\documentclass{article}
\usepackage{iclr2027_conference,times}

\usepackage{amsmath,amsfonts,bm}

\def\eqref#1{equation~\ref{#1}}

\def\1{\bm{1}}

\DeclareMathAlphabet{\mathsfit}{\encodingdefault}{\sfdefault}{m}{sl}
\SetMathAlphabet{\mathsfit}{bold}{\encodingdefault}{\sfdefault}{bx}{n}

\usepackage{hyperref}
\usepackage{url}

\usepackage{booktabs}
\usepackage{graphicx}
\usepackage{subcaption}
\usepackage{multirow}
\usepackage{array}
\usepackage{amssymb}
\usepackage{amsthm}
\usepackage{xcolor}
\usepackage{tikz}
\usepackage{wrapfig}
\usepackage{algorithm}
\usepackage[noend]{algpseudocode}
\usetikzlibrary{arrows.meta,positioning,fit,backgrounds}
\usepackage[capitalize,noabbrev]{cleveref}

\theoremstyle{plain}
\newtheorem{theorem}{Theorem}
\newtheorem{lemma}{Lemma}
\newtheorem{proposition}{Proposition}
\newtheorem{corollary}{Corollary}

\theoremstyle{definition}
\newtheorem{definition}{Definition}
\newtheorem{assumption}{Assumption}
\newtheorem{property}{Property}
\theoremstyle{remark}
\newtheorem{remark}{Remark}

\crefname{assumption}{Assumption}{Assumptions}
\Crefname{assumption}{Assumption}{Assumptions}
\crefname{conjecture}{Conjecture}{Conjectures}
\Crefname{conjecture}{Conjecture}{Conjectures}
\crefname{property}{Property}{Properties}
\Crefname{property}{Property}{Properties}

\newcommand{\myparagraph}[1]{\vspace{0.4em}\noindent\textbf{#1}}

\newif\ifdraft
\draftfalse
\ifdraft
  \newcommand{\todo}[1]{{\color{red}\textbf{[TODO: #1]}}}
  \newcommand{\note}[1]{{\color{blue}\textbf{[Note: #1]}}}
\else
  \newcommand{\todo}[1]{}
  \newcommand{\note}[1]{}
\fi

\newcommand{\ie}{i.e.,\ }

\newcommand{\Chat}{\widehat{\mathcal{C}}}
\newcommand{\Gz}{G_{0}}
\newcommand{\Kset}{\mathcal{K}}
\newcommand{\Meek}[2]{\mathrm{Meek}(#1, #2)}
\newcommand{\Space}{\mathfrak{G}_{\Chat}}
\newcommand{\dirset}[1]{\mathrm{dir}(#1)}
\newcommand{\Ext}[1]{[#1]}
\newcommand{\rval}{r_{\mathrm{val}}}
\newcommand{\rclaim}{r_{\mathrm{claim}}}

\newcommand{\reps}{r_{\varepsilon}}
\newcommand{\rmu}{r_{\mu}}
\newcommand{\kgz}{k_{\Gz}}
\newcommand{\phione}{\varphi_{1}}
\newcommand{\Ostar}{\mathbf{O}}
\newcommand{\taub}{\tau_{b}}
\newcommand{\Pa}{\mathrm{pa}}
\newcommand{\An}{\mathrm{an}}
\newcommand{\De}{\mathrm{de}}

\newcommand{\cn}{\mathrm{cn}}
\newcommand{\doop}[1]{\mathrm{do}(#1)}

\providecommand{\coloneqq}{\mathrel{\mathop{:}}=}

\definecolor{revcolor}{RGB}{0,0,0}
\newcommand{\rev}[1]{\textcolor{revcolor}{#1}}

\definecolor{linkcolor}{RGB}{83,83,182}

\hypersetup
{
  colorlinks=true,
  citecolor=linkcolor,
  linkcolor= linkcolor,%
  urlcolor=blue,
  pdfstartview=FitH,
  pdftitle={},
  pdfauthor={},
  pdfcreator={},
  pdfsubject={},
  pdfkeywords={},     
}

\title{A Diagnostic Radius for Knowledge-Induced Causal Effect Estimation}

\author{%
Seong Woo Ahn$^{1,}$\thanks{Equal contribution.}\ \,$^{,}$\thanks{Corresponding author: \texttt{seong-woo.ahn@centralesupelec.fr}.} \quad
Jos\'e Lucas De Melo Costa$^{1,}$\footnotemark[1] \quad
Alessandro Leite$^{2}$ \quad
Rapha\"el Minato$^{1}$ \\
\textbf{Fabrice Popineau$^{1}$ \quad
Arpad Rimmel$^{1}$ \quad
Bich-Li\^en Doan$^{1}$} \\
$^{1}$Universit\'e Paris-Saclay, CNRS, CentraleSup\'elec, LISN, France \\
$^{2}$INSA Rouen Normandie, LITIS, France
}

\iclrfinalcopy

\begin{document}

\maketitle

\begin{abstract}
Observational causal discovery usually identifies an equivalence class of causal graphs rather than a unique graph. In applied settings, background or expert knowledge can further constrain uncertain edge orientations, after which sound orientation rules propagate their logical consequences. We give a query-specific certificate: the fewest closure orientations that must be contradicted before a fixed adjustment set can fail, conditional on a correct equivalence class, computed exactly by retractions without enumerating the space of knowledge states. On synthetic graphs whose generator spreads instances across radius levels by targeting the treatment's separation from the adjustment set, this breakdown radius tracks survival to corrupted knowledge at a rank correlation of 0.75 to 0.81 under three- and four-tier corruption, against at most 0.14 for structural Hamming distance to the true graph. When the query is instead drawn without targeting separation, the radius ranks survival at 0.29 and the structural proxy separation at 0.34, both well above SHD, with the radius still leading SHD by about 0.3. On published networks, with knowledge scenarios constructed by large language model elicitation, it ranks survival within fixed knowledge states, where knowledge counts are constant. We release code and benchmarks so that a breakdown radius can be reported alongside any causal estimate that relies on an adjustment set.

\end{abstract}

\section{Introduction}
\label{sec:introduction}

From observational data, causal discovery recovers an equivalence class of
graphs, represented by a \emph{completed partially directed acyclic graph}
(CPDAG). Some of its edges are directed; the others stay undirected because the
data cannot decide them. \textcolor{revcolor}{In applied work, an analyst orients the remaining edges.} The analyst asserts orientations they believe to hold, Meek's rules~\citep{meek1995} propagate those assertions to everything they entail, and the result is a maximally oriented partially directed acyclic graph~(MPDAG) from
which a covariate adjustment set $Z$ is read off with the generalized adjustment
criterion~\citep{perkovic2018complete,perkovic2020identifying}, often as the
optimal set of \citet{henckel2022optimal}, and the reported estimate
is adjusted for it.

The assertions that produced $Z$ are checked for consistency with the data and
never against the process that generated it. Meek's algorithm either returns a valid MPDAG
or reports a contradiction; it cannot ask whether an asserted orientation is the
one that holds in the world, because the data are silent on those edges. Expert knowledge is also
variable: two analysts rarely supply the same claims, and an elicited language
model supplies yet another set. The data
cannot flag a wrong claim on these edges, but they do fix the space of claims
an analyst could make, and within that space the dependence of the conclusion
on the claims actually made can be measured.

We measure it,\footnote{Code and benchmarks: \url{https://github.com/chrisahn99/ck-radius}.} in the spirit of sensitivity
analysis~\citep{rosenbaum2002observational,cinelli2020sensitivity} and of the
breakdown point of robust statistics. Rosenbaum's $\Gamma$ states how much hidden bias a
matched comparison tolerates; we state how many orientation errors, with the skeleton fixed by
the data, an adjustment set tolerates. Fix the analyst's graph $\Gz$ and the adjustment set
$Z$ read from it, and consider the knowledge states they could have
reached by withholding a claim, reversing one, or adding one they had declined
to make. Each consistent revision is an MPDAG for the same CPDAG, and each either admits
$Z$ or does not. Following \citet{taeb2025posets}, we order these states by the
models they represent and measure distance by elementary revisions. The
\emph{breakdown radius} $\rval$ is then the distance from $\Gz$ to the nearest
state in which $Z$ is no longer a valid adjustment set: the fewest elementary revisions of the
analyst's closure orientations that can invalidate the conclusion. It is computed from
the analyst's own inputs, with no appeal to the data-generating graph.

The robustness of an adjustment set is a separate property from the accuracy of the knowledge
behind it. Benchmarks of elicited knowledge score its agreement with a published
graph~\citep{zhou2024causalbnbench,kitson2026pdg}, a score that needs the graph the analyst
lacks. The radius scores the conclusion itself and, like a sensitivity
parameter, is reported beside the estimate.

\myparagraph{Contributions.}
\begin{itemize}
  \item We equip the space of knowledge
  states that a CPDAG admits with a model-oriented metric and define the breakdown
  radius of a committed adjustment set on it (\Cref{sec:distance}).
  \item We prove that failure
  is upward-closed on a join-semilattice whose closure operator has the
  anti-exchange property, so the nearest failure is reached by retracting
  orientations, and that distance on this space is an orientation Hamming
  distance. Infinite robustness is decided by a single adjustment-criterion call
  on $\Chat$, and a finite radius is found exactly by retractions, with a SAT
  certificate when the failure is not nearby (\Cref{sec:tractability}).
  \item On published networks with knowledge elicited from language models,
  $\rval$ ranks survival within a fixed knowledge state, where the number of
  claims is constant (\Cref{sec:real}). On synthetic graphs it ranks survival
  far better than the structural Hamming distance (SHD) to the data-generating
  graph, and keeps ranking it when separation, a structural stand-in that is
  often undefined on published networks, is held fixed (\Cref{sec:synthetic}).
\end{itemize}
\Cref{sec:epsilon} carries the same geometry to the effect scale. Under a linear-Gaussian
model, inside the region $\rval$ certifies, the reported effect carries no identification
bias, and a mean-bias profile illustrates how analyses sharing a radius can differ.

\section{Related work}
\label{sec:related}

\myparagraph{CPDAGs with background knowledge.}
\citet{meek1995} gave the orientation rules and the consistency test for
asserted orientations, and
\citet{perkovic2017cpdag,perkovic2020identifying,perkovic2018complete}
characterise the resulting MPDAGs, effect identification in them and their
valid adjustment sets. MPDAGs also arise from tiered or interventional
knowledge \citep{scheines1998tetrad,hauser2012characterization}, and discovered
graphs are marginalised after discovery \citep{bang2026marginalising}.
Methods that make discovery robust to unreliable knowledge
\citep{hyttinen2014asp,wang2026robust,long2023imperfect,li2024weakly,ejaz2025lges}
change what discovery returns, whereas the radius takes the discovered graph as
given (\Cref{app:related}). \citet{taeb2025posets} already define covering-graph distances, including for
MPDAGs, and apply metric neighbourhoods to the robustness of covariate
adjustment under graph misspecification, the closest predecessor of this work.
We apply their model-oriented distance construction to the poset of
orientation-knowledge states compatible with a fixed CPDAG, ordered as sets of
compatible causal DAG hypotheses rather than observational distributions. Unlike
their unrestricted MPDAG poset, which is not graded, this one is graded; this
gives the distance in closed form and an exact computation of the distance to a
query's failure boundary (\Cref{sec:tractability}). \citet{padh2025assumed}
bound a causal query over a collection of plausible graphs, a broader
graph-uncertainty optimisation where we instead give an exact
orientation-error-budget certificate for one fixed set; \citet{henckel2024gadjid}
give an adjustment-based distance between two graphs for evaluating a learned
graph, not the distance from a knowledge state to the failure of a fixed
adjustment set.

\myparagraph{Knowledge elicited from language models.}
Benchmarks score the orientations language models give against published graphs
\citep{zhou2024causalbnbench,kitson2026pdg,kiciman2023causal,vashishtha2023causalorder};
prior-data fitted networks estimate effects in a forward pass, one given
a partial graph \citep{balazadeh2025causalpfn,robertson2025dopfn,reuter2026usewhat}.

\myparagraph{Robustness of adjustment and sensitivity analysis.}
Existing work tests disagreement between valid adjustment sets
\citep{su2022robustness}, selects sets under graph uncertainty
\citep{hu2025adjustment}, or enumerates the effects an equivalence class admits
\citep{maathuis2009,guo2021minimal}, all for fixed knowledge; the radius varies
it. Sensitivity analysis asks how strong an unmeasured confounder must be to
overturn a conclusion
\citep{rosenbaum2002observational,cinelli2020sensitivity,javurek2026amortizing}
; the radius asks it of background knowledge.

\section{Preliminaries}
\label{sec:preliminaries}

We follow \citet{pearl2009causality} and \citet{spirtes2000causation};
the notation is collected in App.~\Cref{tab:notation}. A causal
directed acyclic graph (DAG) over $\mathcal{V} = \{X_1,\dots,X_d\}$ encodes
direct causal influences, with parents, ancestors and descendants $\Pa$, $\An$,
$\De$. Under the Markov and faithfulness assumptions, DAGs encoding the same
conditional independencies form a Markov equivalence class, represented by a
CPDAG sharing their skeleton and v-structures
\citep{andersson1997characterization}. Background knowledge that constrains
further orientations refines the class to an MPDAG
\citep{meek1995,perkovic2017cpdag}. We write $\Ext{G}$ for the DAGs an MPDAG $G$
represents and $\dirset{G}$ for its directed edges.

\myparagraph{Meek closure and closure orientations.}
Meek's rules R1--R4 orient an undirected edge whenever the alternative would
create a new v-structure or a directed cycle. We write $\Meek{\Chat}{\Kset}$ for
the MPDAG obtained by imposing orientations $\Kset$ on a CPDAG $\Chat$ and closing
under R1--R4, and call $\Kset$ \emph{consistent} when this does not fail. Closure
propagates consequences, so the MPDAG generally carries more orientations than
were asserted. We call
\begin{equation}
  \label{eq:closureorientations}
  \Kset_{G} \;\coloneqq\; \dirset{G} \setminus \dirset{\Chat}
\end{equation}
the \emph{closure orientations} of $G$, so that
$\Kset \subseteq \Kset_{\Meek{\Chat}{\Kset}}$.

\myparagraph{Adjustment.}
For the effect of $X$ on $Y$, a set $Z$ is a valid adjustment set in an MPDAG $G$
when it satisfies the generalized adjustment criterion
\citep{perkovic2018complete,perkovic2020identifying}, equivalently when it is
valid in every DAG of $\Ext{G}$; the effect is identified by adjustment in
$G$ if and only if such a set exists. Among valid sets we use the optimal set
$\Ostar$, whose efficiency interpretation depends on the estimation regime
\citep{henckel2022optimal,rotnitzky2020efficient}. Because validity is universal
over $\Ext{G}$, withdrawing an orientation enlarges $\Ext{G}$ and can only make
validity harder to satisfy.

\myparagraph{Standing assumptions.}
We assume causal sufficiency and correct conditional independence information, so
the skeleton and v-structures of $\Chat$ are given and are not themselves
perturbed. Background knowledge is orientation knowledge about the edges the data
left undirected.

\section{The geometry of knowledge states and the breakdown radius}
\label{sec:distance}

An analyst holds an estimated CPDAG $\Chat$, asserts orientations $\Kset$ for
edges the data left undirected, obtains $\Gz = \Meek{\Chat}{\Kset}$, chooses a valid
adjustment set $Z$ for a query $(X,Y)$ in $\Gz$ (in what follows the optimal
adjustment set), and holds $Z$ fixed for estimation. This section builds the space
in which $\Gz$ sits and measures how far $Z$ is from failing.

\begin{figure}[t]
  \centering
  \includegraphics[width=\textwidth]{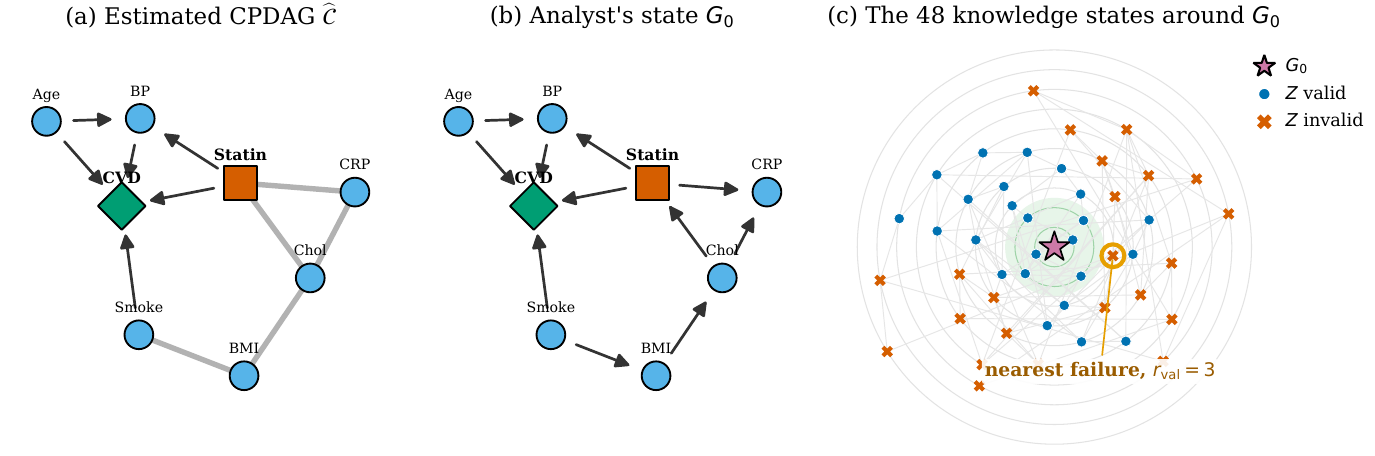}
  \footnotesize
  \caption{The committed set survives every knowledge state within two revisions of $\Gz$; the
  nearest failure lies at $\rval=3$. (a)~Estimated CPDAG; grey edges are undirected.
  (b)~$\Gz$ after Meek closure of four asserted orientations. (c)~The $48$ knowledge states in
  shells by distance from $\Gz$; edges are covering pairs, and the shaded region, where
  $Z=\{\texttt{Age},\texttt{Smoke}\}$ is valid throughout, is the certified region.}
  \label{fig:example}
\end{figure}

\myparagraph{A running example.}
Consider the effect of statin therapy on cardiovascular events, with eight
variables \texttt{Age},
\texttt{Smoke}, \texttt{BMI}, \texttt{Chol} (cholesterol), \texttt{CRP} (an
inflammation marker), \texttt{Statin} (treatment $X$), \texttt{BP} and
\texttt{CVD} (outcome $Y$). The CPDAG (\Cref{fig:example}a) has six compelled
edges and five undirected ones forming a single component on
$\{\texttt{Smoke},\texttt{BMI},\texttt{Chol},\texttt{CRP},\texttt{Statin}\}$, so
the data do not say whether inflammation precedes or follows treatment. The
analyst asserts $\texttt{Smoke}\to\texttt{BMI}$, $\texttt{BMI}\to\texttt{Chol}$,
$\texttt{Chol}\to\texttt{CRP}$ and $\texttt{Statin}\to\texttt{CRP}$ (statins
lower CRP). Meek closure orients all five edges, adding
$\texttt{Chol}\to\texttt{Statin}$ on the analyst's behalf
(\Cref{fig:example}b), so $|\Kset|=4$ while $|\Kset_{\Gz}|=5$. The optimal
adjustment set is $Z=\{\texttt{Age},\texttt{Smoke}\}$.

\myparagraph{Elementary moves.}
The skeleton and v-structures are fixed by the data, so knowledge can change only
the orientation of undirected edges; an assertion that contradicts a compelled
edge is inconsistent with the data, and Meek's algorithm already rejects it. Two
\emph{atomic moves} remain: orient an undirected edge, or retract (un-orient) a
closure orientation. A reversal costs two
moves. Moves act on the closure $\Kset_{\Gz}$: an orientation that R1--R4
entailed is as revisable as one the analyst stated.

\begin{definition}[Knowledge states]
\label{def:space}
The \emph{space of knowledge states} induced by $\Chat$ is
$\Space = \{\,\Meek{\Chat}{\Kset} : \Kset \text{ consistent with } \Chat\,\}$;
equivalently, $G \in \Space$ if and only if
$\Meek{\Chat}{\Kset_G} = G$.
\end{definition}

The fixpoint test enforces $\Ext{G}\subseteq\Ext{\Chat}$. Weaker tests, that
$G$ is an MPDAG in its own right or that its undirected part is chordal, admit
graphs outside the class (\Cref{app:theory}). Following
\citet{taeb2025posets}, we order states by the models they represent,
\begin{equation}
  G_1 \preceq G_2 \iff \Ext{G_1} \subseteq \Ext{G_2},
\end{equation}
so more knowledge means a lower element, with $\Chat$ at the top and the
DAGs of the class at the bottom. We write $G_1 \lessdot G_2$ when $G_2$ covers
$G_1$; covering pairs form the \emph{neighbour graph}.

\begin{definition}[Distance]
\label{def:distance}
$d(G,H)$ is the length of a shortest path between $G$ and $H$ in the neighbour
graph: the least number of elementary revisions carrying one knowledge state to
the other.
\end{definition}

Every state is joined to $\Chat$ by a chain of covering pairs, so the neighbour
graph is connected and $d$ is a metric on $\Space$ (\Cref{cor:distance} gives it
in closed form). The running example has $48$ states and $96$ covering pairs.

\begin{definition}[Breakdown radius]
\label{def:radius}
Let $\Gz = \Meek{\Chat}{\Kset}$ be the analyst's knowledge state, and let
$Z \subseteq \mathcal{V}\setminus\{X,Y\}$ be a valid adjustment set for $(X,Y)$
in $\Gz$; in this paper we take $Z$ to be the optimal adjustment set of $\Gz$. Holding $Z$ fixed, its breakdown radius is
\begin{equation}
  \rval \;=\; \min\bigl\{\, d(\Gz, G) \;:\; G \in \Space,\;
  Z \text{ is not a valid adjustment set for } (X,Y) \text{ in } G \,\bigr\},
\end{equation}
with $\rval = \infty$ when no state invalidates $Z$. Since $Z$ is valid in
$\Gz$, $\rval \ge 1$.
\end{definition}

The claims the radius counts are the orientations of the closure
$\Kset_{\Gz}$, whether the analyst stated them or Meek's rules entailed them from
what was stated.\footnote{Elicited claims, $|\Kset| \le |\Kset_{\Gz}|$, are a different unit
(\Cref{sec:rclaim}).}

\begin{remark}[Reading the radius]
\label{rem:units}\label{rem:quantifier}
$\rval=k$ asserts that \emph{some} revision of $k$ closure orientations
invalidates $Z$ and that no revision of fewer does. The states within distance
$\rval-1$ are certified, so $\rval-1$ revisions are safe and a radius of one
means that no revision is guaranteed safe. The radius locates the nearest
failure; it does not say which orientation the analyst got wrong, and it counts
closure orientations, not elicited claims. Nor does failure of the committed
$Z$ \rev{at an arbitrary state} mean failure of identification: another adjustment set may remain valid
\rev{there, although not at a state above $\Gz$, and so not at any nearest failing state (\Cref{prop:sameradius})}.
\end{remark}

In the running example $\rval = 3$ (\Cref{fig:example}c). A nearest failing
state retracts $\texttt{BMI}\to\texttt{Chol}$, $\texttt{Smoke}\to\texttt{BMI}$
and $\texttt{Chol}\to\texttt{Statin}$, the last supplied by closure rather than
asserted: without all three, the data cannot rule out that \texttt{Statin} is
an ancestor of the confounder block, so \texttt{Smoke} may be downstream of
treatment and adjusting for it invalid. Withdrawing any one or two of them
leaves $Z$ valid.

\section{Exact computation by retraction search}
\label{sec:tractability}\label{sec:heuristic}

\begin{figure}[t]
\centering
\includegraphics[width=\textwidth]{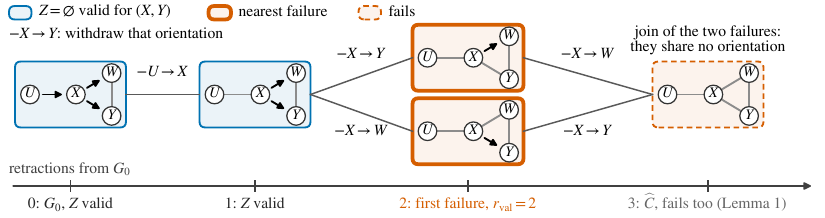}
\caption{\rev{A four-node walkthrough of \Cref{sec:tractability}, query $(X,Y)$, $Z=\varnothing$. Each column holds the states reached from $\Gz$ by that many retractions. A retraction removes one closure orientation (edge labels), and the join of two states keeps the orientations they share. Failure is upward-closed. The radius is the first level with a failure, $\rval=2$; the rightmost state is $\Chat$.}}
\label{fig:walkthrough}
\end{figure}

Evaluating \Cref{def:radius} by enumerating $\Space$ is feasible only for small
examples: the space grows exponentially in the number of undirected edges, and
building its covering relation is quadratic in its size. We show that the search
can be confined to states obtained from $\Gz$ by \emph{withdrawing}
orientations. All proofs are in \Cref{app:proofs,app:antiexchange}, with a map of
how the results depend on one another in \Cref{app:map}. \rev{\Cref{fig:walkthrough} draws such retractions on four nodes.}

\begin{lemma}[Failure is upward-closed]
\label{lem:upward}
If $Z$ is invalid in $G$ and $G \preceq G'$, then $Z$ is invalid in $G'$.
\end{lemma}

\begin{lemma}[Join-semilattice]
\label{lem:join}
For $G, H \in \Space$, $G \vee H = \Meek{\Chat}{\Kset_G \cap \Kset_H}$ is the
least upper bound of $G$ and $H$, so $\Space$ is a join-semilattice with maximum
$\Chat$.
\end{lemma}

Write $\mathrm{cl}(S) = \Kset_{\Meek{\Chat}{S}}$ for the closure operator that
Meek's rules induce on sets of orientations. The order is well behaved because
this operator never lets two new orientations force each other.

\begin{proposition}[Anti-exchange]
\label{prop:antiexchange}
Fix $H \in \Space$. On the ground set $\Kset_H$, $S \mapsto \mathrm{cl}(S) =
\Kset_{\Meek{\Chat}{S}}$ for $S \subseteq \Kset_H$ is an anti-exchange closure
operator: for closed $S \subseteq \Kset_H$ and distinct $x,y \in \Kset_H
\setminus S$, if $y \in \mathrm{cl}(S \cup \{x\})$ then
$x \notin \mathrm{cl}(S \cup \{y\})$.
\end{proposition}

What the search uses is its consequence: every covering step adds or removes
exactly one orientation, so the order is graded by the corank $|\Kset_G|$
(decreasing upward); the rank is $\rho(G) = m - |\Kset_G|$, for $m$ the number
of undirected edges of $\Chat$.

\begin{theorem}[Monotone reachability]
\label{thm:monotone}
If $\rval<\infty$, a nearest failing state is reachable from $\Gz$ by a
path that only retracts orientations. Hence $\rval$ equals the least number of retractions from $\Gz$
that invalidates $Z$.
\end{theorem}

The reason is that the join of $\Gz$ with a nearest failing state also fails
(\Cref{lem:upward}) and is no farther from $\Gz$, and gradedness reaches it by
single retractions.

\begin{corollary}[Distance and the radius, in closed form]
\label{cor:distance}
For $G,H \in \Space$: (a)~$d(G,H) = |\Kset_G \triangle \Kset_H|$, the number of
closure orientations that one of the two states holds and the other does not
($\triangle$ is the symmetric difference), so orienting or retracting one edge
costs one and reversing one costs two. (b)~$\rval = \infty$ if and only if $Z$ is a valid
adjustment set in $\Chat$; otherwise $\rval \le |\Kset_{\Gz}|$. (c)~$\rval =
\min\{\, |\Kset_{\Gz}\setminus\dirset{D}| : D \in \Ext{\Chat},\ Z \text{ invalid
for } (X,Y) \text{ in } D \,\}$.
\end{corollary}

Part (c) reads as an orientation-error budget: if the true DAG lies in
$\Ext{\Chat}$ and contradicts fewer than $\rval$ closure orientations of
$\Gz$, $Z$ is a valid adjustment set in it.

\Cref{thm:monotone} uses only that failure is upward-closed, so the same search
also finds the nearest state whose worst-case bias exceeds a tolerance
(\Cref{sec:epsilon}).

\begin{lemma}[Order identification]
\label{lem:orderid}
For $G, H \in \Space$, $\Ext{G} \subseteq \Ext{H}$ if and only if
$\dirset{H} \subseteq \dirset{G}$.
\end{lemma}

By \Cref{lem:orderid}, covers are generated by set arithmetic on $\Kset_G$, and
validity in an MPDAG is decided in polynomial time by the adjustment criterion,
without listing $\Ext{G}$.

\begin{algorithm}[t]
\caption{Breakdown radius $\rval(\Chat,\Kset,X,Y,Z)$}
\label{alg:radius}
\footnotesize
\begin{algorithmic}[1]
\State $\Gz \gets \Meek{\Chat}{\Kset}$; if $Z$ invalid in $\Gz$, \Return \textsc{InvalidInput}
  \Comment{status, not a radius}
\State if $Z$ valid in $\Chat$, \Return $\infty$
  \Comment{\Cref{cor:distance}(b)}
\State $\mathcal{F} \gets \{\Kset_{\Gz}\}$
  \Comment{frontier of closed orientation sets}
\For{$k = 1, 2, \dots, b$} \Comment{upward search, depth budget $b$}
  \State $\mathcal{F} \gets \{S\setminus\{e\} : S\in\mathcal{F},\ e\in S,\ \mathrm{cl}(S\setminus\{e\}) = S\setminus\{e\}\}$
  \Comment{covers (\Cref{thm:monotone})}
  \If{some $S\in\mathcal{F}$ has $Z$ invalid in $\Meek{\Chat}{S}$}
    \Return $k$ \Comment{with $\Meek{\Chat}{S}$ as witness}
  \EndIf
\EndFor
\For{$k = b+1, \dots, |\Kset_{\Gz}|-1$} \Comment{SAT certificate}
  \If{\textsc{Sat}(closed $S\subseteq\Kset_{\Gz}$, $|\Kset_{\Gz}\setminus S|\le k$, $Z$ invalid in $\Meek{\Chat}{S}$)}
    \Return $k$
  \EndIf
\EndFor
\State \Return $|\Kset_{\Gz}|$ \Comment{retracting to $\Chat$, which fails}
\end{algorithmic}
\end{algorithm}

\myparagraph{The algorithm.} A single adjustment-criterion call on $\Chat$
settles whether $\rval$ is finite (\Cref{cor:distance}(b)). Otherwise
\Cref{alg:radius} runs a breadth-first search over retractions and stops at the
first shell that contains a failure. Beyond a small depth budget it asks a SAT
solver whether a failure lies within $k$ retractions; an unsatisfiable answer
certifies that none does (\Cref{app:encodings}). Both stages are exact, the
budget affects running time only. The search avoids building the whole space.
\rev{\Cref{app:complexity} analyses the cost of the search and complexity of the problem, \Cref{app:computation} reports running times.}

\section{The radius ranks survival under corrupted knowledge}
\label{sec:simulation}

\providecommand{\aucfrac}{\mathrm{AUC}}
\providecommand{\aucfracfail}{\mathrm{AUC}_{\mathrm{alarm=fail}}}
\providecommand{\kacc}{k_{\mathrm{acc}}}
\providecommand{\arate}{a_{\mathrm{rate}}}

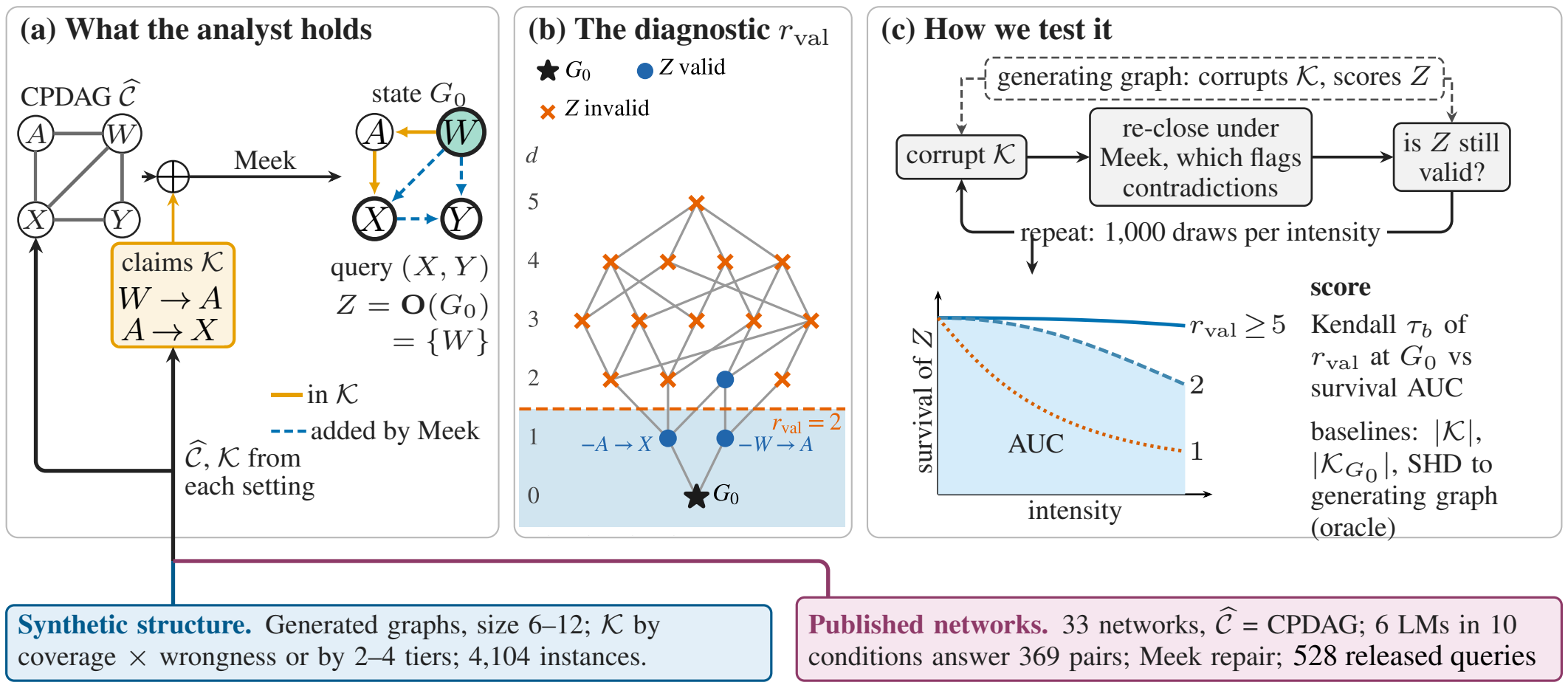
\begin{figure}[t]
  \centering
  \begin{tikzpicture}
  \node[anchor=south west,inner sep=0pt] (protoimg) at (0,0) {\includegraphics[width=\textwidth]{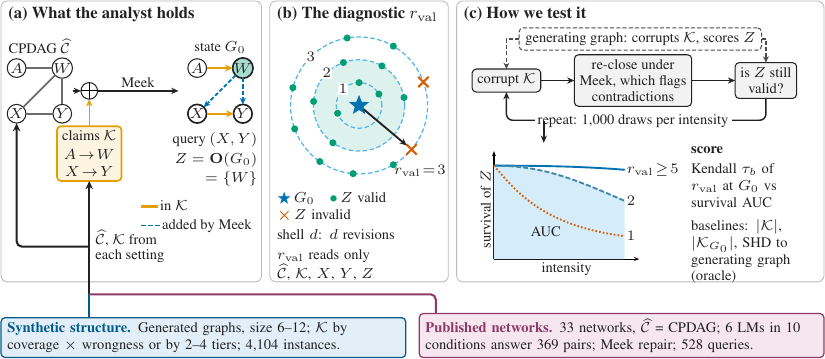}};
  \begin{scope}[x={(protoimg.south east)},y={(protoimg.north west)}]
    \fill[white] (131.5/396,1-11.0/172.154) rectangle (213.0/396,1-134.6/172.154);
    \node[inner sep=0pt] at (172.2/396,1-72.8/172.154) {\includegraphics[width=0.2091\textwidth]{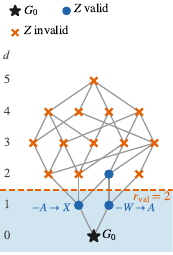}};
    \fill[fill={rgb,255:red,246;green,230;blue,239}] (326.6/396,1-170.2/172.154) rectangle (390.8/396,1-162.4/172.154);
    \node[text=revcolor,font=\fontsize{7.6}{9}\selectfont,anchor=base west,inner sep=0pt] at (327.0/396,1-167.6/172.154) {528 released queries};
  \end{scope}
  \begin{scope}[shift={(protoimg.north west)}, x=0.0025253\textwidth, y=-0.0025253\textwidth,
      tv/.style={circle, draw={rgb,255:red,34;green,34;blue,34}, fill=white, inner sep=0pt, minimum size=9pt, font=\fontsize{8.6}{10}\selectfont},
      clm/.style={-{Latex[length=3.2pt,width=3pt]}, draw={rgb,255:red,230;green,159;blue,0}, line width=0.9pt, shorten >=0.3pt},
      mk/.style={-{Latex[length=3.2pt,width=3pt]}, draw={rgb,255:red,0;green,114;blue,178}, line width=0.8pt, dash pattern=on 2.2pt off 1.3pt, shorten >=0.3pt}]
    \draw[draw={rgb,255:red,108;green,108;blue,108}, line width=0.8pt] (8.1,37.2) -- (8.1,50.1);
    \fill[white] (88.4,27.2) rectangle (122.8,61.2);
    \node[tv, line width=0.5pt] (pa) at (94.5,32.6) {$A$};
    \node[tv, line width=1.1pt, fill={rgb,255:red,166;green,221;blue,206}] (pw) at (116.6,32.6) {$W$};
    \node[tv, line width=1.1pt] (px) at (94.5,54.7) {$X$};
    \node[tv, line width=1.1pt] (py) at (116.6,54.7) {$Y$};
    \draw[clm] (pw) -- (pa);
    \draw[clm] (pa) -- (px);
    \draw[mk] (pw) -- (px);
    \draw[mk] (pw) -- (py);
    \draw[mk] (px) -- (py);
    \fill[fill={rgb,255:red,252;green,243;blue,224}] (29.3,70.6) rectangle (56.2,86.8);
    \node[font=\fontsize{8.4}{10}\selectfont, inner sep=0pt] at (42.4,74.9) {$W\,{\to}\,A$};
    \node[font=\fontsize{8.4}{10}\selectfont, inner sep=0pt] at (42.4,82.9) {$A\,{\to}\,X$};
  \end{scope}
  \end{tikzpicture}
  \caption{One protocol for both experiments. (a)~What the analyst holds.
  (b)~The radius, which reads only $\Chat$, $\Kset$, $X$, $Y$ and $Z$\rev{, for the toy of (a): all $17$ states above $\Gz$ from its enumeration, in rows by the number $d$ of retracted orientations. Retracting the orientation of either claim, or of both, while the orientations added by Meek are kept, leaves $Z$ valid; each nearest failure retracts two orientations, at least one of them added by Meek, so $\rval=2$}.
  (c)~Each corrupted draw is re-closed and $Z$ scored there; the survival AUC
  is ranked against $\rval$ and the baselines by Kendall's $\taub$.}
  \label{fig:protocol}
\end{figure}

\textcolor{revcolor}{We test whether a larger radius predicts that the committed set $Z$ remains a valid adjustment set as the analyst's claims are corrupted more heavily. Survival is assessed in the corrupted, re-closed knowledge state, not in the data-generating DAG, and is summarised by the survival AUC of Section~\ref{sec:protocol}. We run this test in two settings sharing one protocol (\Cref{fig:protocol}): synthetic structure (\Cref{sec:synthetic}) and published structures with elicited knowledge (\Cref{sec:real})}. The radius reads only $(\Chat,\Kset,X,Y,Z)$; the data-generating DAG only builds the CPDAG and corrupts knowledge.

\subsection{Protocol}
\label{sec:protocol}\label{sec:survival-protocol}

\myparagraph{Survival.} We commit $Z$ at $\Gz$ and corrupt the claims at a grid of intensities, $1{,}000$ draws per point, re-closing each draw under Meek's rules. Survival is scored in that corrupted, re-closed state, with the same adjustment criterion as the radius: $Z$ survives a draw when it is still a valid adjustment set there, and the survival AUC is the surviving fraction, averaged over a ten-point intensity grid. Survival measures whether the adjustment guarantee holds, conditional on the corruption being consistent -- not the probability that $Z$ is valid in the data-generating DAG. Draws with no consistent MPDAG are set aside, as $\rval$ is defined on consistent states. Two error classes are simulated:
\begin{itemize}\setlength{\itemsep}{0pt}\setlength{\topsep}{2pt}\setlength{\parsep}{0pt}
  \item \emph{flip} errors reverse claims independently at random;
  \item \emph{tiered} errors misplace variables within an ordering the analyst holds, so errors are block-correlated, as when an analyst imports a wrong causal story.
\end{itemize}

\myparagraph{Predictors.} Each predictor, taken at the uncorrupted state, is scored by Kendall's $\taub$ with the survival AUC. Two predictors are the analyst's counts $|\Kset|$ and $\kgz=|\Kset_{\Gz}|$; two grade accuracy, as benchmarks of elicited knowledge do~\citep{zhou2024causalbnbench,kitson2026pdg}: the SHD from $\Gz$ to the data-generating graph (raw sign; survival tracks the guarantee, not correctness, so accuracy need not predict it) and the claim accuracy $\kacc$, and neither is available to an analyst. The fifth is a structural stand-in for the radius that an analyst could read off the graph without any search: the \emph{separation} $s$, the length of a shortest path from $X$ to a member of $Z$ inside $X$'s undirected component of $\Chat$. Few orientations lie between $X$ and $Z$ when $s$ is small, so small $s$ suggests a nearby failure; but $s$ certifies nothing, names no orientation, and is undefined when no member of $Z$ lies in that component. It tests whether the exact search buys anything over reading the graph. Head-to-head comparisons use a paired bootstrap of the difference in $\taub$, and App.~\Cref{tab:protocol} gives every setting of both experiments.

\subsection{Verification on synthetic structure}
\label{sec:synthetic}\label{sec:ranking}

Among admissible queries drawn without targeting separation, $66\%$ have $\rval=1$, which
leaves little to rank, so the generator places the query at the minimum, median or maximum
achievable separation to spread instances across radius levels. It spans $4{,}104$ instances ($32.8$M draws; \Cref{tab:protocol}).

\begin{figure}[t]
  \centering
  \includegraphics[width=0.8\textwidth]{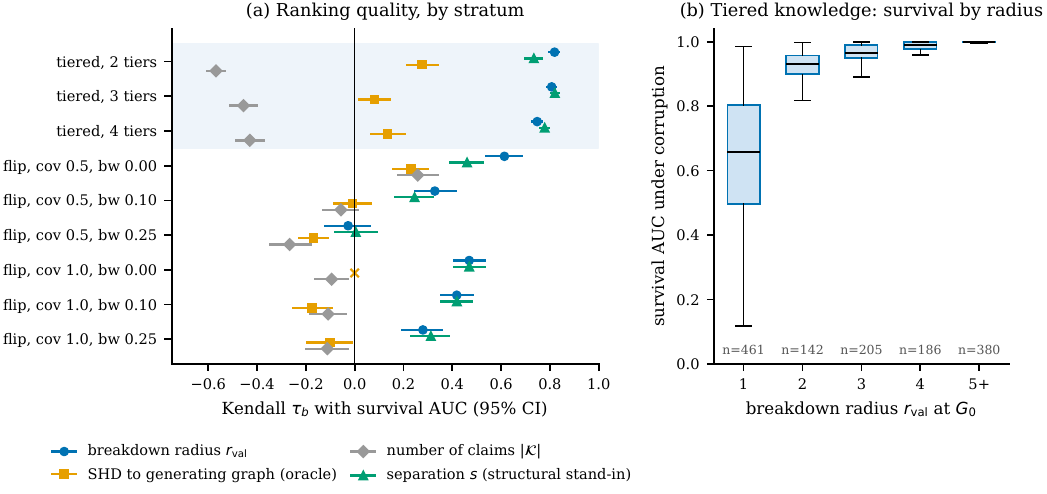}
  \caption{The radius ranks survival at $\taub$ of $0.75$--$0.81$ at three and
  four tiers, against at most $0.14$ for SHD to the data-generating graph;
  the two-tier value reflects corruptions that change nothing (\Cref{sec:synthetic}). (a)~Kendall $\taub$ between each predictor and survival AUC, per
  stratum, $95\%$ instance-bootstrap intervals ($2{,}000$ resamples); tiered
  strata shaded, cov is coverage, bw base wrongness; the cross marks a
  stratum where SHD is constant ($\Gz$ is the data-generating DAG). (b)~Survival
  AUC under tiered corruption by the radius at $\Gz$ ($1{,}374$ instances).}
  \label{fig:ranking}
\end{figure}

\myparagraph{Tiered knowledge.} At three and four tiers $\rval$ ranks survival at
$\taub=0.81$ and $0.75$ ($480$ instances each, intervals within $\pm0.02$), against $0.08$ and
$0.14$ for SHD (\Cref{fig:ranking}a), and still at $0.76$ and $0.75$ on corruptions that change
the closure. At two tiers the whole-sample $0.82$ (SHD $0.28$) falls to $-0.03$ on such
corruptions: there it measures how often a relocation changes nothing (\Cref{app:experiments}).
The claim count ranks survival negatively ($-0.57$ to $-0.43$; App.~\Cref{tab:synth-paired}),
and median survival AUC rises from $0.66$ at $\rval=1$ to $1.00$ at $\rval\ge5$
(\Cref{fig:ranking}b).

\myparagraph{Independent flips.} Flips are harder: $84\%$ of draws are contradictions Meek
closure flags. $\rval$ still ranks survival positively in five of six flip strata, $\taub$
from $0.28$ to $0.61$ (\Cref{fig:ranking}a), leading SHD under either sign wherever it varies, and the claim
count by $+0.24$ to $+0.56$ (App.~\Cref{tab:synth-paired}). The exception is half coverage
with $25\%$ base wrongness, where knowledge is sparse and already wrong and the negated single-claim fragility
$-\phione$ beats $\rval$ by $0.37$ (App.~\Cref{tab:synth-paired}).

\myparagraph{The radius against its structural stand-in.} Separation ranks survival at least as
well as the radius: slightly but significantly better at three and four tiers on this generator
(\Cref{fig:ranking}a, App.~\Cref{tab:synth-paired}) and when the query is drawn uniformly ($480$
instances, \Cref{app:unconfounded}: pooled $\taub=0.34$ vs.\ $0.29$, both leading SHD), so where $s$ is defined reading the graph is a good heuristic. The radius is exact
($\rval\le s$ on every tiered instance of the main sweep), names orientations whose retraction breaks $Z$,
and ranks survival at fixed $s$ ($0.49$ tiered, $0.38$ flips) while $s$ barely does at fixed
$\rval$ (\Cref{app:experiments}).

\subsection{Validation on published networks with elicited knowledge}
\label{sec:real}

\myparagraph{Elicitation and release.}\label{sec:elicitation} On published Bayesian
networks and DAGs from applied studies, one fixed questionnaire asks, for each chain component of at most twenty nodes, for a causal order, read as an
orientation or a decline on each of $369$ undirected pairs. Six language models answer it
under ten conditions, two with scrambled names (App.~\Cref{tab:conditions}), with Qwen2.5 7B as
primary. Inconsistent answers are repaired by dropping the least confident
orientations; states, questionnaire and answers are released with a datasheet
(\Cref{app:datasheet}). Survival is scored as on synthetic structure. \rev{On the $528$ released queries, chosen from the CPDAG alone, the radius ranks survival within knowledge states at $\taub=0.63$ $[0.45, 0.76]$ ($731$ units in $88$ states on $18$ networks; \Cref{app:datasheet}).} The
scrambled-name control of \citet{kitson2026pdg} detects no memorisation at 7B or
72B, and the elicited orientations are not significantly more accurate than matched random ones,
which the diagnostic does not require (App.~\Cref{tab:memorisation}).

\begin{table}[t]
  \centering
  \footnotesize
  \setlength{\tabcolsep}{4pt}
  \caption{On published networks the radius ranks survival, including inside a fixed knowledge
  state. Kendall $\taub$ [95\% CI] with the survival AUC, network-cluster bootstrap, on the
\rev{full cohort, including the $94$ valid empty committed sets (\Cref{app:experiments})}. Pooled:
  eight real-name conditions ($\rev{2{,}516}$ units, $24$ networks); balanced: $\rev{38}$ queries
  scorable in all eight ($\rev{304}$ units, $7$ networks); within state: inside each network and
  condition ($\rev{2{,}067}$ units, $\rev{93}$ states, $18$ networks). Separation is scored only where
  defined ($\rev{1{,}483}$, $\rev{152}$ and $\rev{1{,}307}$ units); there, within state, $\rval$ scores $0.68$
  and $s$ $\rev{0.45}$. Bold: interval excludes zero.}
  \label{tab:real-pooled}\label{tab:balanced}
  \begin{tabular}{lccc}
    \toprule
    predictor & pooled & balanced & within state \\
    \midrule
    $\rval$ & \textbf{+0.324 [0.130, 0.488]} & \textbf{+0.397 [0.141, 0.621]} & \textbf{+0.429 [0.071, 0.687]} \\
    $\kgz$ & \textbf{+0.186 [0.044, 0.311]} & +0.356 [$-$0.032, 0.526] & constant \\
    $|\Kset|$ & \textbf{+0.161 [0.041, 0.309]} & +0.316 [$-$0.094, 0.453] & constant \\
    SHD, generating graph (oracle) & +0.026 [$-$0.104, 0.179] & +0.211 [$-$0.169, 0.456] & constant \\
    separation $s$, where defined & +0.255 [$-$0.056, 0.484] & +0.050 [$-$0.067, 0.251] & +0.454 [$-$0.196, 0.594] \\
    claim accuracy $\kacc$ (oracle) & +0.039 [$-$0.103, 0.174] & -- & constant \\
    \bottomrule
  \end{tabular}
\end{table}

\myparagraph{Ranking.}\label{sec:cardinality}\label{sec:contradictions} Within a single
knowledge state, $|\Kset|$, $\kgz$, SHD and $\kacc$ are constant; the radius still ranks survival there (\Cref{tab:real-pooled}, within state; permutation
$p<0.001$). Its interval stays above zero with any single network removed, and scrambled names
give a similar value, so we find no evidence that the ranking rests on recall of the networks
(\Cref{app:elicited}). On the balanced panel, which fixes the query set across conditions, the
counts' intervals include zero, though paired differences are not significant
(\Cref{app:experiments}). Pooled over the eight real-name conditions the radius beats SHD to the
generating graph by \rev{$+0.30$ $[0.06, 0.49]$}; its lead over the counts is not significant.
\rev{A pipeline error had excluded $94$ eligible records with valid empty sets; the tables
include them, and without them the pooled and within-state values are $0.32$ $[0.12, 0.48]$
and $0.42$ $[0.05, 0.68]$ (\Cref{app:experiments}).}
Separation is the only other predictor that varies within a state, and it is undefined on \rev{$37\%$}
of the within-state units; where defined, the radius's paired lead over it is \rev{$+0.23$
$[0.07, 0.98]$} ($15$ network clusters).

\section{From breakdown to magnitude: the radius on the effect scale}
\label{sec:epsilon}\label{sec:epsilon-mean}\label{sec:epsilon-worstcase}

How far can an estimate move once the committed set is no longer guaranteed? Of
the first five queries on each of $32$ published networks, $49$ commit a valid
set with finite radius and non-zero bias in an enumerable component, and $44$
have $\rval=1$ (\Cref{app:biasradius}). Sets sharing a radius can still differ
in how far; this section, the only one needing a parametric model, separates
them.

\begin{assumption}[Linear-Gaussian model]
\label{as:lg}
The observational law is generated by a linear-Gaussian structural equation
model whose DAG lies in $\Ext{\Chat}$, with population covariance
$\Sigma \succ 0$.
\end{assumption}

Write $\beta(S;\Sigma)$ for the coefficient on $X$ in the population regression of
$Y$ on $\{X\}\cup S$. The analyst reports $\theta_Z = \beta(Z;\Sigma)$, one number
whichever DAG generated the data. Each candidate DAG $D$ assigns the effect
$\tau_D = 0$ if $Y\notin\De_D(X)$ and $\tau_D = \beta(\Pa_D(X);\Sigma)$
otherwise, as in \textsc{ida} \citep{maathuis2009}, so a
state $G$ leaves the finite set $T(G) = \{\tau_D : D \in \Ext{G}\}$ open, and the
worst-case bias it allows is
\begin{equation}
  B(G) \;=\; \max\{\,|\theta_Z-\tau| \;:\; \tau\in T(G)\,\}.
  \label{eq:B}
\end{equation}

\begin{theorem}[Zero bias on the certified region]
\label{thm:zero}
Under \Cref{as:lg}, every state within distance $\rval-1$ of $\Gz$ has $B(G)=0$:
inside the region the radius certifies, the reported effect carries no
identification bias. If moreover the true DAG lies in $\Ext{\Chat}$ and
contradicts fewer than $\rval$ closure orientations of $\Gz$
(Cor.~\ref{cor:distance}(c)), $\theta_Z$ equals the true effect; this is a
population identity and does not by itself validate confidence intervals
after data-dependent selection of the graph and adjustment set.
\end{theorem}

\Cref{app:biasradius} gives the proof and a retraction search for the nearest
state exceeding a bias tolerance, but the worst case usually jumps to its
maximum as soon as validity fails and rarely separates queries sharing a
radius, so we report the mean instead.

\myparagraph{An illustrative mean-bias profile.} $B$ depends only on the orientations in
$X$'s undirected component of $\Chat$, since $\tau_D$ depends only on
$\Pa_D(X)$ and chain components are oriented independently. We average $B$
uniformly (not as an expectation over true DAGs or an error model) over the
states $\Space^{X}$ that agree with $\Gz$ outside that component, at each
distance from $\Gz$,
\begin{equation}
  \mu(d) = \operatorname{mean}\{B(G) : G\in\Space^{X},\ d(\Gz,G)=d\},
  \qquad
  \rmu(\varepsilon) = \min\{d : \mu(d)>\varepsilon|\theta_Z|\}.
  \label{eq:rmu}
\end{equation}
$\rmu(\varepsilon)$ is the smallest number of revisions at which the average
bias exceeds $\varepsilon$ of the reported effect -- descriptive, not a
guarantee (\Cref{thm:zero} and the worst-case ceiling $B(\Chat)$ are). Queries
with $\theta_Z=0$ are excluded, since a relative tolerance is then undefined.

\begin{table}[t]
  \centering
  \footnotesize
  \setlength{\tabcolsep}{2.4pt}
  \caption{Mean-bias profiles beside the radius, five of $49$ queries (\Cref{tab:rmufull}). $D$:
  largest distance within $X$'s component; $B(\Chat)/|\theta_Z|$: largest possible bias,
  relative to the estimate; \textsc{unr}: never exceeds $\varepsilon$.}
  \label{tab:rmumain}
  \begin{tabular}{llrrr rrrrrr}
    \toprule
    & & & & & \multicolumn{6}{c}{$\rmu$ at tolerance $\varepsilon$} \\
    \cmidrule(lr){6-11}
    network & query & $\rval$ & $D$ & $B(\Chat)/|\theta_Z|$ & $2\%$ & $10\%$ & $25\%$ & $40\%$ & $60\%$ & $90\%$ \\
    \midrule
    \texttt{barley} & \texttt{dg25}\,$\to$\,\texttt{s2225} & 3 & 6 & 1.53 & 3 & 3 & 3 & 3 & 3 & 5 \\
    \texttt{barley} & \texttt{frspdag}\,$\to$\,\texttt{dg25} & 2 & 6 & 1.00 & 2 & 2 & 2 & 2 & 3 & 3 \\
    \texttt{magic-irri} & \texttt{G3212}\,$\to$\,\texttt{FT} & 2 & 7 & 1.23 & 2 & 2 & 2 & 4 & 4 & 6 \\
    \texttt{Schipf\_2010} & \texttt{A}\,$\to$\,\texttt{U} & 1 & 8 & 1.00 & 1 & 1 & 3 & 4 & 5 & 7 \\
    \texttt{Kampen\_2014} & \texttt{AFF}\,$\to$\,\texttt{CDR} & 1 & 13 & 1.00 & 1 & 2 & 5 & 7 & 9 & 12 \\
    \bottomrule
  \end{tabular}
\end{table}

\myparagraph{What the profile shows.} In \Cref{tab:rmumain}, the radius alone ranks
\texttt{barley} \texttt{dg25}\,$\to$\,\texttt{s2225} safest, yet its mean bias crosses every
tolerance but $90\%$ at once and keeps rising, while the two queries sharing $\rval=1$ and
$B(\Chat)/|\theta_Z|=1.00$ reach $90\%$ only
after seven and twelve revisions -- illustrations, not corpus findings, since deeper
components (\Cref{app:rmu-full}) grade more finely.

\section{Limitations and conclusion}
\label{sec:discussion}\label{sec:conclusion}

\myparagraph{Limitations.} \emph{Discovery error.} The radius takes the skeleton
and v-structures of $\Chat$ as correct: a missed weak edge can open a back-door
path no revision reaches, so the radius should be reported beside a
skeleton-stability check.
\emph{Stand-in.} Where defined, separation ranks average-case survival at least
as well, better at three and four tiers (\Cref{sec:synthetic}); the radius adds exactness and named orientations.
\emph{Worst case.} The radius locates the nearest failure, so it is conservative
($44\%$ of the states beyond the certified region of the running example still
admit $Z$; \Cref{app:example}); as a ranking it concerns consistent corruptions,
since Meek closure flags contradictions (\Cref{sec:simulation}).
\emph{Units.} The radius counts closure orientations, not elicited claims; the
claim radius $\rclaim\le\rval$ is positively associated with it ($\taub=0.66$)
but can rank queries differently, and where one claim entails many
orientations both should be reported (\Cref{sec:rclaim,rem:rclaim-form}).
\emph{Model.} Only \Cref{sec:epsilon} needs \Cref{as:lg}
(\Cref{app:gformula} treats general models). \emph{Coverage.} The SAT stage is
reached on $6$ of $256$ timing instances (legacy implementation), so its scaling is untested; the
effect-scale results use one coefficient draw per network.

\myparagraph{Conclusion.} The breakdown radius is an exact, query-specific
certificate: if the true DAG lies in the equivalence class of $\Chat$ and
contradicts fewer than $\rval$ of the analyst's closure orientations, the
committed adjustment set remains valid. It is a worst-case guarantee, not a predictor of average-case survival: it tracks survival on
radius-spanning stress tests, modestly on uniformly drawn queries, where
separation does at least as well, and within fixed elicited knowledge states. It certifies one
committed set rather than identification itself, and the elicited scenarios
test the diagnostic, not the accuracy of the knowledge. On the effect scale the certified
region carries no population identification bias, which does not by itself
validate intervals after the graph and set are chosen from data.

\section*{Reproducibility statement}

The space of knowledge states, the distance and the breakdown radius are
defined in \Cref{sec:distance}, and the order-theoretic results they rest on are
stated and proved in \Cref{app:theory}, with the
anti-exchange property proved in \Cref{app:antiexchange}. The exact search is
given in \Cref{sec:tractability} and its constraint encodings in
\Cref{app:encodings}. \Cref{tab:protocol} lists every setting of both
experiments, and the datasheet of \Cref{app:datasheet} documents the elicitation
from the questionnaire and prompts to the repaired knowledge states. The
code, needed to
reproduce every table are available at
\url{https://github.com/chrisahn99/ck-radius}.

\section*{Ethics statement}

This work is a diagnostic for causal effect estimation and involves no human
subjects and no personal data. The graphs used in \Cref{sec:real} are published
Bayesian networks and DAGs drawn from applied papers, and no data were collected
for this study. The language models we elicit from are open-weight models, and
their prompts contain only the variable names of published networks or scrambled labels. The diagnostic is
meant to quantify a dependence that usually goes unstated: that of a reported
causal estimate on expert assertions the data cannot check. We see one risk of
misuse. Reporting a large radius as evidence that the analyst's knowledge agrees
with the process that generated the data would invert its meaning, and
\Cref{rem:units} states the distinction. \rev{All sets valid in $\Gz$ under the generalized adjustment criterion share one radius (\Cref{prop:sameradius}), so the radius cannot
be used to choose among them; that choice rests on efficiency.}
Asserting more orientations to raise it makes none of them more accurate.

\section*{AI use statement}

Large language models enter this work in two roles. Six open-weight models were queried for causal orientations
(\Cref{sec:real}); their answers are data, and they took no part
in analysing them. As tools, we used an AI coding assistant (Claude) to write the experiment code and revise text.  We have
reviewed all AI-assisted work, and we take responsibility for the final content
of this paper.

\bibliography{references}
\bibliographystyle{iclr2027_conference}

\appendix
\crefalias{section}{appendix}
\crefalias{subsection}{subappendix}
\section{Extended related work}
\label{app:related}

Two lines of work sit next to those discussed in \Cref{sec:related}: causal
discovery whose background knowledge may itself be wrong, and amortized and
foundation-model approaches, which supply or consume such knowledge.

\subsection{Causal discovery under imperfect background knowledge}

Beyond the conflict-resolution and soft-knowledge work already cited in
\Cref{sec:related} \citep{hyttinen2014asp,wang2026robust,li2024weakly},
\citet{bang2023tiered} and \citet{bang2025tiered} study a complementary source
of structure in background knowledge: a partial temporal or causal
tiering of the variables, rather than edge-level orientation
assertions, and characterise the equivalence classes and identification
results such tiering licenses, including under latent confounding and across
overlapping datasets. \citet{ejaz2025lges} take background knowledge as a
search heuristic rather than a hard constraint, using it to prune the space
explored by greedy equivalence search. In all of these, a consistent
constraint, once admitted, is taken as given. The breakdown radius quantifies
how much the downstream conclusion depends on such constraints: it measures how
many of them must be withdrawn before the adjustment set loses validity,
whichever consistent state agrees with the data-generating graph.
\rev{The radius is the distance from $\Gz$ to the nearest knowledge state in which no set identifies the effect of $X$ on $Y$ by adjustment, that is, to the nearest state that is not amenable in the sense of \citet{perkovic2017cpdag,perkovic2018complete}. It is therefore a property of $\Gz$, $X$ and $Y$, not of the committed set. Among graph distances, we compare it with the structural Hamming distance and the adjustment identification distance of \citet{henckel2024gadjid} (\Cref{app:unconfounded}).}

Language models are a second source of imperfect background knowledge.
\citet{kiciman2023causal} give early evidence that LLMs can supply causal
judgements competitive with, and sometimes better calibrated than, purely
data-driven discovery; \citet{vashishtha2023causalorder} elicit causal
orderings from an LLM instead of full graphs, since orderings are easier to
elicit reliably, and show that even partial, noisy orderings improve downstream
discovery. \citet{long2023imperfect} is the closest in spirit to our
motivation. They treat an LLM as an imperfect expert whose suggestions are
checked for consistency with the data before being incorporated, which is the
pipeline whose downstream sensitivity our radius measures. \Cref{sec:real}
computes the radius on published networks for background knowledge elicited in
this way.

\subsection{Amortized and foundation-model approaches to causal structure and effects}

A separate line of work learns to produce a causal graph, or a causal effect,
directly from data via a model trained (or conditioned) once and reused across
problem instances, rather than by running a discovery algorithm from scratch on
each dataset. Its starting point is continuous structure learning on a single
dataset: NOTEARS relaxes the acyclicity constraint \citep{zheng2018notears},
and DiBS \citep{lorch2021dibs}, BCD Nets \citep{cundy2021bcdnets} and
differentiable DAG sampling \citep{charpentier2022dpdag} place variational or
differentiable inference over graphs in place of combinatorial search.
\citet{lorch2022avici} and \citet{lowe2022amortized} amortize this inference: a
network trained once, across many synthetic datasets, maps a new dataset
directly to a posterior over graphs with no retraining. The same idea, applied
to Bayesian inference generally by \citet{muller2022transformers} and to
tabular prediction by TabPFN \citep{hollmann2023tabpfn}, now extends to causal
effect estimation. CausalPFN \citep{balazadeh2025causalpfn}, CausalFM
\citep{ma2026causalfm} and Do-PFN \citep{robertson2025dopfn} train a
prior-data fitted network once on simulated causal data and return an effect
estimate for a new problem in a single forward pass, with no graph discovered
or asserted. \citet{reuter2026usewhat} come closest to our setting: they
condition such a network on a \emph{partial} graph, so that whatever background
knowledge is available still constrains the amortized estimate. Auditing this
pipeline with our radius is a possible extension, with a learned model taking
the place of Meek's rules between the partial graph and the estimate, though
the present results are established only for the classical elicit-then-adjust
pipeline with a fixed adjustment set. \citet{melnychuk2026frequentist}
show that the bias of a prior-data fitted network need not vanish with the
data, so misspecification in the training prior, the model-based analogue of a
wrong orientation, leaves a residual bias. This paper asks, for the classical
elicit-then-adjust pipeline, how many structural commitments must be wrong
before the reported effect changes; extending the same question to an
amortized estimator conditioned on a partial graph, with that partial graph
taken as the knowledge state, is left open.

\section{Notation}
\label{app:notation}

\begin{table}[!ht]
  \centering
  \footnotesize
  \caption{Symbols used throughout. Every symbol is defined at first use in the text.}
  \label{tab:notation}
  \begin{tabular}{@{}ll@{}}
    \toprule
    \multicolumn{1}{c}{Symbol} & \multicolumn{1}{c}{Description} \\
    \midrule
    \multicolumn{2}{@{}l}{\textsc{Graphs and knowledge}}\\
    $\Chat$ & the estimated CPDAG; $\Ext{\Chat}$ its Markov equivalence class \\
    $\Kset$ & the orientations the analyst elicits and asserts \\
    $\Meek{\Chat}{\Kset}$ & the MPDAG obtained by imposing $\Kset$ and closing under R1--R4 \\
    $\Gz$ & the analyst's knowledge state, $\Gz = \Meek{\Chat}{\Kset}$ \\
    $\Kset_G$ & the closure orientations of $G$, $\dirset{G}\setminus\dirset{\Chat}$; $\Kset\subseteq\Kset_{\Gz}$ \\
    $|\Kset_G|$ & the corank: how many closure orientations $G$ carries \\
    $\rho(G)$ & the rank, \rev{$\rho(G) = u - |\Kset_G|$, for $u$} the number of undirected edges of $\Chat$ \\
    \rev{$\kgz$} & \rev{the number of closure orientations of $\Gz$, $\kgz = |\Kset_{\Gz}|$} \\
    $\Ext{G}$ & the DAGs the state $G$ represents \\
    $Z$ & the adjustment set read off $\Gz$ and then held fixed \\
    \addlinespace
    \multicolumn{2}{@{}l}{\textsc{The space and its geometry}}\\
    $\Space$ & the space of knowledge states induced by $\Chat$ \\
    $G \preceq H$ & model inclusion, $\Ext{G}\subseteq\Ext{H}$; lower means more knowledge \\
    $G \vee H$ & the join, \ie the least state weaker than both \\
    $d(G,H)$ & hop count on the covering graph of $\preceq$ \\
    $\rval$ & breakdown radius: distance to the nearest state where $Z$ is invalid \\
    \addlinespace
    \multicolumn{2}{@{}l}{\textsc{Effect scale} (requires the linear-Gaussian law of \Cref{as:lg}, \Cref{sec:epsilon})}\\
    $\Sigma$ & the population covariance of the observational law \\
    $\beta(S;\Sigma)$ & coefficient on $X$ in the population regression of $Y$ on $\{X\}\cup S$ \\
    $\theta_Z$ & $\beta(Z;\Sigma)$: the single number the pipeline reports \\
    $\tau_D$ & $0$ if $Y\notin\De_D(X)$, else $\beta(\Pa_D(X);\Sigma)$: the effect the candidate DAG $D$ assigns \\
    $T(G)$ & $\{\tau_D : D\in\Ext{G}\}$: the effect ambiguity $G$ leaves open \\
    $B(G)$ & worst-case bias, $\max\{|\theta_Z-\tau| : \tau\in T(G)\}$ \\
    $\beta^{\uparrow}(d)$ & the largest $B$ over the ball of radius $d$ about $\Gz$ \\
    $\varepsilon$ & the bias tolerance the analyst is willing to carry \\
    $\reps$ & $\varepsilon$-bias radius: least $d$ with $\beta^{\uparrow}(d)>\varepsilon|\theta_Z|$ (defined only for $\theta_Z\ne0$) \\
    $\mu(d)$ & mean of $B$ over the states at distance $d$ from $\Gz$ that agree with it outside $X$'s undirected component \\
    $\rmu$ & mean-bias profile: at each $\varepsilon$, the least $d$ with $\mu(d)>\varepsilon|\theta_Z|$ (defined only for $\theta_Z\ne0$) \\
    \bottomrule
  \end{tabular}
\end{table}

A ball of radius $k$ about $\Gz$ is $\{G : d(\Gz,G)\le k\}$ and the shell
at distance $k$ is $\{G : d(\Gz,G)=k\}$. Every guarantee in the paper
is stated on a ball; shell-wise quantities are descriptive
(\Cref{rem:orderdistance}).

\section{Order-theoretic results and proofs}
\label{app:theory}

Throughout, $\Chat$ is a CPDAG, $\Space$ the space of \Cref{def:space}, and for
$G \in \Space$ we write $\Kset_G = \dirset{G} \setminus \dirset{\Chat}$, so that
by Meek's theorem $\Ext{G} = \{D \in \Ext{\Chat} : D \models \Kset_G\}$ and $G$
is \emph{maximally oriented}: every edge left undirected in $G$ takes both
orientations among the DAGs in $\Ext{G}$. We write $\mathrm{cl}$ for the
induced closure operator on orientation sets, $\mathrm{cl}(S) =
\Kset_{\Meek{\Chat}{S}}$. \rev{Meek's theorem is taken as an input in its simultaneous form \citep{meek1995}: for $S$ consistent with $\Chat$, the graph $\Meek{\Chat}{S}$, obtained by imposing all of $S$ at once and closing under R1--R4, is maximally oriented and $\Ext{\Meek{\Chat}{S}} = \{D \in \Ext{\Chat} : S \subseteq \dirset{D}\}$. A minimum over the empty set is $\infty$.}

\subsection{Membership}

\Cref{def:space} characterises membership by a fixpoint condition, and two
\rev{other} conditions show why. Asking only that a graph be a valid MPDAG
\emph{in its own right} admits graphs from a different Markov equivalence
class: on a chain $A - B - C$ the collider $A \to B \leftarrow C$ is vacuously
Meek-closed and extends itself. Asking that each component of the undirected
subgraph be chordal is a necessary structural property of CPDAGs, not by
itself a characterisation, and it misses MPDAGs that carry
background knowledge, because knowledge can place a directed edge inside an
otherwise undirected component so that the chord which would resolve it is
present but directed. The minimal instance is $\Chat = K_4$ minus one edge, with
$\Kset = \{V_0 \to V_1\}$. The resulting state is Meek-closed, has five DAG
extensions and is maximally oriented, yet its undirected part is not chordal.
Such states are absent below five undirected edges and make up $10.2\%$ of
space elements at eight, so the fixpoint condition matters in practice.

\subsection{How the results fit together}
\label{app:map}

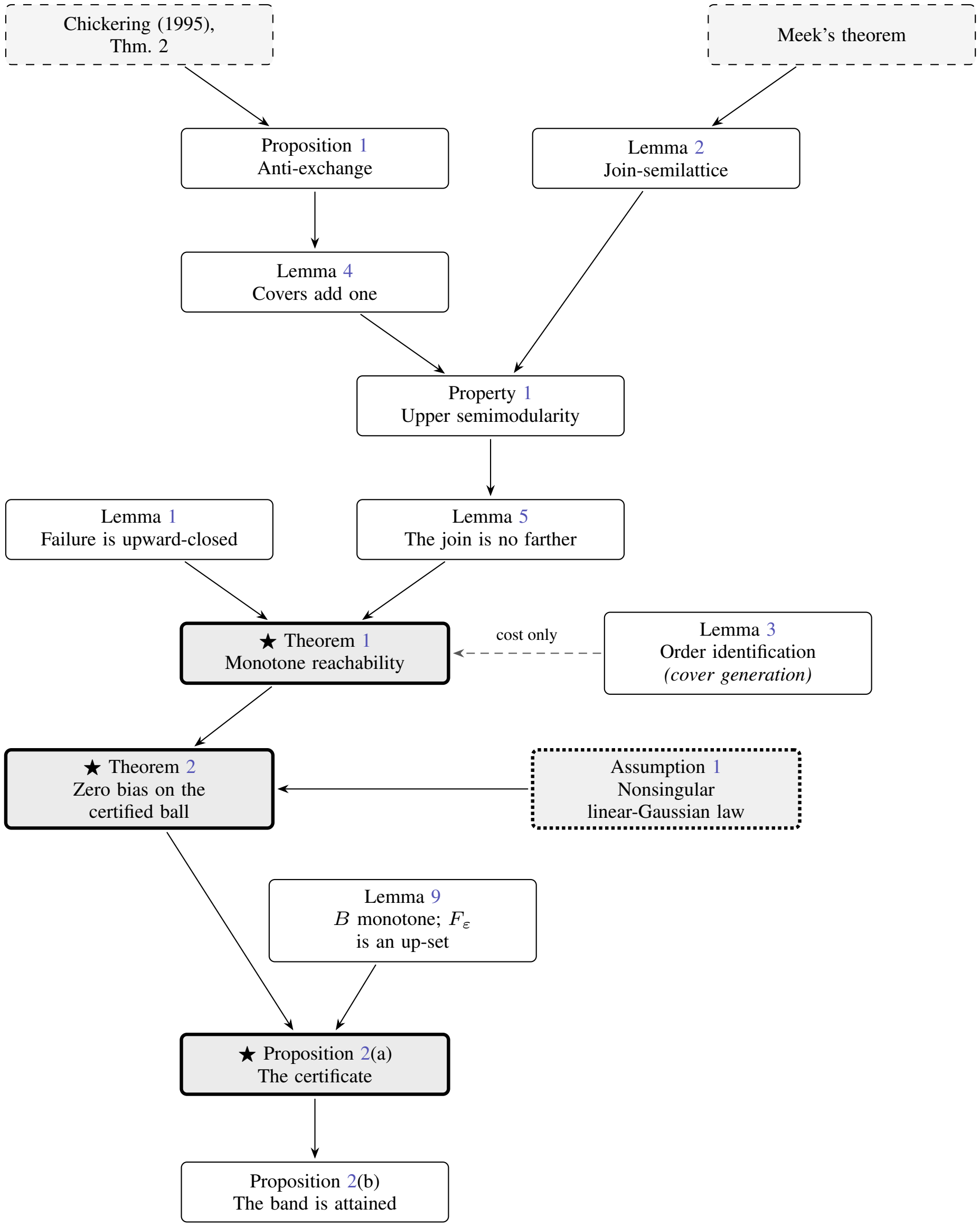
\begin{figure}[p]
  \centering
  \begin{tikzpicture}[
    font=\scriptsize,
    node distance=0pt,
    box/.style={draw, rounded corners=2pt, align=center, inner sep=3.5pt,
                text width=31mm, minimum height=7.5mm},
    ext/.style={box, dashed, fill=black!4},
    sup/.style={box},
    main/.style={box, line width=1.2pt, fill=black!8},
    asm/.style={box, fill=black!6, densely dotted, line width=1.2pt},
    side/.style={box, fill=white},
    ar/.style={-{Stealth[length=4pt]}, shorten >=1pt, shorten <=1pt},
    arw/.style={ar, densely dashed, gray!70!black},
  ]
    \node[ext] (ck) at (-3.3, 0)   {Chickering (1995),\\ Thm.~2};
    \node[ext] (mk) at ( 5.5, 0)   {Meek's theorem};

    \node[sup] (ae) at (-1.1,-1.55) {\Cref{prop:antiexchange}\\ Anti-exchange};
    \node[sup] (jn) at ( 3.3,-1.55) {\Cref{lem:join}\\ Join-semilattice};
    \node[sup] (co) at (-1.1,-3.10) {\Cref{lem:coverone}\\ Covers add one};
    \node[sup] (sm) at ( 1.1,-4.65) {\Cref{prop:semimodular}\\ Upper semimodularity};
    \node[sup] (jl) at ( 1.1,-6.20) {\Cref{lem:joinnearer}\\ The join is no farther};
    \node[sup] (up) at (-3.3,-6.20) {\Cref{lem:upward}\\ Failure is upward-closed};
    \node[main](mt) at (-1.1,-7.75) {$\bigstar$ \Cref{thm:monotone}\\ Monotone reachability};
    \node[side](oi) at ( 4.2,-7.75) {\Cref{lem:orderid}\\ Order identification\\ \emph{(cover generation)}};

    \node[asm] (lg) at ( 3.3,-9.45) {\Cref{as:lg}\\ Nonsingular\\ linear-Gaussian law};
    \node[main](zb) at (-3.3,-9.45) {$\bigstar$ \Cref{thm:zero}\\ Zero bias on the\\ certified ball};
    \node[sup] (mo) at ( 0.0,-11.1) {\Cref{lem:mono}\\ $B$ monotone; $F_\varepsilon$\\ is an up-set};
    \node[main](ct) at (-1.1,-12.9) {$\bigstar$ \Cref{thm:cert}(a)\\ The certificate};
    \node[sup] (tg) at (-1.1,-14.5) {\Cref{thm:cert}(b)\\ The band is attained};

    \draw[ar] (ck) -- (ae);
    \draw[ar] (mk) -- (jn);
    \draw[ar] (ae) -- (co);
    \draw[ar] (co) -- (sm);
    \draw[ar] (jn) -- (sm);
    \draw[ar] (sm) -- (jl);
    \draw[ar] (jl) -- (mt);
    \draw[ar] (up) -- (mt);
    \draw[arw] (oi) -- node[above, midway, font=\tiny, text=black] {cost only} (mt);

    \draw[ar] (lg) -- (zb);
    \draw[ar] (mt) -- (zb);
    \draw[ar] (zb) -- (ct);
    \draw[ar] (mo) -- (ct);
    \draw[ar] (ct) -- (tg);
  \end{tikzpicture}
  \caption{Dependency graph of the formal results. An arrow means ``is used in
  the proof of''. Dashed boxes are external results taken as input; the heavy
  boxes marked $\bigstar$ are the main results; the dotted box is the
  paper's only parametric assumption. \Cref{lem:orderid} makes cover
  generation cheap\rev{, which its dashed arrow marks; it also enters the proof of \Cref{lem:coverone} (arrow omitted for space), which uses \Cref{prop:antiexchange} and no convex-geometry result}.
  \Cref{as:lg} feeds only the right-hand branch, so the validity radius of
  \Cref{sec:distance,sec:tractability} is model-free.}
  \label{fig:proofmap}
\end{figure}

\Cref{fig:proofmap} is the dependency graph of the formal results stated in
\Cref{sec:tractability,sec:epsilon} and proved in this appendix and in
\Cref{app:biasradius}. The order-theoretic spine on the left
terminates in \Cref{thm:monotone}, and every lemma on it serves that theorem.
\Cref{cor:distance} is a direct corollary of \Cref{thm:monotone} together with
\Cref{lem:coverone,lem:join,lem:orderid} and is omitted from the figure for
space; its proof is below.
\Cref{as:lg}, the one parametric restriction in the paper, enters only on the
right-hand branch. The results of \Cref{sec:distance,sec:tractability}
therefore hold for any observational law compatible with $\Chat$, and only
those of \Cref{sec:epsilon} require the linear-Gaussian model.

\subsection{The domain of the order-theoretic argument}
\label{app:domain}

\rev{Anti-exchange, and the one-element covers it yields (\Cref{lem:coverone}),} are applied to
a fixed finite ground set and to no larger one. Fix $G \in \Space$ and take as
ground set its closure orientations $\Kset_G$, with the operator
$S \mapsto \mathrm{cl}(S)$ restricted to subsets $S \subseteq \Kset_G$.

\begin{remark}[Ground set and consistency]
\label{rem:groundset}
The argument uses three properties of this domain. (i)~\emph{Every subset is consistent}: any $D \in \Ext{G}$ contains
every orientation of $S \subseteq \Kset_G$ and lies in $\Ext{\Chat}$, so it
witnesses the consistency of $S$. (ii)~\emph{Closure stays inside the ground
set}: $\Meek{\Chat}{S} \succeq G$ by monotonicity of closure, so
$\mathrm{cl}(S) \subseteq \Kset_G$ by \Cref{lem:orderid}, and $\mathrm{cl}$ is a
closure operator on the Boolean lattice of subsets of $\Kset_G$. (iii)~Given (i)
and (ii), anti-exchange yields that every covering pair of closed sets inside
$\Kset_G$ differs by one element, so a shortest route to a failing state
decomposes into single retractions.
\end{remark}

\begin{remark}[Rank and chain length]
\label{rem:rank}
Gradedness is stated through the corank $|\Kset_G|$ (decreasing upward);
equivalently the rank \rev{$\rho(G) = u - |\Kset_G|$, for $u$ the number of
undirected edges of $\Chat$ (written $m$ in \Cref{sec:tractability})}. A retraction moves
\emph{upward} in $\preceq$ while \emph{removing} an orientation, so
$|\Kset_G|$ decreases along an upward chain: if $\Gz \preceq J$ then
$\Kset_J \subseteq \Kset_{\Gz}$ and the length of a saturated chain from $\Gz$
to $J$ is the nonnegative quantity $|\Kset_{\Gz}| - |\Kset_J|$, which equals
$d(\Gz,J)$ along such a chain.
\end{remark}

\subsection{Proofs}
\label{app:proofs}

\begin{proof}[Proof of \Cref{lem:upward}]
Validity of $Z$ in a state is a universal statement over the DAGs it represents.
If $Z$ is invalid in $G$, some $D \in \Ext{G}$ has $Z$ invalid; since
$\Ext{G} \subseteq \Ext{G'}$, that same $D$ lies in $\Ext{G'}$ and witnesses
failure there.
\end{proof}

\begin{proof}[Proof of \Cref{lem:join}]
Write $J = \Meek{\Chat}{\Kset_G \cap \Kset_H}$. \emph{Upper bound}: any
$D \in \Ext{G}$ satisfies $\Kset_G$, hence $\Kset_G \cap \Kset_H$, hence lies in
$\Ext{J}$; symmetrically for $H$. \emph{Least}: let $W \in \Space$ with
$\Ext{G} \cup \Ext{H} \subseteq \Ext{W}$ and take $e = (a \to b) \in \Kset_W$.
Every $D \in \Ext{G}$ satisfies $e$, so the edge $a \sim b$ is oriented
identically across $\Ext{G}$; since $G$ is maximally oriented, $G$ contains
$a \to b$ as a directed edge, and as $e \notin \dirset{\Chat}$ we get
$e \in \Kset_G$, and symmetrically $e \in \Kset_H$. Hence
$\Kset_W \subseteq \Kset_G \cap \Kset_H$ and $\Ext{J} \subseteq \Ext{W}$.
\end{proof}

Meets exist for any pair with a common lower bound. Since
$\Kset_G \cup \Kset_H$ may be inconsistent and the empty model set is not an
element, $\Space$ is a join-semilattice with a top.

\begin{lemma}[Covers add one orientation]
\label{lem:coverone}
If $G \lessdot H$ in $\Space$ then $|\Kset_G \setminus \Kset_H| = 1$.
\end{lemma}

{\color{revcolor}
\begin{proof}
Let $G \lessdot H$ and put $A = \Kset_H$, $B = \Kset_G$. By \Cref{lem:orderid},
$A \subsetneq B$, both sets are closed, and every subset of $B$ is consistent
(\Cref{rem:groundset}(i)). For $x \in B \setminus A$, extensivity and
monotonicity of $\mathrm{cl}$ give $A \subsetneq \mathrm{cl}(A \cup \{x\})
\subseteq \mathrm{cl}(B) = B$. The state $H' = \Meek{\Chat}{A \cup \{x\}}$ has
$\Kset_{H'} = \mathrm{cl}(A \cup \{x\})$, so \Cref{lem:orderid} gives
$G \preceq H' \prec H$; since $H$ covers $G$, $H' = G$, that is,
$\mathrm{cl}(A \cup \{x\}) = B$. If distinct $x, y$ both lay in $B \setminus A$,
then $y \in \mathrm{cl}(A \cup \{x\})$ and $x \in \mathrm{cl}(A \cup \{y\})$,
which \Cref{prop:antiexchange}, applied on the ground set $\Kset_G$ to the
closed set $A$, forbids. Hence $|B \setminus A| = 1$.
\end{proof}
}

In particular $|\Kset_G| = |\dirset{G}| - |\dirset{\Chat}|$ is a corank
function (rank \rev{$\rho(G) = u - |\Kset_G|$, for $u$ the number of undirected
edges of $\Chat$}), and the order is graded. \rev{Every minimal element of
$\Space$ is a DAG $D \in \Ext{\Chat}$, since a state with an undirected edge lies
above each of its extensions, and $|\Kset_D| = u$; so every maximal chain has
length $u$. Applied to each step of a saturated chain, \Cref{lem:coverone} also
shows that for closed $A \subseteq B \subseteq \Kset_{\Gz}$, $A$ is reached from
$B$ by removing one orientation at a time through closed sets. Hence the frontier
of \Cref{alg:radius} at step $j$ contains every closed $S \subseteq \Kset_{\Gz}$
with $|\Kset_{\Gz} \setminus S| = j$.}

\begin{property}[Upper semimodularity]
\label{prop:semimodular}
For $G \lessdot H$ and any $W \in \Space$, either $G \vee W = H \vee W$ or
$G \vee W \lessdot H \vee W$.
\end{property}

\begin{proof}
Work on the orientation side, where by \Cref{lem:join} the join is intersection.
By \Cref{lem:coverone}, $\Kset_G = \Kset_H \sqcup \{e\}$. If $e \notin \Kset_W$
then $\Kset_G \cap \Kset_W = \Kset_H \cap \Kset_W$ and the joins coincide. If
$e \in \Kset_W$ then $\Kset_G \cap \Kset_W = (\Kset_H \cap \Kset_W) \sqcup
\{e\}$; intersections of closed sets are closed, so both are elements, and no
closed set lies strictly between two sets differing by one element.
\end{proof}

\begin{lemma}[The join is no farther]
\label{lem:joinnearer}
For all $G_0, G \in \Space$, $d(\Gz, G \vee \Gz) \le d(\Gz, G)$.
\end{lemma}

\begin{proof}
Let $\Gz = P_0, \ldots, P_d = G$ be a shortest path in the neighbour graph and
put $Q_i = P_i \vee \Gz$, so $Q_0 = \Gz$ and $Q_d = G \vee \Gz$. Each
consecutive pair $\{P_i, P_{i+1}\}$ is a covering pair in one direction, so by
\Cref{prop:semimodular} $Q_i$ and $Q_{i+1}$ are equal or adjacent. Deleting
repetitions leaves a walk of length at most $d$.
\end{proof}

\begin{proof}[Proof of \Cref{thm:monotone}]
Let $G$ be a nearest failing state, $d(\Gz, G) = \rval$, and put
$J = G \vee \Gz$. Then $G \preceq J$, so by \Cref{lem:upward} $Z$ fails at $J$;
by \Cref{lem:joinnearer}, $d(\Gz, J) \le \rval$. \rev{By \Cref{lem:coverone}, every step of a path in the neighbour graph
changes $|\Kset|$ by exactly one, so no path from $\Gz$ to $J$ is shorter than
$|\Kset_{\Gz}| - |\Kset_J|$, and a saturated chain from $\Gz$ to $J$, which
exists because $\Space$ is finite, has exactly that length} (\Cref{rem:rank}): the distance to $J$ is realised by
a monotone upward path. A retraction-only search therefore reaches a failing
state in at most $\rval$ steps, and cannot do better, since $\rval$ is the
minimum over all of $\Space$.
\end{proof}

\begin{proof}[Proof of \Cref{cor:distance}]
(a) By \Cref{lem:coverone} every covering step adds or removes exactly one
orientation, so every path between $G$ and $H$ has length at least
$|\Kset_G \triangle \Kset_H|$. For the converse, let $J = G \vee H$ and
$S = \Kset_G \cap \Kset_H$. Both $\Kset_G$ and $\Kset_H$ are closed ($G,H \in
\Space$), and $\mathrm{cl}$ is monotone and extensive, so
$S \subseteq \mathrm{cl}(S) \subseteq \mathrm{cl}(\Kset_G) \cap
\mathrm{cl}(\Kset_H) = S$: the intersection of closed sets is closed, so
$\Kset_J = S$ by \Cref{lem:join}. By \Cref{rem:rank}, $\Kset_J \subseteq \Kset_G$
gives a saturated chain of retractions from $G$ to $J$ of length
$|\Kset_G| - |\Kset_J| = |\Kset_G \setminus \Kset_H|$, and symmetrically from $H$ to
$J$ of length $|\Kset_H \setminus \Kset_G|$. Concatenating gives a walk from $G$
to $H$ of length $|\Kset_G \triangle \Kset_H|$, so $d(G,H) \le |\Kset_G
\triangle \Kset_H|$; with the lower bound, equality.

(b) $\Ext{G} \subseteq \Ext{\Chat}$ for every $G \in \Space$, and validity of an
adjustment set is universal over the DAGs represented, so if $Z$ is valid in
$\Chat$ it is valid in every $D \in \Ext{\Chat}$, hence in every state:
$\rval = \infty$. Conversely, if $Z$ is invalid in $\Chat$ then $\Chat$ itself
is a failing state, and by (a), $d(\Gz,\Chat) = |\Kset_{\Gz} \triangle
\Kset_{\Chat}| = |\Kset_{\Gz}|$ since $\Kset_{\Chat} = \emptyset$; so
$\rval \le |\Kset_{\Gz}|$.

(c) Let $D \in \Ext{\Chat}$ with $Z$ invalid for $(X,Y)$ in $D$, and put
\rev{$S = \Kset_{\Gz} \cap \dirset{D} = \Kset_{\Gz} \cap \Kset_D$. Every orientation of $S$
holds in $D$, so $S$ is consistent and $\mathrm{cl}(S)$ is defined. By monotonicity of
$\mathrm{cl}$, $\mathrm{cl}(S) \subseteq \mathrm{cl}(\Kset_{\Gz}) = \Kset_{\Gz}$, and,
since $D \in \Space$ is itself a state, $\mathrm{cl}(S) \subseteq \mathrm{cl}(\Kset_D) = \Kset_D$.
Hence $\mathrm{cl}(S) \subseteq \Kset_{\Gz} \cap \Kset_D = S$, so $S$ is closed. Let
$G' = \Meek{\Chat}{S}$. By Meek's theorem, $\Ext{G'} = \{D' \in \Ext{\Chat} : S \subseteq \dirset{D'}\}$,
which contains $D$, so $Z$ is invalid in $G'$. By (a), $d(\Gz,G') = |\Kset_{\Gz} \setminus S|
= |\Kset_{\Gz} \setminus \dirset{D}|$, so the right-hand side is an upper bound on $\rval$
(with $\min\varnothing = \infty$).}

Conversely, by \Cref{thm:monotone} take a nearest failing state $G$ with
$\Kset_G \subseteq \Kset_{\Gz}$ and $|\Kset_{\Gz} \setminus \Kset_G| = \rval$.
Since $Z$ is invalid in $G$, some $D \in \Ext{G} \subseteq \Ext{\Chat}$ has $Z$
invalid, and $\dirset{G} \subseteq \dirset{D}$ gives $\Kset_G \subseteq
\dirset{D}$, so $|\Kset_{\Gz} \setminus \dirset{D}| \le |\Kset_{\Gz} \setminus
\Kset_G| = \rval$. The two bounds meet.
\end{proof}

\begin{remark}[The claim radius, in the same form]
\label{rem:rclaim-form}
The argument of \Cref{cor:distance}(c) \rev{has a direct analogue for} the elicited set
$\Kset$ of \Cref{sec:rclaim} in place of $\Kset_{\Gz}$\rev{, which need not be closed}:
\begin{equation*}
  \rclaim = \min\{\, |\Kset \setminus \dirset{D}| : D \in \Ext{\Chat},\
  Z \text{ invalid for } (X,Y) \text{ in } D \,\},
\end{equation*}
hence $\rclaim \le \rval$, since $\Kset \subseteq \Kset_{\Gz}$. For a failing
$D$, retracting $R = \Kset \setminus \dirset{D}$ leaves claims contained in
$\dirset{D}$, so by soundness of the Meek closure -- the extensions of
$\Meek{\Chat}{S}$ are exactly the DAGs of $\Ext{\Chat}$ containing $S$ -- $D \in
\Ext{\Meek{\Chat}{\Kset\setminus R}}$ and $Z$ fails there; conversely if
retracting $R$ makes $Z$ invalid, some failing $D \in
\Ext{\Meek{\Chat}{\Kset\setminus R}}$ contains $\Kset \setminus R$, so
$\Kset \setminus \dirset{D} \subseteq R$. This gives a direct exact
optimisation encoding of $\rclaim$: minimise violated commitments over the DAG
extensions of $\Chat$ subject to an adjustment-failure witness. The released encodings reach the same
optimum through an explicit closed intermediate state rather than this bare
form (\Cref{app:encodings}).
\end{remark}

\begin{proof}[Proof of \Cref{lem:orderid}]
($\Leftarrow$) Weaker orientation constraints admit more extensions.
($\Rightarrow$) Let $a \to b \in \dirset{H}$. Every $D \in \Ext{H}$ orients it
that way, and $\Ext{G} \subseteq \Ext{H}$, so every $D \in \Ext{G}$ does too;
since $G$ is maximally oriented, $a \to b \in \dirset{G}$.
\end{proof}

\begin{proof}[Proof of \Cref{lem:mono}]
Each $\tau_D$, defined as $0$ if $Y\notin\De_D(X)$ and as $\beta(\Pa_D(X);\Sigma)$
otherwise, is a function of the graph $D$ and the
law $\Sigma$ alone: it does not depend on the knowledge state through which
$D$ was reached. Hence $\Ext{G} \subseteq \Ext{H}$ gives
\begin{equation*}
  T(G) = \{\tau_D : D \in \Ext{G}\}
  \;\subseteq\; \{\tau_D : D \in \Ext{H}\} = T(H).
\end{equation*}
By \eqref{eq:B}, $B$ is the maximum of the fixed function
$\tau \mapsto |\theta_Z - \tau|$ over that set, and a maximum over a subset is
no larger, so $B(G) \le B(H)$.

For the consequences, let $G \in F_\varepsilon$ and $G \preceq H$. Then
$B(H) \ge B(G) > \varepsilon$, so $H \in F_\varepsilon$ and $F_\varepsilon$ is
upward-closed. If $\varepsilon \le \varepsilon'$ and $B(G) > \varepsilon'$
then $B(G) > \varepsilon$, so $F_{\varepsilon'} \subseteq F_\varepsilon$.
\end{proof}

The argument uses no property of adjustment sets, of $d$-separation or of the
particular $\Sigma$: only that $B$ is a maximum over a set indexed by
$\Ext{\cdot}$, and that $\Ext{\cdot}$ grows as knowledge is withdrawn.

\begin{remark}[Order is not distance]
\label{rem:orderdistance}
\Cref{lem:mono} orders only comparable states, and neither consequence is a
statement about $d(\Gz,\cdot)$. States at distance $1$ and $2$ are typically
incomparable. \Cref{sec:epsilon-eval} exhibits a four-node instance in
which the nearer carries bias $1.34$ and the further none, and along a
path that is not a chain of retractions nothing forces $B$ to rise.
What is monotone in the distance is $\beta^{\uparrow}$, and for a different
and more elementary reason than \Cref{lem:mono}: $\beta^{\uparrow}(d)$
maximises $B$ over the ball of radius $d$, balls grow with $d$, and a maximum
over a superset is no smaller. The distinction is practical as well as
formal, because a maximum tabulated over the \emph{shells} need not rise with
$d$: distinct shells are disjoint, so no inclusion holds between them and a
shell maximum may fall while the running maximum over the ball does not.
\Cref{lem:mono} makes $F_\varepsilon$ an up-set and so confines the search to
retractions; ball inclusion makes $\beta^{\uparrow}$ a staircase.
\end{remark}

\subsection{The anti-exchange property}
\label{app:antiexchange}

We prove \Cref{prop:antiexchange}. Fix $H \in \Space$ as in
\Cref{rem:groundset} and work inside its domain, ground set $\Kset_H$; for
$S \subseteq \Kset_H$ write $G_S = \Meek{\Chat}{S}$ for the associated state,
so $\mathrm{cl}(S) = \Kset_{G_S}$. Distinct $x, y \in \Kset_H$ can never orient
the same edge of $\Chat$'s skeleton, since $\Kset_H$ (being $\dirset{H}
\setminus \dirset{\Chat}$, a set of directed edges of the single DAG-like state
$H$) contains at most one orientation of each edge; the case of the axiom in
which $x$ and $y$ orient the same edge therefore cannot arise and needs no
argument. The remaining case, $x$ and $y$ orienting distinct undirected edges
of $G_S$, needs more care. An edge $a \to b$ is \emph{covered} in $D$ if
$\Pa(b) = \Pa(a) \cup \{a\}$, and reversing a covered edge preserves the
equivalence class. Chickering's theorem connects any two DAGs of
$\Ext{\Chat}$ by a sequence of covered-edge reversals with every intermediate
DAG in $\Ext{\Chat}$. The orientations of $\Kset_{G_S}$ are uncompelled in
$\Ext{\Chat}$, so the theorem is free to reverse them, and the existence of a
path alone does not keep it inside $\Ext{G_S}$. Reorienting within a chordal
chain component, the classical device, does not apply either, because an MPDAG
carrying background knowledge can have a non-chordal undirected part. The
instance of the Membership discussion shows this: for $\Chat = K_4$ minus the
edge $\{V_2, V_3\}$ and $\Kset = \{V_0 \to V_1\}$, the undirected part
$V_0 {-} V_2 {-} V_1 {-} V_3 {-} V_0$ of the resulting state is a chordless
four-cycle.

The argument instead uses the length of such a path, which the theorem also
supplies. We take the following as an established input, as the opening
paragraph of this appendix takes Meek's theorem.

\myparagraph{Chickering (1995), Thm.~2}
\citep{chickering1995transformational}. If $D, D' \in
\Ext{\Chat}$ differ on $m$ edges, there is a sequence of exactly $m$ distinct
covered-edge reversals in $D$, after each of which the graph remains in
$\Ext{\Chat}$, and after all of which $D = D'$.

\begin{lemma}[No agreeing edge is ever touched]
\label{lem:aeb1}
In the sequence supplied by the theorem above for $D, D' \in \Ext{\Chat}$
differing on $m$ edges, the $m$ reversed edges are exactly the $m$ edges on
which $D$ and $D'$ differ, each reversed once; no edge on which $D$ and $D'$
agree is ever reversed.
\end{lemma}

\begin{proof}
Let $D = D_0, D_1, \dots, D_m = D'$ be the supplied sequence and let
$\delta_k$ be the number of edges on which $D_k$ and $D'$ differ, so $\delta_0
= m$ and $\delta_m = 0$. Each step reverses exactly one edge, so $|\delta_k -
\delta_{k-1}| = 1$; a walk of $m$ unit steps from $m$ to $0$ must decrease at
every step, so every step reverses an edge on which the current graph and $D'$
still differ. The reversals are of distinct edges and there are $m$ of them,
so they are exactly the initially differing edges, one each.
\end{proof}

\begin{lemma}[The sequence stays inside $\Ext{G}$]
\label{lem:aeb2}
For $D_A, D_B \in \Ext{G}$ there is a sequence of covered-edge reversals from
$D_A$ to $D_B$ with every intermediate DAG in $\Ext{G}$.
\end{lemma}

\begin{proof}
$D_A$ and $D_B$ both extend $G$, so they agree on all of $\dirset{G}$. Apply
the theorem above to $D_A, D_B$: by \Cref{lem:aeb1} no edge of $\dirset{G}$ is
ever reversed, so every intermediate $D_k$ retains $\dirset{G}$; each $D_k$
lies in $\Ext{\Chat}$ by the theorem, and a DAG of $\Ext{\Chat}$ that contains
$\dirset{G}$ is by definition an element of $\Ext{G}$.
\end{proof}

\emph{Completing the proof.} \rev{Since $S$ is closed, $\Kset_{G_S} = \mathrm{cl}(S) = S$, and $x \notin S$, so $x$ is not an
orientation of $G_S$. Its reverse is not one either: $\Kset_{G_S} = S \subseteq \Kset_H$
(\Cref{rem:groundset}(ii)), and $\Kset_H$ contains $x$, hence not its reverse, since $H$
orients each edge at most one way. So the edge of $x$ is undirected in $G_S$, and likewise
the edge of $y$.} Assume for contradiction that $y \in \mathrm{cl}(S \cup
\{x\})$ and $x \in \mathrm{cl}(S \cup \{y\})$ for distinct undirected edges
$e_1 = u_1 {-} v_1$ and $e_2 = u_2 {-} v_2$ of $G_S$. Monotonicity
and idempotence of $\mathrm{cl}$ force $\mathrm{cl}(S \cup \{x\}) =
\mathrm{cl}(S \cup \{x,y\}) = \mathrm{cl}(S \cup \{y\})$, so every $D \in
\Ext{G_S}$ satisfies $x \iff y$: no extension exhibits a mixed configuration $x
\wedge \neg y$ or $\neg x \wedge y$.

$G_S$ is maximally oriented and $e_1$ is undirected in $G_S$, so some $D_A \in
\Ext{G_S}$ satisfies $x$ and some $D_B \in \Ext{G_S}$ satisfies $\neg x$; by the
equivalence just established, $D_A \models x \wedge y$ and $D_B \models \neg x
\wedge \neg y$, so $D_A$ and $D_B$ differ on both $e_1$ and $e_2$. Apply
\Cref{lem:aeb2} (with $G = G_S$) to $D_A, D_B$: every intermediate $D_k$ lies in $\Ext{G_S}$, and
by \Cref{lem:aeb1} $e_1$ is reversed at exactly one step $i$ and $e_2$ at
exactly one step $j$, with $i \neq j$ since the reversed edges are distinct.
If $i < j$ then $D_i$ has $e_1$ already reversed and $e_2$ not yet, so $D_i
\models \neg x \wedge y$; if $j < i$ then $D_j \models x \wedge \neg y$.
Either way an element of $\Ext{G_S}$ exhibits a mixed configuration,
contradicting the paragraph above. $\qed$

\subsection{Exhaustive corroboration}
\label{app:corroboration}

The statements proved above were also checked exhaustively on small graphs
(\Cref{tab:aeverify}). The two lemmas behind the anti-exchange proof correspond to rows
L2 and L3. Row AE checks anti-exchange in its semantic form, by a route that
does not pass through Chickering's theorem. The remaining results were
checked in the same way. The fixpoint condition of \Cref{def:space} coincides
with reachability on all $1{,}588$ states over every CPDAG on three and four
nodes with an undirected edge ($133$ classes). \Cref{lem:coverone} holds on \rev{all $2{,}658$ covering pairs there and on $2{,}690$ sampled at five nodes,} and \Cref{lem:orderid}
on $80{,}480$ ordered pairs. Retraction-only radii equal
brute-force distances in $150$ comparisons at three nodes, $13{,}008$ at four
and $1{,}977{,}820$ across all $8{,}782$ CPDAGs on five nodes, as
\Cref{thm:monotone} states.

\begin{table}[h]
  \centering
  \caption{Exhaustive check of the lemmas behind the anti-exchange proof over every CPDAG on at
  most five nodes, with one sampled row at $n=6$. Each statement
  holds on every one of the $3{,}584{,}369$ instances checked.}
  \label{tab:aeverify}
  \begin{tabular}{lp{0.56\linewidth}r}
    \toprule
    check & statement & instances \\
    \midrule
    L1 & a covered-edge reversal preserves the equivalence class, exhaustive
    at $n = 3, 4, 5$ (all $29{,}281$ DAGs at $n=5$) & $50{,}758$ \\
    L1, $n=6$ & same, $4{,}000$ sampled DAGs & $7{,}034$ \\
    L2 & a difference-reducing sequence of exactly $m$ reversals exists,
    exhaustive over every equivalence class and ordered pair at $n = 3, 4, 5$
    & $206{,}878$ \\
    L3 & every intermediate DAG stays inside $\Ext{G}$, exhaustive over all
    $8{,}782$ CPDAGs and $116{,}992$ knowledge states at $n = 5$ &
    $2{,}907{,}242$ \\
    L4 & $\Ext{G}$ is connected under reversals that remain in $\Ext{G}$, same
    scope as L3 & $118{,}643$ \\
    AE & no two distinct undirected edges induce the same
    bipartition of $\Ext{G}$, same scope as L3 & $293{,}814$ \\
    \bottomrule
  \end{tabular}
\end{table}

\begingroup
\color{revcolor}
\subsection{All valid adjustment sets share one radius}
\label{app:sameradius}
\newcounter{srsaveproposition}\newcounter{srsavecorollary}%
\setcounter{srsaveproposition}{\value{proposition}}%
\setcounter{srsavecorollary}{\value{corollary}}%
\setcounter{proposition}{0}\setcounter{corollary}{0}%
\renewcommand{\theproposition}{\thesubsection.\arabic{proposition}}%
\renewcommand{\thecorollary}{\thesubsection.\arabic{corollary}}%
\def\theHproposition{sr.proposition.\arabic{proposition}}%
\def\theHcorollary{sr.corollary.\arabic{corollary}}%

This subsection shows that the radius belongs to the query and the analyst's knowledge, not to the adjustment set: every set valid in $\Gz$ fails at the same knowledge states and so has the same radius. The table below lists what is established, where, and how it was checked. The dependencies between the results are drawn after it, then a three-node example that shows every statement at once; the formal statements and proofs follow, and the numerical checks are collected at the end.

\begin{center}\begin{minipage}{\linewidth}\centering
\small
\renewcommand{\arraystretch}{1.25}
\captionof{table}{\rev{The results of this subsection: each question on how the radius depends on the committed set, its answer, the statement that proves it and the population on which it was checked.}}\label{tab:sameradius-summary}
\begin{tabular}{@{}>{\raggedright\arraybackslash}p{0.24\linewidth}>{\raggedright\arraybackslash}p{0.30\linewidth}>{\raggedright\arraybackslash}p{0.15\linewidth}>{\raggedright\arraybackslash}p{0.21\linewidth}@{}}
\toprule
\textbf{Question} & \textbf{Answer} & \textbf{Result} & \textbf{Checked on} \\
\midrule
Does the radius depend on which valid set is committed? & No, under the generalized adjustment criterion: all sets valid in $\Gz$ are valid in exactly the same DAGs and states. & Prop.~\ref{prop:sameradius}\,(i)--(iii) & all 12,060 cases on 4 nodes; 381,680 on 5 nodes; 2,772 + 1,895 network queries \\
What fails at the nearest failing state? & Every adjustment set, not only $Z$. & Prop.~\ref{prop:sameradius}\,(iv) & --- (proof) \\
Can $\rval$ be computed before choosing $Z$? & Yes: it is the distance to the nearest state that is not amenable relative to $(X,Y)$. & Cor.~\ref{cor:amenability} & 11,660 and 6,949 queries, two implementations \\
Can a set invalid in the true DAG have a larger radius than a valid one? & Not among sets valid in $\Gz$, whether or not the true DAG is in the class. & Cor.~\ref{cor:truthinclass} & --- (proof) \\
What is \emph{not} covered? & Sets invalid in $\Gz$; the back-door criterion; estimator variance; a true DAG outside the class. & scope notes below & example (b) below \\
\bottomrule
\end{tabular}
\end{minipage}\end{center}

\myparagraph{How the results depend on each other.} An arrow means ``is used in the proof of''; dashed boxes are external results, heavy boxes the statements of the table above.

\begin{center}
\begin{tikzpicture}[
    font=\scriptsize,
    box/.style={draw, rounded corners=2pt, align=center, inner sep=3pt, text width=26mm, minimum height=8mm},
    ext/.style={box, dashed, fill=black!4},
    main/.style={box, line width=1.1pt, fill=black!8},
    ar/.style={-{Stealth[length=4pt]}, shorten >=1pt, shorten <=1pt},
  ]
  \node[ext] (me)  at (-4.5, 0) {Markov equivalence: the DAGs of $\Ext{\Chat}$ share one model $\mathcal M$};
  \node[ext] (gac) at (-1.5, 0) {GAC sound and complete in DAGs \citep{perkovic2018complete}};
  \node[ext] (cd)  at ( 1.5, 0) {\Cref{cor:distance}(a)--(c), \Cref{lem:orderid}};
  \node[ext] (am)  at ( 4.5, 0) {Amenability \citep{perkovic2017cpdag,perkovic2020identifying}};
  \node[box] (i)   at (-3.0,-1.6) {(i) same verdict in every DAG of $\Ext{\Chat}$};
  \node[box] (ii)  at (-3.0,-3.1) {(ii) same verdict in every knowledge state};
  \node[main] (iii) at (-4.5,-4.6) {(iii) same $\rval$ and $\rclaim$ for every valid set};
  \node[main] (iv)  at (-1.5,-4.6) {(iv) at a nearest failing state, no set is valid};
  \node[main] (ct)  at (-4.5,-6.2) {\Cref{cor:truthinclass}: invalid in $D^\star$ never has the larger radius\\ {\tiny(also uses (i), \Cref{cor:distance}(c))}};
  \node[main] (ca)  at ( 3.0,-6.2) {\Cref{cor:amenability}: $\rval$ is the distance to the nearest non-amenable state};
  \draw[ar] (me) -- (i); \draw[ar] (gac) -- (i);
  \draw[ar] (i) -- (ii);
  \draw[ar] (ii) -- (iii); \draw[ar] (ii) -- (iv);
  \draw[ar] (cd) -- (iv);
  \draw[ar] (iii) -- (ct);
  \draw[ar] (iv) -- (ca); \draw[ar] (am) -- (ca);
\end{tikzpicture}
\end{center}

\myparagraph{The statements on one example.} Take $\Chat = W - X - Y$ and $\Kset = \{W \to X\}$; Meek's rule~1 adds $X \to Y$, so $\Gz: W \to X \to Y$ and $\Kset_{\Gz} = \{W\to X, X\to Y\}$. Both $\emptyset$ and $\{W\}$ are valid in $\Gz$. Panel (a) shows the states above $\Gz$ (retracting $X\to Y$ alone is undone by the closure, so there are three). Both sets stay valid, and fail, together (\Cref{prop:sameradius}(ii)); both have $\rval=2$ (iii); at the failing state no set is valid (iv), and that state is exactly the first non-amenable one (\Cref{cor:amenability}). Panel (b) is the limit of \Cref{cor:truthinclass}: a true DAG outside the class.

\begin{center}
\begin{tikzpicture}[
    v/.style={circle, draw, inner sep=1pt, minimum size=4.2mm, font=\scriptsize},
    d/.style={-{Stealth[length=3.5pt]}, thick},
    u/.style={thick},
    lab/.style={font=\scriptsize, align=center, text width=29mm},
    st/.style={draw, rounded corners=3pt, inner sep=4pt},
    stp/.style={-{Stealth[length=5pt]}, gray, line width=0.8pt},
  ]
  \begin{scope}[shift={(0,0)}]
    \node[v] (w) at (0,0) {$W$}; \node[v] (x) at (0.85,0) {$X$}; \node[v] (y) at (1.7,0) {$Y$};
    \draw[d] (w) -- (x); \draw[d] (x) -- (y);
    \node[st, fit=(w)(x)(y)] (s0) {};
    \node[lab, below=1mm of s0] {$\Gz$, $d=0$\\ amenable\\ $\emptyset$ and $\{W\}$ valid};
  \end{scope}
  \begin{scope}[shift={(3.45,0)}]
    \node[v] (w) at (0,0) {$W$}; \node[v] (x) at (0.85,0) {$X$}; \node[v] (y) at (1.7,0) {$Y$};
    \draw[u] (w) -- (x); \draw[d] (x) -- (y);
    \node[st, fit=(w)(x)(y)] (s1) {};
    \node[lab, below=1mm of s1] {retract $W\to X$, $d=1$\\ amenable\\ $\emptyset$ and $\{W\}$ valid};
  \end{scope}
  \begin{scope}[shift={(6.9,0)}]
    \node[v] (w) at (0,0) {$W$}; \node[v] (x) at (0.85,0) {$X$}; \node[v] (y) at (1.7,0) {$Y$};
    \draw[u] (w) -- (x); \draw[u] (x) -- (y);
    \node[st, fit=(w)(x)(y), line width=1.1pt] (s2) {};
    \node[lab, below=1mm of s2] {retract $X\to Y$, $d=2=\rval$\\ \textbf{not amenable}\\ \textbf{no set valid} (both fail)};
  \end{scope}
  \draw[stp] (s0) -- (s1); \draw[stp] (s1) -- (s2);
  \node[font=\small] at (-0.6,0.75) {(a)};
  \begin{scope}[shift={(10.5,0)}]
    \node[v] (w) at (0,0) {$W$}; \node[v] (x) at (0.85,0) {$X$}; \node[v] (y) at (1.7,0) {$Y$};
    \draw[d] (w) -- (x); \draw[d] (x) -- (y); \draw[d] (w) to[bend left=40] (y);
    \node[st, dashed, fit=(w)(x)(y)] (s3) {};
    \node[lab, below=1mm of s3] {$D^\star \notin \Ext{\Chat}$\\ no closure orientation wrong\\ $\emptyset$ invalid, $\{W\}$ valid};
    \node[font=\small] at (-0.6,0.75) {(b)};
  \end{scope}
\end{tikzpicture}
\end{center}

\myparagraph{Setting and the two inputs.}
Fix $X \neq Y$. A set $Z \subseteq \mathcal{V}\setminus\{X,Y\}$ is valid in a DAG $D$ when it satisfies the generalized adjustment criterion in $D$, and valid in an MPDAG $G$ when it is valid in every $D \in \Ext{G}$ (\Cref{sec:preliminaries}). The result below uses two standard inputs.
\begin{itemize}
\item \emph{Markov equivalence.} The DAGs of $\Ext{\Chat}$ share their d-separation statements, so the set $\mathcal{M}$ of strictly positive densities over $\mathcal{V}$ that are Markov to one of them is the same for all of them.
\item \emph{Soundness and completeness.} The criterion is sound and complete in DAGs \citep[Thm.~5; for DAGs, Thms.~56--57]{perkovic2018complete}: for $S \subseteq \mathcal{V}\setminus\{X,Y\}$ and $D \in \Ext{\Chat}$, $S$ satisfies it in $D$ if and only if $F_S(p) = T_D(p)$ for every $p \in \mathcal{M}$, where $F_S(p)(y \mid x) = \int p(y \mid x, s)\, p(s)\, ds$ (with $F_\emptyset(p) = p(y \mid x)$) is the adjustment functional and $T_D(p)(y \mid x)$ is the law of $Y$ under $\doop{X=x}$ given by the truncated factorization of $p$ along $D$.
\end{itemize}
The idea in one line: two sets valid in $\Gz$ compute the same functional of $p$, and validity in any DAG of the class is a property of that functional alone.

\begin{proposition}[The radius does not depend on the valid set]
\label{prop:sameradius}
Let $\Kset$ be consistent with $\Chat$, $\Gz = \Meek{\Chat}{\Kset}$, and let $Z_1$ and $Z_2$ be valid adjustment sets for $(X,Y)$ in $\Gz$. Then:
\begin{itemize}
\item[(i)] for every $D \in \Ext{\Chat}$, $Z_1$ is valid in $D$ if and only if $Z_2$ is;
\item[(ii)] for every $G \in \Space$, $Z_1$ is valid in $G$ if and only if $Z_2$ is;
\item[(iii)] $\rval(Z_1) = \rval(Z_2)$ and $\rclaim(Z_1) = \rclaim(Z_2)$;
\item[(iv)] no adjustment set is valid for $(X,Y)$ in a failing state $G$ of $Z_1$ with $\Gz \preceq G$; every nearest failing state is such a state, so
$\rval = \min\{\, d(\Gz,G) : G \in \Space,\ \text{no adjustment set is valid for } (X,Y) \text{ in } G \,\}$.
\end{itemize}
In particular, when $\Ostar$ is defined and valid in $\Gz$, it attains the largest radius among the sets valid in $\Gz$, and so does every other set valid in $\Gz$.
\end{proposition}

\begin{proof}
(i) \emph{Same functional, same verdict.} Since $\Kset$ is consistent, $\Ext{\Gz}$ is non-empty; fix $D_0 \in \Ext{\Gz}$. Both sets are valid in $\Gz$, hence in $D_0$, so soundness gives $F_{Z_1}(p) = T_{D_0}(p) = F_{Z_2}(p)$ for every $p \in \mathcal{M}$. For $D \in \Ext{\Chat}$, soundness and completeness give
$Z_1$ valid in $D$ $\iff$ $F_{Z_1} = T_D$ on $\mathcal{M}$ $\iff$ $F_{Z_2} = T_D$ on $\mathcal{M}$ $\iff$ $Z_2$ valid in $D$.

(ii) \emph{From DAGs to states.} Every $G \in \Space$ has $\Ext{G} \subseteq \Ext{\Chat}$, and validity in $G$ is validity in every $D \in \Ext{G}$; apply (i).

(iii) \emph{Same failing states, same distance.} By (ii), $Z_1$ and $Z_2$ have the same failing states. $\rval$ is the least distance from $\Gz$ to a failing state (\Cref{def:radius}), and $\rclaim$ is the least number of elicited claims whose retraction leads to a failing state (\Cref{sec:rclaim}), so both coincide.

(iv) \emph{Above $\Gz$, failing means no set is valid; the nearest failing state is above $\Gz$.} Let $G$ be a failing state of $Z_1$ with $\Gz \preceq G$, and suppose some $Z'$ is valid in $G$. Since $\Ext{\Gz} \subseteq \Ext{G}$, $Z'$ is valid in every DAG of $\Ext{\Gz}$, hence in $\Gz$, and (ii) applied to $Z_1$ and $Z'$ makes $Z_1$ valid in $G$, a contradiction. Now let $G$ be a nearest failing state, so $d(\Gz,G) = \rval < \infty$. Some $D \in \Ext{G}$ has $Z_1$ invalid, so $|\Kset_{\Gz} \setminus \dirset{D}| \ge \rval$ by \Cref{cor:distance}(c). Since $\dirset{G} \subseteq \dirset{D}$, $\Kset_{\Gz} \setminus \dirset{D} \subseteq \Kset_{\Gz} \setminus \Kset_G$, and \Cref{cor:distance}(a) gives
$\rval = |\Kset_{\Gz} \triangle \Kset_G| \ge |\Kset_{\Gz} \setminus \Kset_G| \ge \rval$.
Hence $\Kset_G \subseteq \Kset_{\Gz}$, so $\dirset{G} \subseteq \dirset{\Gz}$ and $\Gz \preceq G$ by \Cref{lem:orderid}. A state with no valid adjustment set is a failing state of $Z_1$, so the minimum in (iv) is at least $\rval$, and a nearest failing state attains it. If $\rval = \infty$, $Z_1$ is valid in every state (\Cref{cor:distance}(b)) and both sides are infinite.

The last claim follows from (iii).
\end{proof}

Part (iv) sharpens the last sentence of \Cref{rem:units}: a set other than $Z$ can remain valid at a failing state of $Z$ only when that state is not above $\Gz$; at every nearest failing state none is.

\begin{corollary}[The radius is an amenability distance]\label{cor:amenability}
Under the hypotheses of \Cref{prop:sameradius}, a knowledge state $G \succeq \Gz$ makes a set valid in $\Gz$ fail
if and only if $G$ is not amenable relative to $(X, Y)$ in the sense of
\citet[Definition~4.3]{perkovic2017cpdag}. Hence $\rval$ is the distance from $\Gz$ to the nearest
state that is not amenable relative to $(X, Y)$, and it can be computed from $(\Chat, \Kset, X, Y)$ before any
adjustment set is chosen.
\end{corollary}
\begin{proof}[Proof sketch]
If $G$ is not amenable, no set is an adjustment set in $G$ \citep[Theorem~4.4]{perkovic2017cpdag}. For the converse,
suppose that $G \succeq \Gz$ is a failing state and is amenable. Retraction only removes orientations, so $\mathrm{Pa}(X, G) \subseteq \mathrm{Pa}(X, \Gz)$, and $Y \notin
\mathrm{Pa}(X, \Gz)$ because an edge $Y \to X$ is a non-causal path no set blocks; if $G$ were amenable,
$\mathrm{Pa}(X, G)$ would be an adjustment set \citep[Theorem~3.6 and Proposition~4.2]{perkovic2020identifying}, which
\Cref{prop:sameradius}(iv) excludes at a failing state.
\end{proof}

\begin{corollary}[A set invalid in the generating DAG never has the larger radius]
\label{cor:truthinclass}
Under the hypotheses of \Cref{prop:sameradius}, let $D^\star$ be the data-generating DAG. If $D^\star \in \Ext{\Chat}$, either every set valid in $\Gz$ is valid in $D^\star$ or none is, and in the second case $|\Kset_{\Gz} \setminus \dirset{D^\star}| \ge \rval$. Whether or not $D^\star \in \Ext{\Chat}$, no set valid in $\Gz$ and invalid in $D^\star$ has a larger radius than a set valid in both.
\end{corollary}

\begin{proof}
The first statement is \Cref{prop:sameradius}(i) with $D = D^\star$. In the second case $D^\star$ is one of the DAGs over which \Cref{cor:distance}(c) minimises, so $\rval \le |\Kset_{\Gz} \setminus \dirset{D^\star}|$. The last statement holds because all sets valid in $\Gz$ have the same radius (\Cref{prop:sameradius}(iii)).
\end{proof}

\myparagraph{Scope: what these results do not say.}
\begin{itemize}
\item \emph{Sets invalid in $\Gz$, estimator variance, and sufficient criteria.} The proposition concerns sets valid in $\Gz$ under the generalized adjustment criterion. It says nothing about sets invalid in $\Gz$, about the variance of the corresponding estimators, or about a sufficient criterion such as the back-door criterion, under which the radius can depend on the set (\Cref{app:predicate}); the proof uses completeness.
\item \emph{A true DAG outside the class.} Outside the class, sets valid in $\Gz$ can differ in validity in $D^\star$ while sharing a radius, and \Cref{cor:distance}(c) gives no bound. Example (b) above: in $D^\star$ with edges $W \to X$, $X \to Y$ and $W \to Y$, the empty set is invalid and $\{W\}$ is valid, although $\Kset_{\Gz} \subseteq \dirset{D^\star}$: no closure orientation is wrong, and the error is a missing adjacency.
\end{itemize}

\myparagraph{Numerical checks.} Every statement above is proved; the checks below test the proofs and the implementations against each other. No check found an exception.

\begin{center}\begin{minipage}{\linewidth}\centering
\small
\renewcommand{\arraystretch}{1.2}
\captionof{table}{\rev{Numerical checks of the statements of this subsection. No check found an exception.}}\label{tab:sameradius-checks}
\begin{tabular}{@{}>{\raggedright\arraybackslash}p{0.20\linewidth}>{\raggedright\arraybackslash}p{0.50\linewidth}>{\raggedright\arraybackslash}p{0.20\linewidth}@{}}
\toprule
\textbf{Statement} & \textbf{Population} & \textbf{Result} \\
\midrule
\Cref{prop:sameradius}(i) & all $12{,}060$ combinations of a query $(X,Y)$ and two DAGs $D_0, D$ of one class on four nodes with at least two sets valid in $D_0$ (exhaustive) & no exception \\
 & a sample of $381{,}680$ such combinations on five nodes & no exception \\
\Cref{prop:sameradius}(iii) & the $2{,}772$ published-network queries with a valid set besides the committed one (above $60$ nodes, at most $20$ sampled sets per query) & same radius for every listed set \\
 & independent implementation: the $1{,}895$ elicited queries with at least two valid sets; every subset of the possible ancestors of $X$ and $Y$ outside the forbidden nodes tested when there are at most ten (on $1{,}271$ queries, up to $1{,}024$ valid sets), up to $20$ sampled otherwise & same radius for every listed set \\
\Cref{cor:amenability} & $11{,}660$ queries (released, elicited and synthetic knowledge states), one implementation & $\rval$ = distance to nearest non-amenable state on all \\
 & $6{,}949$ queries, a second, independent implementation & same, on all \\
 & all $11{,}130$ nearest failing states of the $10{,}223$ queries with finite radius & all non-amenable \\
\bottomrule
\end{tabular}
\end{minipage}\end{center}

\setcounter{proposition}{\value{srsaveproposition}}%
\setcounter{corollary}{\value{srsavecorollary}}%
\endgroup

{\color{revcolor}
\subsection{Computational complexity}
\label{app:complexity}
\newcounter{cxsavelemma}\newcounter{cxsaveproposition}\newcounter{cxsaveremark}%
\setcounter{cxsavelemma}{\value{lemma}}%
\setcounter{cxsaveproposition}{\value{proposition}}%
\setcounter{cxsaveremark}{\value{remark}}%
\setcounter{lemma}{0}\setcounter{proposition}{0}\setcounter{remark}{0}%
\renewcommand{\thelemma}{\thesection.\arabic{lemma}}%
\renewcommand{\theproposition}{\thesection.\arabic{proposition}}%
\renewcommand{\theremark}{\thesection.\arabic{remark}}%
\def\theHlemma{cx.lemma.\arabic{lemma}}%
\def\theHproposition{cx.proposition.\arabic{proposition}}%
\def\theHremark{cx.remark.\arabic{remark}}%

Throughout this subsection the input is a CPDAG $\Chat$ on $n = |\mathcal{V}|$ ($d$ in \Cref{sec:preliminaries})
vertices with $u$ undirected edges, a set $\Kset$ of orientations consistent with
$\Chat$, single vertices $X \neq Y$, and a set $Z \subseteq
\mathcal{V}\setminus\{X,Y\}$ that is valid for $(X,Y)$ in $\Gz =
\Meek{\Chat}{\Kset}$ under the generalized adjustment criterion.
\Cref{tab:cx-summary} fixes the notation and collects the results, and
\Cref{fig:cx-states,fig:cx-shells,fig:cx-tree,fig:cx-onemove,fig:cx-why} illustrate them on small
instances. One Meek closure and one test of the criterion are polynomial in $n$
\citep{meek1995,perkovic2017cpdag,perkovic2018complete}. Besides
Meek's theorem, two external results are used: the structure of CPDAGs and the
characterisation of Markov equivalence by skeleton and v-structures
\citep{andersson1997characterization} (a CPDAG is a chain graph, so it has no
partially directed cycle and no directed edge inside a chain component, and it
has no induced subgraph $a \to b - c$); and the soundness and completeness of the
generalized adjustment criterion in DAGs over strictly positive densities
\citep[Thm.~5; for DAGs, Thms.~56--57]{perkovic2018complete}. All results below concern one treatment and one
outcome.

\definecolor{cxvalid}{RGB}{0,114,178}
\definecolor{cxfail}{RGB}{213,94,0}
\tikzset{
  cxv/.style={circle, draw, fill=white, inner sep=0.4pt, minimum size=11.5pt, font=\scriptsize},
  cxu/.style={line width=0.9pt, draw=black!45},
  cxd/.style={line width=0.9pt, draw=black, -{Stealth[length=4.2pt,width=4pt]}},
  cxdr/.style={line width=0.9pt, draw=black, {Stealth[length=4.2pt,width=4pt]}-},
  cxbox/.style={rounded corners=3pt, inner sep=4.5pt, line width=0.9pt},
  cxok/.style={cxbox, draw=cxvalid, fill=cxvalid!9},
  cxbad/.style={cxbox, draw=cxfail, fill=cxfail!10},
  cxbadfirst/.style={cxbox, draw=cxfail, fill=cxfail!10, line width=1.8pt},
  cxopen/.style={cxbox, draw=black!40, dashed, fill=black!3},
  cxcover/.style={draw=black!35, line width=0.5pt},
  cxstep/.style={draw=black!80, line width=1.2pt},
  cxlab/.style={font=\footnotesize, inner sep=1.5pt},
  cxon/.style={font=\footnotesize, inner sep=1.2pt, fill=white, midway},
}
\newcommand{\cxpathstate}[6]{%
  \begin{scope}[shift={(#2,#3)}]
    \node[cxv] (#1A) at (-0.72,0) {$A$};
    \node[cxv] (#1X) at (0,0) {$X$};
    \node[cxv] (#1Y) at (0.72,0) {$Y$};
    \draw[#4] (#1A) -- (#1X);
    \draw[#5] (#1X) -- (#1Y);
    \begin{scope}[on background layer]\node[#6, fit=(#1A)(#1Y)] (#1) {};\end{scope}
  \end{scope}}
\newcommand{\cxstarstate}[7]{%
  \begin{scope}[shift={(#2,#3)}]
    \node[cxv] (#1A) at (-0.72,0) {$A$};
    \node[cxv] (#1X) at (0,0) {$X$};
    \node[cxv] (#1B) at (0.66,0.36) {$B$};
    \node[cxv] (#1Y) at (0.66,-0.36) {$Y$};
    \draw[#4] (#1A) -- (#1X);
    \draw[#5] (#1X) -- (#1B);
    \draw[#6] (#1X) -- (#1Y);
    \begin{scope}[on background layer]\node[#7, fit=(#1A)(#1B)(#1Y)] (#1) {};\end{scope}
  \end{scope}}
\newcommand{\cxmove}[9]{%
  \begin{scope}[shift={(#2,#3)}]
    \node[cxv] (#1A) at (-0.62,0.42) {$A$};
    \node[cxv] (#1B) at (-0.62,-0.42) {$B$};
    \node[cxv] (#1X) at (0,0) {$X$};
    \node[cxv] (#1Y) at (0.62,0.42) {$Y$};
    \node[cxv] (#1C) at (0.62,-0.42) {$C$};
    \draw[#4] (#1A) -- (#1X);
    \draw[#5] (#1B) -- (#1X);
    \draw[#6] (#1X) -- (#1Y);
    \draw[#7] (#1X) -- (#1C);
    \draw[#8] (#1A) -- (#1B);
    \begin{scope}[on background layer]\node[#9, fit=(#1A)(#1B)(#1Y)(#1C)] (#1) {};\end{scope}
  \end{scope}}
\tikzset{cxk/.style={line width=1.5pt, draw=cxfail, -{Stealth[length=4.6pt,width=4.4pt]}},
         cxkr/.style={line width=1.5pt, draw=cxfail, {Stealth[length=4.6pt,width=4.4pt]}-}}

\paragraph{Reading guide.}
The subsection answers three questions (\Cref{fig:cx-map}).
\begin{enumerate}
\item \emph{How large is the space of knowledge states?} Exponential in the
number of undirected edges in the worst case only (\Cref{prop:size}).
\item \emph{What does the search of \Cref{alg:radius} cost?} It is exponential
in the radius only (\Cref{prop:search,prop:tractable}).
\item \emph{Is the problem itself hard?} No: for one treatment and one outcome,
deciding $\rval \le k$ is in P (\Cref{prop:onemove}).
\end{enumerate}
Three terms recur. A \emph{closure orientation} of a state is an edge that the
state directs and $\Chat$ does not (\Cref{sec:preliminaries}). A \emph{Meek
closure} completes a set of orientations with everything it forces. A set of
orientations is \emph{closed} when the closure adds nothing to it, so closed
sets and knowledge states correspond one to one.

\begin{figure}[ht]
\centering
\begin{tikzpicture}[x=1cm,y=1cm,
  cxq/.style={cxopen, text width=3.8cm, align=center, font=\footnotesize, minimum height=0.95cm},
  cxr/.style={cxok, text width=3.8cm, align=center, font=\footnotesize, minimum height=1.75cm},
  cxs/.style={cxbox, draw=black!55, text width=3.8cm, align=center, font=\footnotesize, minimum height=1.55cm},
  cxarr/.style={draw=black!70, line width=0.8pt, -{Stealth[length=4.2pt,width=4pt]}}]
  \foreach \x/\n in {0/a, 4.5/b, 9.0/c} {\coordinate (\n) at (\x,0);}
  \node[cxq] (qa) at (a) {1. How large is the space of knowledge states?};
  \node[cxq] (qb) at (b) {2. What does the search of \Cref{alg:radius} cost?};
  \node[cxq] (qc) at (c) {3. Is the problem itself hard?};
  \node[cxr] (ra) at (0,-1.85) {\Cref{prop:size}\\ at most $3^u$ states;\\ quadratic in $u$ on a path};
  \node[cxr] (rb) at (4.5,-1.85) {\Cref{prop:np,prop:search,prop:tractable}\\ in NP; $\kgz^{O(r)}\,\mathrm{poly}(n)$;\\ cheap on trees};
  \node[cxr] (rc) at (9.0,-1.85) {\Cref{prop:onemove}\\ no: $\delta$ Meek closures\\ and $\delta$ tests};
  \node[cxs] (sa) at (0,-4.05) {\Cref{lem:treeamo,lem:product}\\ a tree is oriented by a root;\\ components do not interact};
  \node[cxs] (sb) at (4.5,-4.05) {\Cref{lem:locality}, \Cref{thm:monotone}\\ the component of $X$ suffices,\\ and so do retractions};
  \node[cxs] (sc) at (9.0,-4.05) {\Cref{lem:parentsets}, \Cref{app:onemove}\\ the parents of $X$ suffice,\\ and so does one change of them};
  \draw[cxarr] (sa) -- (ra); \draw[cxarr] (sb) -- (rb); \draw[cxarr] (sc) -- (rc);
  \draw[cxarr] (sa) -- (sb); \draw[cxarr] (sb) -- (sc);
  \node[cxlab, anchor=east, text=black!60] at (-2.12,0) {\rotatebox{90}{question}};
  \node[cxlab, anchor=east, text=black!60] at (-2.12,-1.85) {\rotatebox{90}{answer}};
  \node[cxlab, anchor=east, text=black!60] at (-2.12,-4.05) {\rotatebox{90}{rests on}};
\end{tikzpicture}
\caption{\rev{Reading guide to this subsection. Each column is one question, the result that answers it, and the lemmas it rests on; an arrow points from a statement to one that uses it. $u$ is the number of undirected edges of $\Chat$, $r = \rval$, and $\delta$ is the number of neighbours of $X$ in its chain component.}}
\label{fig:cx-map}
\end{figure}
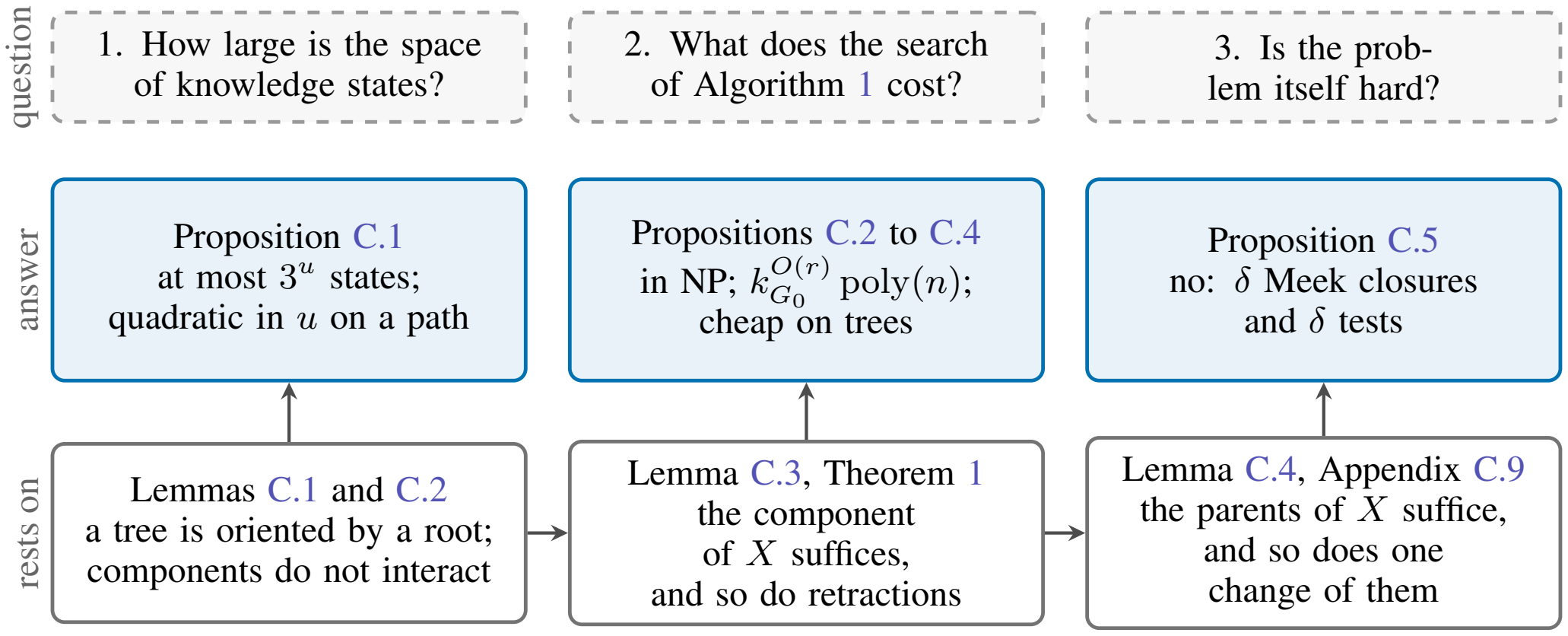

\begin{table}[t]
\centering\small\color{revcolor}
\caption{\rev{Notation (top) and results (bottom) of this subsection; $r = \rval$.}}
\label{tab:cx-summary}
\begin{tabular}{@{}ll@{}}
\toprule
Symbol & Meaning \\
\midrule
$\kgz = |\Kset_{\Gz}|$ & number of closure orientations of $\Gz$ \\
\emph{chain component} & connected component of the undirected part of $\Chat$ \\
$E(T)$,\; $S \cap E(T)$ & undirected edges of a component $T$;\; $\{a \to b \in S : \{a,b\} \in E(T)\}$ \\
$T_X$,\; $q$ & the chain component that contains $X$;\; its number of vertices \\
$\Kset^X$,\; $m_X$ & $\Kset_{\Gz} \cap E(T_X)$, the closure orientations inside $T_X$;\; their number \\
\emph{AMO} of a component & acyclic orientation of its edges without v-structures \\
$T_{\mathrm{Meek}}$,\; $T_{\mathrm{GAC}}$ & cost of one Meek closure;\; of one test of the criterion in a DAG or an MPDAG \\
\bottomrule
\end{tabular}

\vspace{0.8em}
\begin{tabular}{@{}lll@{}}
\toprule
Setting & Cost & Result \\
\midrule
Deciding $\rval \le k$ & in NP; the certificate is one DAG & \Cref{prop:np} \\
Explicit search, any $T_X$ & $\kgz^{O(r)}\,\mathrm{poly}(n)$ & \Cref{prop:search} \\
Deciding $\rval \le k$, $k$ fixed & $\kgz^{O(k)}\,\mathrm{poly}(n)$ & \Cref{prop:tractable}(b) \\
Parameter $m_X$ & $O(2^{m_X}(T_{\mathrm{Meek}} + T_{\mathrm{GAC}}))$ & \Cref{prop:tractable}(a) \\
$T_X$ a tree & $q$ tests of the criterion & \Cref{prop:tractable}(c) \\
Any $T_X$ on $q$ vertices & $q!\,\mathrm{poly}(n)$ & \Cref{prop:tractable}(d) \\
Deciding $\rval \le k$, any $T_X$ & in P: $\delta\,(T_{\mathrm{Meek}} + T_{\mathrm{GAC}})$, $\delta$ the degree of $X$ in $T_X$ & \Cref{prop:onemove} \\
\midrule
Several treatments or outcomes & future work & \Cref{rem:hardness} \\
\bottomrule
\end{tabular}
\end{table}

\noindent An undirected tree can be oriented only by choosing a root (\Cref{fig:cx-states}).
\begin{lemma}[AMOs of a tree]
\label{lem:treeamo}
Let $T$ be a tree on $q$ vertices. Its AMOs are exactly the $q$ orientations
obtained by choosing a root $w$ and directing every edge away from $w$.
\end{lemma}

\begin{proof}
An orientation away from a root is acyclic and gives every vertex at most one
parent, so it has no v-structure, and distinct roots give distinct orientations.
Conversely, let $o$ be an AMO of $T$. Two neighbours of a vertex of a tree are not
adjacent, so a vertex with two parents would be the centre of a v-structure;
hence every vertex has at most one parent. The in-degrees sum to $q-1$, so exactly
one vertex $w$ has no parent. From any vertex, following parents never repeats
a vertex, since $o$ is acyclic, and can stop only at $w$, so this walk is the
tree path to $w$. For an edge $a \to b$ of $o$, $a$ is the parent of $b$ and
therefore lies on the path from $b$ to $w$: the edge points away from $w$.
\end{proof}

\noindent Chain components do not interact: the states, their order and the distance all split component by component.
\begin{lemma}[Product over chain components]
\label{lem:product}
Let $T_1, \dots, T_\ell$ be the chain components of $\Chat$. (i)~Restriction to the
edges of each component is a bijection from $\Ext{\Chat}$ onto the product of the
sets of AMOs of $T_1, \dots, T_\ell$; its inverse adds $\dirset{\Chat}$.
(ii)~For consistent $S$ and every $i$, $\mathrm{cl}(S) \cap E(T_i)$ is the set of
orientations shared by all AMOs of $T_i$ that contain $S \cap E(T_i)$, so it
depends on $T_i$ and $S \cap E(T_i)$ alone. The order $\preceq$ on $\Space$ is the
product of the orders of the factors, and $d(G,H) = \sum_i |(\Kset_G \triangle
\Kset_H) \cap E(T_i)|$.
\end{lemma}

\begin{proof}
First, if $a \to b$ and $b - c$ in $\Chat$, then $a \to c$: the vertices $a$ and
$c$ are adjacent because no induced $a \to b - c$ exists; $a - c$ would put $a$ in
the chain component of $b$ and the directed edge $a \to b$ inside it; and
$c \to a$ would close the partially directed cycle $c \to a \to b - c$. By
connectedness, all vertices of a component have the same parents outside it.

(i) A DAG $D \in \Ext{\Chat}$ restricts to an acyclic orientation of each $T_i$,
and a v-structure of $D$ with both edges in $E(T_i)$ would be absent from
$\Chat$; so each restriction is an AMO, and $D$ is determined by its restrictions
together with $\dirset{\Chat}$. Conversely, choose an AMO $o_i$ of each $T_i$ and
put $D = \dirset{\Chat} \cup \bigcup_i o_i$. It has the skeleton of $\Chat$ and
contains every v-structure of $\Chat$. A directed cycle of $D$ inside one
component contradicts the acyclicity of $o_i$; a directed cycle that uses an edge
of $\dirset{\Chat}$ becomes, once its edges inside components are read as
undirected, a partially directed cycle of $\Chat$, which does not exist. Let
$a \to b \leftarrow c$ be a v-structure of $D$, with $a$ and $c$ non-adjacent. If
both edges lie in $E(T_i)$, $o_i$ excludes it. If only $a - b$ lies in some
$E(T_i)$ and $c \to b$ is directed in $\Chat$, the first paragraph gives
$c \to a$, so $a$ and $c$ are adjacent. If both edges are directed in $\Chat$, it
is a v-structure of $\Chat$. So $D$ is acyclic with the skeleton and the
v-structures of $\Chat$, and $D \in \Ext{\Chat}$.

(ii) Write $S_i = S \cap E(T_i)$ and $A_i(S_i)$ for the AMOs of $T_i$ that contain
$S_i$. By Meek's theorem and (i), $\Ext{\Meek{\Chat}{S}}$ corresponds to
$\prod_i A_i(S_i)$, and every factor is non-empty because $S$ is consistent. Since
$\Meek{\Chat}{S}$ is maximally oriented, an edge of $E(T_i)$ is directed in it
exactly when it has the same orientation in every DAG of $\Ext{\Meek{\Chat}{S}}$,
that is, in every element of $A_i(S_i)$. For products of non-empty sets,
inclusion holds if and only if it holds factor by factor, which is the product
order. The distance follows from \Cref{cor:distance}(a), because $\Kset_G$ and
$\Kset_H$ consist of orientations of edges in the disjoint union of the
$E(T_i)$.
\end{proof}

\noindent The space is large only when the undirected edges are spread over many components; on a single path it is quadratic.
\begin{proposition}[Size of the space]
\label{prop:size}
$|\Space| \le 3^{u}$, with equality when the $u$ undirected edges of $\Chat$ are
pairwise disjoint. If $\Chat$ is an undirected path with $u$ edges, then
$|\Space| = (u+1)(u+2)/2$. The space is therefore exponential in $u$ in the worst
case only.
\end{proposition}

\begin{proof}
A state has the skeleton of $\Chat$, so it is determined by what it does on the
$u$ undirected edges of $\Chat$, each left undirected or oriented one of two
ways; this gives at most $3^u$ states. If these edges are pairwise disjoint, each
chain component is a single edge, whose factor in \Cref{lem:product} has the
three closed sets $\varnothing$, $\{a \to b\}$ and $\{b \to a\}$, so $|\Space| =
3^u$. Let $\Chat$ be the path $v_0 - v_1 - \cdots - v_u$. It is one tree
component, so by \Cref{lem:treeamo} $\Ext{\Chat} = \{D_t : 0 \le t \le
u\}$, where $D_t$ directs every edge away from $v_t$, and the edge
$\{v_{i-1}, v_i\}$ is $v_{i-1} \to v_i$ in $D_t$ exactly when $t \le i-1$.
Each orientation therefore bounds $t$ from one side, and the DAGs containing a
consistent $S$ are the $D_t$ with $t$ in an interval $[a,b]$, $0 \le a \le
b \le u$. Every such interval arises, from $S = \{v_a \to v_{a-1}, v_b \to
v_{b+1}\}$ with the first orientation omitted when $a = 0$ and the second when
$b = u$. By Meek's theorem $\Ext{\Meek{\Chat}{S}}$ is this set of DAGs, and a
state is determined by its extensions because it is maximally oriented. The
states are thus in bijection with the intervals, of which there are
$(u+1)(u+2)/2$.
\end{proof}

For example, the path $A - X - Y$ of \Cref{fig:cx-states} has $u = 2$: the
bound is $3^2 = 9$ and the count is $(2+1)(2+2)/2 = 6$, the six states drawn
there.

\begin{figure}[t]
\centering
\begin{minipage}[c]{0.74\textwidth}
\centering
\begin{tikzpicture}[x=1cm,y=1cm]
  \cxpathstate{ra}{-3.5}{3.2}{cxd}{cxd}{cxok}
  \cxpathstate{rx}{0}{3.2}{cxdr}{cxd}{cxok}
  \cxpathstate{ry}{3.5}{3.2}{cxdr}{cxdr}{cxbad}
  \cxpathstate{ax}{-1.75}{1.6}{cxu}{cxd}{cxok}
  \cxpathstate{xy}{1.75}{1.6}{cxdr}{cxu}{cxbad}
  \cxpathstate{all}{0}{0}{cxu}{cxu}{cxbadfirst}
  \draw[cxstep] (ra.south) -- node[cxon] {$-A \to X$} (ax.north);
  \draw[cxstep] (ax.south) -- node[cxon] {$-X \to Y$} (all.north);
  \draw[cxcover] (rx.south) -- (ax.north);
  \draw[cxcover] (rx.south) -- (xy.north);
  \draw[cxcover] (ry.south) -- (xy.north);
  \draw[cxcover] (xy.south) -- (all.north);
  \node[cxlab, above=1pt of ra] {$\Gz$: root $A$, distance $0$};
  \node[cxlab, above=1pt of rx] {root $X$, distance $2$};
  \node[cxlab, above=1pt of ry] {root $Y$, distance $4$};
  \node[cxlab, left=2pt of ax] {$\{A,X\}$, $1$};
  \node[cxlab, right=2pt of xy] {$\{X,Y\}$, $3$};
  \node[cxlab, below=1pt of all] {$\Chat$: roots $\{A,X,Y\}$, distance $2 = \rval$};
\end{tikzpicture}
\end{minipage}\hfill
\begin{minipage}[c]{0.24\textwidth}
\centering\small
\begin{tabular}{@{}crr@{}}
\toprule
$u$ & path & disjoint \\
\midrule
1 & 3 & 3 \\
2 & 6 & 9 \\
3 & 10 & 27 \\
4 & 15 & 81 \\
5 & 21 & 243 \\
\bottomrule
\end{tabular}
\end{minipage}
\caption{\rev{The six states of the path $A - X - Y$ with $\Kset = \{A \to X\}$ and $Z = \{A\}$, each labelled by the roots it allows (\Cref{lem:treeamo}) and its distance from $\Gz$. $Z$ is valid in the blue states and fails in the orange ones; thick lines are the retractions of \Cref{alg:radius}. Right: number of states for $u$ undirected edges on a path and on pairwise disjoint edges (\Cref{prop:size}).}}
\label{fig:cx-states}
\end{figure}
\noindent Whether $Z$ is valid depends on the parents of $X$ alone, so the radius is decided inside the component of $X$ (\Cref{fig:cx-tree}(a)).
\begin{lemma}[Locality to the treatment's component]
\label{lem:locality}
(i)~If $D, D' \in \Ext{\Chat}$ satisfy $\Pa_D(X) = \Pa_{D'}(X)$, then a set
$Z' \subseteq \mathcal{V}\setminus\{X,Y\}$ is a valid adjustment set for $(X,Y)$
in $D$ if and only if it is one in $D'$. (ii)~For any $D^\ast \in \Ext{\Gz}$,
\begin{equation*}
  \rval = \min\{\, |\Kset^X \setminus \dirset{D}| : D \in \Ext{\Chat}
  \text{ agrees with } D^\ast \text{ outside } E(T_X),\ Z \text{ invalid for }
  (X,Y) \text{ in } D \,\},
\end{equation*}
and if $\rval < \infty$ then $\rval \le m_X$. Moreover every $D \in \Ext{\Chat}$ in which $Z$ is invalid for $(X,Y)$ satisfies $|\Kset^X \setminus \dirset{D}| \ge \rval$.
\end{lemma}

Part (i) says that the parents of $X$ decide which sets are valid. Part (ii)
says that the radius counts disagreements with the analyst inside $T_X$ only: in
the fifth row of \Cref{tab:cx-counts}, a second component triples the number of
states and changes no other entry.

\begin{proof}
(i) Let $P = \Pa_D(X)$. Markov equivalent DAGs have the same set $\mathcal{M}$ of
strictly positive densities Markov to them. For $p \in \mathcal{M}$, $p(x \mid
P) > 0$, and the truncated factorisation gives the post-intervention density of
$\mathcal{V} \setminus \{X\}$ under $\doop{X = x}$ in $D$ as $p(v)/p(x \mid P)$
evaluated at $X = x$, which depends on $p$ and $P$ only; hence
$p_D(y \mid \doop{x}) = p_{D'}(y \mid \doop{x})$ for every $p \in \mathcal{M}$.
By soundness and completeness of the criterion, $Z'$ is valid in $D$ if and only
if $\int p(y \mid x, z')\,p(z')\,dz' = p_D(y \mid \doop{x})$ for every $p \in
\mathcal{M}$. The right-hand side is the same for $D'$, so the condition is the
same.

(ii) Every edge at $X$ that is undirected in $\Chat$ lies in $E(T_X)$, so
$\Pa_D(X)$ is fixed by $\dirset{\Chat}$ and the restriction of $D$ to $E(T_X)$.
Let $D \in \Ext{\Chat}$ with $Z$ invalid, and let $\tilde D$ agree with $D$ on
$E(T_X)$ and with $D^\ast$ elsewhere. By \Cref{lem:product}(i), $\tilde D \in
\Ext{\Chat}$; it has the parents of $X$ that $D$ has, so $Z$ is invalid in
$\tilde D$ by (i). Since $D^\ast$ contains $\Kset_{\Gz}$, $\Kset_{\Gz} \setminus
\dirset{\tilde D} = \Kset^X \setminus \dirset{D}$, whose size is at most
$|\Kset_{\Gz} \setminus \dirset{D}|$ and, by \Cref{cor:distance}(c) applied to $\tilde D$, at least $\rval$, which is the last claim. The minimum of \Cref{cor:distance}(c) may
therefore be taken over DAGs that agree with $D^\ast$ outside $E(T_X)$, on which
its objective is $|\Kset^X \setminus \dirset{D}| \le m_X$.
\end{proof}

A DAG $D^\ast \in \Ext{\Gz}$ is found in polynomial time by orienting an
undirected edge of the current MPDAG either way and closing, until no undirected
edge remains; Meek's theorem keeps every step consistent \citep{meek1995}.

\noindent A single DAG certifies that the radius is at most $k$.
\begin{proposition}[Membership in NP]
\label{prop:np}
Given $\Chat$, $\Kset$, $X$, $Y$ and $Z$ as above and an integer $k$, deciding
whether $\rval \le k$ is in NP. A certificate is a DAG $D \in \Ext{\Chat}$ in
which $Z$ is not a valid adjustment set for $(X,Y)$ and $|\Kset_{\Gz} \setminus
\dirset{D}| \le k$. It has $O(n^2)$ bits and is checked in polynomial time.
\end{proposition}

The certificate is one concrete DAG of the class in which the committed set is
wrong and which contradicts at most $k$ of the analyst's orientations. In
\Cref{fig:cx-states} it is $Y \to X \to A$, which contradicts both orientations
of $\Gz$ and so certifies $\rval \le 2$.

\begin{proof}
The verifier computes $\Gz$ by Meek closure; checks that $D$ is acyclic and has
the skeleton and the v-structures of $\Chat$, which places $D$ in $\Ext{\Chat}$
by the characterisation of Markov equivalence, in $O(n^3)$ time; tests $Z$ in $D$
with one call to the generalized adjustment criterion; and counts
$|\Kset_{\Gz} \setminus \dirset{D}|$. By \Cref{cor:distance}(c), $\rval$ is the
minimum of this count over the DAGs of $\Ext{\Chat}$ in which $Z$ is invalid, so
a certificate exists if and only if $\rval \le k$. When $\rval = \infty$ no such
DAG exists and every candidate is rejected.
\end{proof}

The count is in closure orientations of $\Gz$, the unit of \Cref{def:radius},
not in elicited claims. \Cref{prop:onemove} below sharpens \Cref{prop:np}: for one treatment and one
outcome the decision is in P.

\noindent The explicit search moves through closed sets one level at a time (\Cref{fig:cx-shells}), so its cost is exponential in the radius only.
Level $j$ holds the closed sets obtained by withdrawing $j$ orientations from
$\Gz$. The algorithm examines level $1$, then level $2$, and stops at the first
level that contains a failure, which is level $\rval$.
\begin{proposition}[Cost of the explicit search]
\label{prop:search}
For $j \ge 0$ let $\mathcal{C}_j = \{S \subseteq \Kset_{\Gz} : \mathrm{cl}(S) =
S,\ |\Kset_{\Gz} \setminus S| = j\}$. Let $r = \rval < \infty$, and run
\Cref{alg:radius} with depth budget $b \ge r$, storing each frontier as a set of
closed orientation sets and testing $Z$ for each $S$ in the graph $\Meek{\Chat}{S}$
already built when $S$ entered the frontier.
For $0 \le j \le r$ the frontier at iteration $j$ is
exactly $\mathcal{C}_j$, and the algorithm returns $r$ at iteration $r$. It visits
at most $\sum_{j=0}^{r} \binom{\kgz}{j}$ closed sets, performs at most $1 +
\sum_{j=1}^{r} j \binom{\kgz}{j}$ Meek closures and at most $1 + \sum_{j=0}^{r}
\binom{\kgz}{j}$ tests of the generalized adjustment criterion, and so runs in
time $\kgz^{O(r)}\,\mathrm{poly}(n)$. When $b < r$, the explicit stage obeys
these bounds with $b$ in place of $r$ and is followed by at most $\min(r, \kgz -
1) - b$ SAT calls, whose cost is not bounded here.
\end{proposition}

\begin{proof}
Every subset of $\Kset_{\Gz}$ is consistent (\Cref{rem:groundset}(i)), so the
closures of the frontier update are defined. \emph{Frontiers.} The frontier at
iteration $0$ is $\{\Kset_{\Gz}\} = \mathcal{C}_0$. The update keeps only closed
sets with one element fewer, so by induction the frontier at iteration $j$ lies
in $\mathcal{C}_j$. Conversely, let $S \in \mathcal{C}_j$ with $j \ge 1$, and let
$M$ be a closed set with $S \subsetneq M \subseteq \Kset_{\Gz}$ that is minimal
for inclusion ($\Kset_{\Gz}$ is a candidate). If distinct $x, y$ lay in $M
\setminus S$, then $\mathrm{cl}(S \cup \{x\})$ would be a closed set strictly
containing $S$ and contained in $\mathrm{cl}(M) = M$, hence equal to $M$ by
minimality, and likewise $\mathrm{cl}(S \cup \{y\}) = M$; then $y \in
\mathrm{cl}(S \cup \{x\})$ and $x \in \mathrm{cl}(S \cup \{y\})$, against
\Cref{prop:antiexchange} with $H = \Gz$. So $M = S \cup \{e\}$ for one $e$, $M
\in \mathcal{C}_{j-1}$ lies in the previous frontier by induction, and the update
produces $S$ from it. \emph{Return value.} For $S \in \mathcal{C}_j$ the state
$\Meek{\Chat}{S}$ has closure orientations $S \subseteq \Kset_{\Gz}$, so it lies
at distance $j$ from $\Gz$ by \Cref{cor:distance}(a), and no failing set appears
before iteration $r$. By \Cref{thm:monotone} some failing state $G$ has $\Kset_G
\subseteq \Kset_{\Gz}$ and $|\Kset_{\Gz} \setminus \Kset_G| = r$, and $\Kset_G
\in \mathcal{C}_r$. \emph{Counts.} Put $N_j = |\mathcal{C}_j| \le
\binom{\kgz}{j}$. Lines 1 and 2 of \Cref{alg:radius} make one closure and
two tests. Iteration $j$ makes one closure for each pair $(S, e)$ with $S \in
\mathcal{C}_{j-1}$ and $e \in S$, that is $(\kgz - j + 1) N_{j-1} \le (\kgz - j +
1)\binom{\kgz}{j-1} = j\binom{\kgz}{j}$ closures, and at most $N_j$ tests, each
made in the graph that the closure admitting $S$ has already built.
Summing over $j = 1, \dots, r$ gives the bounds, and with $\sum_{j \le r} j
\binom{\kgz}{j} \le r(r+1)\kgz^{r}$, polynomial costs $T_{\mathrm{Meek}}$ and
$T_{\mathrm{GAC}}$, and $O(\kgz)$ bookkeeping per set (a binary trie keyed by the set removes
duplicates), the time is
$\kgz^{O(r)}\,\mathrm{poly}(n)$. When $b < r$ the same counts hold for
iterations $1, \dots, b$, and the second loop of \Cref{alg:radius} makes one SAT
call per rung from $b + 1$ up to the first satisfiable rung $r$, or up to $\kgz -
1$ when $r = \kgz$.
\end{proof}

\noindent The radius is cheap to compute in four cases; on a tree it is a graph distance (\Cref{fig:cx-tree}).
\begin{proposition}[Tractable cases]
\label{prop:tractable}
(a)~$\rval$ is computable in time $O(2^{m_X}(T_{\mathrm{Meek}} +
T_{\mathrm{GAC}}))$ after polynomial preprocessing, so the problem is
fixed-parameter tractable in $m_X$, and hence in $\kgz$. (b)~Deciding whether
$\rval \le k$ takes time $\kgz^{O(k)}\,\mathrm{poly}(n)$, which is polynomial for
each fixed $k$. (c)~Let $T_X$ be a tree, fix $D^\ast \in \Ext{\Gz}$, write
$D_w$ for the DAG that agrees with $D^\ast$ outside $E(T_X)$ and directs $T_X$
away from $w$, and let $R$ be the set of vertices $w$ of $T_X$ with
$\Kset^X \subseteq \dirset{D_w}$. Then
\begin{equation*}
  \rval = \min\{\, \mathrm{dist}_{T_X}(w, R) : w \in T_X,\ Z \text{ invalid
  for } (X,Y) \text{ in } D_w \,\},
\end{equation*}
which takes $q$ tests of the generalized adjustment criterion. (d)~$\rval$ is
computable in time $q!\,\mathrm{poly}(n)$.
\end{proposition}

The conditions in (c) and (d) concern the chain component of the CPDAG $\Chat$
that contains $X$, not the undirected part of $\Gz$, which can be non-chordal
(\Cref{app:antiexchange}); the other components may have any size and structure.
For part (c), \Cref{fig:cx-tree} reads as follows. The analyst's orientations
allow the roots $A$ and $B$. The committed set fails when the root is $Y$ or $W$,
and $Y$ is two edges away from the nearest allowed root, so $\rval = 2$.

\begin{proof}
(a) For every $F \subseteq \Kset^X$, compute $G_F = \Meek{\Chat}{\Kset_{\Gz}
\setminus F}$ and test $Z$ in it; return the least $|\Kset_{\Gz} \setminus
\Kset_{G_F}|$ over the failing $G_F$, or $\infty$ if none fails. Each $\Kset_{G_F}
\subseteq \Kset_{\Gz}$ (\Cref{rem:groundset}(ii)), so a failing $G_F$ lies at
distance $|\Kset_{\Gz} \setminus \Kset_{G_F}| \ge \rval$ by
\Cref{cor:distance}(a). Conversely, if $\rval < \infty$, \Cref{lem:locality}(ii)
gives a DAG $D$ that agrees with $D^\ast$ outside $E(T_X)$, makes $Z$ invalid, and
has $|\Kset^X \setminus \dirset{D}| = \rval$. For $F = \Kset^X \setminus
\dirset{D}$, every orientation of $\Kset_{\Gz} \setminus F$ holds in $D$ (outside
$E(T_X)$ because $D^\ast$ contains $\Kset_{\Gz}$), so $D \in \Ext{G_F}$ by Meek's
theorem, $G_F$ fails, and the value returned is at most $|F| = \rval$. The loop
makes $2^{m_X}$ closures and tests; the preprocessing computes $\Gz$, $T_X$ and
$D^\ast$.

(b) Run the explicit stage of \Cref{alg:radius} to depth $k$ and answer yes if
and only if it returns a finite radius, which is then at most $k$. The frontier characterisation in the proof of
\Cref{prop:search} holds at every iteration, so it returns exactly when $\rval
\le k$, and the counts of \Cref{prop:search} with $k$ in place of $r$ give
$\kgz^{O(k)}\,\mathrm{poly}(n)$.

(c) By \Cref{lem:product}(i) and \Cref{lem:treeamo}, the DAGs of $\Ext{\Chat}$
that agree with $D^\ast$ outside $E(T_X)$ are exactly the $q$ DAGs $D_w$, so by
\Cref{lem:locality}(ii) it suffices to show $|\Kset^X \setminus
\dirset{D_w}| = \mathrm{dist}_{T_X}(w, R)$. The restriction of $D^\ast$ to
$E(T_X)$ is a root orientation that contains $\Kset^X$, so $R$ is non-empty. Each
orientation $a \to b$ of $\Kset^X$ confines the root to the side of the edge
$\{a,b\}$ that contains $a$, a subtree, so $R$ is an intersection of subtrees and
is itself a subtree. By \Cref{lem:product}(ii) the restrictions to $E(T_X)$ of
the DAGs of $\Ext{\Gz}$ are the orientations away from the vertices of $R$; as
$\Gz$ is maximally oriented, every edge of $T_X$ with all of $R$ on one side is
directed in $\Gz$ away from $R$, and this orientation lies in $\Kset^X$. Let
$w \notin R$, let $w'$ be the vertex of $R$ nearest to $w$, and let $\pi$
be the tree path between them. All of $R$ lies on the side of each edge of $\pi$
that contains $w'$: otherwise the subtree $R$ would contain the endpoint of
that edge on the side of $w$, which is nearer to $w$ than $w'$. So each
edge of $\pi$ is in $\Kset^X$ directed towards $w$, whereas $D_w$ directs
it away from $w$. Off $\pi$, $D_w$ and $D_{w'}$ agree, and $D_{w'}$
contains $\Kset^X$. Hence $\Kset^X \setminus \dirset{D_w}$ consists of the
$|\pi| = \mathrm{dist}_{T_X}(w, R)$ edges of $\pi$, and it is empty when $w
\in R$.

(d) Enumerate the $q!$ orders of the vertices of $T_X$, orient $E(T_X)$ from
earlier to later, and keep the orientations without a v-structure; every AMO of
$T_X$ arises, because every DAG has a topological order. For each, test $Z$ in the
DAG that agrees with $D^\ast$ outside $E(T_X)$ and count $|\Kset^X \setminus
\dirset{D}|$; the least count over failing DAGs is $\rval$ by
\Cref{lem:locality}(ii), and each order costs polynomial time.
\end{proof}

\begin{figure}[t]
\centering
\begin{tikzpicture}[x=1cm,y=1cm]
  \begin{scope}
    \node[cxv] (A) at (-2.3,0) {$A$};
    \node[cxv] (B) at (-1.15,0) {$B$};
    \node[cxv] (X) at (0,0) {$X$};
    \node[cxv, draw=cxfail, line width=1.4pt] (Y) at (1.15,0) {$Y$};
    \node[cxv, draw=cxfail, line width=1.4pt] (W) at (2.3,0) {$W$};
    \node[cxv] (C) at (-1.15,-1.05) {$C$};
    \node[cxv] (D) at (0,-1.05) {$D$};
    \draw[cxu] (A) -- (B);
    \draw[cxd] (B) -- (X); \draw[cxd] (B) -- (C);
    \draw[cxd] (X) -- (D); \draw[cxd] (X) -- (Y); \draw[cxd] (Y) -- (W);
    \begin{scope}[on background layer]
      \node[cxok, fit=(A)(B), inner sep=3pt] (R) {};
    \end{scope}
    \node[cxlab, text=cxvalid, above=0pt of R] {$R$: distance $0$};
    \node[cxlab, above=1pt of X] {$1$};
    \node[cxlab, text=cxfail, above=1pt of Y] {$\mathbf{2}$};
    \node[cxlab, text=cxfail, above=1pt of W] {$3$};
    \node[cxlab, left=1pt of C] {$1$};
    \node[cxlab, right=1pt of D] {$2$};
    \begin{scope}[shift={(1.35,-1.15)}, opacity=0.45]
      \node[cxv] (U) at (0,0) {$U$}; \node[cxv] (V) at (0.95,0) {$V$}; \node[cxv] (S) at (0.475,-0.75) {$S$};
      \draw[cxu] (U) -- (V); \draw[cxu] (V) -- (S); \draw[cxu] (U) -- (S);
    \end{scope}
    \node[cxlab, text=black!60, anchor=north] at (1.82,-2.3) {another component};
    \node[cxlab, anchor=north] at (-1.15,-2.3) {(a) $\Gz$ on $T_X$};
  \end{scope}
  \begin{scope}[shift={(7.3,0)}]
    \node[cxv] (A) at (-2.3,0) {$A$};
    \node[cxv] (B) at (-1.15,0) {$B$};
    \node[cxv] (X) at (0,0) {$X$};
    \node[cxv, draw=cxfail, line width=1.4pt] (Y) at (1.15,0) {$Y$};
    \node[cxv] (W) at (2.3,0) {$W$};
    \node[cxv] (C) at (-1.15,-1.05) {$C$};
    \node[cxv] (D) at (0,-1.05) {$D$};
    \draw[cxd] (B) -- (A);
    \draw[cxd, draw=cxfail, line width=1.5pt] (X) -- (B);
    \draw[cxd, draw=cxfail, line width=1.5pt] (Y) -- (X);
    \draw[cxd] (B) -- (C); \draw[cxd] (X) -- (D); \draw[cxd] (Y) -- (W);
    \node[cxlab, text=cxfail, above=3pt of X] {the two edges between $Y$ and $R$ are reversed};
    \node[cxlab, anchor=north] at (0,-2.3) {(b) $D_Y$, every edge directed away from $Y$};
  \end{scope}
\end{tikzpicture}
\caption{\rev{\Cref{prop:tractable}(c) on a tree, with $\Kset = \{B \to X,\, B \to C\}$ and $Z = \{B\}$. (a)~Each vertex carries its distance to the root set $R$; $Z$ fails for the circled roots, so $\rval = 2$. The grey component plays no part (\Cref{lem:locality}). (b)~The DAG rooted at $Y$.}}
\label{fig:cx-tree}
\end{figure}
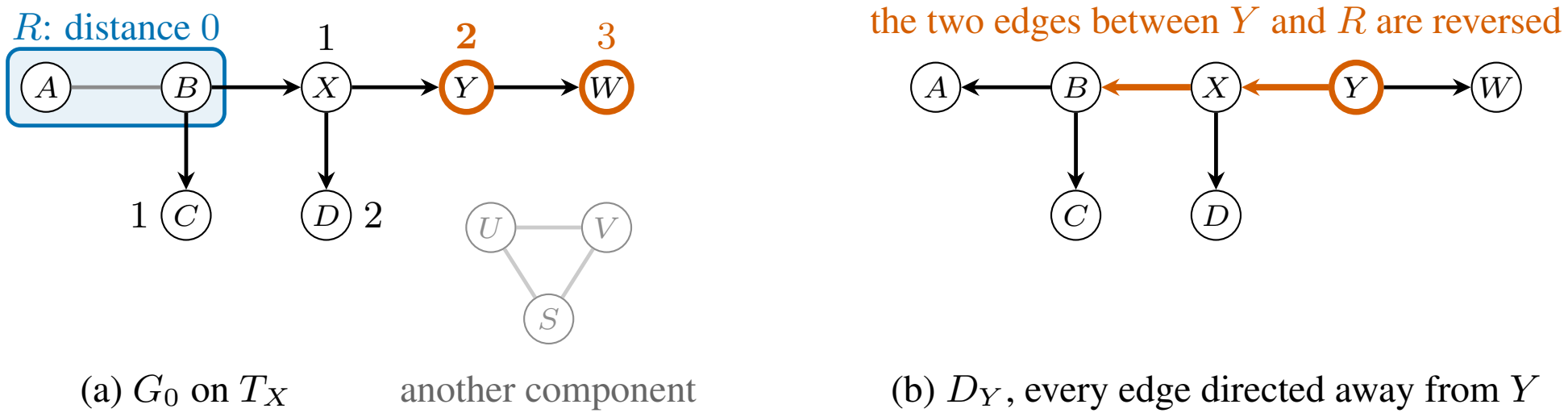
\begin{remark}[A worked instance]
\label{rem:complexity-example}
Take $\Chat = A - X - Y$, $\Kset = \{A \to X\}$ and $Z = \{A\}$
(\Cref{fig:cx-states}). Closure gives $\Gz: A \to X \to Y$, so $\kgz = m_X = 2$.
$Z$ is invalid only in $Y \to X \to A$, where $X \leftarrow Y$ is an open
non-causal path, so $\rval = 2$. In \Cref{alg:radius}, retracting $X \to Y$ is
undone by R1, and the counts are in the first row of \Cref{tab:cx-counts}.
\end{remark}

\begin{figure}[t]
\centering
\begin{tikzpicture}[x=1cm,y=1cm]
  \cxstarstate{g0}{0}{0}{cxd}{cxd}{cxd}{cxok}
  \cxstarstate{s12}{3.85}{2.1}{cxd}{cxd}{cxu}{cxopen}
  \cxstarstate{s13}{3.85}{0}{cxd}{cxu}{cxd}{cxopen}
  \cxstarstate{s23}{3.85}{-2.1}{cxu}{cxd}{cxd}{cxok}
  \cxstarstate{s1}{7.7}{2.1}{cxd}{cxu}{cxu}{cxopen}
  \cxstarstate{s2}{7.7}{0}{cxu}{cxd}{cxu}{cxbadfirst}
  \cxstarstate{s3}{7.7}{-2.1}{cxu}{cxu}{cxd}{cxok}
  \cxstarstate{s0}{11.55}{0}{cxu}{cxu}{cxu}{cxbad}
  \draw[cxcover, dashed] (g0.east) -- node[cxon] {$-X \to Y$} (s12.west);
  \draw[cxcover, dashed] (g0.east) -- node[cxlab, above, font=\scriptsize] {$-X \to B$} (s13.west);
  \draw[cxstep] (g0.east) -- node[cxon] {$-A \to X$} (s23.west);
  \draw[cxstep] (s23.east) -- node[cxon] {$-X \to Y$} (s2.west);
  \draw[cxstep] (s23.east) -- node[cxlab, above, font=\scriptsize] {$-X \to B$} (s3.west);
  \draw[cxcover] (s2.east) -- (s0.west);
  \draw[cxcover] (s3.east) -- (s0.west);
  \draw[black!70, line width=0.6pt, -{Stealth[length=4pt]}] (-1.1,-3.45) -- (12.6,-3.45);
  \foreach \x/\j/\c/\b in {0/0/1/1, 3.85/1/1/3, 7.7/2/2/3, 11.55/3/1/1} {
    \draw[black!70, line width=0.6pt] (\x,-3.37) -- (\x,-3.53);
    \node[cxlab, below] at (\x,-3.55) {$j=\j$: $\c$ of $\b$};
  }
  \node[cxlab, anchor=west] at (-1.1,-3.2) {orientations withdrawn from $\Gz$, and closed sets among the subsets of that size};
  \node[cxlab, text=black!60] at (5.78,3.1) {not closed: R1 restores $\Gz$};
  \node[cxlab, text=cxfail] at (7.7,-0.92) {first failure};
  \node[cxlab, text=cxfail] at (11.55,-0.92) {fails, not visited};
\end{tikzpicture}
\caption{\rev{The eight subsets of $\Kset_{\Gz}$ on a star with centre $X$, for $\Kset = \{A \to X\}$ and $Z = \{A\}$. Five are closed, and \Cref{alg:radius} visits four of them (thick lines) against the bound $7$ of \Cref{prop:search}.}}
\label{fig:cx-shells}
\end{figure}
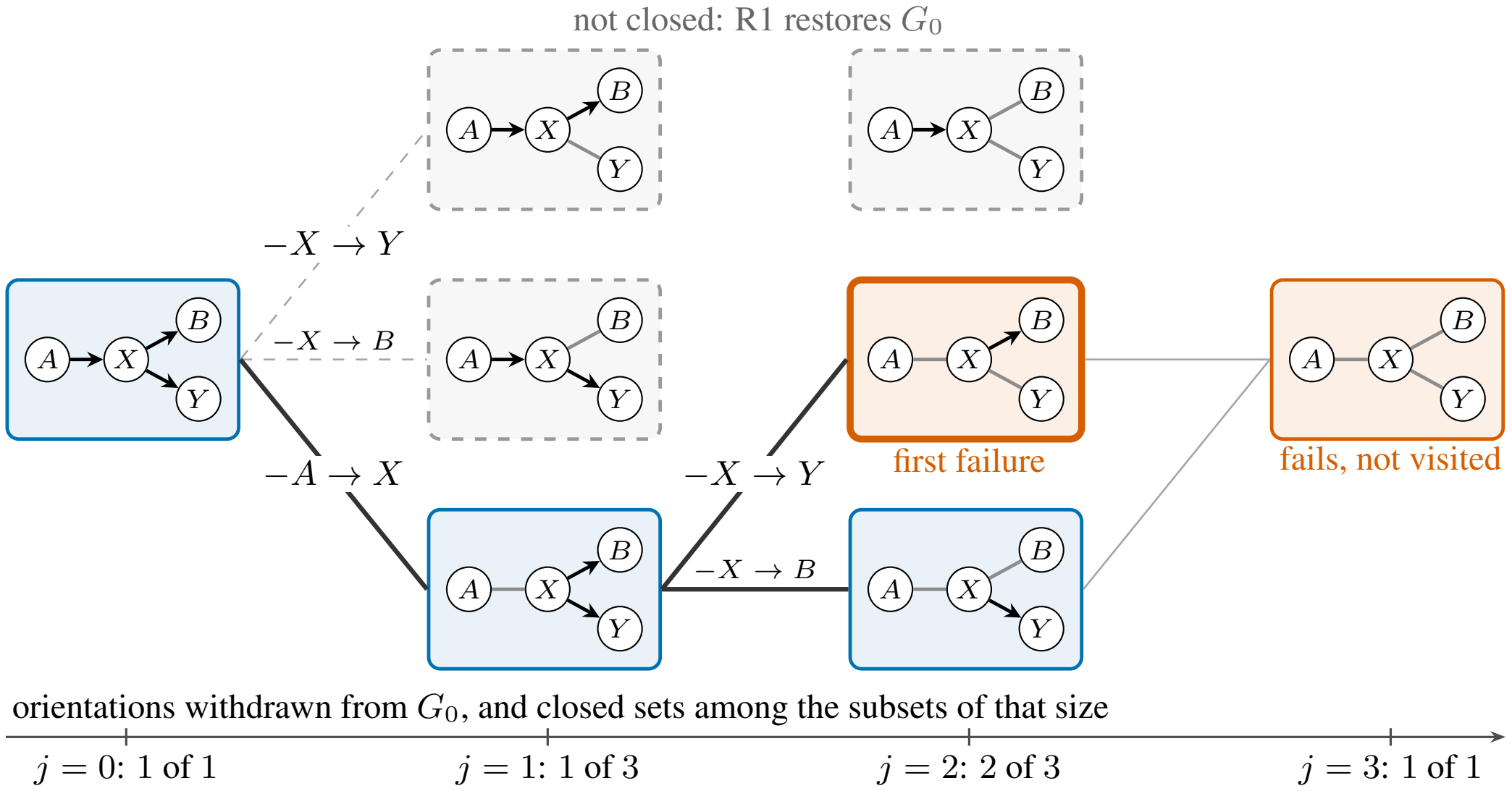
The bounds of \Cref{prop:search} count all subsets of $\Kset_{\Gz}$, whereas the
search stores closed sets only (\Cref{fig:cx-shells}). \Cref{tab:cx-counts}
reports the counts on seven instances small enough to enumerate; on each, four
computations of the radius agree: \Cref{cor:distance}(c) over all DAGs, a
shortest path over the whole space, the loop of \Cref{prop:tractable}(a), and
\Cref{alg:radius}.

\begin{table}[!ht]
\centering\small\color{revcolor}
\setlength{\tabcolsep}{2.4pt}
\caption{\rev{Exhaustive counts on seven small instances, query $(X,Y)$. $|\Space|$ is the number of states by enumeration, next to the bound $3^u$ of \Cref{prop:size}. The last three columns give the closed sets visited, the Meek closures and the tests of the criterion made by \Cref{alg:radius}, with the bounds of \Cref{prop:search} in parentheses. In the fifth row the second component triples the space of the first row and leaves every other entry unchanged (\Cref{lem:locality}).}}
\label{tab:cx-counts}
\begin{tabular}{@{}lllrrrrrrrr@{}}
\toprule
$\Chat$ & $\Kset$ & $Z$ & $|\Space|$ & $3^u$ & $\kgz$ & $m_X$ & $\rval$ & visited & closures & tests \\
\midrule
path $A - X - Y$ & $\{A \to X\}$ & $\{A\}$ & 6 & 9 & 2 & 2 & 2 & 3 (4) & 4 (5) & 4 (5) \\
star on $X$ with $A, B, Y$ & $\{A \to X\}$ & $\{A\}$ & 11 & 27 & 3 & 3 & 2 & 4 (7) & 6 (10) & 5 (8) \\
triangle $A, X, Y$ & $\{A \to X,\, X \to Y\}$ & $\{A\}$ & 19 & 27 & 3 & 3 & 1 & 3 (4) & 4 (4) & 4 (5) \\
path $A - B - X - Y$ & $\{A \to B\}$ & $\{B\}$ & 10 & 27 & 3 & 3 & 3 & 4 (8) & 7 (13) & 5 (9) \\
path $A - X - Y$, edge $U - V$ & $\{A \to X\}$ & $\{A\}$ & 18 & 27 & 2 & 2 & 2 & 3 (4) & 4 (5) & 4 (5) \\
star on $X$ with $A, B, Y$ & $\{X \to Y\}$ & $\varnothing$ & 11 & 27 & 1 & 1 & 1 & 2 (2) & 2 (2) & 3 (3) \\
path $A - B - X - Y - C$ & $\{B \to X\}$ & $\{B\}$ & 15 & 81 & 3 & 3 & 2 & 3 (7) & 6 (10) & 4 (8) \\
\bottomrule
\end{tabular}
\end{table}

\paragraph{The problem is polynomial.}
The bounds above concern \Cref{alg:radius}. We now analyse the problem itself
and show that, for one treatment and one outcome, deciding $\rval \le k$ is in
P. The argument has two steps: the minimum that defines the radius
(\Cref{cor:distance}(c)) is a minimum over the possible parent sets of $X$
(\Cref{lem:parentsets}), and it is attained at one of $\delta$ of them
(\Cref{prop:onemove}), where $\delta$ is the number of neighbours of $X$ in
$T_X$. Write $N_X$ for these neighbours and $P_0 = \{v \in N_X : v \to X \in \Kset^X\}$ for the parents that
$\Gz$ gives $X$ inside $T_X$. A \emph{parent set} is a set $P \subseteq N_X$ of
pairwise adjacent vertices; these are exactly the sets $\Pa_D(X) \cap T_X$ for
$D \in \Ext{\Chat}$. Choosing $P$ amounts to the orientations $\Gamma(P) = \{p \to
X : p \in P\} \cup \{X \to v : v \in N_X \setminus P\}$. Let $F_P$ be the
orientations of edges of $T_X$ in $\Meek{\Chat}{\Gamma(P)}$, let
\begin{equation*}
  C(P) = \{\, a \to b \in \Kset^X : b \to a \in F_P \,\}, \qquad c(P) = |C(P)|,
\end{equation*}
be the orientations of $\Gz$ that $P$ reverses, and let $G_P =
\Meek{\Chat}{\Kset_{\Gz} \setminus C(P)}$.

In words, $c(P)$ is the price, in the unit of the radius, of making $P$ the
parents of $X$, and $G_P$ is the analyst's state with exactly the reversed
orientations withdrawn (\Cref{fig:cx-bymove}).

\begin{figure}[t]
\centering
\begin{tikzpicture}[x=1cm,y=1cm,
  cxarr/.style={draw=black!70, line width=0.8pt, -{Stealth[length=4.2pt,width=4pt]}}]
  \cxmove{g}{0}{0}{cxd}{cxd}{cxd}{cxd}{cxd}{cxok}
  \node[cxlab, anchor=south] at (0,0.78) {$\Gz$: $P_0 = \{A, B\}$};
  \node[cxlab, anchor=north, text width=2.9cm, align=center] at (0,-0.78) {five closure orientations};
  \cxmove{p}{3.6}{0}{cxkr}{cxd}{cxd}{cxd}{cxu}{cxopen}
  \node[cxlab, anchor=south] at (3.6,0.78) {$\Gamma(P)$ for $P = \{B\}$};
  \node[cxlab, anchor=north, text width=2.9cm, align=center] at (3.6,-0.78) {every edge at $X$ is fixed};
  \cxmove{f}{7.2}{0}{cxkr}{cxd}{cxd}{cxd}{cxkr}{cxopen}
  \node[cxlab, anchor=south] at (7.2,0.78) {$F_P$: Meek closure};
  \node[cxlab, anchor=north, text width=2.9cm, align=center] at (7.2,-0.78) {$B \to A$ is forced; $C(P)$ in orange};
  \cxmove{s}{10.8}{0}{cxu}{cxd}{cxd}{cxd}{cxu}{cxok}
  \node[cxlab, anchor=south] at (10.8,0.78) {$G_P$};
  \node[cxlab, anchor=north, text width=2.9cm, align=center] at (10.8,-0.78) {distance $c(P) = 2$, $Z$ valid};
  \draw[cxarr] (1.2,0) -- (2.4,0); \draw[cxarr] (4.8,0) -- (6.0,0); \draw[cxarr] (8.4,0) -- (9.6,0);
\end{tikzpicture}

\vspace{0.7em}
{\small\color{revcolor}
\begin{tabular}{@{}llllcl@{}}
\toprule
$v$ & move & $M_v$ & $C(M_v)$: orientations of $\Gz$ reversed & $c(M_v)$ & $Z$ in $G_{M_v}$ \\
\midrule
$B$ & remove $B$ & $\{A\}$ & $\{B \to X\}$ & $1$ & valid \\
$A$ & remove $A$ & $\{B\}$ & $\{A \to X,\ A \to B\}$ & $2$ & valid \\
$C$ & add $C$, displacing $A$, $B$ & $\{C\}$ & $\{A \to X,\ B \to X,\ X \to C\}$ & $3$ & valid \\
$Y$ & add $Y$, displacing $A$, $B$ & $\{Y\}$ & $\{A \to X,\ B \to X,\ X \to Y\}$ & $3$ & not valid \\
\bottomrule
\end{tabular}}
\caption{\rev{The definitions of the polynomial case on the component of \Cref{fig:cx-onemove}, with $\Kset = \{A \to B,\, B \to X\}$ and $Z = \{A, B\}$. Top: one parent set followed from left to right. Choosing $P = \{B\}$ fixes the four edges at $X$; the closure then forces $B \to A$, because $A \to B$ would close a directed cycle with $B \to X \to A$; two orientations of $\Gz$ come out reversed, and $G_P$ is $\Gz$ with these two withdrawn. Bottom: the four moves of \Cref{prop:onemove}, one per neighbour of $X$. The only move that breaks $Z$ costs $3$, so $\rval = 3$.}}
\label{fig:cx-bymove}
\end{figure}

\noindent Step 1: the radius is a minimum over parent sets.
\begin{lemma}[Parent sets suffice]
\label{lem:parentsets}
For every parent set $P$, the set $\Kset_{\Gz} \setminus C(P)$ is closed, so
$G_P \succeq \Gz$ is a knowledge state with $d(\Gz, G_P) = c(P)$, and every
$D \in \Ext{\Chat}$ with $\Pa_D(X) \cap T_X = P$ that contains $\Kset_{\Gz}
\setminus \Kset^X$ satisfies $|\Kset^X \setminus \dirset{D}| \ge c(P)$, with
equality for some such $D$. Consequently
\begin{equation*}
  \rval = \min\{\, c(P) : P \text{ a parent set},\ Z \text{ not valid in } G_P \,\}.
\end{equation*}
\end{lemma}

\noindent Step 2: there can be $2^{\delta}$ parent sets, but the minimum is
attained one change away from $P_0$ (\Cref{fig:cx-onemove}). For $v \in N_X$, the \emph{move} at
$v$ is
\begin{equation*}
  M_v = P_0 \setminus \{v\} \ \text{ if } v \in P_0, \qquad
  M_v = (P_0 \cap N(v)) \cup \{v\} \ \text{ otherwise},
\end{equation*}
where $N(v)$ is the set of neighbours of $v$: a parent is removed, or a neighbour
becomes a parent and displaces the old parents it is not adjacent to.

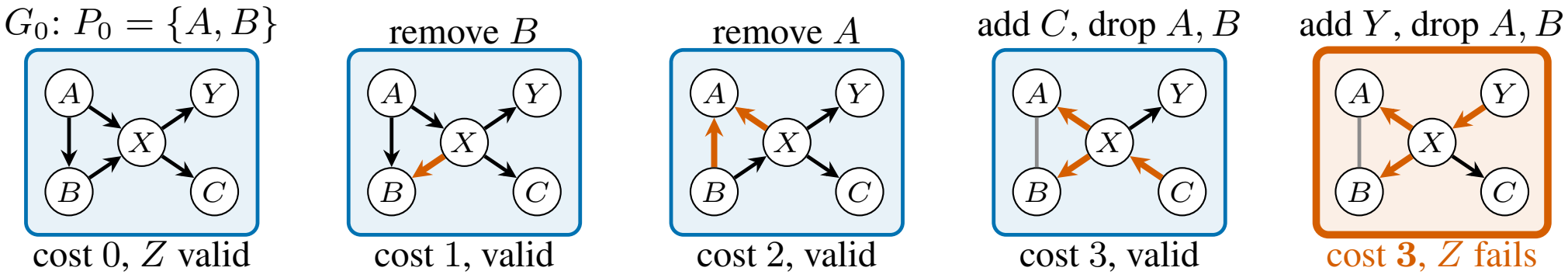
\begin{figure}[t]
\centering
\begin{tikzpicture}[x=1cm,y=1cm]
  \cxmove{g}{0}{0}{cxd}{cxd}{cxd}{cxd}{cxd}{cxok}
  \node[cxlab, anchor=south] at (0,0.78) {$\Gz$: $P_0 = \{A,B\}$};
  \node[cxlab, anchor=north] at (0,-0.78) {cost $0$, $Z$ valid};
  \cxmove{a}{2.75}{0}{cxd}{cxkr}{cxd}{cxd}{cxd}{cxok}
  \node[cxlab, anchor=south] at (2.75,0.78) {remove $B$};
  \node[cxlab, anchor=north] at (2.75,-0.78) {cost $1$, valid};
  \cxmove{b}{5.5}{0}{cxkr}{cxd}{cxd}{cxd}{cxkr}{cxok}
  \node[cxlab, anchor=south] at (5.5,0.78) {remove $A$};
  \node[cxlab, anchor=north] at (5.5,-0.78) {cost $2$, valid};
  \cxmove{c}{8.25}{0}{cxkr}{cxkr}{cxd}{cxkr}{cxu}{cxok}
  \node[cxlab, anchor=south] at (8.25,0.78) {add $C$, drop $A, B$};
  \node[cxlab, anchor=north] at (8.25,-0.78) {cost $3$, valid};
  \cxmove{y}{11}{0}{cxkr}{cxkr}{cxkr}{cxd}{cxu}{cxbadfirst}
  \node[cxlab, anchor=south] at (11,0.78) {add $Y$, drop $A, B$};
  \node[cxlab, text=cxfail, anchor=north] at (11,-0.78) {cost $\mathbf{3}$, $Z$ fails};
\end{tikzpicture}
\caption{\rev{\Cref{prop:onemove} on a component with $\Kset = \{A \to B,\, B \to X\}$ and $Z = \{A, B\}$. Left: $\Gz$. Then the four moves, one per neighbour of $X$; each panel shows the orientations forced by the new parents of $X$, the thick orange arrows are the orientations of $\Gz$ they reverse, and a grey edge is left free. A new parent that is not adjacent to an old one displaces it, since the parents of $X$ must be pairwise adjacent. Only the last move breaks $Z$, so $\rval = 3$; the sixth parent set, $\varnothing$, is never examined.}}
\label{fig:cx-onemove}
\end{figure}
\begin{figure}[t]
\centering
\begin{tikzpicture}[x=1cm,y=1cm]
  \begin{scope}
    \node[cxv] (P1) at (-1.0,0.55) {$p$};
    \node[cxv] (P2) at (-1.0,-0.55) {$p'$};
    \node[cxv] (X) at (0,0) {$X$};
    \node[cxv] (V) at (1.0,0.55) {$v$};
    \node[cxv] (W) at (1.0,-0.55) {$w$};
    \node[cxv] (T) at (2.0,0.55) {$t$};
    \node[cxv] (O) at (-2.0,0.55) {$o$};
    \draw[cxd] (P1) -- (X); \draw[cxd] (P2) -- (X);
    \draw[cxu] (P1) -- (P2);
    \draw[cxd] (X) -- (V); \draw[cxd] (X) -- (W);
    \draw[cxd] (V) -- (T);
    \draw[cxd] (P2) to[bend right=38] (W);
    \draw[cxu] (O) -- (P1);
    \begin{scope}[on background layer]
      \node[cxok, fit=(P1)(P2)(X), inner sep=3pt] (K) {};
      \node[cxopen, fit=(V)(W)(T), inner sep=3pt] (R) {};
    \end{scope}
    \node[cxlab, text=cxvalid, above=0pt of K] {source};
    \node[cxlab, above=0pt of R] {reached from $X$};
    \node[cxlab, anchor=north, text width=4.2cm, align=center] at (0,-1.55) {(a) Parents $P$ and $X$ act as a source: every edge into the region reached from $X$ points away. Edges behind $P$ stay free.};
  \end{scope}
  \begin{scope}[shift={(4.9,0)}]
    \node[cxv] (Z) at (-1.0,0.55) {$z$};
    \node[cxv, draw=cxfail, line width=1.4pt] (P) at (-1.0,-0.55) {$p$};
    \node[cxv] (X) at (0,0) {$X$};
    \node[cxv] (Y) at (1.3,-0.55) {$Y$};
    \draw[cxd] (Z) -- (X);
    \draw[cxd, draw=cxfail, line width=1.5pt] (P) -- (X);
    \draw[cxu, draw=cxfail, line width=1.5pt, dashed] (P) to[bend right=30] (Y);
    \draw[cxu] (Z) -- (P);
    \node[cxlab, anchor=north, text width=4.0cm, align=center] at (0.1,-1.55) {(b) $Z$ fails through one vertex: a new parent $p$ joined to $Y$ off $X$ and the old parents, or a dropped parent joined to $Y$ off $X$ and the new ones.};
  \end{scope}
  \begin{scope}[shift={(9.3,0.25)}]
    \node[cxv] (X) at (-1.3,0) {$X$};
    \node[cxv, fill=cxvalid!18] (U) at (-0.45,0.7) {$U$};
    \node[cxv, fill=cxvalid!18] (A) at (-0.2,0) {$A$};
    \node[cxv] (V) at (-0.45,-0.7) {$V$};
    \node[cxv] (C) at (0.55,-0.7) {$C$};
    \node[cxv] (Y) at (1.45,-0.7) {$Y$};
    \draw[cxk] (U) -- (X); \draw[cxk] (A) -- (X);
    \draw[cxd] (X) -- (V); \draw[cxd] (U) -- (A); \draw[cxd] (A) -- (V);
    \draw[cxd] (V) -- (C); \draw[cxd] (C) -- (Y);
    \node[cxlab, anchor=north, text width=4.3cm, align=center] at (0.05,-1.8) {(c) Parents $\{U, A\}$ break $Z$ at cost $2$. The single move ``add $U$'' also breaks it, at cost $1$.};
  \end{scope}
\end{tikzpicture}
\caption{\rev{Why one move suffices. (a)~\Cref{lem:source}: what a parent set forces. (b)~\Cref{lem:culprit}: when the adjustment set fails. (c)~The exchange step: from any failing parent set, here $\{U, A\}$ in a state where $X$ has no parent and every edge points away from $X$, one of the moves named by (b) fails as well and reverses no more orientations (orange).}}
\label{fig:cx-why}
\end{figure}
\begin{proposition}[Polynomial time: one move suffices]
\label{prop:onemove}
For one treatment and one outcome,
\begin{equation*}
  \rval = \min\{\, c(M_v) : v \in N_X,\ Z \text{ not valid in } G_{M_v} \,\},
\end{equation*}
and $\rval = \infty$ when $Z$ is valid in every $G_{M_v}$. The right-hand side
is evaluated with $\delta$ Meek closures and $\delta$ tests of the criterion,
after $\Gz$ and $T_X$ are computed. Hence deciding $\rval \le k$ is in P.
\end{proposition}

The argument is in \Cref{app:onemove} and the complete proofs are in
\Cref{app:onemove-details}; the idea, in \Cref{fig:cx-why}, has three parts.
\begin{enumerate}
\item A parent set turns $X$ and its parents into a source, so what it forces,
and therefore what it reverses, is read off the paths that leave them
(\Cref{lem:source}).
\item The set $Z$ fails through a single vertex: a new parent, or a dropped one
that is still connected to the outcome (\Cref{lem:culprit}).
\item The move at that vertex fails as well and reverses no more orientations
than the parent set it came from (\Cref{lem:om-remove,lem:om-add}).
\end{enumerate}
On the instance of \Cref{fig:cx-onemove}, six parent sets exist and the four
moves cost $1$, $2$, $3$ and $3$; only the last breaks $Z$, so $\rval = 3$. The
minimum over the moves equals the minimum over all parent sets on every instance
we could enumerate: all connected chordal components with at most six vertices,
with every closed set of orientations and every position of the outcome
($679{,}047$ instances).
\Cref{prop:onemove} is a statement about the complexity of the problem. The
experiments use \Cref{alg:radius}, which is exact, and every reported radius is
unchanged.

\begin{remark}[Scope and future work]
\label{rem:hardness}
For one treatment and one outcome the decision $\rval \le k$ is in P
(\Cref{prop:onemove}), so the exponential factors of \Cref{prop:search} and of
\Cref{prop:tractable} bound \Cref{alg:radius}, which is the procedure the
experiments ran, and are not lower bounds for the problem. With several
treatments or several outcomes, validity depends on the parents of every
treatment at once and the argument of \Cref{prop:onemove} does not apply; we
leave the complexity of that case, including an analysis of NP-hardness, to
future work. \Cref{lem:locality} also sharpens \Cref{cor:distance}(b): a finite
radius is at most $m_X$, and when the true DAG lies in $\Ext{\Chat}$ only its
disagreements with $\Kset^X$ count against the budget of \Cref{cor:distance}(c).
\end{remark}
\providecommand{\cxneed}[1]{\par\begingroup\dimen0=\pagegoal \advance\dimen0 by -\pagetotal \ifdim\dimen0<#1\relax\newpage\fi\endgroup}
\providecommand{\pfstep}[1]{\par\smallskip\noindent\emph{#1}\enspace}
\providecommand{\pfwhy}{\noindent\emph{Why.}\enspace}
\cxneed{9.5cm}
\subsection{Proofs for the polynomial case}
\label{app:onemove}

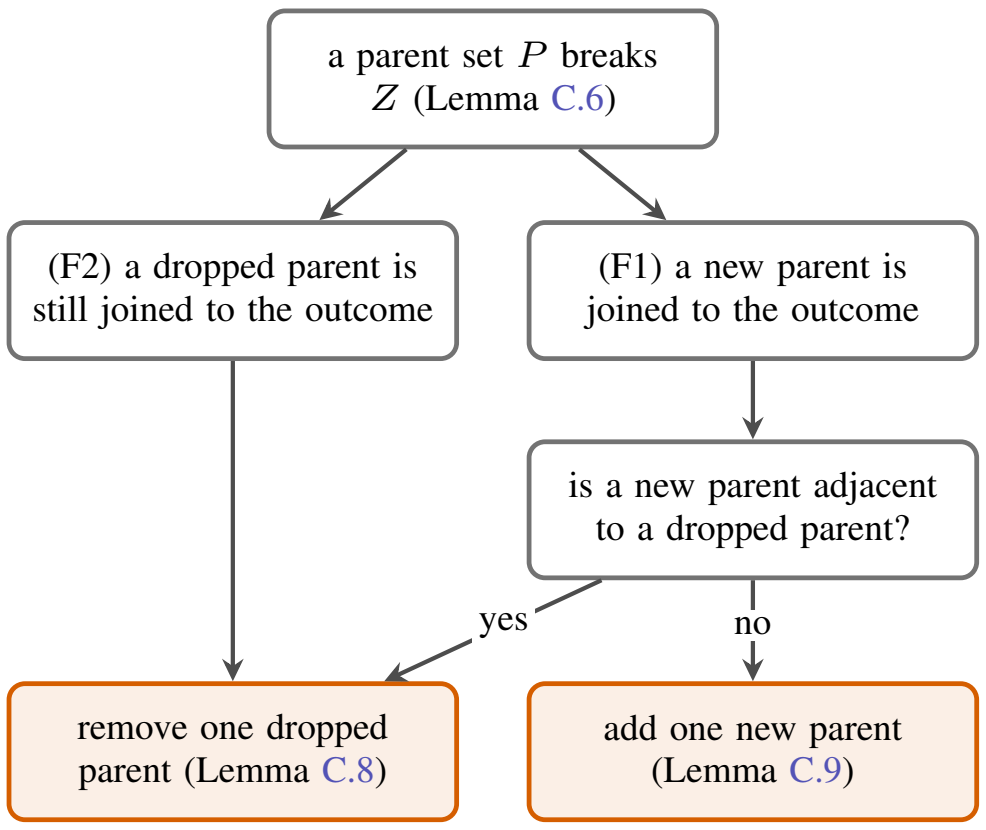
\begin{wrapfigure}{r}{7.0cm}
\centering
\vspace{-8pt}
\begin{tikzpicture}[x=1cm,y=1cm,
  cxn/.style={cxbox, draw=black!55, text width=2.75cm, align=center, font=\scriptsize, minimum height=0.9cm, inner sep=3pt},
  cxm/.style={cxbad, text width=2.75cm, align=center, font=\scriptsize, minimum height=0.9cm, inner sep=3pt},
  cxarr/.style={draw=black!70, line width=0.8pt, -{Stealth[length=4.2pt,width=4pt]}}]
  \node[cxn] (start) at (0,0) {a parent set $P$ breaks $Z$ (\Cref{lem:culprit})};
  \node[cxn] (f2) at (-1.72,-1.4) {(F2) a dropped parent is still joined to the outcome};
  \node[cxn] (f1) at (1.72,-1.4) {(F1) a new parent is joined to the outcome};
  \node[cxn] (q) at (1.72,-2.85) {is a new parent adjacent to a dropped parent?};
  \node[cxm] (rem) at (-1.72,-4.45) {remove one dropped parent (\Cref{lem:om-remove})};
  \node[cxm] (add) at (1.72,-4.45) {add one new \mbox{parent} (\Cref{lem:om-add})};
  \draw[cxarr] (start) -- (f2); \draw[cxarr] (start) -- (f1);
  \draw[cxarr] (f2) -- (rem);
  \draw[cxarr] (f1) -- (q);
  \draw[cxarr] (q) -- node[cxon, pos=0.45, font=\scriptsize] {yes} (rem);
  \draw[cxarr] (q) -- node[cxon, pos=0.45, font=\scriptsize] {no} (add);
\end{tikzpicture}
\caption{\rev{The proof of \Cref{prop:onemove}. From a parent set that breaks $Z$ it produces one move (orange) that breaks $Z$ and reverses no more orientations.}}
\label{fig:cx-flow}
\vspace{-6pt}
\end{wrapfigure}
\paragraph{Plan.}
From a parent set $P$ that breaks $Z$, the proof produces a move that also
breaks $Z$ and costs no more (\Cref{fig:cx-flow}). \Cref{lem:source} lists the
orientations that a parent set forces, which gives its cost and
\Cref{lem:parentsets}. \Cref{lem:culprit} shows that $Z$ breaks through one
vertex, a new parent or a dropped one. \Cref{lem:om-remove,lem:om-add} show
that the move at that vertex costs at most $c(P)$, with
\Cref{lem:om-anchor} for what they need about $\Gz$. Each lemma is followed by
the reason it holds; the complete proofs are in \Cref{app:onemove-details}.

\paragraph{Setting.}
Here $T = T_X$, which is connected and chordal
\citep{andersson1997characterization}, $A = \Kset^X$, orientations and AMOs are
those of $T$, and $a \sim b$ means that $a$ and $b$ are adjacent in $T$. An
\emph{induced path} has no edge between non-consecutive vertices. A
\emph{clique order} lists the vertices so that the earlier neighbours of each
vertex are pairwise adjacent; orienting each edge from its earlier to its later
end turns the clique orders of $T$ into its AMOs. For a parent set $P$, we
write $P^{+} = P \cup \{X\}$, $R(P)$ for the set of vertices other than $X$
joined to $X$ by a path of $T - P$, and $O(P)$ for the set of vertices outside
$P^{+} \cup R(P)$ (\Cref{fig:cx-regions}). A closed set of orientations obeys
the rules R1 and R2 of \Cref{fig:cx-rules}, and R1 propagates an orientation
along an induced path.

\begin{figure}[!hb]
\centering
\begin{tikzpicture}[x=1cm,y=1cm,
  cxnew/.style={line width=1.5pt, draw=cxvalid, -{Stealth[length=4.6pt,width=4.4pt]}},
  cxnewu/.style={line width=1.5pt, draw=cxvalid}]
  \begin{scope}
    \node[cxv] (a) at (0,0) {$a$}; \node[cxv] (b) at (0.95,0) {$b$}; \node[cxv] (c) at (1.9,0) {$c$};
    \draw[cxd] (a) -- (b); \draw[cxnew] (b) -- (c);
    \node[cxlab, anchor=north, text width=3.0cm, align=center] at (0.95,-0.75) {(R1) $a$ and $c$ not adjacent: $c \to b$ would add a v-structure};
  \end{scope}
  \begin{scope}[shift={(3.3,0)}]
    \node[cxv] (a) at (0,0) {$a$}; \node[cxv] (b) at (0.95,0.62) {$b$}; \node[cxv] (c) at (1.9,0) {$c$};
    \draw[cxd] (a) -- (b); \draw[cxd] (b) -- (c); \draw[cxnew] (a) -- (c);
    \node[cxlab, anchor=north, text width=3.0cm, align=center] at (0.95,-0.75) {(R2) $c \to a$ would close a directed cycle};
  \end{scope}
  \begin{scope}[shift={(6.55,0)}]
    \node[cxv] (v0) at (0,0) {$v_0$}; \node[cxv] (v1) at (0.95,0) {$v_1$}; \node[cxv] (v2) at (1.9,0) {$v_2$}; \node[cxv] (v3) at (2.85,0) {$v_3$};
    \draw[cxd] (v0) -- (v1); \draw[cxnew] (v1) -- (v2); \draw[cxnew] (v2) -- (v3);
    \node[cxlab, anchor=north, text width=3.3cm, align=center] at (1.42,-0.75) {(Propagation) on an induced path, R1 applies edge after edge};
  \end{scope}
  \begin{scope}[shift={(10.65,0)}]
    \node[cxv] (v0) at (0,0) {$v_0$}; \node[cxv] (v1) at (0.95,0) {$v_1$}; \node[cxv] (v2) at (1.9,0) {$v_2$}; \node[cxv] (y) at (0.95,0.85) {$y$};
    \draw[cxu] (v0) -- (v1); \draw[cxu] (v1) -- (v2); \draw[cxu] (y) -- (v0); \draw[cxu] (y) -- (v2);
    \draw[cxnewu] (y) -- (v1);
    \node[cxlab, anchor=north, text width=2.9cm, align=center] at (0.95,-0.75) {(Chord step) otherwise a cycle of length four has no chord};
  \end{scope}
\end{tikzpicture}
\caption{\rev{The tools of the proofs. In the first three panels the black orientations belong to a closed set and the blue ones follow. In the last panel all edges are undirected: a vertex adjacent to both ends of an induced path of a chordal graph is adjacent to every vertex of the path.}}
\label{fig:cx-rules}
\end{figure}

\begin{lemma}[What a parent set forces]
\label{lem:source}
Let $P$ be a parent set, and call \emph{rooted path} of $P$ an induced path
$k, y_1, \dots, y_m, w$ with $k \in P^{+}$, $m \ge 1$ and
$y_1, \dots, y_m, w \in R(P)$. No edge joins $O(P)$ to $R(P) \cup \{X\}$, and
$F_P$ consists exactly of
\begin{itemize}
\item[(i)] $p \to X$ for $p \in P$;
\item[(ii)] $k \to r$ for $k \in P^{+}$ and $r \in R(P)$ with $k \sim r$;
\item[(iii)] $y_m \to w$ for every rooted path $k, y_1, \dots, y_m, w$ of $P$.
\end{itemize}
In particular $F_P$ orients no edge
inside $P \cup O(P)$, and $C(P)$ is the union of four sets, its kinds 1 to 4:
\begin{equation*}
\begin{aligned}
  C(P) ={}& \{v \to X \in A : v \notin P\} \,\cup\, \{X \to p \in A : p \in P\}
  \,\cup\, \{r \to k \in A : k \in P,\ r \in R(P)\} \\
  & \cup\, \{w \to y_m \in A : k, y_1, \dots, y_m, w \text{ is a rooted path of } P\}.
\end{aligned}
\end{equation*}
\end{lemma}

\cxneed{4.5cm}
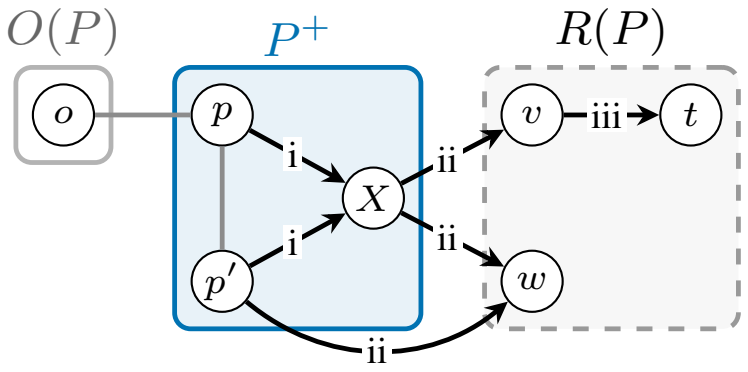
\begin{wrapfigure}{r}{6.2cm}
\centering
\vspace{-10pt}
\begin{tikzpicture}[x=1cm,y=1cm, cxt/.style={font=\scriptsize, inner sep=0.8pt, fill=white, text=black}]
  \node[cxv] (O) at (-2.05,0.55) {$o$};
  \node[cxv] (P1) at (-1.0,0.55) {$p$};
  \node[cxv] (P2) at (-1.0,-0.55) {$p'$};
  \node[cxv] (X) at (0,0) {$X$};
  \node[cxv] (V) at (1.05,0.55) {$v$};
  \node[cxv] (W) at (1.05,-0.55) {$w$};
  \node[cxv] (T) at (2.1,0.55) {$t$};
  \draw[cxd] (P1) -- node[cxt, pos=0.45] {i} (X);
  \draw[cxd] (P2) -- node[cxt, pos=0.45] {i} (X);
  \draw[cxu] (P1) -- (P2);
  \draw[cxu] (O) -- (P1);
  \draw[cxd] (X) -- node[cxt, pos=0.45] {ii} (V);
  \draw[cxd] (X) -- node[cxt, pos=0.45] {ii} (W);
  \draw[cxd] (P2) to[bend right=40] node[cxt, pos=0.5] {ii} (W);
  \draw[cxd] (V) -- node[cxt, pos=0.45] {iii} (T);
  \begin{scope}[on background layer]
    \node[cxok, fit=(P1)(P2)(X), inner sep=3pt] (K) {};
    \node[cxopen, fit=(V)(W)(T), inner sep=3pt] (R) {};
    \node[cxbox, draw=black!30, fit=(O), inner sep=3pt] (OO) {};
  \end{scope}
  \node[cxlab, text=cxvalid, above=0pt of K] {$P^{+}$};
  \node[cxlab, above=0pt of R] {$R(P)$};
  \node[cxlab, text=black!60, above=0pt of OO] {$O(P)$};
\end{tikzpicture}
\caption{\rev{\Cref{lem:source} for $P = \{p, p'\}$. Arrows are forced, with their item; $X, v, t$ is a rooted path. Grey edges stay free.}}
\label{fig:cx-regions}
\vspace{-8pt}
\end{wrapfigure}
\pfwhy
Making $P$ the parents of $X$ turns $P^{+}$ into a source for the region
$R(P)$ that $X$ still reaches. A shortest path from $X$ into $R(P)$ is induced
and begins with an edge out of $X$, so propagation directs it; an edge
$r \to k$ with $k \in P$ would then close a directed cycle through $X$. This
gives (ii), and propagation from (ii) gives (iii). Nothing else is forced: no
edge joins $O(P)$ to $R(P) \cup \{X\}$, so clique orders of
$T[P \cup O(P)]$ and of $T[P^{+} \cup R(P)]$ assemble into clique orders of
$T$, and they can be chosen to orient any other edge either way. The cost
$c(P)$ counts the orientations of the analyst against this flow. The
orientations shared by the AMOs whose topological orders begin with a given
clique are studied by \citet{wienobst2023polynomial}; \Cref{lem:source} states
what is needed here.

\paragraph{Why \Cref{lem:parentsets} holds.}
Overwrite any AMO $D_0$ with $F_P$ on the edges that $F_P$ orients. The result
$\Pi$ is again an AMO: R1 excludes a new v-structure, and R2 with
\Cref{lem:source} excludes a directed triangle. When $D_0$ comes from a DAG of
$\Gz$, $\Pi$ agrees with $A$ exactly on $A \setminus C(P)$. Hence this set is
closed, $G_P$ is a state at distance $c(P)$ from $\Gz$, and no DAG in which the
parents of $X$ are $P$ disagrees with fewer orientations. The formula for
$\rval$ follows, because a DAG with the same parents of $X$ as a failing DAG
fails too (\Cref{lem:locality}).

The \emph{terminal set} $B$ is $\{Y\}$ if $Y \in T$, and otherwise the set of
vertices $b \neq X$ of $T$ from which a path of directed edges of $\Chat$ leads
to $Y$. For a vertex set $W$, a vertex $v \notin W$ is \emph{joined to $B$ off
$W$} when a path of $T - W$ leads from $v$ to a vertex of $B$; the path may
consist of $v$ alone.

\begin{lemma}[When the adjustment set fails]
\label{lem:culprit}
For a parent set $P$, $Z$ is not valid in $G_P$ if and only if (F1)~some
$p \in P \setminus P_0$ is joined to $B$ off $\{X\} \cup P_0$, or (F2)~some
$z \in P_0 \setminus P$ is joined to $B$ off $\{X\} \cup P$.
\end{lemma}

\cxneed{5.4cm}
\begin{wrapfigure}{r}{6.2cm}
\centering
\vspace{-14pt}
\begin{tikzpicture}[x=1cm,y=1cm,
  cxpath/.style={draw=cxfail, line width=1.3pt, dashed}]
  \begin{scope}
    \node[cxv] (Z) at (-1.0,0.45) {$z$};
    \node[cxv, draw=cxfail, line width=1.3pt] (P) at (-1.0,-0.45) {$p$};
    \node[cxv] (X) at (0,0) {$X$};
    \node[cxv] (B) at (2.3,-0.45) {$b$};
    \draw[cxd] (Z) -- (X); \draw[cxk] (P) -- (X); \draw[cxu] (Z) -- (P);
    \draw[cxpath] (P) to[bend right=5] (B);
    \node[cxlab, anchor=north, font=\scriptsize] at (0.65,-0.82) {(F1) new parent $p$; the path avoids $X$ and $P_0$};
  \end{scope}
  \begin{scope}[shift={(0,-1.95)}]
    \node[cxv, draw=cxfail, line width=1.3pt] (Z) at (-1.0,0.45) {$z$};
    \node[cxv] (P) at (-1.0,-0.45) {$p$};
    \node[cxv] (X) at (0,0) {$X$};
    \node[cxv] (B) at (2.3,0.45) {$b$};
    \draw[cxu, draw=cxfail, line width=1.3pt] (Z) -- (X); \draw[cxd] (P) -- (X); \draw[cxu] (Z) -- (P);
    \draw[cxpath] (Z) to[bend left=18] (B);
    \node[cxlab, anchor=north, font=\scriptsize] at (0.65,-0.75) {(F2) dropped parent $z$; the path avoids $X$ and $P$};
  \end{scope}
\end{tikzpicture}
\caption{\rev{\Cref{lem:culprit}: the changed vertex (orange) is still joined to $b \in B$.}}
\label{fig:cx-witness}
\vspace{-8pt}
\end{wrapfigure}
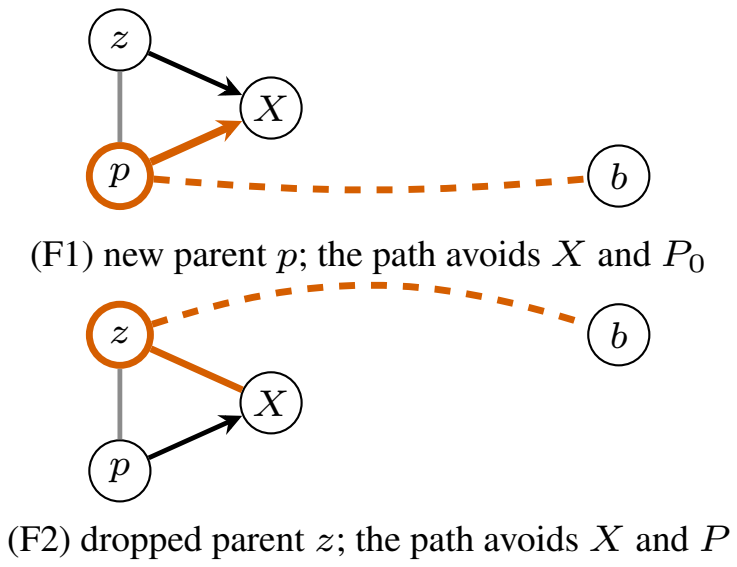
\pfwhy
The set $B$ stands for the outcome inside $T$. By \Cref{cor:amenability}, $Z$
is not valid in a state exactly when the state has a \emph{witness}: a path of
$T$ from $X$ to $B$ whose first edge the state leaves unoriented and on which
none of its orientations points backward. Under (F1) or (F2), $X$ followed by a shortest path from the named
vertex to $B$ is a witness, unless an orientation points backward on it; R1
and R2 then pass the property to the next vertex of the path. Conversely, the
second vertex of a shortest witness is a dropped parent, which gives (F2), or a
new parent, which gives (F1); otherwise $\Gz$ itself would have a witness,
although $Z$ is valid in it.

\begin{lemma}[The analyst's state around $X$]
\label{lem:om-anchor}
(a)~Some AMO $D_A$ contains $A$ and has $P_0$ as the set of parents of $X$.
Hence $k \to r \in D_A$ and $r \to k \notin A$ whenever $k \in P_0^{+}$,
$r \in R(P_0)$ and $k \sim r$. (b)~If $X = v_0, v_1, \dots, v_l$ is an induced
path with $v_1 \notin P_0$, then $A$ contains no $v_{i+1} \to v_i$.
\end{lemma}

\pfwhy
(a)~Among the AMOs that contain $A$, take one with the fewest parents of $X$.
A parent $q \notin P_0$ could be removed by re-orienting $q$ and its
descendants as in an AMO that contains $A$ and $X \to q$, which exists because
$A$ is closed and leaves $X - q$ unoriented. (b)~R1 would carry a backward orientation down the path to
$v_1 \to X$.

\begin{lemma}[Removing a parent]
\label{lem:om-remove}
Let $z \in P_0$ and let $P$ be a parent set with $z \notin P$. Then
$C(M_z) \setminus C(P) \subseteq \{z \to p \in A : p \in P_0 \setminus P\}$, and
$c(M_z) \le c(P)$.
\end{lemma}

\cxneed{4.5cm}
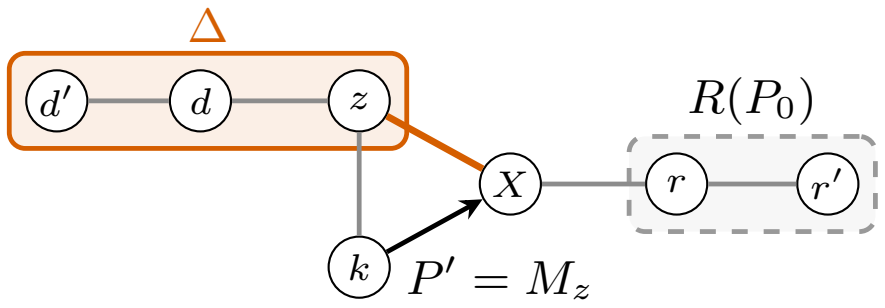
\begin{wrapfigure}{r}{6.2cm}
\centering
\vspace{-16pt}
\begin{tikzpicture}[x=1cm,y=1cm]
  \node[cxv] (K) at (-1.0,-0.55) {$k$};
  \node[cxv] (Z) at (-1.0,0.55) {$z$};
  \node[cxv] (X) at (0,0) {$X$};
  \node[cxv] (R1) at (1.1,0) {$r$};
  \node[cxv] (R2) at (2.1,0) {$r'$};
  \node[cxv] (D1) at (-2.05,0.55) {$d$};
  \node[cxv] (D2) at (-3.0,0.55) {$d'$};
  \draw[cxd] (K) -- (X); \draw[cxu, draw=cxfail, line width=1.3pt] (Z) -- (X);
  \draw[cxu] (K) -- (Z); \draw[cxu] (X) -- (R1); \draw[cxu] (R1) -- (R2);
  \draw[cxu] (Z) -- (D1); \draw[cxu] (D1) -- (D2);
  \begin{scope}[on background layer]
    \node[cxbad, fit=(Z)(D1)(D2), inner sep=3pt] (DD) {};
    \node[cxopen, fit=(R1)(R2), inner sep=3pt] (RR) {};
  \end{scope}
  \node[cxlab, text=cxfail, above=0pt of DD] {$\Delta$};
  \node[cxlab, above=0pt of RR] {$R(P_0)$};
  \node[cxlab, anchor=west] at (-0.75,-0.62) {$P' = M_z$};
\end{tikzpicture}
\caption{\rev{\Cref{lem:om-remove}: $X$ reaches $\Delta$ through $z$ only; $\Delta$ does not touch $R(P_0)$.}}
\label{fig:cx-remove}
\vspace{-8pt}
\end{wrapfigure}
\pfwhy
Let $\Delta$ be the set of vertices that $X$ reaches once $z$ is freed and did
not reach before. Its only neighbour of $X$ is $z$, it does not touch
$R(P_0)$, and $\Delta \setminus \{z\}$ is also reached from $X$ under $P$. So
an orientation that $M_z$ reverses inside $\Delta$ is reversed by $P$ as well,
or is an exception $z \to p$; one inside $R(P_0)$ would contradict
\Cref{lem:om-anchor}. Each exception is paid for by $p \to X$, which $P$
reverses and $M_z$ does not.

\begin{lemma}[Adding a parent]
\label{lem:om-add}
Let $P$ be a parent set and $q \in P \setminus P_0$ such that (i)~$P_0 \cap
N(q) \subseteq P$ and (ii)~$A$ contains no $q' \to q$ with
$q' \in P \setminus P_0$. Then $C(M_q) \subseteq C(P)$, so $c(M_q) \le c(P)$.
\end{lemma}

\cxneed{4.5cm}
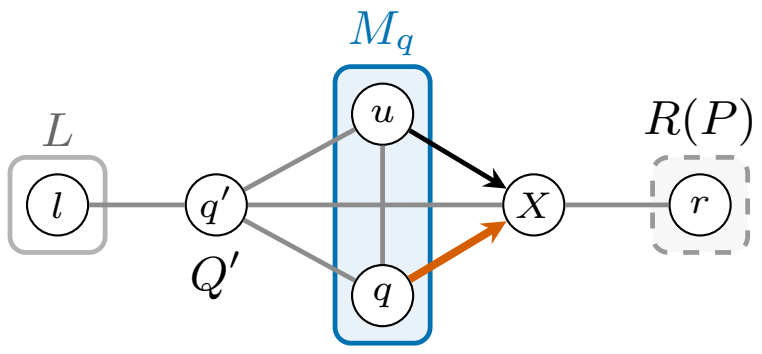
\begin{wrapfigure}{r}{6.2cm}
\centering
\vspace{-10pt}
\begin{tikzpicture}[x=1cm,y=1cm]
  \node[cxv] (U) at (-1.0,0.6) {$u$};
  \node[cxv] (Q) at (-1.0,-0.6) {$q$};
  \node[cxv] (X) at (0,0) {$X$};
  \node[cxv] (R) at (1.1,0) {$r$};
  \node[cxv] (QP) at (-2.1,0) {$q'$};
  \node[cxv] (L1) at (-3.15,0) {$l$};
  \draw[cxd] (U) -- (X); \draw[cxk] (Q) -- (X);
  \draw[cxu] (U) -- (Q); \draw[cxu] (X) -- (R);
  \draw[cxu] (QP) -- (U); \draw[cxu] (QP) -- (Q); \draw[cxu] (QP) -- (X);
  \draw[cxu] (QP) -- (L1);
  \begin{scope}[on background layer]
    \node[cxok, fit=(U)(Q), inner sep=3pt] (MM) {};
    \node[cxopen, fit=(R), inner sep=3pt] (RR) {};
    \node[cxbox, draw=black!30, fit=(L1), inner sep=3pt] (LL) {};
  \end{scope}
  \node[cxlab, text=cxvalid, above=0pt of MM] {$M_q$};
  \node[cxlab, above=0pt of RR] {$R(P)$};
  \node[cxlab, text=black!60, above=0pt of LL] {$L$};
  \node[cxlab, anchor=north] at (-2.1,-0.25) {$Q'$};
\end{tikzpicture}
\caption{\rev{\Cref{lem:om-add}, schematic: $P = M_q \cup Q'$. What $M_q$ reaches and $P$ does not is $Q'$ and the region $L$ behind it.}}
\label{fig:cx-add}
\vspace{-8pt}
\end{wrapfigure}
\pfwhy
Here $M_q \subseteq P$; write $Q' = P \setminus M_q$. What $M_q$ reaches and
$P$ does not is $Q'$ and a region $L$ behind it, which touches neither $X$ nor
$R(P)$. An orientation that $M_q$ reverses at $X$ or on the side of $R(P)$ is
reversed by $P$ too. One that involves $Q'$ or $L$ would contradict
hypothesis~(ii) or the AMO $D_A$ of \Cref{lem:om-anchor}, which directs the
paths from $Q'$ into $L$ away from $Q'$.

\begin{proof}[Proof of \Cref{prop:onemove}]
\emph{Reduction.}\enspace Every move is a parent set, so by \Cref{lem:parentsets} it suffices to show
that, for each parent set $P$ such that $Z$ is not valid in $G_P$, some
$v \in N_X$ has $Z$ not valid in $G_{M_v}$ and $c(M_v) \le c(P)$; this also
gives $\rval = \infty$ when $Z$ is valid in every $G_{M_v}$. By
\Cref{lem:culprit}, applied to $P$ and then to the move, it is enough to derive
from (F1) or (F2) for $P$ a move $M_v$ for which (F1) or (F2) holds and
$c(M_v) \le c(P)$.

\pfstep{Case (F2): a parent is removed.} Under (F2), let $\pi$ be a path of $T - X - P$ from some
$z \in P_0 \setminus P$ to $B$, and let $z'$ be its last vertex in $P_0$. Then
$z' \notin P$, and the part of $\pi$ from $z'$ on avoids $X$ and
$P_0 \setminus \{z'\} = M_{z'}$. So (F2) holds for $M_{z'}$, with the vertex
$z'$, and $c(M_{z'}) \le c(P)$ by \Cref{lem:om-remove}.

\pfstep{Case (F1): a parent is removed or added.} Under (F1), let $p \in P \setminus P_0$ be joined to $B$ off $\{X\} \cup P_0$,
and $Q = P \setminus P_0$. Each $q \in Q$ is $p$ or is adjacent to $p$, so it is
joined to $B$ off $\{X\} \cup P_0$. If some $q \in Q$ has a neighbour
$z \in P_0 \setminus P$, then $z$ followed by a path from $q$ to $B$ off
$\{X\} \cup P_0$ shows (F2) for $M_z$, and $c(M_z) \le c(P)$ by
\Cref{lem:om-remove}. Otherwise $P_0 \cap N(q) \subseteq P$ for every $q \in Q$.
Since $A$ lies in an AMO, it has no directed cycle inside $Q$, so some $q \in Q$
is the head of no orientation of $A$ with tail in $Q$. Then (F1) holds for $M_q$,
with the vertex $q$, and $c(M_q) \le c(P)$ by \Cref{lem:om-add}.

\pfstep{Cost.} The argument follows one vertex of $B$ at a time, and the moves depend on $T$,
$X$ and $A$ only, so the same $\delta$ candidates serve every vertex of $B$. For
the cost, one closure $\Meek{\Chat}{\Gamma(M_v)}$ per $v \in N_X$ gives
$F_{M_v}$, hence $C(M_v)$ and $c(M_v)$. The set $\Kset_{\Gz} \setminus C(M_v)$ is
closed (\Cref{lem:parentsets}), so $G_{M_v}$ is $\Gz$ with the orientations of
$C(M_v)$ made undirected, and one test of the criterion decides whether $Z$ is
valid in it. Comparing the minimum with $k$ decides $\rval \le k$ in polynomial
time.
\end{proof}

\setcounter{lemma}{\value{cxsavelemma}}%
\setcounter{proposition}{\value{cxsaveproposition}}%
\setcounter{remark}{\value{cxsaveremark}}%
}

\section{Computation}
\label{app:computation}\label{sec:sat}\label{sec:hybrid}

\myparagraph{Two complementary searches.} \Cref{cor:distance}(b) settles
infinite robustness with a single adjustment-criterion call on $\Chat$, so what
remains is to locate a finite radius. The upward search of \Cref{alg:radius}
finds a nearby failure quickly. When the nearest failure lies beyond the depth
budget, certifying that $Z$ survives every state within distance $k$ needs more
than the upward search: the SAT stage of \Cref{alg:radius} asks, at each radius
$k$, whether there is a closed state obtained by
retracting at most $k$ orientations in which $Z$ is invalid; one Boolean variable
encodes each possible orientation, and clauses encode Meek-closedness,
acyclicity, the absence of new v-structures, and a witness DAG in which $Z$
violates the adjustment criterion. An unsatisfiable answer at $k$ is a proof that
no failure lies within $k$ retractions. \Cref{alg:radius} runs the upward
search under a small depth budget and moves to the SAT stage when no failure
lies within it; we call this combination the hybrid. The switch affects only
running time, since both stages return the same radius \rev{whenever every solver call returns SAT or UNSAT (\Cref{rem:exact})}.

\begin{figure}[h]
  \centering
  \includegraphics[width=\textwidth]{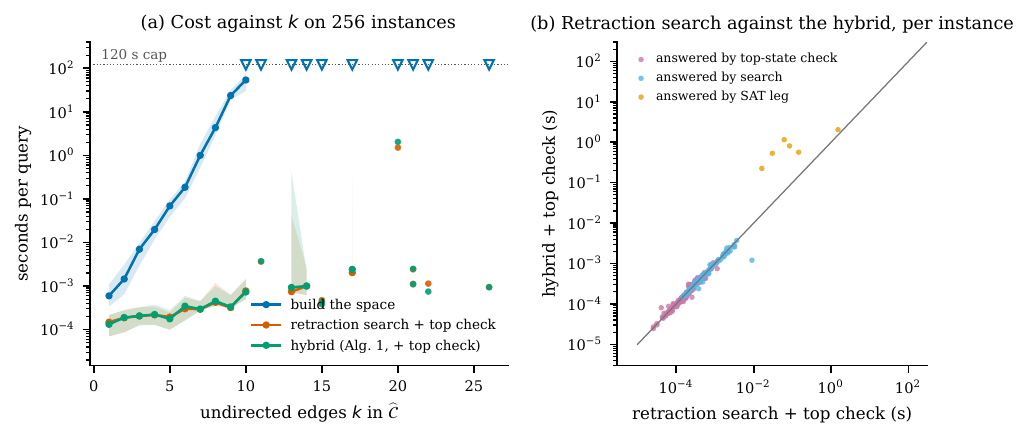}
  \caption{Legacy timings, measured with an earlier implementation using the
  back-door criterion; they do not benchmark the final generalized-adjustment
  implementation. Cost per query on one family of $256$ instances, with the
  top-state check (\Cref{cor:distance}(b)) run first on every method that
  reaches \Cref{alg:radius}. (a)~Median time against the number $k$ of
  undirected edges, for building the space, the retraction search, and the
  hybrid, on the same instances; bands are interquartile ranges over at least
  three completed runs, dots are individual runs elsewhere, and triangles mark
  the $k$ at which at least one run exceeds $120$\,s. The cost of building the
  space grows exponentially in $k$ and exceeds $120$\,s on every instance
  beyond $k=10$. (b)~Retraction search against the hybrid, per instance,
  coloured by which stage answers: the top-state check, the bounded search, or
  the SAT stage.}
  \label{fig:e2e}\label{fig:scaling}
\end{figure}

\myparagraph{Instances and timing.} We time every method on the same instances
and the same query. The family has $256$ Erd\H{o}s--R\'enyi instances:
$n \in \{8,10,12,14,16,18,20,24\}$ variables, edge probability
$p \in \{0.3, 0.5, 0.7, 0.85\}$ and eight draws per cell, with $\Gz$ the
data-generating DAG under full knowledge. An instance whose CPDAG has no
undirected edge is redrawn ($14$ of $256$), so $k$, the number of undirected
edges of $\Chat$, ranges from $1$ to $26$\rev{ (this $k$ is the $u$ of
\Cref{sec:tractability}, not the retraction depth of the solver)}. The query is the first pair $(X,Y)$
whose optimal adjustment set is non-empty and valid. Three methods answer it:
building the whole space and searching it breadth-first, the retraction search
alone, and the hybrid of \Cref{alg:radius} with depth budget $3$. Each run has a
time limit of $120$\,s. \rev{The timings of \Cref{fig:e2e,tab:envelope}, and the other timings of this appendix unless stated otherwise,} were measured with an
earlier implementation using a back-door validity oracle, which the
generalized criterion replaced (\Cref{app:predicate}). They do not benchmark
the final generalized-adjustment implementation; they are reported only as
legacy measurements of the search strategy. \rev{\Cref{app:finaltime} times the final implementation.}

\myparagraph{Results.} On all $256$ instances, every method that answers
within $120$\,s returns the same radius; \Cref{tab:envelope} gives the per-$k$
medians. The retraction search removes the enumeration bottleneck. The median
cost of building the space rises from $0.6$\,ms at $k=1$ to $54$\,s at $k=10$,
and enumeration exceeds $120$\,s on $2$ of the $8$ instances at $k=10$ and on
all $20$ with $k \ge 11$. The median retraction search stays below $0.1$\,s at
every $k \le 10$, and on $12$ of the $20$ instances with $k \ge 11$ it answers
in under $0.1$\,s.

The top-state check (\Cref{cor:distance}(b)) settles $164$ of the $256$
instances -- $64\%$ of the family, with $\Gz$ the fully informed
data-generating DAG -- in one adjustment-criterion call on $\Chat$, median
$0.14$\,ms, before either search runs. The hybrid returns the radius on all
$256$ instances, with median $0.25$\,ms and maximum $2.0$\,s ($n=18$,
$k=20$). Of the remaining $92$ instances, $86$ are answered by the bounded
search within its depth-$3$ budget; the SAT stage is reached only on the $6$
whose radius is finite but lies beyond that budget (radii $4,4,4,5,5,6$,
between $0.22$ and $2.04$\,s each). These timings therefore exercise the SAT
stage lightly; its scaling on harder, finite-radius instances is not
established here. For transparency: without the top-state
check, the same family gives hybrid median $1.1$\,ms, maximum $45.6$\,s, and
$85$ SAT dispatches. \rev{\emph{Depth budget.} With the final implementation, on $144$ dense random graphs ($n=8$ to $18$, edge probability $0.6$ to $0.9$, radii up to $6$), every depth budget $b$ and both solver modes return the same radius: $b$ affects running time only. Total time is smallest at $b=6$ with the ladder of solver calls (\Cref{app:encodings}), and at $b=2$ when the SAT stage makes a single call minimising the number of withdrawn orientations; that call takes $0.79$ $[0.73, 0.85]$ of the ladder's time on the $68$ instances that reach the solver at $b=0$.}

\myparagraph{Runtime on the evaluated states.} The timings above use fully
informed states, while \Cref{sec:simulation} evaluates corrupted ones. With the
same earlier implementation, on all
$4{,}104$ of those the radius is computed in under $0.2$\,s, with a median of
$3.2$\,ms under flips ($2{,}730$ instances) and $1.9$\,ms under tiered
corruption ($1{,}374$ instances); the 95th percentiles are $79$\,ms and
$57$\,ms. On the elicited states of the
published networks, the median over the $99$ queries within the scope stated in
\Cref{sec:epsilon-eval} is $27$\,ms.

\subsection{The constraint encodings}
\label{app:encodings}

Three encodings of the radius query differ in what they search and in what
they assume. \rev{Given the results they assume, E1 and E2 return $\rval$ and E3 an upper
bound, so none reports a radius that is too small.}

\begin{center}\begin{minipage}{\linewidth}\centering
\captionof{table}{\rev{The three encodings of the radius query: what each searches, the result it assumes and what it guarantees.}}\label{tab:encodings}
\begin{tabular}{llll}
\toprule
 & searches & assumes & guarantee \\
\midrule
E1 & retractions of $\Kset_{\Gz}$ & \Cref{thm:monotone} & \rev{$r_{E1} = \rval$} \\
E2 & every closed state, distance via the join & \Cref{lem:join}, \Cref{lem:coverone} & \rev{$r_{E2} = \rval$} \\
E3 & walks of single-orientation covering steps & \rev{\Cref{lem:orderid}} & $\rval \le r_{E3}$ \\
\bottomrule
\end{tabular}
\end{minipage}\end{center}

E1 is the encoding used by \Cref{alg:radius}. E2 exploits \Cref{lem:join}: since
the join is intersection and $\Kset_{\Gz}$ is a constant, the distance objective
collapses to the symmetric difference $|\Kset_{\Gz} \,\triangle\, \Kset_G|$, a
single linear constraint over one copy of the orientation variables -- exactly
the closed form of \Cref{cor:distance}(a).

\rev{E3 assumes only \Cref{lem:orderid}, which identifies the order with inclusion of closure orientations.} Consecutive states in an E3 walk are closed
and differ by one orientation, and two sets differing by a single
element admit nothing strictly between them, so each such pair is a covering
pair without appeal to \Cref{lem:coverone} or \Cref{prop:antiexchange}. An E3
walk of length $k$ to a failing state therefore proves $\rval \le k$ directly.
On $1{,}007$ instances $r_{E3} = r_{E1}$ on every one, as \Cref{thm:monotone}
predicts. They comprise every four-node instance and generated graphs of up to
twenty nodes, dense graphs with high knowledge among them. E3 unrolls one copy of the closure encoding
per step, so its size grows with the radius as well as with the graph.

\myparagraph{\rev{The rung encoding (E1), in detail.}}
The SAT stage of \Cref{alg:radius} is a ladder of solver calls \rev{built on a closure encoding and a failure encoding}, and solved with Google OR-Tools' CP-SAT solver.

\emph{Variables.} One Boolean $s_e$ per ordered adjacent pair $e=(u,v)$ of
$\Chat$'s skeleton ($O(n^2)$ many), pinned to $\dirset{\Chat}$ on the edges
$\Chat$ already directs and, for the retraction-only search, forced to $0$ on
every $e\notin\Kset_{\Gz}\cup\dirset{\Chat}$; for $e\in\Kset_{\Gz}$ a paired Boolean
$\overline s_e=1-s_e$ marks retraction. A Boolean $\mathrm{und}_e$ per
skeleton edge records ``present and left undirected,'' and an integer
$\mathrm{pos}_v\in\{0,\dots,n-1\}$ per node orders the state graph. The
witness DAG reuses one Boolean $e_{u,v}$ per ordered adjacent pair
($O(n^2)$), an integer $\mathrm{epos}_v$ per node, a Boolean $\mathrm{rx}_v$
marking descent from $X$ in $D$, Booleans $\mathrm{ancy}_v$, $\mathrm{cn}_v$ and
$\mathrm{forb}_v$ marking that $v$ is an ancestor of $Y$, a causal node
($\mathrm{rx}_v$ and $v=Y$ or $\mathrm{ancy}_v$) and in the forbidden set (a causal
node or a descendant of one), and a Boolean $\mathrm{ancz}_v$ marking that
$v\in Z$ or $v$ has a descendant in $Z$ within $D'$, the proper back-door graph
($D$ with each edge $X\to v$ for which $\mathrm{cn}_v$ deleted) -- each the target of a topological fixpoint with $O(n^2)$ auxiliary
support literals\rev{, posted as an equivalence: the indicator equals the
disjunction of its support literals, and each support literal equals its
conjunction, so that, $D$ being acyclic, each indicator has exactly one
admissible value, the intended one} -- plus an explicit bounded simple path: position variables
$q_{i,v}$ for $i=0,\dots,n-1$ ($O(n^2)$) and activity flags $\mathrm{act}_i$
($O(n)$), and mode flags $\mathrm{mode}_a,\mathrm{mode}_b$ combined into a
top-level literal $\mathrm{fails}$. In total $O(n^2)$ variables. The R3/R4
Meek-rule clauses and the collider/non-collider clauses at each path
position are each indexed by four vertices, giving $O(n^4)$ constraints
overall; the remaining families are $O(n^2)$ or $O(n^3)$.

\emph{Constraints.} (i) \emph{$F=\{e:s_e\}$ is Meek-closed, where
$F=\dirset{\Chat}\cup S$ for $S=F\setminus\dirset{\Chat}\subseteq\Kset_{\Gz}$.}
Each rule
instance is a clause forbidding its firing configuration: R1 forbids
$s_{a,b}\wedge\mathrm{und}_{b,c}$ for $a,c$ non-adjacent; R2 forbids
$s_{a,c}\wedge s_{c,b}\wedge\mathrm{und}_{a,b}$; R3 forbids
$\mathrm{und}_{a,b}\wedge\mathrm{und}_{a,c}\wedge\mathrm{und}_{a,e}\wedge
s_{c,b}\wedge s_{e,b}$ for non-adjacent $c,e$; R4 forbids
$\mathrm{und}_{a,b}\wedge\mathrm{und}_{a,c}\wedge s_{c,w}\wedge s_{w,b}$ for
non-adjacent $c,b$, exactly as encoded (this clause does not additionally
require $a,w$ adjacent, as Meek's original R4 does. This is not a
weakening: in a consistent state, block~(ii) supplies an extension $D$; if
some extension had $b\to a$, then $a\to c$ would give the cycle
$a\to c\to w\to b\to a$, and $c\to a$ would give the v-structure
$c\to a\leftarrow b$ ($c,b$ non-adjacent) absent from $\Chat$; so $a\to b$
holds in every extension, is compelled given $S$, and by completeness of
Meek's rules \citep{meek1995} $a-b$ cannot remain undirected in a closed
consistent state. The clause as encoded therefore excludes nothing
legitimate, even without the $a,w$-adjacency condition of Meek's original
R4). A
further clause forbids any v-structure
$a\to b\leftarrow c$ ($a,c$ non-adjacent) absent from $\Chat$, and
$\mathrm{pos}_u<\mathrm{pos}_v$ is enforced whenever $s_{u,v}$, ruling out
directed cycles; \rev{with block~(ii), which supplies an extension of $F$ and hence its
consistency, these force every satisfying $F$ to be the directed edges of a
genuine knowledge state, by input (M$'$) of \Cref{rem:exact}}. (ii) \emph{$D$
is a consistent extension of $\Meek{\Chat}{S}$}: every skeleton edge of $D$
is oriented exactly one way; $s_{u,v}\Rightarrow e_{u,v}$ pins $D$ to contain
$\dirset{\Chat}\cup S$; $\mathrm{epos}_u<\mathrm{epos}_v$ whenever $e_{u,v}$
rules out cycles; and the v-structure clause of (i), applied to $e$, rules
out v-structures absent from $\Chat$. (iii) \emph{$Z$ is invalid in $D$}
under the generalized adjustment criterion, matching
\rev{the released validity check on DAGs}: $\mathrm{mode}_a$ is the
disjunction over $z\in Z$ of $\mathrm{forb}_z$, where
$\mathrm{rx}_v=\bigvee_{u\to v\in D}(u{=}X\vee\mathrm{rx}_u)$ and the other
indicators are evaluated in topological order (safe because $D$ is already
forced acyclic); $\mathrm{mode}_b$ asserts a simple $X$-to-$Y$ path of length
$\le n$ in $D'$, position-indexed by $q,\mathrm{act}$, that is d-connecting
given $Z$, with collider/non-collider conditions at each internal position
keyed on $\mathrm{ancz}$; the model asserts $\mathrm{mode}_a\vee\mathrm{mode}_b$
and fixes $\mathrm{fails}=1$. Given $Z\cap\mathrm{forb}=\varnothing$, $Z$ blocks
every proper non-causal path in $D$ if and only if it d-separates $X$ and $Y$ in
$D'$ \citep{perkovic2018complete}, so (iii) is exactly the failure of the
criterion.
(\Cref{def:radius} takes $Z\subseteq\mathcal{V}\setminus\{X,Y\}$, so the
reference definition's ``$X\in Z$ or $Y\in Z$'' disjunct is vacuous and is not
encoded.)
The d-connecting path is encoded explicitly, not as a Boolean fixpoint,
because the Bayes-ball state graph has cycles: an unguarded fixpoint
over-reports failure and a level-guarded one under-reports it -- silently
weakening the ladder's UNSAT certificates -- whereas every d-connecting path
can be taken simple, so bounding its length by $n$ loses nothing. (iv)
\emph{Cardinality.} $|\Kset_{\Gz}\setminus S|\le k$ is posted, once per rung,
as a single native linear constraint $\sum_{e\in\Kset_{\Gz}}\overline s_e\le
k$ on a clone of the base model -- there is no hand-built sequential-counter,
totalizer, or PySAT cardinality network. The whole model is solved by Google
OR-Tools' CP-SAT (a lazy-clause-generation CP/SAT solver), single-threaded
and seeded for determinism.

\myparagraph{Validation of the criterion and of the reported radii.}
\label{app:predicate}
The survival oracle and the radius use one implementation of the generalized
adjustment criterion on MPDAGs \citep{perkovic2018complete}, i.e.\ the
b-adjustment criterion for MPDAGs, stated with b-possibly causal paths
\citep[Thm.~4.4]{perkovic2017cpdag}, validated
semantically -- by agreement with enumeration of DAG extensions, not by trusting
the implementation -- on every case of the exhaustive three-to-four node scope
($74{,}568$ cases, $28{,}464$ non-amenable) and on a $2.4$M-case five-node sample. \rev{The rung encoding} agrees with the
brute-force radius on all $17{,}976$ queries on three and four nodes, for optimal
and arbitrary valid sets.
An earlier version of the pipeline decided validity with Pearl's back-door
criterion \citep{pearl2009causality}, which is sufficient but not necessary: on
the CPDAG $W \,{-}\, X \,{-}\, Y$ with $\Gz: W \to X \to Y$ and the valid,
non-optimal $Z = \{W\}$, it gives radius $1$ where the generalized criterion
gives $2$. For the committed optimal set the two coincide on every small graph
we checked ($5{,}304$ queries on three and four nodes, $58{,}414$ on a five-node
sample), and every
reported radius was recomputed under the generalized criterion: all $4{,}104$
synthetic, $480$ uniform-query, $3{,}027$ elicited and $99$ effect-scale units
agree exactly, as does the running example. \rev{The README of the released code lists, for each section and appendix, the result files and the scripts that produce them.} Only the radius oracle changed:
every corrupted-state validity label and hence every survival AUC was computed
with the generalized criterion from the start, so no label, AUC or table
entry changes. The back-door criterion survives only in the
instance-admission gates of the two synthetic generators. The uniform-query
gate applies it in the fully oriented true DAG to the optimal and the empty
set, neither of which contains a descendant of $X$, so there the two criteria
coincide; its perturbation check already uses the generalized criterion. The
gate of the main synthetic generator requires that some atomic perturbation of
the true knowledge invalidate some valid set, and decides this with the
back-door criterion over all back-door-valid sets. Both are selection rules:
they determine which instances enter a sweep, not any radius, label or AUC
reported on them.

\begin{lemma}[\rev{Soundness and completeness of the rung-$k$ model}]
\label{lem:e1rung}
Fix $k$. \rev{Assume inputs (M) and (A) of \Cref{rem:exact}, with the
indicators of block~(iii) defined by equivalences as above.} The rung-$k$ model is satisfiable if and only if there is a
Meek-closed $S\subseteq\Kset_{\Gz}$ with $|\Kset_{\Gz}\setminus S|\le k$ and
$Z$ invalid in $\Meek{\Chat}{S}$.
\end{lemma}
\rev{\emph{Proof.}} Because validity is universal over $\Ext{G}$
(\Cref{sec:preliminaries}), $Z$ is invalid in $\Meek{\Chat}{S}$ iff some
$D\in\Ext{\Meek{\Chat}{S}}$ has $Z$ invalid in $D$, and $\Ext{\Meek{\Chat}{S}}$
is exactly the DAGs sharing $\Chat$'s skeleton, containing
$\dirset{\Chat}\cup S$, acyclic, with no v-structure beyond $\Chat$'s
\citep{meek1995,perkovic2017cpdag} -- precisely constraint block (ii). Given
such $S,D$ (so $F=\dirset{\Chat}\cup S$ is the directed-edge set of
$\Meek{\Chat}{S}$), setting $s_e=\mathbb 1[e\in F]$ satisfies (i) because $F$
is Meek-closed, being the closure set of a real MPDAG, setting
$e_{u,v}=\mathbb 1[u\to v\in D]$ satisfies (ii), $D$'s invalidity witnesses
(iii), and the cardinality bound is the hypothesis. Conversely, a satisfying
assignment gives $F=\{e:s_e\}$ and, by the domain restriction on $s_e$,
$S=F\setminus\dirset{\Chat}\subseteq\Kset_{\Gz}$; with $D=\{e_{u,v}\}$, $D$ is
acyclic, shares
$\Chat$'s skeleton, contains $F=\dirset{\Chat}\cup S$, and has no v-structure
beyond $\Chat$'s -- block (ii) -- so $D$ is a consistent extension of $\Chat$
and $F$ is consistent. Block (i) makes $F$ closed under R1--R4, so $S$ is the
corresponding closure set relative to $\Chat$. \rev{By input (M$'$) of \Cref{rem:exact}}, $\Meek{\Chat}{S}$ orients exactly $S$ beyond $\Chat$, so
$S=\Kset_{\Meek{\Chat}{S}}$ and $\Meek{\Chat}{S}$ is a genuine knowledge state
(the exhaustive check of the closure clauses against the closed-knowledge-state
space corroborates this). Then
$D\in\Ext{\Meek{\Chat}{S}}$ satisfies the reference invalidity predicate by
construction of (iii), and $|\Kset_{\Gz}\setminus S|\le k$ by (iv). $\square$

Taking the least SAT rung over $k=0,1,\dots$ therefore returns
$r_{E1}=\min\{|\Kset_{\Gz}\setminus S| : S\subseteq\Kset_{\Gz}\text{ closed},\
Z\text{ invalid in }\Meek{\Chat}{S}\}$, which equals $\rval$ by
\Cref{thm:monotone}. This realises
\Cref{cor:distance}(c) through an explicit closed intermediate state $S$
rather than a bare search over $D\in\Ext{\Chat}$ with
$|\Kset_{\Gz}\setminus\dirset{D}|\le k$; E2 keeps
the same decomposition -- it reuses the structural constraints (i), (ii) and
the failure block (iii) unchanged, but not E1's retraction-only domain
restriction (\emph{Variables}, above: $s_e$ forced to $0$ outside
$\Kset_{\Gz}\cup\dirset{\Chat}$); that restriction is lifted, so $S$ ranges
over every subset of the full skeleton consistent with block (i) rather than
only over $S\subseteq\Kset_{\Gz}$, i.e.\ E2 searches every closed state $F$,
not only retractions of $\Kset_{\Gz}$, and
only the objective changes, from (iv) to the join-distance sum of
\Cref{lem:join} -- so neither released encoding is literally the bare-$D$
formulation of
\Cref{cor:distance}(c), though both are equivalent to it by the argument
above.

\emph{Statuses.} The released \rev{radius function} reports
each outcome of \Cref{alg:radius} as a named method rather than a bare number:
\rev{an error for \textsc{Fail} (inconsistent $\Kset$),}
\texttt{degenerate} for \textsc{InvalidInput} ($Z$ invalid in $\Gz$),
\texttt{top\_state} for $\rval=\infty$, \texttt{local\_up\_fast} and
\texttt{e1\_ladder} for a finite radius found by the search or the SAT stage, and
\texttt{exact=False} for a timeout. The experiments additionally record, before
the radius is computed, whether the knowledge was inconsistent and whether an
adjustment set exists (\Cref{app:experiments}).

\emph{The ladder.} \Cref{alg:radius} calls the top-state check of
\Cref{cor:distance}(b) once, then the bounded retraction search for
$k=1,\dots,b$, and only then dispatches one rung-$k$ solver call for each
$k=b+1,\dots,|\Kset_{\Gz}|-1$ in increasing order, stopping at the first SAT;
\rev{the released solver for the rung encoding} implements the same ladder standalone from $k=0$,
with a per-rung time limit (default $60$\,s)\rev{; used standalone, it must be
called with \texttt{criterion=gac}, since its default, the back-door criterion,
can give a smaller radius}. A run is \emph{exact} when
every rung up to the returned radius resolves to SAT or UNSAT within its limit (the rung $|\Kset_{\Gz}|$ is
always satisfiable once $Z$ fails in $\Chat$); a rung that times
out (CP-SAT returns UNKNOWN) instead reports $\rval\ge k$ with
\texttt{exact=False}, a partial bound rather than a certified value.

{\color{revcolor}
\begin{remark}[Conditions for exactness]
\label{rem:exact}
\Cref{alg:radius} returns $\rval$ under four conditions.
(K)~$\Kset$ is consistent with $\Chat$; otherwise no knowledge state carries
$\Kset$, the algorithm returns \textsc{Fail}, and the released function raises
an error.
(M)~Meek's theorem in its simultaneous form (\Cref{app:theory}), and its
consequence (M$'$): a partially directed graph $P$ with the skeleton of $\Chat$,
$\dirset{\Chat} \subseteq \dirset{P}$, closed under R1--R4 and with an extension
in $\Ext{\Chat}$, equals $\Meek{\Chat}{S}$ for $S = \dirset{P} \setminus
\dirset{\Chat}$, because imposing $S$ on $\Chat$ gives $P$ and closing changes
nothing.
(A)~Soundness and completeness of the generalized adjustment criterion in
MPDAGs, and its DAG form: $Z \subseteq \mathcal{V}\setminus\{X,Y\}$ is an
adjustment set in a DAG if and only if it contains no node of the forbidden set
and d-separates $X$ and $Y$ in the proper back-door graph
\citep{perkovic2018complete}.
(T)~Every solver call returns SAT or UNSAT.
Under (K), (M) and (A), the search stage is exact by
\Cref{lem:coverone,thm:monotone}, and each rung model decides its question by
\Cref{lem:e1rung}. If (T) fails first at rung $k$, the search and the
rungs below $k$ have excluded every failure within $k-1$ retractions, so the
output $\rval \ge k$ is a certified lower bound, reported as inexact and never
as the radius.
\end{remark}
}

The encodings agree with exhaustive enumeration wherever enumeration is
feasible. The closure clauses reproduce the enumerated space on all
$133$ CPDAGs with an undirected edge on three and four nodes ($1{,}588$
elements), and the radii equal the
brute-force radius on all $1{,}044$ exhaustive instances on four nodes and on
all $346$ generated instances up to twenty nodes for which a brute-force
radius is computable.

\Cref{tab:envelope} gives the per-$k$ medians behind \Cref{fig:e2e}.
\label{app:envelope}

\begin{table}[h]
  \centering
  \small
  \setlength{\tabcolsep}{5pt}
  \caption{Legacy timings (earlier back-door implementation; not a benchmark
  of the final implementation). Median seconds per query and median speed-up of the retraction
  search (with the top-state check) over building the space, by the number
  $k$ of undirected edges, on the family of \Cref{fig:e2e}. Search and hybrid
  both run the top-state check first. Ratios are medians over instances on
  which both methods answer within $120$\,s. For $k \ge 11$ building the space
  exceeds $120$\,s on every instance, so no ratio is given.}
  \label{tab:envelope}
  \begin{tabular}{rrrrrr}
    \toprule
    $k$ & instances & space & search & hybrid & space/search \\
    \midrule
    1 & 32 & 0.0006 & 0.00015 & 0.00013 & 5.2 \\
    2 & 43 & 0.0015 & 0.00019 & 0.00019 & 12.5 \\
    3 & 35 & 0.0070 & 0.00020 & 0.00021 & 38.6 \\
    4 & 35 & 0.020 & 0.00022 & 0.00022 & 137 \\
    5 & 24 & 0.069 & 0.00019 & 0.00018 & 447 \\
    6 & 21 & 0.186 & 0.00030 & 0.00035 & 1{,}196 \\
    7 & 12 & 1.00 & 0.00029 & 0.00030 & 3{,}344 \\
    8 & 19 & 4.35 & 0.00042 & 0.00045 & 9{,}559 \\
    9 & 7 & 23.7 & 0.00032 & 0.00033 & 81{,}870 \\
    10 & 8 & 53.9$^{\dagger}$ & 0.00077 & 0.00073 & 62{,}190 \\
    11--26 & 20 & $>120$ & 0.00045--1.51 & 0.00041--2.04 & -- \\
    \bottomrule
  \end{tabular}

  \smallskip
  {\footnotesize $^{\dagger}$Median over the $6$ of $8$ instances on which building the space takes under $120$\,s.}
\end{table}

{\color{revcolor}
\subsection{Running time of the final implementation}
\label{app:finaltime}

\myparagraph{Setup.} Final implementation (generalized adjustment criterion,
depth budget $b=3$), $120$\,s per call, one machine with two dedicated cores. On
each graph the query is the first ordered pair, in a fixed order, whose optimal
set in the generating DAG is non-empty and valid.

\begin{center}\begin{minipage}{\linewidth}\centering
  \small
  \captionof{table}{\rev{The two graph families timed with the final implementation.}}\label{tab:finaltime-families}
  \begin{tabular}{llrr}
    \toprule
    family & graphs & $n$ & instances \\
    \midrule
    dense & as in \Cref{fig:e2e} & $8$--$24$ & $256$ ($32$ per $n$) \\
    sparse & Erd\H{o}s--R\'enyi, expected degree $2$ or $4$ & $16$--$400$ & $160$ ($16$ per $n$) \\
    \bottomrule
  \end{tabular}
\end{minipage}\end{center}

\myparagraph{Results.}
\begin{itemize}
  \item Every hybrid run finishes within $60$\,s, up to $n=400$, and no method
  that finishes returns a different radius on any of the $416$ instances.
  \item Dense family: the median per $n$ stays below $0.9$\,ms, the slowest run
  takes $4.38$\,s, and the SAT stage is reached on $6$ of the $256$ instances.
  \item Sparse family (table below): the median grows from $0.30$\,ms at $n=16$ to
  $19.7$\,ms at $n=400$; the slowest run takes $3.04$\,s ($n=300$). The top-state
  check answers $123$ of the $160$ instances and the depth-$3$ search the other
  $37$, so these queries never reach the SAT stage.
\end{itemize}
These are timings on two generators, not a complexity bound.

\begin{center}\begin{minipage}{\linewidth}\centering
  \small
  \setlength{\tabcolsep}{5pt}
  \captionof{table}{\rev{Sparse family: time of the hybrid per query, by number of nodes.}}\label{tab:finaltime-sparse}
  \begin{tabular}{rrrrr}
    \toprule
    $n$ & undirected edges & top-state & median [95\% interval], ms & slowest, ms \\
    \midrule
    16 & 1--9 & 9 & 0.302 [0.167, 1.02] & 3.59 \\
    24 & 4--10 & 13 & 0.276 [0.226, 0.542] & 3.63 \\
    32 & 1--12 & 12 & 0.421 [0.234, 2.23] & 10.1 \\
    48 & 4--19 & 10 & 0.675 [0.465, 3.24] & 23.1 \\
    64 & 6--22 & 11 & 1.11 [0.565, 5.60] & 41.7 \\
    100 & 13--27 & 14 & 1.50 [1.01, 2.59] & 13.6 \\
    150 & 20--45 & 14 & 3.15 [2.35, 9.26] & 42.8 \\
    200 & 29--60 & 12 & 4.66 [3.40, 52.5] & 271 \\
    300 & 38--85 & 14 & 9.85 [7.75, 32.2] & 3{,}040 \\
    400 & 59--115 & 14 & 19.7 [14.3, 54.8] & 248 \\
    \bottomrule
  \end{tabular}
\end{minipage}\end{center}

{\footnotesize Sparse family: hybrid time per query in ms (median with an
order-statistic $95\%$ interval, and slowest of $16$ runs); ``top-state'' counts
the instances answered by the top-state check.}

\myparagraph{Against listing the equivalence class.} By \Cref{cor:distance}(c),
$\rval$ can also be computed without searching knowledge states: list every DAG
$D\in\Ext{\Chat}$, test $Z$ in each, and take the minimum of
$|\Kset_{\Gz}\setminus\dirset{D}|$ over the DAGs where $Z$ fails. We compare the
hybrid with this listing, plain and pruned on reversed orientations of
$\Kset_{\Gz}$, on $9{,}811$ queries, with $Z$ the optimal set at $\Gz$:
\begin{itemize}
  \item $2{,}674$ queries on graphs of the two families above ($8$ to $400$ nodes,
  more seeds, full or half of the orientations recovered);
  \item the $188$ query--state units of the eight real-name conditions, with non-empty
  knowledge, on the five networks above $500$ nodes that admit a certificate
  (\Cref{app:datasheet});
  \item $2{,}365$ committed queries of the per-query records;
  \item $4{,}584$ synthetic instances (the $4{,}104$ of \Cref{sec:synthetic} and
  $480$ with the query drawn uniformly).
\end{itemize}
$|\Ext{\Chat}|$ is counted exactly \citep{he2015counting}. Listing runs to
completion when $|\Ext{\Chat}|\le10^6$ (limit $300$\,s); otherwise it runs for
$20$\,s and its total time is projected from its rate (on $30$ classes of
$10^{5}$ to $10^{7.5}$ DAGs given $1{,}800$\,s, the measured rate was within a
factor of $2$ of the projection on all $30$). Wherever a listing finished, it
returned the hybrid's radius. These timings come from a different machine, with
eight runs in parallel, so only comparisons within a row are meaningful.

\begin{center}\begin{minipage}{\linewidth}\centering
  \small
  \setlength{\tabcolsep}{4pt}
  \captionof{table}{\rev{The hybrid (\Cref{alg:radius}) against listing every DAG of the equivalence class, on $9{,}811$ queries: size of the class, time of the hybrid, and how often listing finishes and is faster.}}\label{tab:listing}
  \begin{tabular}{lrrrrrrr}
    \toprule
    queries & number & \multicolumn{1}{c}{$\log_{10}|\Ext{\Chat}|$} & \multicolumn{2}{c}{hybrid} & \multicolumn{3}{c}{listing $\Ext{\Chat}$} \\
    \cmidrule(lr){4-5}\cmidrule(lr){6-8}
     & & median [max] & median & $<1$\,s & finished & faster & median time \\
    \midrule
    $n=8$--$24$ & 1{,}544 & 1.1 [3.4] & 0.37\,ms & 99.8\% & 100\% & 4.9\% & 2.4\,ms \\
    $n=32$--$64$ & 422 & 2.3 [4.8] & 0.96\,ms & 100\% & 100\% & 0.2\% & 90\,ms \\
    $n=100$ & 141 & 4.2 [6.1] & 6.0\,ms & 100\% & 89\% & 0\% & 15\,s \\
    $n=150$ & 144 & 6.8 [9.3] & 15\,ms & 97.9\% & 3\% & 0\% & 2.2\,h$^{*}$ \\
    $n=200$ & 143 & 10.5 [12.8] & 40\,ms & 98.6\% & 0\% & 0\% & 4 yr$^{*}$ \\
    $n=300$ & 138 & 13.5 [19.9] & 52\,ms & 91.3\% & 0\% & 0\% & $2.5\cdot10^{3}$ yr$^{*}$ \\
    $n=400$ & 142 & 18.6 [23.2] & 115\,ms & 89.4\% & 0\% & 0\% & $5\cdot10^{8}$ yr$^{*}$ \\
    \midrule
    \texttt{link} ($724$ nodes) & 85 & 35.3 & 71\,ms & 100\% & 0\% & 0\% & $2\cdot10^{26}$ yr$^{*}$ \\
    \texttt{munin}, \texttt{munin4} & 87 & 4.6 & 31\,ms & 100\% & 0\% & 0\% & 11\,min$^{*}$ \\
    \texttt{munin2} & 8 & 11.4 & 2.8\,s & 0\% & 0\% & 0\% & 180 yr$^{*}$ \\
    \texttt{munin3} & 8 & 6.3 & 0.15\,s & 100\% & 0\% & 0\% & 12\,h$^{*}$ \\
    \midrule
    per-query records & 2{,}365 & 1.4 [7.5] & 0.76\,ms & 99.8\% & 94\% & 6.6\% & 8.9\,ms \\
    synthetic (\Cref{sec:synthetic}) & 4{,}584 & 1.1 [2.2] & 1.9\,ms & 100\% & 100\% & 51.7\% & 1.7\,ms \\
    \midrule
    all & 9{,}811 & 1.2 [35.3] & 1.3\,ms & 99.5\% & 91\% & 26.6\% & 2.8\,ms$^{*}$ \\
    \bottomrule
  \end{tabular}

  \smallskip
  {\footnotesize ``Faster'': listing finished and took less time than the hybrid. $^{*}$Median includes projected times.}
\end{minipage}\end{center}

\myparagraph{Takeaway.} Listing is faster only on small classes:
\begin{itemize}
  \item on $51.7\%$ of the synthetic instances, whose classes have at most a few
  hundred DAGs and whose deep radii send the hybrid to its SAT stage, by a median
  of $42$\,ms;
  \item elsewhere, on $4.5\%$ $[3.9, 5.1]$ of queries, by a median of $0.2$\,ms,
  and on only $2$ of the $1{,}355$ queries whose class exceeds $10^3$ DAGs.
\end{itemize}
Pruning does not help at scale: on the $1{,}046$ classes above $10^4$ DAGs the
pruned listing finishes within $120$\,s on $26\%$ and before the hybrid on one.
Listing certifies $\rval=\infty$ only by visiting the whole class; the top-state
check does it with one validity test (here on $286$ queries with more than
$10^6$ DAGs).
}

{\color{revcolor}
\subsection{Other exact solvers for the SAT stage}
\label{app:solvers}

\myparagraph{Setup.} The SAT stage of \Cref{alg:radius} solves the rung encoding
E1 (\Cref{app:encodings}) with CP-SAT. To test whether this choice matters, we
translate the same E1 model, constraint by constraint, into a mixed-integer
linear program (big-M from the variable bounds) and into weighted CNF (order
encoding of node positions, sequential counters for cardinalities, one soft
clause per retracted orientation). Each query is answered from $k=0$, without
the upward search, by the nine exact methods of the table: three CP-SAT modes,
three MILP solvers (as bundled with OR-Tools 9.15), two CNF solvers (PySAT,
CaDiCaL 1.9.5), and the retraction search with no depth bound. Each method has
one thread and $300$\,s per query; times include building and translating the
model, with eight runs in parallel on a laptop, so only comparisons within a
column are meaningful. The query sets are the columns of the table:
\begin{itemize}
  \item $132$ queries on $81$ dense Erd\H{o}s--R\'enyi graphs ($n=10$ to $24$,
  edge probability $0.5$ to $0.85$, radii $1$ to $13$);
  \item the $1{,}911$ queries of \Cref{app:finaltime} on which the hybrid reached
  its SAT stage (radii $4$ to $11$, mostly small synthetic instances);
  \item for each $n\in\{24,32,48,64\}$, the $10$ queries with the largest finite
  radius in the two families of \Cref{app:finaltime} (radii $2$ to $6$).
\end{itemize}
Every method that finished returned the hybrid's radius on all $2{,}083$
queries, and every returned witness, re-closed, makes $Z$ fail with the stated
number of retractions.

\begin{center}\begin{minipage}{\linewidth}\centering
  \small
  \setlength{\tabcolsep}{4.5pt}
  \captionof{table}{\rev{Exact methods compared on $2{,}083$ queries: median time in seconds to the exact radius, by query set.}}\label{tab:solvers}
  \begin{tabular}{llrrrrr}
    \toprule
    & & \multicolumn{3}{c}{dense graphs, by $\rval$} & reached SAT & largest \\
    \cmidrule(lr){3-5}
    & method & $1$--$3$ ($66$) & $4$--$6$ ($58$) & $\ge7$ ($8$) & stage ($1{,}911$) & $\rval$ ($40$) \\
    \midrule
    CP-SAT & ladder & 0.39 & 1.34 & 17.9 & 0.062 & 2.72 \\
    & minimisation & 0.33 & 0.53 & 3.16 & 0.031 & 1.92 \\
    & core-based & 0.33 & 0.52 & 3.88 & 0.031 & 1.84 \\
    \midrule
    MILP & SCIP & 3.23 [1] & 8.98 & $>$300 [6] & 0.21 & 16.3 [1] \\
    & HiGHS & 3.37 [3] & 45.5 [16] & $>$300 [7] & 0.21 [3] & 14.3 [3] \\
    & CBC & 19.2 [12] & $>$300 [44] & $>$300 [7] & 1.07 [9] & $>$300 [22] \\
    \midrule
    CNF & MaxSAT (RC2) & 1.24 & 1.89 & 11.4 & 0.128 & 4.22 \\
    & SAT ladder (CaDiCaL) & 1.26 & 1.81 & 10.1 & 0.124 & 4.18 \\
    \midrule
    \multicolumn{2}{l}{retraction search, no depth bound} & 0.0012 & 0.11 & $>$300 [5] & 0.0028 & 0.014 \\
    \bottomrule
  \end{tabular}

  \smallskip
  {\footnotesize Median time in seconds to the exact radius, counting a query
  not finished within $300$\,s as $300$\,s; in brackets, the number of such
  queries when not $0$. Numbers of queries in parentheses.}
\end{minipage}\end{center}

\myparagraph{Results.}
\begin{itemize}
  \item \emph{CP-SAT.} A CP-SAT mode is the fastest of the eight solver methods on
  every one of the $2{,}083$ queries. One minimisation call, plain or core-based
  (within $1\%$ of each other), takes a median $0.50$ of the ladder's time, and
  $0.16$ on the eight deepest queries.
  \item \emph{MILP.} The solvers take a median $3.5$ (SCIP) to $19$ (CBC) times as long
  as the ladder ($8.5$ to $180$ times on dense graphs with $\rval$ from $4$ to
  $6$); SCIP, HiGHS and CBC leave $8$, $32$ and $94$ queries unfinished.
  \item \emph{CNF.} MaxSAT and SAT solve the translated clauses faster than CP-SAT
  solves its model (median $0.30$ and $0.15$ of the minimisation call on dense
  graphs with $\rval\ge4$), but the translation dominates (median $1.2$\,s), so in
  total they take $1.4$ to $3.3$ times as long as the ladder, except on the eight
  queries with $\rval\ge7$, where they are faster than the ladder and take about
  three times as long as one minimisation call.
  \item \emph{Retraction search, no depth bound.} Fastest of all nine methods on
  $98.7\%$ of queries, since retraction spaces are small, but its time grows with
  the radius: median $0.001$\,s at $\rval=1$, $0.07$\,s at $4$, $2.4$\,s at $6$
  and $8.4$\,s at $7$. It does not finish on any of the five queries with
  $\rval=11$ or $13$, which one CP-SAT minimisation call answers in $2.7$ to
  $5.0$\,s.
\end{itemize}
This is the division of labour in \Cref{alg:radius}: the upward search answers
shallow radii, and the solver certifies deep ones.
}

\section{The bias radius in full}
\label{app:biasradius}

The worst-case bias radius $\reps$ of \Cref{sec:epsilon-worstcase} is
developed here with its proofs and experiments, followed by the coverage and
the full table of the mean-bias profile $\rmu$ of \Cref{sec:epsilon-mean}.
\Cref{as:lg} is in force throughout this appendix and
nowhere before it: every statement in \Cref{app:proofs} is order-theoretic and
holds for any observational law compatible with $\Chat$.

\subsection{Zero bias on the certified ball, and monotonicity}
\label{app:eps-basics}

The bias vanishes identically on the region that $\rval$ already certifies. Recall from \Cref{app:notation} that the \emph{closed ball}
of radius $k$ about $\Gz$ is $\{G \in \Space : d(\Gz,G) \le k\}$. The certified
region is the ball of radius $\rval-1$. It contains $\Gz$ and every state within
distance $\rval-1$ of it, and since $\rval$ is defined as a minimum,
no state in it makes $Z$ invalid.

\Cref{thm:zero} states that, under \Cref{as:lg}, if
$d(\Gz,G)\le \rval-1$ then $T(G)=\{\theta_Z\}$, and hence $B(G)=0$;
equivalently, $\sup\{B(G) : d(\Gz,G) \le \rval-1\} = 0$.

The proof is in \Cref{app:proofs-bias}. The bias on this ball is algebraically
zero at the population level, for every law that satisfies \Cref{as:lg} and is
compatible with the equivalence class. If moreover the true DAG lies in
$\Ext{\Chat}$ and contradicts fewer than $\rval$ closure orientations of
$\Gz$, $\theta_Z$ equals the true effect (\Cref{thm:zero}); this is a
population identity and does not by itself validate confidence intervals
after data-dependent selection of the graph and the adjustment set. Every
state in the ball yields the same estimand.
The converse can fail only in the conservative direction. At distance $\rval$
some state admits a graph in which $Z$ is invalid, yet $\beta(Z;\Sigma)$ may
still equal $\tau_D$ for the particular $\Sigma$ at hand. Hence $\rval$ is a
lower bound on every bias radius defined below.

\begin{lemma}[Monotonicity of worst-case bias]
\label{lem:mono}
If $\Ext{G}\subseteq\Ext{H}$ then $T(G)\subseteq T(H)$ and $B(G)\le B(H)$.
Consequently $F_\varepsilon=\{G : B(G)>\varepsilon\}$ is upward-closed, and
$F_{\varepsilon'}\subseteq F_\varepsilon$ whenever $\varepsilon\le
\varepsilon'$.
\end{lemma}

The proof is in \Cref{app:proofs}; it uses only the fact that $T(G)$ is indexed
by $\Ext{G}$.

\Cref{lem:mono} is monotonicity along the order. Monotonicity along the distance
is a different \rev{property; neither implies the other}, and it does not hold for $B$: two states at
the same distance are typically incomparable, and a state one shell further out
can carry strictly less bias than a nearer one (\Cref{sec:epsilon-eval} gives
\rev{an instance on three nodes}). The worst case over the ball is monotone in the distance, and
a certificate must be built from it, because a guarantee has to cover whichever
wrong claims the analyst actually holds.

\subsection{The radius and its computation}
\label{app:eps-radius}

Writing $\beta^{\uparrow}(d)$ for the largest $B$ over the ball of radius $d$
about $\Gz$, define
\begin{equation}
  \reps \;=\; \min\{\,d(\Gz,G) \;:\; B(G)>\varepsilon|\theta_Z|\,\}
        \;=\; \min\{\,d : \beta^{\uparrow}(d)>\varepsilon|\theta_Z|\,\}.
  \label{eq:reps}
\end{equation}
As in \eqref{eq:rmu}, queries with $\theta_Z=0$ are excluded, since the
relative tolerance is then undefined and unstable when $|\theta_Z|$ is small;
we report the ceiling $B(\Chat)$ alongside $\reps$ for this reason, as
$B_{\mathrm{rel}}(\Chat)=B(\Chat)/|\theta_Z|$ in the tables.
The reduction that makes $\rval$ computable applies verbatim. The proof of
\Cref{thm:monotone} uses one property of failure, that it is upward-closed;
adjustment sets and $d$-separation do not enter. It is therefore a statement
about arbitrary up-sets, and \Cref{lem:mono} places $F_{\varepsilon|\theta_Z|}$ among them.
The nearest $\varepsilon$-violating state is again reachable by retraction
alone, and the search is again confined to withdrawals of the analyst's own
commitments. The up-set of $\Gz$ is parameterised by the \rev{closed} subsets of
$\Kset_{\Gz}$, and shell $d$ is generated directly from the \rev{closed sets
$S\subseteq\Kset_{\Gz}$ with $|\Kset_{\Gz}\setminus S|=d$}, so a
shell can be built without traversing any shell beneath it. \rev{For maxima the
closedness filter can be dropped, and the maximum over the whole ball equals the
maximum over its shell in the up-set (\Cref{lem:upsetmax}). A mean over a shell of the up-set
would need the filter, since an unfiltered deletion set can close to a state
nearer to $\Gz$.}

{\color{revcolor}
\begin{lemma}[Maxima over the ball and over the up-set]
\label{lem:upsetmax}
Fix any map $D\mapsto\tau_D$ on $\Ext{\Chat}$, for instance the one built from
$\Sigma$ or from $\hat\Sigma$, and any $\theta_Z$. Call $S\subseteq\Kset_{\Gz}$
closed when $\mathrm{cl}(S)=S$. For $0\le k\le|\Kset_{\Gz}|$,
\begin{align*}
  \beta^{\uparrow}(k)
  &= \max\{B(\Meek{\Chat}{S}) : S\subseteq\Kset_{\Gz}\ \text{closed},\
    |\Kset_{\Gz}\setminus S|=k\}\\
  &= \max\{B(\Meek{\Chat}{S}) : S\subseteq\Kset_{\Gz},\
    |\Kset_{\Gz}\setminus S|=k\},
\end{align*}
and $\beta^{\uparrow}(k)=B(\Chat)$ for every $k\ge|\Kset_{\Gz}|$.
\end{lemma}
}

By \Cref{thm:zero} no state in the ball of radius $\rval-1$ needs to be
evaluated, and since, restricted to the retraction up-set
($0\le k\le|\Kset_{\Gz}|$), the maximum over a ball is attained on its
outermost shell \rev{(\Cref{lem:upsetmax})}, interior states need no evaluation either: every state at
retraction depth $j<k$ lies below some state at depth $k$ (it can be extended
by further retractions), and $B$ is monotone (upward) in the order
(\Cref{lem:mono}), so the maximum over depths at most $k$ is attained at
depth $k$. A single traversal answers
every $\varepsilon$, including a threshold chosen afterwards, because each
radius is then a lookup on a monotone staircase, and monotonicity licenses
bisection, which locates a distant first crossing in a logarithmic number of
shells. This shortcut is licensed by \Cref{thm:zero}, a population identity:
$B(G)=0$ on the certified ball holds for the population covariance $\Sigma$,
but not in general for an unrestricted empirical covariance $\hat\Sigma$,
which need not satisfy the conditional independences of $\Gz$. The
\emph{Finite samples} paragraph below applies the same shortcut to $\hat\Sigma$
and states what that does and does not certify. Evaluating $B$ requires no graph enumeration. The
ambiguity set is determined by the possible parent sets of the treatment, which
are obtained by orienting the undirected edges at $X$ each way and keeping the
assignments whose Meek closure is consistent. This costs $2^{\deg(X)}$
polynomial closures, where $\deg(X)$ counts undirected edges at the treatment
alone. Two-sided bounds come without an exhaustive pass. $\rval$ and any
radius at a smaller $\varepsilon$ bound $\reps$ from below at no cost; a single
greedy retraction chain that reaches a violating state bounds it from above
with an explicit witness state; and one evaluation at $\Chat$, the maximum of the
order and hence of $B$, settles $\reps=\infty$ for every threshold above it.
These costs hold in the linear-Gaussian regime of \Cref{as:lg}, where each
$\tau_D$ is a linear solve.

Maximising $B$ over the ball gives a certificate in effect units.

\begin{proposition}[Effect-scale certificate]
\label{thm:cert}
Under \Cref{as:lg}:
(a) if at most $k$ of the orientations of $\Kset_{\Gz}$ are false of the
data-generating DAG, then $|\theta_Z-\tau^{*}|\le \beta^{\uparrow}(k)$; in
particular $\theta_Z=\tau^{*}$ whenever $k<\rval$, the error is at most
$\varepsilon|\theta_Z|$ when $k<\reps$, and when $r_{\varepsilon_x}\le k<r_{\varepsilon_y}$
the worst case lies in $(\varepsilon_x|\theta_Z|,\varepsilon_y|\theta_Z|]$;
(b) for every $k$ there is a graph $D\in\Ext{\Chat}$ that reproduces the
observed covariance matrix $\Sigma$, contradicts at most $k$ of the analyst's
orientations, and realises $|\theta_Z-\tau_D|=\beta^{\uparrow}(k)$.
\end{proposition}

The proofs are in \Cref{app:proofs-bias}. For part~(a), withdrawing exactly the false
orientations gives a state that still represents the data-generating DAG, so
that DAG lies in the ambiguity set of this state and the bound applies to it.
The budget is counted in orientations of the closure, the same unit as $\rval$.
Meek's rules cascade, so a few wrong assertions can produce a larger number of
wrong closure orientations, and the budget $k$ must be read in closure
orientations.

By part~(b) the bound is tight: it is attained by a graph the analyst has no
evidence against.

For part~(b), take a state at distance at most $k$
attaining $\beta^{\uparrow}(k)$ and, inside it, a graph attaining the maximum.
That graph is Markov equivalent to the data-generating DAG, so some
linear-Gaussian parameterisation of it reproduces $\Sigma$, and it withholds at
most $k$ of $\Kset_{\Gz}$ \rev{because the maximising state can be taken in the
up-set of $\Gz$ (\Cref{lem:upsetmax})}. Under
\Cref{as:lg}, Markov equivalent graphs impose the same covariance constraints,
so the witness cannot be ruled out on the evidence the analyst holds. The band
is therefore as tight as the CPDAG, the data and the error budget allow, and
refining the $\varepsilon$ grid refines it further.

\subsection{Proofs for the bias radius}
\label{app:proofs-bias}

\rev{The proof of \Cref{thm:zero} applies adjustment in DAGs that need not have
generated the data. The first lemma below supplies that step; the second shows
that $\tau_D$ depends on $D$ only through $\Pa_D(X)$, for any covariance.}

{\color{revcolor}
\begin{lemma}[Linear-Gaussian transfer]
\label{lem:lgtransfer}
Under \Cref{as:lg}, for every $D\in\Ext{\Chat}$: (i) $\Sigma$ is the covariance
of a linear-Gaussian structural equation model on $D$; (ii) in that model the
total effect of $X$ on $Y$ is $\tau_D$; (iii) if $Z$ is an adjustment set for
$(X,Y)$ in $D$, then $\beta(Z;\Sigma)=\tau_D$.
\end{lemma}

\begin{proof}
(i) Centre the variables, which changes no covariance and no regression
coefficient, and let $D^{*}\in\Ext{\Chat}$ be the generating DAG. The law is Gaussian and
Markov to $D^{*}$, and DAGs of one equivalence class have the same
$d$-separations, so it is Markov to $D$. For each vertex $V$ let
$P_V=\Pa_D(V)$, $b_V=\Sigma_{P_VP_V}^{-1}\Sigma_{P_VV}$ and
$N_V=V-b_V^{\top}P_V$. By the local Markov property $V$ is independent of its
non-descendants given $P_V$, so for a Gaussian law the conditional mean of $V$
given its non-descendants is $b_V^{\top}P_V$, and $N_V$ is uncorrelated with
every non-descendant of $V$. If $U$ precedes $V$ in a topological order of $D$,
$N_U$ is a linear function of non-descendants of $V$, so $N_U$ and $N_V$ are
uncorrelated; being jointly Gaussian, the $N_V$ are independent, and each has
positive variance because $\Sigma\succ0$. Hence $V=b_V^{\top}P_V+N_V$ is a
linear-Gaussian model on $D$ with covariance $\Sigma$.
(iii) In that model $\mathbb{E}[Y\mid\mathrm{do}(X=x)]$ is affine in $x$ and
its slope is the total effect. If $Z$ is an adjustment set in $D$,
$\mathbb{E}[Y\mid\mathrm{do}(X=x)]=\mathbb{E}_Z\,\mathbb{E}[Y\mid X=x,Z]$, and
for a Gaussian law $\mathbb{E}[Y\mid X=x,Z]=\beta(Z;\Sigma)\,x+\gamma^{\top}Z+c$,
so the slope is $\beta(Z;\Sigma)$.
(ii) If $Y\notin\De_D(X)$, no directed path leads from $X$ to $Y$ and the total
effect is $0=\tau_D$. Otherwise $Y\notin\Pa_D(X)$ by acyclicity, $\Pa_D(X)$
satisfies the back-door criterion for $(X,Y)$ in $D$ \citep{pearl2009causality},
and (iii) gives the total effect $\beta(\Pa_D(X);\Sigma)=\tau_D$.
\end{proof}

\begin{lemma}[Parents decide descendancy within the class]
\label{lem:parentsdecide}
Let $D,D'\in\Ext{\Chat}$ with $\Pa_D(X)=\Pa_{D'}(X)=P$ and $Y\notin P$. Then
$Y\in\De_D(X)$ if and only if $Y\in\De_{D'}(X)$, and both hold if and only if
$X$ and $Y$ are $d$-connected given $P$. Hence, for every $\Sigma\succ0$,
$\tau_D=\tau(\Pa_D(X))$, where $\tau(P)=0$ if $Y\in P$ or $X\perp_d Y\mid P$,
and $\tau(P)=\beta(P;\Sigma)$ otherwise. Under \Cref{as:lg}, moreover,
$\beta(P;\Sigma)=0$ whenever $Y\notin P$ and $X\perp_d Y\mid P$, so
$\tau_D=\beta(\Pa_D(X);\Sigma)$ whenever $Y\notin\Pa_D(X)$.
\end{lemma}

\begin{proof}
If $Y\notin\De_D(X)$, then $Y$ is a non-descendant of $X$ outside $P$, and the
local Markov property gives $X\perp_d Y\mid P$ in $D$. If $Y\in\De_D(X)$, a
directed path from $X$ to $Y$ contains no vertex of $P$, since a parent of $X$
on it would close a cycle; it has no collider, so it is open given $P$.
DAGs of one class have the same $d$-separations, so the condition, and with it
descendancy of $Y$, is the same in $D'$. If $Y\in P$, then $Y\notin\De_D(X)$ by
acyclicity and $\tau_D=0$. For the last claim, under \Cref{as:lg} the law is
Markov to every DAG of the class (\Cref{lem:lgtransfer}(i)), so
$X\perp_d Y\mid P$ gives $X\perp Y\mid P$, and the coefficient on $X$ in the
Gaussian regression of $Y$ on $\{X\}\cup P$ is $0$.
\end{proof}

\begin{proof}[Proof of \Cref{lem:upsetmax}]
Write $M_k$ and $M'_k$ for the maxima over closed and over all
$S\subseteq\Kset_{\Gz}$ with $|\Kset_{\Gz}\setminus S|=k$. Every such $S$ is
consistent, and $H=\Meek{\Chat}{S}$ has
$S\subseteq\Kset_H=\mathrm{cl}(S)\subseteq\mathrm{cl}(\Kset_{\Gz})=\Kset_{\Gz}$,
so $H\succeq\Gz$ by \Cref{lem:orderid} and
$d(\Gz,H)=|\Kset_{\Gz}\setminus\Kset_H|\le k$ by \Cref{cor:distance}(a).
Hence $M_k\le M'_k\le\beta^{\uparrow}(k)$. Conversely, let $d(\Gz,G)\le k$ and
$J=G\vee\Gz$. By \Cref{lem:joinnearer}, $j=d(\Gz,J)\le k$; since
$G\preceq J$, $\Ext{G}\subseteq\Ext{J}$ and $B(G)\le B(J)$ by
\Cref{lem:mono}; since $\Gz\preceq J$, $\Kset_J\subseteq\Kset_{\Gz}$
(\Cref{lem:orderid}) and $|\Kset_{\Gz}\setminus\Kset_J|=j$. A maximal chain
of the finite interval $[J,\Chat]$ consists of covers, each removing exactly
one orientation (\Cref{lem:coverone}), and ends at $\Kset_{\Chat}=\varnothing$.
As $k-j\le|\Kset_{\Gz}|-j=|\Kset_J|$, it has an element $J'$ with
$|\Kset_{J'}|=|\Kset_J|-(k-j)$. Then $S=\Kset_{J'}\subseteq\Kset_{\Gz}$ is
closed with $|\Kset_{\Gz}\setminus S|=k$, and $J\preceq J'$ gives
$B(G)\le B(J)\le B(J')\le M_k$. So $\beta^{\uparrow}(k)=M_k=M'_k$. For
$k\ge|\Kset_{\Gz}|$, $d(\Gz,\Chat)=|\Kset_{\Gz}|\le k$ by
\Cref{cor:distance}(a), and $\Ext{G}\subseteq\Ext{\Chat}$ for every
$G\in\Space$, so the maximum is $B(\Chat)$ by \Cref{lem:mono}.
\end{proof}
}

\begin{proof}[Proof of \Cref{thm:zero}]
Let $d(\Gz,G) \le \rval - 1$. By the definition of $\rval$ as a minimum
(\Cref{def:radius}), no state at distance at most $\rval - 1$ fails, so $Z$ is a
valid adjustment set in $G$. Validity in an MPDAG is a universal statement over
the DAGs it represents, so $Z$ is a valid adjustment set in every
$D \in \Ext{G}$. Fix such a $D$. \rev{It need not be the generating DAG, but by
\Cref{lem:lgtransfer} $\Sigma$ is the covariance of a linear-Gaussian model on
$D$ whose total effect is $\tau_D$, and in that model the valid set $Z$
identifies the total effect through the}
population least-squares coefficient: $\beta(Z;\Sigma) = \tau_D$. This is the
only step of the argument that uses linearity, and positive definiteness makes
the coefficient unique. Hence $\tau_D = \theta_Z$ for every
$D \in \Ext{G}$, so $T(G) = \{\theta_Z\}$ and
$B(G) = \max|\theta_Z - \theta_Z| = 0$. As this holds at every such $G$,
including $\Gz$ itself, the supremum over the closed ball is $0$.
\rev{For the second claim, let $S$ be the set of orientations of $\Kset_{\Gz}$
that the true DAG $D^{*}$ contradicts, so $|S|<\rval$. The state
$H=\Meek{\Chat}{\Kset_{\Gz}\setminus S}$ has $D^{*}\in\Ext{H}$ and
$d(\Gz,H)\le|S|\le\rval-1$, as in the proof of \Cref{thm:cert}(a), so
$\tau_{D^{*}}\in T(H)=\{\theta_Z\}$, and $\tau_{D^{*}}$ is the true effect by
\Cref{lem:lgtransfer}(ii): on $D^{*}$ the model of \Cref{lem:lgtransfer}(i)
is the generating one, since the coefficients of a linear-Gaussian model on a
DAG are the regressions of each vertex on its parents.}
\end{proof}

\begin{proof}[Proof of \Cref{thm:cert}(a)]
Let $D^{*}$ be the data-generating DAG, $\tau^{*} = \tau_{D^{*}}$, and let
$S \subseteq \Kset_{\Gz}$ be the set of orientations of $\Kset_{\Gz}$ that
$D^{*}$ violates, so $|S| \le k$ by hypothesis. Put
$H = \Meek{\Chat}{\Kset_{\Gz} \setminus S}$. Then $D^{*} \in \Ext{\Chat}$
satisfies every orientation in $\Kset_{\Gz} \setminus S$, so $D^{*} \in \Ext{H}$
by Meek's theorem, and therefore $\tau^{*} \in T(H)$. \rev{Since
$\Kset_{\Gz}\setminus S\subseteq\Kset_H=\mathrm{cl}(\Kset_{\Gz}\setminus S)
\subseteq\mathrm{cl}(\Kset_{\Gz})=\Kset_{\Gz}$, \Cref{lem:orderid} gives
$H \succeq \Gz$, and \Cref{cor:distance}(a) gives
$d(\Gz,H) = |\Kset_{\Gz}\setminus\Kset_H| \le |S| \le k$.} Combining,
\begin{equation*}
  |\theta_Z - \tau^{*}| \;\le\; \max\{|\theta_Z - \tau| : \tau \in T(H)\}
  \;=\; B(H) \;\le\; \beta^{\uparrow}(k),
\end{equation*}
the last step because $H$ lies in the ball of radius $k$ over which
$\beta^{\uparrow}(k)$ is a maximum. The three specialisations follow. If
$k < \rval$ then $H$ lies in the ball of radius $\rval - 1$, so $B(H) = 0$ by
\Cref{thm:zero} and $\theta_Z = \tau^{*}$. If $k < \reps$ then
$\beta^{\uparrow}(k) \le \varepsilon|\theta_Z|$ by \eqref{eq:reps}, since
$\reps$ is the least $d$ at which $\beta^{\uparrow}$ exceeds
$\varepsilon|\theta_Z|$. If
$r_{\varepsilon_x} \le k < r_{\varepsilon_y}$ then $\beta^{\uparrow}(k) \le
\varepsilon_y|\theta_Z|$ by the same argument, while
$\beta^{\uparrow}(r_{\varepsilon_x}) > \varepsilon_x|\theta_Z|$ and $\beta^{\uparrow}$ is
non-decreasing, so $\beta^{\uparrow}(k) > \varepsilon_x|\theta_Z|$.
\end{proof}

\begin{proof}[Proof of \Cref{thm:cert}(b)]
Fix $k$. The maximum defining $\beta^{\uparrow}(k)$ is over a finite set, so it
is attained: choose $H$ with $d(\Gz,H) \le k$ and $B(H) = \beta^{\uparrow}(k)$.
\rev{Then $J = H \vee \Gz$ has $d(\Gz,J) \le d(\Gz,H) \le k$ by
\Cref{lem:joinnearer}, and $B(J) \ge B(H)$ by \Cref{lem:mono}, since
$\Ext{H}\subseteq\Ext{J}$; so $B(J)=\beta^{\uparrow}(k)$, and replacing $H$ by
$J$ we may take $H \succeq \Gz$. Then}
$\Kset_H \subseteq \Kset_{\Gz}$ \rev{(\Cref{lem:orderid})} with
$|\Kset_{\Gz}| - |\Kset_H| = d(\Gz,H) \le k$ \rev{(\Cref{cor:distance}(a))}. Choose $D \in \Ext{H}$ attaining
$|\theta_Z - \tau_D| = B(H)$, which again exists because $T(H)$ is finite. Then
$D \in \Ext{H} \subseteq \Ext{\Chat}$, so $D$ is Markov equivalent to the
data-generating DAG; under \Cref{as:lg} Markov equivalent DAGs impose the same
constraints on a jointly Gaussian law, so some linear-Gaussian parameterisation
of $D$ has population covariance $\Sigma$ \rev{(\Cref{lem:lgtransfer}(i))}. Finally $D$ satisfies every
orientation of $\Kset_H$, so the orientations of $\Kset_{\Gz}$ it can contradict
lie in $\Kset_{\Gz} \setminus \Kset_H$, of which there are at most $k$.
\end{proof}

\begin{remark}[What the witness is]
Part~(b) asserts that the witness $D$ reproduces the observed covariance
matrix and respects all but at most $k$ of the analyst's claims. It makes no
claim that $D$ is the data-generating DAG. This is the sense in which
the analyst cannot rule $D$ out on the evidence they hold, and the band is tight
relative to the CPDAG, the data and the error budget.
\end{remark}

\subsection{Evaluation of the worst-case radius}
\label{sec:epsilon-eval}

\myparagraph{The construction under direct computation.} Seven consequences of
\Cref{app:eps-basics,app:eps-radius} can be checked by direct computation, and
we checked them on $400$ instances, each with three independent parameter
draws. All $436{,}798$ comparisons below agree at an absolute tolerance of
$10^{-9}$.

\begin{center}\begin{minipage}{\linewidth}\centering
\small
\captionof{table}{\rev{Consequences of the bias-radius results checked by direct computation, with the number of comparisons for each. All agree.}}\label{tab:bias-checks}
\begin{tabular}{lr}
\toprule
consequence & comparisons \\
\midrule
$B = 0$ on every state of the certified ball & $1{,}758$ \\
$B$ monotone over every ordered pair of the enumerated space & $372{,}099$ \\
staircase non-decreasing and attained on its outermost shell (retraction
up-set, $0\le k\le|\Kset_{\Gz}|$) & $17{,}160$ \\
incremental, bisection and brute-force radii coincide & $5{,}844$ \\
$\reps$ non-decreasing in $\varepsilon$ and never below $\rval$ & $5{,}844$ \\
realised error within the bound of \Cref{thm:cert}(a), budget in closure orientations & $22{,}680$ \\
ambiguity set from the parent sets of $X$ equals the enumerated one & $11{,}413$ \\
\bottomrule
\end{tabular}
\end{minipage}\end{center}

\begin{figure}[t]
  \centering
  \includegraphics[width=\textwidth]{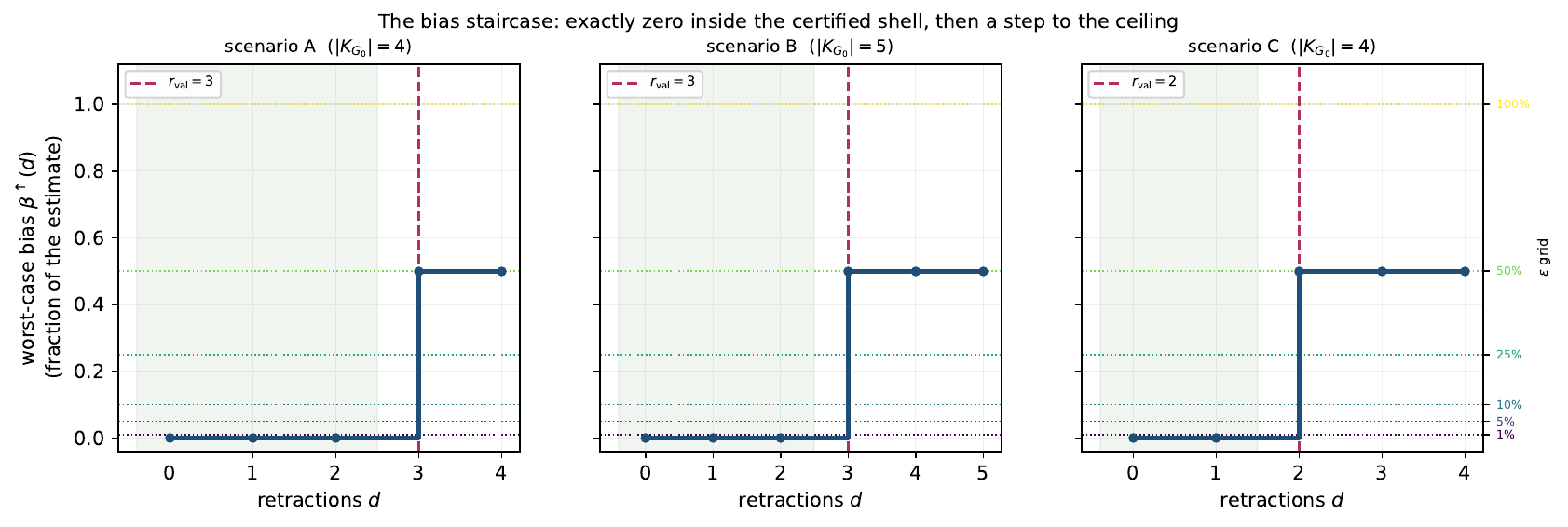}
  \caption{The bias staircase on the running example, one panel per
  knowledge state. The worst-case bias is zero for $d < \rval$
  (shaded), then steps to the ceiling; the dotted rules are the
  $\varepsilon$ grid, so each radius can be read off the plot.
  \Cref{tab:shells} reports a sampled mean over drawn coefficients, which rises
  gradually; the curve here is the supremum.}
  \label{fig:staircase}
\end{figure}

\myparagraph{The staircase on the running example.} \Cref{fig:staircase} gives
the exact worst case in place of the sampled-mean column of \Cref{app:example}.
The mean rises shell by shell. The worst case, at the reported parameter draw,
is flat for $d < \rval$, then jumps to $B(\Chat)$, the largest bias any
perturbation can produce, and stays there. What rises gradually with depth is
the proportion of states at which $Z$ fails, while the size of the worst
failure is fixed from $\rval$ on (\Cref{app:example} reports the shape over
further coefficient draws). The radii
computed over the retraction up-set agree with a breadth-first search over the
whole enumerated space in all three knowledge states.

Depths beyond $|\Kset_{\Gz}|$ add no information: $d(\Gz,\Chat)=|\Kset_{\Gz}|$
and $\Chat$ maximises $B$, so $\beta^{\uparrow}(k)=B(\Chat)$ for every
$k\ge|\Kset_{\Gz}|$. When $\reps = \rval$, the bias radius
still adds information, since it supplies the magnitude that $\rval$ leaves
open. The validity radius says that the third revision breaks the set, and the
band says what breaking it costs.

\myparagraph{Why a supremum over the ball.} The construction maximises over a
ball and uses a supremum over the ambiguity set. The two instances below show
that both choices are needed.

First, bias is non-monotone in distance\rev{, already at three nodes. On
$\Chat\colon W - X - Y$ with $\Gz\colon X\to W,\ X\to Y$, $Z=\varnothing$, and
$X=N_X$, $W=X+N_W$, $Y=X+N_Y$ for independent standard normal $N_X,N_W,N_Y$
(so $\theta_Z=1$), the state $\Meek{\Chat}{\{X\to W\}}$ at distance one also
represents $Y\to X\to W$ and carries worst-case bias $1$, while the DAG
$W\to X\to Y$ at distance two carries none. \rev{Such witnesses are common: $355$ of $761$ random four-node instances}; one has a state at distance one carrying bias $1.34$ and a state at
distance two carrying none.} The two states are incomparable in the order, so
\Cref{lem:mono} is untouched, and a certificate read off a single perturbation
path would be wrong on this instance. For this reason $\beta^{\uparrow}$
maximises over the ball, and a maximum tabulated shell by shell need not rise
with $d$ (\Cref{rem:orderdistance}).

Second, a sampled mean absolute bias in place of the supremum would break the
search. On identical pairs, the mean is non-monotone under the order on at least
$34.7\%$ of comparable pairs ($278$ of $801$). A pair counts only when the
deficit exceeds three combined Monte-Carlo standard errors in each of two
independent repetitions, so this rate is a lower bound, and the median margin
is $9.6$ standard errors. The worst case defined here is monotone on every one
of these pairs. Because $\{$mean $> \varepsilon\}$ is not an up-set, the
retraction search does not apply to it. A mean-based distance disagrees with
brute force over the whole space on $269$ of $644$ thresholds, in the inspected
cases by missing a crossing at distance two. On a separate matched subsample of $50$ instances, the
mean-based and worst-case distances differ on at least one threshold on $42$,
in both directions: $23$ larger, $14$ smaller and $5$ mixed, with $8$ equal.
There the mean is non-monotone under the order on $49$ of the $50$, while the
supremum is monotone by \Cref{lem:mono}.

\myparagraph{How this bears on $\rmu$.} The mean-bias profile $\rmu$ of
\Cref{sec:epsilon-mean} is also built from a mean, and neither difficulty
arises for it. It averages the exact worst case $B$ over each shell, with no
coefficient sampling, and it is computed on the full space $\Space$, or, when
that space is too large, on the states restricted to $X$'s undirected
component, without the retraction search; together these cover $62$ of the
$66$ queries of \Cref{app:rmu-full} ($48$ by whole-space enumeration, $14$ by
component-restricted enumeration).

\begin{figure}[t]
  \centering
  \includegraphics[width=0.8\textwidth]{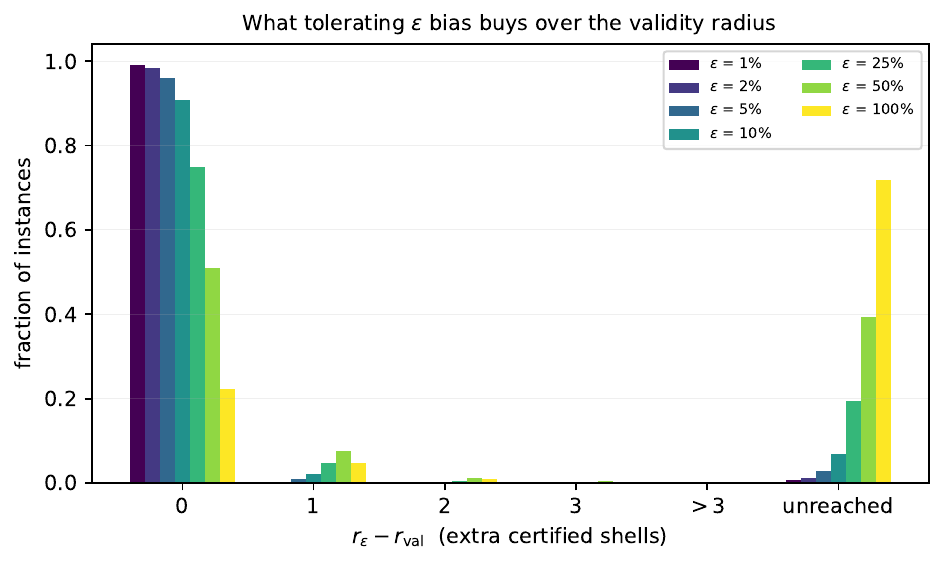}
  \caption{Distribution of $\reps - \rval$ over $900$ instances. As
  $\varepsilon$ grows, the bias radius extends past $\rval$ by about one shell
  on a growing share of instances, and at $\varepsilon = 100\%$ the threshold
  is never reached on $70.1\%$ of them \rev{($61.0\%$ or $72.1\%$ depending on how a bias equal to the tolerance is counted; see the text)}, a ceiling that $\rval$ cannot
  express.}
  \label{fig:whatepsbuys}
\end{figure}

\myparagraph{What the refinement adds, over 900 instances.} The experiment
covers $900$ instances over five generators, node counts $6$ to $12$, three
knowledge coverages and four corruption regimes. The main contribution of the
bias radius is a ceiling. The fraction of instances on which the threshold is
never reached grows from $1.4\%$ at $\varepsilon = 1\%$ to $70.1\%$ at
$\varepsilon = 100\%$ (\Cref{fig:whatepsbuys}). \rev{At $\varepsilon = 100\%$ many instances have a relative bias exactly equal to
the tolerance, so this share depends on how a tie is counted: $61.0\%$
$[57.8, 64.1]$ if a tie reaches the threshold, $72.1\%$ $[69.1, 74.9]$ if only a
bias above it does (ties within $10^{-9}$); below $100\%$ the two conventions agree.
Under internal standardisation of the linear model (\Cref{app:scale}) the two
conventions give $55.4\%$ and $65.1\%$.} On \rev{the original coefficients, six to seven} instances in ten, no
perturbation of the analyst's knowledge, however large, can move the estimate by
its own magnitude. $\rval$ cannot make this statement, and it comes from the
same traversal. The radius itself also extends: $\reps$ exceeds $\rval$ on
$1.0\%$ of instances at $\varepsilon = 1\%$, on $24.5\%$ at $25\%$ and on
$75.6\%$ at $100\%$, typically by one shell (mean gain $1.00$ to $1.14$).

Three further observations hold on all $900$ instances. Empirically, $r_0 = \rval$ on
every one; the converse to \Cref{thm:zero} allows a coincidental cancellation
at the breakdown radius for \rev{particular parameter values}, and none is observed. The staircase is a step in $84.1\%$ of instances and a ramp
in $15.1\%$, so the worst case usually saturates as soon as validity fails, and
the gradual rise of a sampled mean mostly reflects a growing fraction of failing
states within each shell. The bound of \Cref{thm:cert}(a) holds on all $900$
instances. Among instances with a non-degenerate
bound, the ratio of realised error to the bound has median $1.000$ and maximum
$1.000$: \Cref{thm:cert}(b) guarantees only that some DAG attains the bound, not
that the actual data-generating DAG typically does, so this near-universal
attainment is an empirical observation rather than a consequence of the
proposition.

Incremental traversal and bisection return the same radius on every
instance; incremental traversal evaluates a median of one state (mean $2.09$,
maximum $65$), and the greedy retraction chain alone returns the exact radius on
$98.4\%$ of instances.

\myparagraph{Finite samples.} $\rval$ takes no numerical input and has no
sampling distribution given its graphical inputs; when $\Chat$ is instead
estimated from data, $\rval$ inherits the sampling variability of $\Chat$.
$\reps$ depends on a covariance and has one. The plug-in radius (reported below in graphically truncated form) substitutes, in
\eqref{eq:reps}, the unbiased sample covariance $\hat\Sigma$ for $\Sigma$,
without projecting it onto the Gaussian model of $\Chat$, and reads every
downstream quantity, including $\hat\theta_Z=\beta(Z;\hat\Sigma)$, off it.
\rev{Each possible parent set $P$ of $X$ receives $\hat\tau(P)=0$ if $Y\in P$
and $\hat\tau(P)=\beta(P;\hat\Sigma)$ otherwise; this is what our
implementation computes. In population it equals $\tau_D$, because
$\beta(P;\Sigma)=0$ whenever $Y\notin P$ and $X\perp_d Y\mid P$
(\Cref{lem:parentsdecide}). For $\hat\Sigma$ the two can differ only at such
$P$, where the definition of \Cref{sec:epsilon} gives $0$, and the difference
can move the radius: on $\Chat\colon X - W - Y$ with $\Kset=\{X\to W\}$,
$Z=\varnothing$ and, in node order $(X,W,Y)$, unit diagonal and off-diagonal
entries $(.5,.4,.5)$ in $\hat\Sigma$, the truncated radius at
$\varepsilon=0.75$ is $\infty$ with $\hat\tau$ and $1$ with $\tau_D$. Every
finite-sample number below uses $\hat\tau$.} The
identity $B=0$ on the certified ball (\Cref{thm:zero}) is a population
statement and need not hold for $\hat\Sigma$: for $\Gz\colon W\to X\to Y$ with
$Z=\varnothing$ (so $\rval=2$) and, in node order $(W,X,Y)$,
$\hat\Sigma=\left(\begin{smallmatrix}1 & .5 & .4\\ .5 & 1 & .5\\ .4 & .5 &
1\end{smallmatrix}\right)$, $\hat\theta_Z=0.5$ while
$\hat\tau_{\Gz}=\beta(\{W\};\hat\Sigma)=0.4$, so $\hat B(\Gz)=0.1$ already
exceeds a $10\%$ relative tolerance and the raw plug-in radius there is $0$.
The implementation nonetheless skips the certified ball, as in the population
case, so the quantity we report is a \emph{graphically truncated plug-in
radius}: the population construction -- zero
inside the ball -- evaluated with $\hat\Sigma$ outside it. Because $B$ is
monotone in the order for any covariance (\Cref{lem:mono}), skipping changes no
value of the staircase at depths $\ge\rval$; it only removes crossings below
$\rval$, so the reported radius is never smaller than the raw plug-in radius,
that is, it is less conservative than the raw plug-in.

We evaluated the plug-in construction on $120$ instances at sample sizes from
$100$ to $10{,}000$. It exceeds the population radius in at most $5.0\%$ of
cases at $n=100$ and in $0$ to $0.8\%$ at $n=10{,}000$. Both radii are at least
$\rval$ and the shortcut acts only below $\rval$, so these exceedances arise
from sampling noise at depths $\ge\rval$. A nonparametric bootstrap resamples
the observations with replacement and recomputes $\hat\Sigma$ and the whole
staircase ($200$ replicates), holding $\rval$ fixed and judging every replicate
against the absolute threshold $\varepsilon|\hat\theta_Z|$ fixed once from the
observed data. Reporting the $5\%$ quantile of the resampled radius brings the
exceedance rate to $0.0\%$ in every cell, while understating the radius on $1$
to $17\%$ of instances. This is a single quantile of the radius, not a
pointwise or simultaneous band over states or depths, and we claim no
finite-sample coverage guarantee: the rates above are empirical, on this
corpus. This bootstrap variant was empirically conservative on the evaluated
instances; it is not a certified lower confidence bound for the population
radius.

\myparagraph{On real graphs.} The same computation runs on $32$ published
networks, each with a background knowledge set elicited from a language model,
on the first five $(X,Y)$ queries per network, $160$ instances in all. We
report the $66$ instances, from $21$ of the $32$ networks, on which $\Gz$
commits a valid adjustment set and the computation completes within $120$
seconds per query. Of the other $94$, $27$ admit no identified adjustment set
at $\Gz$, on $33$ the optimal-set construction does not apply, so no set is
committed, and $34$ lie in the largest networks (the \texttt{munin} family,
\texttt{link}, \texttt{diabetes}, \texttt{arth150} and \texttt{andes}). Of the
$66$, $13$ have no failure anywhere in the enumerated space, including every
query on \texttt{win95pts}, and $53$ have a finite radius.

On $46$ of these $53$ the radius is $1$: a single retraction of a closure
orientation already invalidates the committed adjustment set
(\Cref{rem:quantifier}), and the witness returned with the radius names an
orientation whose retraction breaks $Z$, a candidate for the analyst to
check first; other single orientations may do the same. The ceiling of the bias radius then grades these analyses. On $31$ of
the $53$, the tolerance $\varepsilon = 100\%$ is never crossed, so an
opposite-sign effect is excluded against every retraction, though zero may
remain compatible. On the other $22$,
$\reps = \rval$ at every tolerance. $\rval$ is purely graph-theoretic and uses
only the CPDAG and the asserted knowledge. The $\reps$ values are in addition
conditional on a linear-Gaussian structural equation model attached to the
network's DAG, with one fixed set of coefficients (\Cref{as:lg}).

\subsection{The mean-bias profile: coverage and the full table}
\label{app:rmu-full}

\myparagraph{How to read $\rmu$.} Three properties go with the profile of
\Cref{sec:epsilon}. It is reported beside $\rval$ and certifies \rev{no safety}: $\mu$ is an average\rev{,} $\mu(d)\le\beta^{\uparrow}(d)$\rev{,} and every guarantee is stated
against $\beta^{\uparrow}$. \rev{A crossing of $\mu$ at $d$ shows that some state at distance $d$ crosses, so $\reps\le\rmu$, but nothing is guaranteed below $\rmu$.} It marks an onset, the first distance at which the
average exceeds $\varepsilon$. $\mu$ need not be monotone in $d$, because far
shells contain heavily oriented states that pin the effect down and pull the
average back. On \texttt{mediator} $I\to Y$, $\mu$ rises to $4.57$ at $d=4$ and
falls to $1.00$ by $d=7$; over the $49$ instances, $\mu$ is non-monotone on $9$,
and $16$ of the $271$ finite cells record a crossing that does not persist to
the outermost shell. Finally it is conditional on \Cref{as:lg}: every $\rmu$ and
$B(\Chat)$ is computed against a linear-Gaussian model attached to the
network's DAG. \textsc{unr} marks a tolerance the mean profile never crosses,
$\varepsilon$ \rev{at or} above the peak of $\mu$; it is a statement about the mean, not
about the worst case $B(\Chat)$, which $\mu$ does not bound.
We report $\rmu$ per query rather than as a median, since a median over a
denominator that shrinks as $\varepsilon$ rises would track the denominator.

\myparagraph{Which states enter the average.} $B(G)$ depends only on the
orientations inside the undirected component of $X$ in $\Chat$: \rev{within the class $\tau_D$ is a function of $\Pa_D(X)$ for every
covariance, $\hat\Sigma$ included (\Cref{lem:parentsdecide}), and $\Ext{G}$ is
the product, over the chain components of $\Chat$, of the orientations of each
component that $G$ allows \citep{andersson1997characterization}, since the
constraint $\Kset_G\subseteq\dirset{D}$ splits by component. Validity is local
in the same way: by soundness and completeness of the generalized adjustment
criterion \citep{perkovic2018complete}, $Z$ is valid in $D\in\Ext{\Chat}$ if and
only if adjustment for $Z$ returns the interventional law of $D$ on every
positive law of the class, and that law is fixed by $\Pa_D(X)$, so two DAGs of $\Ext{\Chat}$ with the same parents of $X$
make $Z$ valid or invalid together.} Averaging $B$ over every state of a shell would
therefore mix in states that differ from $\Gz$ only on components irrelevant to
the query, each with the bias of its restriction to $X$'s component, and dilute
$\mu$ without moving $\rval$ or $B(\Chat)$: \rev{if $\Chat$ is $X - Y$ together with $q$ disjoint edges $U_i - V_i$, all oriented in $\Gz$, and $Z=\emptyset$, the shell at distance one has $q+1$ states and only the retraction of $X\to Y$ has non-zero bias, so these} $q$ disconnected, oriented pairs divide the whole-space $\mu(1)$ by
$q+1$. We therefore average over the states that agree with $\Gz$ outside
$X$'s component, the only ones that can change $B$. On the $39$ instances whose whole space is enumerable we
checked that $B$ is constant across states sharing the same restriction to
$X$'s component. The restriction matters: $16$ of the $39$ spaces contain other
undirected components, and on those the whole-space average delays every
onset (on \texttt{hepar2} \texttt{RHepatitis}\,$\to$\,\texttt{THepatitis} it
gives onsets from $1$ to $9$ across the tolerances, where the restricted
profile crosses every tolerance at $d=1$).

\myparagraph{Component size as a confound.} The graded behaviour follows
$D$, the largest distance from $\Gz$ within $X$'s component (Pearson $+0.75$
between $D$ and the number of distinct finite values of $\rmu$). A deeper
component offers more distances at which the mean can cross a tolerance, so
differences between profiles partly reflect component size rather than
fragility, and we report them descriptively. That number
is $1.00$ on average on the $21$ instances with $D\le3$, $1.25$ on the $12$ with
$D\in[4,6]$, $2.82$ on the $11$ with $D\in[7,9]$ and $3.60$ on the $5$ with
$D\ge10$. Across the $49$ instances the $\rmu$ profile alone takes $22$
distinct signatures and $32$ together with the ceiling, against $3$ for
$\rval$. Much of this comes from the ceiling itself: $B(\Chat)$ alone takes
$21$ distinct values and $(\rval,B(\Chat))$ together $22$, so the profile adds
$10$ signatures beyond the radius and the ceiling, some of which the component
size alone may explain. The profile is descriptive, not a guarantee; the guarantees are \Cref{thm:zero} and the worst-case
ceiling.

\myparagraph{Coverage.} $\rmu$ is computed from the enumerated space, which has up to
$3^{k}$ elements in the $k$ undirected edges of $\Chat$ and a covering relation
quadratic in that size. On $48$ of the $66$ instances the whole space has at
most $2{,}997$ states, the largest being \texttt{hepar2} at $k=9$. The other
$18$ belong to eight networks with larger undirected-edge counts
(\texttt{Kampen\_2014}, \texttt{andes}, \texttt{child}, \texttt{ecoli70},
\texttt{magic-irri}, \texttt{magic-niab}, \texttt{paths}, \texttt{win95pts});
for these we enumerate only the states that agree with $\Gz$ outside $X$'s
component, which is all $\mu$ needs, with distances from
\Cref{cor:distance}(a). On the $39$ queries both ways apply, the two
computations agree exactly. This covers $14$ of the $18$; the other $4$
(\texttt{ecoli70} and three \texttt{paths} queries, with $13$ or $14$
undirected edges in $X$'s component) exceed $900$\,s. This is a property of
the implementation behind these mean-profile experiments, which evaluates $B$
by enumerating DAG extensions state by state, not of the method: the
parent-set route of \Cref{app:eps-radius}, which needs no graph enumeration,
was not used for this table.
Every $\rmu$ is exact, with no
sampling or estimation. The worst-case radius covers all $66$, at $49{,}427$
subsets in total, because \Cref{thm:monotone} confines its search to the
retraction up-set. Of the $62$ computed instances, $13$ have no failure
anywhere and therefore zero bias everywhere, so their $\rmu$ is \textsc{unr}
at every tolerance; \Cref{tab:rmufull} lists the remaining $49$.

\begin{table}[p]
  \centering
  \scriptsize
  \setlength{\tabcolsep}{2pt}
  \caption{All $49$ instances with a finite $\rval$ and non-zero bias, one row
  per query, with knowledge elicited from the primary language model. $|\Kset|$
  is the size of the elicited knowledge and $D$ the largest distance from
  $\Gz$ among the states that differ from it only inside $X$'s undirected
  component, over which $\mu$ averages. $\rmu$ is the smallest perturbation size at which
  the mean bias exceeds $\varepsilon$; $\mu$ is non-monotone on $9$ of the
  $49$, and $^{*}$ marks a crossing that does not persist to the outermost shell
  ($16$ of the $271$ finite cells, on $5$ instances). \textsc{unr}: the
  tolerance \rev{is at least} the peak of $\mu$, so the mean profile crosses it at no
  distance; this bounds the mean, not the worst case, which peak and
  $\rmu$ need not reach (e.g.\ \texttt{Schipf\_2010} \texttt{A}\,$\to$\,\texttt{PA}:
  peak $0.56$, $B_{\mathrm{rel}}(\Chat)=1.000$, \textsc{unr} at $60\%$ and $90\%$). ``peak'' is
  $\max_d \mu(d)/|\theta_Z|$ with the $d$ attaining it, and $B_{\mathrm{rel}}(\Chat)=B(\Chat)/|\theta_Z|$. Every $\rmu$, peak and
  $B(\Chat)$ entry is conditional on a linear-Gaussian SEM with one fixed draw
  of coefficients on the network's DAG (\Cref{as:lg}); $\rval$ is purely
  graph-theoretic, and $\rval=1$ means that a single retraction reaches a
  failure.}
  \label{tab:rmufull}
  \begin{tabular}{llrrr rrrrrr rr}
    \toprule
    & & & & & \multicolumn{6}{c}{$\rmu$ at tolerance $\varepsilon$} & & \\
    \cmidrule(lr){6-11}
    Network & Query & $|\Kset|$ & $\rval$ & $D$ & $2\%$ & $10\%$ & $25\%$ & $40\%$ & $60\%$ & $90\%$ & peak ($d$) & $B_{\mathrm{rel}}(\Chat)$ \\
    \midrule
    \texttt{barley} & \texttt{dg25}\,$\to$\,\texttt{aks\_m2} & 7 & 3 & 6 & 3 & 5 & \textsc{unr} & \textsc{unr} & \textsc{unr} & \textsc{unr} & 0.18 (5) & 0.184 \\
    \texttt{barley} & \texttt{dg25}\,$\to$\,\texttt{s2225} & 7 & 3 & 6 & 3 & 3 & 3 & 3 & 3 & 5 & 1.52 (5) & 1.525 \\
    \texttt{water} & \texttt{CKNI\_12\_15}\,$\to$\,\texttt{CBODN\_12\_45} & 6 & 3 & 6 & 3 & 3 & 3 & 3 & 3 & 3 & 2.25 (5) & 2.245 \\
    \texttt{barley} & \texttt{frspdag}\,$\to$\,\texttt{dg25} & 7 & 2 & 6 & 2 & 2 & 2 & 2 & 3 & 3 & 1.00 (3) & 1.000 \\
    \texttt{magic-irri} & \texttt{G3212}\,$\to$\,\texttt{FT} & 8 & 2 & 7 & 2 & 2 & 2 & 4 & 4 & 6 & 1.22 (6) & 1.225 \\
    \texttt{Acid\_1996} & \texttt{x1}\,$\to$\,\texttt{x10} & 1 & 1 & 2 & 1 & 1 & 1 & 1 & 1 & 1 & 1.93 (1) & 1.927 \\
    \texttt{Acid\_1996} & \texttt{x1}\,$\to$\,\texttt{x11} & 1 & 1 & 2 & 1 & 1 & 1 & 1 & 1 & 1 & 1.63 (1) & 1.629 \\
    \texttt{Acid\_1996} & \texttt{x1}\,$\to$\,\texttt{x12} & 1 & 1 & 2 & 1 & 1 & 1 & \textsc{unr} & \textsc{unr} & \textsc{unr} & 0.38 (1) & 0.384 \\
    \texttt{Acid\_1996} & \texttt{x1}\,$\to$\,\texttt{x13} & 1 & 1 & 2 & 1 & 1 & \textsc{unr} & \textsc{unr} & \textsc{unr} & \textsc{unr} & 0.13 (1) & 0.126 \\
    \texttt{Didelez\_2010} & \texttt{Age}\,$\to$\,\texttt{HRT} & 3 & 1 & 4 & 1 & 1 & 1 & 1 & 1 & 1 & 3.45 (1) & 3.453 \\
    \texttt{Didelez\_2010} & \texttt{Age}\,$\to$\,\texttt{Occ} & 3 & 1 & 4 & 1 & 1 & 1 & 1 & 1 & 1 & 1.00 (1) & 1.000 \\
    \texttt{Didelez\_2010} & \texttt{Age}\,$\to$\,\texttt{S} & 3 & 1 & 4 & 1 & 1 & 1 & 1 & 1 & 1 & 1.22 (1) & 1.223 \\
    \texttt{Didelez\_2010} & \texttt{Age}\,$\to$\,\texttt{Smo} & 3 & 1 & 4 & 1 & 1 & 1 & 1 & 1 & 1 & 1.00 (1) & 1.000 \\
    \texttt{Didelez\_2010} & \texttt{Age}\,$\to$\,\texttt{TCI} & 3 & 1 & 4 & 1 & 1 & 1 & 1 & 1 & 1 & 1.47 (1) & 1.473 \\
    \texttt{Kampen\_2014} & \texttt{AFF}\,$\to$\,\texttt{AIS} & 10 & 1 & 13 & 1 & 1 & 2 & 5 & 8 & 12 & 1.00 (12) & 1.000 \\
    \texttt{Kampen\_2014} & \texttt{AFF}\,$\to$\,\texttt{CDR} & 10 & 1 & 13 & 1 & 2 & 5 & 7 & 9 & 12 & 1.00 (12) & 1.000 \\
    \texttt{Kampen\_2014} & \texttt{AFF}\,$\to$\,\texttt{FTW} & 10 & 1 & 13 & 1 & 1 & 1 & 2 & 2$^{*}$ & 4$^{*}$ & 1.02 (8) & 1.619 \\
    \texttt{Kampen\_2014} & \texttt{AFF}\,$\to$\,\texttt{SAN} & 10 & 1 & 13 & 1 & 1 & 1 & 1 & 1 & 1 & 28.34 (7) & 58.153 \\
    \texttt{Polzer\_2012} & \texttt{Caries}\,$\to$\,\texttt{Diabetes} & 5 & 1 & 8 & 1 & 1 & 1 & 2 & 2 & 3 & 1.00 (8) & 1.000 \\
    \texttt{Schipf\_2010} & \texttt{A}\,$\to$\,\texttt{PA} & 6 & 1 & 8 & 1 & 1$^{*}$ & 1$^{*}$ & 2$^{*}$ & \textsc{unr} & \textsc{unr} & 0.56 (5) & 1.000 \\
    \texttt{Schipf\_2010} & \texttt{A}\,$\to$\,\texttt{S} & 6 & 1 & 8 & 1$^{*}$ & 1$^{*}$ & 1$^{*}$ & 3$^{*}$ & \textsc{unr} & \textsc{unr} & 0.53 (5) & 1.000 \\
    \texttt{Schipf\_2010} & \texttt{A}\,$\to$\,\texttt{T2DM} & 6 & 1 & 8 & 1 & 1$^{*}$ & 2$^{*}$ & 3$^{*}$ & 5$^{*}$ & \textsc{unr} & 0.64 (5) & 0.791 \\
    \texttt{Schipf\_2010} & \texttt{A}\,$\to$\,\texttt{TT} & 6 & 1 & 8 & 1 & 1 & 1 & 1 & 1 & 5 & 1.29 (7) & 1.422 \\
    \texttt{Schipf\_2010} & \texttt{A}\,$\to$\,\texttt{U} & 6 & 1 & 8 & 1 & 1 & 3 & 4 & 5 & 7 & 1.00 (7) & 1.000 \\
    \texttt{Sebastiani\_2005} & \texttt{ANXA2.5}\,$\to$\,\texttt{ANXA2.11} & 4 & 1 & 2 & 1 & 1 & 1 & 1 & 1 & 1 & 1.00 (1) & 1.000 \\
    \texttt{Shrier\_2008} & \texttt{Coach}\,$\to$\,\texttt{IntraGameProprioception} & 3 & 1 & 2 & 1 & 1 & 1 & \textsc{unr} & \textsc{unr} & \textsc{unr} & 0.30 (1) & 0.296 \\
    \texttt{Shrier\_2008} & \texttt{Coach}\,$\to$\,\texttt{TeamMotivation} & 3 & 1 & 2 & 1 & 1 & 1 & 1 & 1 & 1 & 1.00 (1) & 1.000 \\
    \texttt{Thoemmes\_2013} & \texttt{e0}\,$\to$\,\texttt{s1} & 1 & 1 & 2 & 1 & 1 & 1 & 1 & 1 & 1 & 1.00 (1) & 1.000 \\
    \texttt{Thoemmes\_2013} & \texttt{e0}\,$\to$\,\texttt{s2} & 1 & 1 & 2 & 1 & 1 & 1 & 1 & 1 & 1 & 1.00 (1) & 1.000 \\
    \texttt{Thoemmes\_2013} & \texttt{e0}\,$\to$\,\texttt{s3} & 1 & 1 & 2 & 1 & 1 & 1 & 1 & 1 & 1 & 1.00 (1) & 1.000 \\
    \texttt{Thoemmes\_2013} & \texttt{e0}\,$\to$\,\texttt{x} & 1 & 1 & 2 & 1 & 1 & 1 & 1 & 1 & 1 & 1.00 (1) & 1.000 \\
    \texttt{Thoemmes\_2013} & \texttt{e0}\,$\to$\,\texttt{y} & 1 & 1 & 2 & 1 & 1 & 1 & 1 & 1 & 1 & 1.00 (1) & 1.000 \\
    \texttt{alarm} & \texttt{ANAPHYLAXIS}\,$\to$\,\texttt{BP} & 1 & 1 & 2 & 1 & 1 & 1 & 1 & 1 & 1 & 1.00 (1) & 1.000 \\
    \texttt{alarm} & \texttt{ANAPHYLAXIS}\,$\to$\,\texttt{HRBP} & 1 & 1 & 2 & 1 & 1 & 1 & 1 & 1 & 1 & 1.00 (1) & 1.000 \\
    \texttt{andes} & \texttt{GIVEN\_1}\,$\to$\,\texttt{SNode\_100} & 10 & 1 & 2 & 1 & 1 & 1 & 1 & 1 & 1 & 1.00 (1) & 1.000 \\
    \texttt{andes} & \texttt{HORIZ53}\,$\to$\,\texttt{SNode\_118} & 10 & 1 & 4 & 1 & 1 & 1 & 1 & 1 & 1 & 1.00 (1) & 1.000 \\
    \texttt{asia} & \texttt{asia}\,$\to$\,\texttt{dysp} & 3 & 1 & 2 & 1 & 1 & 1 & 1 & 1 & 1 & 1.00 (1) & 1.000 \\
    \texttt{asia} & \texttt{asia}\,$\to$\,\texttt{either} & 3 & 1 & 2 & 1 & 1 & 1 & 1 & 1 & 1 & 1.00 (1) & 1.000 \\
    \texttt{asia} & \texttt{asia}\,$\to$\,\texttt{tub} & 3 & 1 & 2 & 1 & 1 & 1 & 1 & 1 & 1 & 1.00 (1) & 1.000 \\
    \texttt{asia} & \texttt{asia}\,$\to$\,\texttt{xray} & 3 & 1 & 2 & 1 & 1 & 1 & 1 & 1 & 1 & 1.00 (1) & 1.000 \\
    \texttt{asia} & \texttt{bronc}\,$\to$\,\texttt{dysp} & 3 & 1 & 2 & 1 & 1 & 1 & 1 & 1 & \textsc{unr} & 0.84 (2) & 1.256 \\
    \texttt{child} & \texttt{CO2}\,$\to$\,\texttt{DuctFlow} & 10 & 1 & 14 & 1 & 1 & 2 & 2 & 3 & 3 & 1.00 (3) & 1.000 \\
    \texttt{hepar2} & \texttt{RHepatitis}\,$\to$\,\texttt{THepatitis} & 5 & 1 & 2 & 1 & 1 & 1 & 1 & 1 & 1 & 1.00 (1) & 1.000 \\
    \texttt{magic-niab} & \texttt{G1217}\,$\to$\,\texttt{FT} & 5 & 1 & 4 & 1 & 1 & 1 & 1 & \textsc{unr} & \textsc{unr} & 0.44 (1) & 0.441 \\
    \texttt{magic-niab} & \texttt{G1217}\,$\to$\,\texttt{YLD} & 5 & 1 & 4 & 1 & 1 & 1 & 1 & 1 & 1 & 1.13 (1) & 1.127 \\
    \texttt{mediator} & \texttt{I}\,$\to$\,\texttt{X} & 4 & 1 & 7 & 1 & 1 & 1 & 2 & 2 & 4 & 1.00 (6) & 1.000 \\
    \texttt{mediator} & \texttt{I}\,$\to$\,\texttt{Y} & 4 & 1 & 7 & 1 & 1 & 1 & 1 & 1 & 1 & 4.57 (4) & 4.967 \\
    \texttt{mediator} & \texttt{I}\,$\to$\,\texttt{Z} & 4 & 1 & 7 & 1 & 1 & 2$^{*}$ & 2$^{*}$ & 3$^{*}$ & \textsc{unr} & 0.75 (4) & 1.000 \\
    \texttt{mediator} & \texttt{X}\,$\to$\,\texttt{Y} & 4 & 1 & 7 & 1 & 1 & 2 & 2 & 2 & 6 & 1.00 (6) & 1.000 \\
    \bottomrule
  \end{tabular}
\end{table}

{\color{revcolor}
\subsection{Scale of the variables}
\label{app:scale}

\begin{proposition}[Scale]
\label{prop:scale}
(a) $\Space$, $d$, $\Gz$ and the set of states at which $Z$ fails are
determined by $(\Chat,\Kset,X,Y,Z)$, so $\rval$ is the same for every law
compatible with $\Chat$, including the law of $(c_iV_i+a_i)_i$ with every
$c_i\neq0$. If $\Chat$ is the output of the PC algorithm with Fisher-$z$ tests,
$\Chat$ and $\rval$ are unchanged by such maps.
(b) Let $\Sigma\succ0$, $C=\mathrm{diag}(c_1,\dots,c_p)$ with every $c_i\neq0$,
and $q=c_Y/c_X$. For every $S\subseteq\mathcal{V}\setminus\{X,Y\}$,
$\beta(S;C\Sigma C)=q\,\beta(S;\Sigma)$. Hence $\theta_Z$ and every $\tau_D$
are multiplied by $q$, and $B$, $\beta^{\uparrow}$ and $\mu$ by $|q|$. If
$\theta_Z\neq0$, then $\reps$ and $\rmu(\varepsilon)$ are unchanged for every
$\varepsilon\ge0$, and the radius at an absolute threshold $\lambda$ on the
rescaled variables equals the radius at $\lambda/|q|$ on the original ones. The
same holds for $\hat\Sigma$ and $\hat\tau$, and for bootstrap replicates
rescaled with one fixed $C$; a bootstrap that standardises each replicate
separately is not covered.
\end{proposition}

\begin{proof}
(a) The definitions of $\Space$, $d$ and $\Gz$ use only $\Chat$ and $\Kset$,
and validity of $Z$ in a state is a graphical criterion, so no law enters
$\rval$. Under $V_i\mapsto c_iV_i+a_i$ every population or sample partial
correlation is unchanged up to sign, and the Fisher-$z$ statistic depends on
its absolute value and on the sample size, so every test, and hence the output
of PC, is unchanged.
(b) For $A=\{X\}\cup S$ the regression coefficients of $Y$ on $A$ are
$b=\Sigma_{AA}^{-1}\Sigma_{AY}$. Rescaling gives $C_A\Sigma_{AA}C_A$ and
$c_YC_A\Sigma_{AY}$, so $b'=c_YC_A^{-1}b$, whose entry on $X$ is $q\,b_X$.
Parent sets and descendant relations are graphical, and
$Y\notin\Pa_D(X)$ whenever $Y\in\De_D(X)$ by acyclicity, so $\tau'_D=q\,\tau_D$,
including the case $\tau_D=0$, and the same for $\hat\tau$. Then
$T'(G)=q\,T(G)$, $B'(G)=|q|\,B(G)$, and $\beta^{\uparrow}$ and $\mu$, a
maximum and a mean of $B$ over sets of states that do not depend on the law,
scale by $|q|$. The relative condition $B'(G)>\varepsilon|\theta'_Z|$ is
$B(G)>\varepsilon|\theta_Z|$, and $B'(G)>\lambda$ is $B(G)>\lambda/|q|$; as
$d$ is unchanged, so are the radii. A bootstrap replicate rescaled with $C$ has
covariance $C\hat\Sigma^{(b)}C$, and the argument applies to each replicate.
\end{proof}
In floating point the implementation declines relative units when
$|\theta_Z|<10^{-12}$, an absolute cutoff that a rescaling can cross.

\myparagraph{Standardised generators.} We repeated the mean-bias profiles of
\Cref{tab:rmufull} over ten coefficient draws for each of the $49$ queries. \rev{The original generator draws each edge coefficient with a magnitude uniform on $[0.3, 1.5]$ and a random sign, and each noise variance uniform on $[0.5, 1.5]$.}
Standardising the generated variables, which \Cref{prop:scale} covers, left
every relative mean-bias profile, every relative ceiling and every $\rmu$
identical on all $490$ query and draw pairs. Standardising inside the generator \citep{ormaniec2025standardizing}
changes the law itself and is not covered by \Cref{prop:scale}, although
$\rval$, which uses no law, is unchanged. Under it and under a third generator
\citep{herman2025unitless}, both with var-sortability \citep{reisach2021varsortability} $0.50$
against $0.91$ for the original coefficients, the number of distinct $\rmu$
signatures has median $22.5$ or $23$ over the ten draws, as under the original
generator ($22$ for the draw of \Cref{tab:rmufull}), while $57$ to $73\%$ of
queries keep the same signature under internal standardisation as under the original coefficients of
the same draw.
}

\subsection{Beyond the linear-Gaussian model}
\label{app:gformula}

The validity radius $\rval$ is graphical and model-free: it is defined by the
validity of $Z$ and holds for any observational law compatible with $\Chat$. The
effect-scale results use \Cref{as:lg} in one place. We define both $\theta_Z$
and each $\tau_D$ as population least-squares coefficients, and linearity makes
such a coefficient equal to the causal effect when one adjusts for a valid set.
In a general structural causal model, a valid adjustment set identifies the
effect through the $g$-formula, which is a regression coefficient only when the
outcome regression is linear in $X$ with no $X$--$Z$ interaction.
Nonsingularity of $\Sigma$ makes the coefficient unique. Redefining $\tau_D$ and
$\theta_Z$ as $g$-formula contrasts adjusting for $\Pa_D(X)$ and $Z$ carries
\Cref{thm:cert} and \Cref{lem:mono} to any structural causal model with
positivity, because their order-theoretic content uses only that $B(G)$ is a
maximum over a set indexed by $\Ext{G}$ and that $\Ext{\cdot}$ grows as
knowledge is withdrawn. The estimand then becomes a $g$-formula contrast, and
each $\tau_D$ is computed by a nonparametric regression in place of the
$2^{\deg(X)}$ linear solves of the linear-Gaussian case.

\section{The worked example in full}
\label{app:example}

\Cref{tab:shells} gives the shell-by-shell profile of the running example under
the knowledge state of \Cref{sec:distance}. Its bias column is a sampled mean
over drawn linear-Gaussian coefficients. The exact worst case, shown in
\Cref{fig:staircase} and \Cref{tab:worstcase}, is flat for $d < \rval$
and then steps directly to the ceiling. The gradual rise of the mean past
shell $3$ therefore reflects the growing fraction of states in each shell at
which $Z$ is invalid. Over the $900$ instances of \Cref{sec:epsilon-eval},
the worst-case staircase is a step in $84.1\%$ of instances and a ramp in
$15.1\%$.

\myparagraph{\rev{Retraction and join on the example.}} \rev{\Cref{fig:example}c draws these moves. $\Gz$ orients all five undirected edges of $\Chat$, so each neighbour of $\Gz$ withdraws one closure orientation. A withdrawal gives a knowledge state only when Meek's rules, applied to the remaining orientations, do not re-derive it. Of the five, only $\texttt{Smoke}\to\texttt{BMI}$ and $\texttt{Statin}\to\texttt{CRP}$ pass this test. Withdrawing $\texttt{BMI}\to\texttt{Chol}$, for instance, leaves $\texttt{Smoke}\to\texttt{BMI}$ with \texttt{Smoke} and \texttt{Chol} non-adjacent, and rule R1 orients the edge again. The first shell therefore holds two states (\Cref{tab:shells}). Their join (\Cref{lem:join}) keeps the three orientations they share, $\texttt{BMI}\to\texttt{Chol}$, $\texttt{Chol}\to\texttt{CRP}$ and $\texttt{Chol}\to\texttt{Statin}$, which form a closed set, so it withdraws both and lies in the second shell. $Z$ stays valid in every state of the first two shells. The one failing state of the third shell keeps only $\texttt{Chol}\to\texttt{CRP}$ and $\texttt{Statin}\to\texttt{CRP}$: it withdraws $\texttt{BMI}\to\texttt{Chol}$, $\texttt{Smoke}\to\texttt{BMI}$ and $\texttt{Chol}\to\texttt{Statin}$, so $\rval=3$.}

\begin{table}[h]
  \centering
  \caption{Shell profile of the running example: number of states at each
  distance from $\Gz$, how many invalidate $Z = \{\texttt{Age},
  \texttt{Smoke}\}$, and the sampled mean absolute bias of the $Z$-adjusted
  estimator there; \Cref{fig:staircase} gives the exact worst-case staircase
  for the same instance. On shells $0$ to $2$ the bias is zero by
  \Cref{thm:zero}, and the computed means are below $10^{-15}$. The mean
  absolute total effect across the space is
  $1.15$ and the asymptotic standard error at $n = 1000$ is $0.024$.}
  \label{tab:shells}
  \begin{tabular}{rrrr}
    \toprule
    shell & states & $Z$ invalid & mean abs.\ bias \\
    \midrule
    0 & 1 & 0 & 0 \\
    1 & 2 & 0 & 0 \\
    2 & 4 & 0 & 0 \\
    \textbf{3} & \textbf{5} & \textbf{1} & \textbf{0.033} \\
    4 & 8 & 3 & 0.077 \\
    5 & 8 & 4 & 0.127 \\
    6 & 8 & 5 & 0.214 \\
    7 & 4 & 3 & 0.314 \\
    8 & 5 & 4 & 0.466 \\
    9 & 2 & 2 & 0.551 \\
    10 & 1 & 1 & 0.619 \\
    \bottomrule
  \end{tabular}
\end{table}

\begin{table}[h]
  \centering
  \caption{The same shells, with the exact worst-case bias
  $\beta^{\uparrow}(d)$ at one fixed coefficient draw, replacing the
  sampled mean of \Cref{tab:shells}. The reported estimate is
  $\theta_Z = 0.3262$ and here coincides with the effect in the
  data-generating DAG, so the realised error is zero. The worst case is flat
  for $d < \rval = 3$ and then steps to $B(\Chat)$, the largest bias any
  perturbation can produce. Since $\beta^{\uparrow}$ maximises over the whole
  ball and $d(\Gz,\Chat)=|\Kset_{\Gz}|=5$, it equals $B(\Chat)$ at every
  $d\ge5$; shells past $5$ add no information. Radii computed over the
  retraction up-set agree with a search over the whole space.}
  \label{tab:worstcase}
  \begin{tabular}{rrrrr}
    \toprule
    shell & states & $Z$ invalid & worst-case bias & relative \\
    \midrule
    0 & 1 & 0 & $0.0000$ & $0.0\%$ \\
    1 & 2 & 0 & $0.0000$ & $0.0\%$ \\
    2 & 4 & 0 & $0.0000$ & $0.0\%$ \\
    \textbf{3} & \textbf{5} & \textbf{1} & $\mathbf{0.1629}$ & $\mathbf{49.9\%}$ \\
    4 & 8 & 3 & $0.1629$ & $49.9\%$ \\
    5 & 8 & 4 & $0.1629$ & $49.9\%$ \\
    6 & 8 & 5 & $0.1629$ & $49.9\%$ \\
    7 & 4 & 3 & $0.1629$ & $49.9\%$ \\
    8 & 5 & 4 & $0.1629$ & $49.9\%$ \\
    9 & 2 & 2 & $0.1629$ & $49.9\%$ \\
    10 & 1 & 1 & $0.1629$ & $49.9\%$ \\
    \bottomrule
  \end{tabular}
\end{table}

The two tables share the states and $Z$-invalid columns and differ in the
last. What rises shell by shell in \Cref{tab:shells} is the proportion of
states at which $Z$ is invalid, while at this draw the worst case is reached at $\rval$ and
grows no further. The shape also
depends on the coefficients. Over $400$ further coefficient draws the worst
case is flat past $\rval$ on $221$ and rises once more on $179$, with a median
relative rise of zero. At $\varepsilon = 50\%$ the threshold is never reached
on $334$ of the $400$ draws, which is the ceiling of \Cref{sec:epsilon} on a
single graph.

\myparagraph{Three knowledge states, compared.} Alongside the state used in the
main text, in which the analyst asserts $\texttt{Statin}\to\texttt{CRP}$
(statins lower CRP), we computed two others on the same CPDAG. The illustrative
data-generating DAG is built to reverse that edge, so the assertion, clinically
plausible and consistent with the data, is the wrong one in this example. A
mild state declines to say whether inflammation precedes treatment. A compound
state holds the reversed assertion and also omits a claim that agrees with the
data-generating DAG. The mild state and the main-text state both have
$\rval = 3$, and the compound state has $\rval = 2$: a wrong assertion
combined with a gap brings the first invalidating state one shell closer, and
the radius registers the difference.

\myparagraph{Against a naive count.} A simpler distance is the Hamming distance
on the knowledge set, which counts the assertions that differ. The two
correlate with Spearman coefficient $0.73$ to $0.77$ across the three states,
and about $29\%$ of elements differ by two or more. The difference is
systematic. The naive count understates how far a state is, because one
assertion edit can cascade through Meek's rules into several covering steps. One
element of this space sits eight covering steps from $\Gz$ and only four
assertion edits away, because those four edits reverse the orientation of the
entire confounder block.

\myparagraph{Calibration.} Because every DAG of the class is known here, each
element of the space can be treated in turn as a hypothetical data-generating
state. Of the states lying outside the certified radius, a fraction of $0.43$
to $0.47$ across the three knowledge states still admit $Z$. The certificate
is therefore conservative: a state outside the radius is one where validity is
no longer certified, which is weaker than a prediction that $Z$ is invalid
there.

\myparagraph{Other valid sets.} Computing the radius for every valid adjustment
set of $\Gz$, rather than only the optimal one, gives a flat profile: all
twenty-eight valid sets have $\rval = 3$, and the optimal set is the most
efficient in causal linear models under least-squares adjustment
\citep{henckel2022optimal} and as robust as every alternative. \rev{This is not
specific to the instance: every set valid in $\Gz$ is invalid in exactly the
same knowledge states (\Cref{prop:sameradius}), so all valid sets share one
radius and the choice among them rests on efficiency alone.}

\clearpage
\section{Experimental protocol}
\label{app:protocol}

\Cref{tab:protocol} lists the settings of both experiments stage by stage.
Rows that span both columns are shared by the two settings, which differ only in
where the structure and the claims come from and in the unit of the
bootstrap.

\par\medskip\noindent\begin{minipage}{\linewidth}
  \centering
  \footnotesize
  \setlength{\tabcolsep}{4pt}
  \renewcommand{\arraystretch}{1.15}
  \captionof{table}{Experimental protocol of \Cref{sec:synthetic,sec:real}. The
  data-generating graph sets up only the CPDAG, the corruption and the oracle baselines; the
  radius uses the analyst's inputs alone.}
  \label{tab:protocol}
  \begin{tabular}{@{}p{\dimexpr0.16\linewidth-2\tabcolsep\relax}
                  p{\dimexpr0.42\linewidth-2\tabcolsep\relax}
                  p{\dimexpr0.42\linewidth-2\tabcolsep\relax}@{}}
    \toprule
    stage & synthetic structure (\Cref{sec:synthetic}) & published networks (\Cref{sec:real}) \\
    \midrule
    structure
      & Generated DAGs; undirected-component size $\{6,8,10,12\}$, crossed with
        the minimum, median and maximum achievable separation between treatment
        and adjustment set
      & $33$ published networks, Bayesian networks and DAGs from applied
        studies; chain components of at most $20$ nodes, so answers exist on
        $32$ networks, of which $27$ enter the per-query records and $24$ the
        survival ranking (\Cref{app:datasheet}) \\
    \addlinespace
    CPDAG $\Chat$
      & \multicolumn{2}{p{\dimexpr0.84\linewidth-2\tabcolsep\relax}}{%
        The CPDAG of the data-generating graph, so that the skeleton and the
        v-structures are correct, as the theory assumes} \\
    \addlinespace
    claims $\Kset$
      & Flipped knowledge: coverage $\{0.5,1.0\}$ $\times$ base wrongness
        $\{0,0.10,0.25\}$. Tiered knowledge: an ordering with $\{2,3,4\}$ tiers.
        $40$ instances per cell where the generator admits them ($2{,}730$ flip,
        $1{,}374$ tiered)
      & A causal order per component from six language models at temperature
        zero under ten conditions, two with scrambled names
        (\Cref{tab:conditions}), read as an orientation or a decline for each of
        $369$ undirected pairs; Qwen2.5 7B is the primary model, with a random
        and an empty state as controls \\
    \addlinespace
    analyst's state
      & \multicolumn{2}{p{\dimexpr0.84\linewidth-2\tabcolsep\relax}}{%
        $\Gz=\Meek{\Chat}{\Kset}$; for a query $(X,Y)$ the adjustment set
        $Z=\Ostar(\Gz)$ is committed at $\Gz$ and held fixed under corruption} \\
    \addlinespace
    radius
      & \multicolumn{2}{p{\dimexpr0.84\linewidth-2\tabcolsep\relax}}{%
        $\rval$, the fewest elementary revisions of the closure orientations from $\Gz$ to a
        consistent state in which $Z$ is invalid, computed from $\Chat$,
        $\Kset$, $X$, $Y$ and $Z$ alone, without sampling; its exact value
        comes with a certificate naming an orientation set whose retraction
        breaks $Z$} \\
    \addlinespace
    corruption
      & \multicolumn{2}{p{\dimexpr0.84\linewidth-2\tabcolsep\relax}}{%
        $\Kset$ corrupted at a grid of intensities with $1{,}000$ draws per grid
        point, by flips (claims reversed independently and uniformly at random)
        or by tiered errors (variables misplaced within the ordering); each draw
        is re-closed under Meek's rules, which flag contradictory draws and
        set them aside} \\
    \addlinespace
    outcome
      & \multicolumn{2}{p{\dimexpr0.84\linewidth-2\tabcolsep\relax}}{%
        Whether $Z$ remains a valid adjustment set, scored in each corrupted
        and re-closed state, the data-generating graph setting up only the
        CPDAG and the corruption; the surviving
        fraction, averaged over a ten-point intensity grid, is the survival AUC of the
        instance} \\
    \addlinespace
    predictors
      & \multicolumn{2}{p{\dimexpr0.84\linewidth-2\tabcolsep\relax}}{%
        $\rval$ against the analyst's counts $|\Kset|$ and $\kgz=|\Kset_{\Gz}|$,
        and against two oracle quantities no analyst can compute: the SHD from
        $\Gz$ to the data-generating graph and, on published networks, the claim
        accuracy $\kacc$; each is evaluated at the uncorrupted state} \\
    \addlinespace
    statistic
      & \multicolumn{2}{p{\dimexpr0.84\linewidth-2\tabcolsep\relax}}{%
        Kendall's $\taub$ between predictor and survival AUC; head-to-head
        comparisons by a paired bootstrap of the difference in $\taub$ on the
        same units} \\
    \addlinespace
    scale
      & $4{,}104$ instances and $32.8$M corruption draws, of which $15.1$M
        tiered; bootstrap clustered by instance
      & \rev{$543$ pairs admitted by the screen on $25$ networks (\Cref{tab:real-pooled});} \rev{$2{,}516$ scored units, including the $94$ valid empty sets}
        over the eight real-name conditions on $24$ networks; bootstrap
        clustered by network; \rev{release frame: $528$ queries per condition on $27$ networks (\Cref{app:datasheet})} \\
    \bottomrule
  \end{tabular}
\end{minipage}
\medskip

\section{Additional experimental detail}
\label{app:experiments}

\begin{figure}[h]
  \centering
  \includegraphics[width=0.7\textwidth]{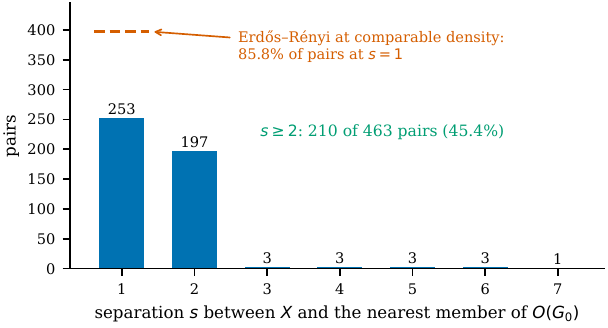}
  \caption{Separation $s$ between the treatment $X$ and the nearest member of
  the adjustment set, inside the undirected component of $X$, over the $463$
  treatment--outcome pairs of the published networks where $s$ is defined.
  Separation of at least $2$ occurs in $45.4\%$ of these pairs, against $14.2\%$
  in Erd\H{o}s--R\'enyi ensembles at comparable density (dashed marker).}
  \label{fig:separation}
\end{figure}

\myparagraph{Synthetic design.} The synthetic track crosses
component size $\{6,8,10,12\}$ with the minimum, median and maximum achievable
separation between treatment and adjustment set, and, for flipped knowledge, coverage
$\{0.5,1.0\}$ and base wrongness $\{0,0.10,0.25\}$; tiered knowledge uses
$\{2,3,4\}$ tiers. There are $40$ instances per cell where the generator admits
them ($2{,}730$ flip and $1{,}374$ tiered), and $1{,}000$ draws per grid point:
$17.68$M flip and $15.11$M tiered draws. Meek closure flags $84.4\%$ of flip
draws and $59.4\%$ of tiered draws as contradictory, so an analyst sees these
errors at once, as contradictions to resolve (our elicitation pipeline resolves them
by dropping the least confident orientations). Independent reversals of a closed claim set
collide with consistency more often than block-correlated relocations do. The
radius is aimed at the errors closure cannot see: those that keep the knowledge
consistent and still break $Z$.

\myparagraph{Paired comparisons on synthetic structure.} \Cref{tab:synth-paired}
reports the paired bootstrap difference in $\taub$ between $\rval$ and five
baselines. The count $\kgz$ coincides with $|\Kset|$ at full coverage, and
where the two differ, $\rval$ leads $\kgz$ by $+0.19$ to $+0.73$. The
single-claim fragility $\phione$ (\Cref{sec:rclaim}) rises with fragility, the
opposite sense of a radius, so it enters as $-\phione$; on that corrected sign
$\rval$ leads in six of nine strata, ties in two, and trails at half coverage
with $25\%$ base wrongness ($-0.37$), the stratum where $\rval$ itself does not
rank survival. Against the claim radius $\rclaim$ (\Cref{sec:rclaim}), on the
rows where $\rclaim$ is not censored, $\rval$ coincides with it on flips except
at half coverage with $25\%$ base wrongness, where the two tie, and leads on
tiered knowledge at three and four tiers;
$\rclaim$ is constant at two tiers, so the comparison is undefined there.
Separation between treatment and adjustment set is the generator's own design
variable, so it is a strong baseline here by construction: published networks
reach large separations far more often than random graphs do
(\Cref{fig:separation}), which is why the generator targets separation
directly, and on this generator separation ranks survival about as well as
the radius, ahead of it at three and four tiers (daggers in the table) and
behind it elsewhere. The radius differs from separation on $56\%$ of the
$4{,}104$ instances. Holding the generator's separation cell exactly fixed --
so only instances where $\rval$ itself still varies contribute -- the radius
still ranks survival, at $\taub=0.49$ $[0.40, 0.56]$ on tiered knowledge
($320$ instances) and $0.38$ $[0.31, 0.43]$ under flips ($1{,}132$ instances),
so its ranking is not solely an artefact of the design; within these same
cells the counts, SHD and $-\phione$ are not distinguishable from zero, except
$-\phione$ on flips ($\taub=0.18$).

\myparagraph{Which predictor wins where they disagree.} Instance-level paired $\taub$ on the
$2{,}287$ instances where $\rval\ne$ separation gives no single winner: separation leads in some
design cells, $\rval$ in others. The pair-level test is cleaner and avoids that composition
effect: over every pair of instances whose $\rval$-order and separation-order strictly disagree,
survival sides with $\rval$ on $85\%$ of such pairs at half coverage with no base wrongness and
$82\%$ at two tiers, but with separation on $64\%$ at half coverage with $25\%$ base wrongness,
$62\%$ at full coverage with $25\%$ base wrongness, $69\%$ at three tiers and $88\%$ at four
tiers; other cells are near even.
Conditioning the other way -- holding $\rval$ fixed within a design cell -- separation orders
survival only weakly, $\taub=0.12$ $[0.05,0.23]$ under flips and $0.04$ $[-0.12,0.20]$ on tiered
knowledge (the latter over just $141$ instances where separation still varies at fixed $\rval$),
against $0.38$ and $0.49$ the other way round (above): the radius carries information about
survival that separation does not, and the reverse holds far less, or not at all in the tiered
arm.

\myparagraph{Robustness and accuracy come apart.} SHD measures how wrong the knowledge
is; $\rval$ measures how much can go wrong before $Z$ breaks. With full coverage and zero
base wrongness $\Gz$ is the data-generating DAG, so SHD is zero on all $480$ flip instances, yet
$\rval$ still ranks survival, ahead of the claim count by $+0.564$ $[0.461, 0.668]$
(App.~\Cref{tab:synth-paired}).
SHD enters with its raw sign, higher meaning less accurate knowledge. Survival
measures persistence of the adjustment guarantee, not correctness, so accuracy
need not predict it in either direction, and its $\taub$ is positive in some strata
and negative in others. The comparison with $\rval$ does not hinge on this choice:
$\taub(\rval)-|\taub(\mathrm{SHD})|$ is positive in every stratum where SHD varies
except flips at half coverage with $25\%$ base wrongness, the stratum where
$\rval$ itself does not rank survival, and on the published networks $\rval$'s
lead only grows if SHD is negated.

\begin{table}[h]
  \centering
  \small
  \caption{Synthetic structure: paired bootstrap difference in $\taub$,
  $\rval$ minus each baseline, instance-clustered, $10{,}000$ resamples,
  $N=1{,}000$ draws per grid point. cov is knowledge coverage and
  bw base wrongness; flip and tiered corruption use different intensity
  axes and are not compared row to row. $-\phione$ is the fragility
  $\phione$ with its sign corrected (\Cref{sec:rclaim}); $\rclaim$ is compared on the rows
  where its search is not censored; ``id.'' marks an exact identity between $\rval$ and the baseline on the matched rows;
  ``const.'' marks a baseline constant on the stratum, leaving the
  difference undefined. Bold: interval excludes zero in favour of $\rval$;
  \textdagger: interval excludes zero against $\rval$. SHD enters with its raw
  sign; \ddag: the one lead that depends on it, since against $-$SHD the point
  difference is about $-0.20$ (see text). In the flip stratum
  with cov 1.0 and bw 0.00, $\Gz$ is the data-generating graph, so SHD is
  constant. At two tiers exactly one claim breaks $Z$ on every instance, so
  $\phione=1/|\Kset|$ and $-\phione$ orders instances as $|\Kset|$ does; the two
  differences there are therefore identical.}
  \label{tab:synth-paired}
  \resizebox{\textwidth}{!}{%
  \begin{tabular}{lrcccccc}
    \toprule
    stratum & $n$ & $\taub(\rval)$ & $\Delta$ vs.\ sep. & $\Delta$ vs.\ $-\phione$ & $\Delta$ vs.\ $\rclaim$ & $\Delta$ vs.\ $|\Kset|$ & $\Delta$ vs.\ SHD \\
    \midrule
    flip, cov 0.5, bw 0.00 & 480 & 0.614 & \textbf{0.153 [0.118, 0.190]} & \textbf{0.235 [0.197, 0.275]} & 0 (id.) & \textbf{0.355 [0.245, 0.465]} & \textbf{0.384 [0.302, 0.466]} \\
    flip, cov 0.5, bw 0.10 & 480 & 0.328 & \textbf{0.083 [0.040, 0.128]} & $-$0.017 [$-$0.077, 0.040] & 0 (id.) & \textbf{0.385 [0.278, 0.489]} & \textbf{0.338 [0.244, 0.434]} \\
    flip, cov 0.5, bw 0.25 & 476 & $-$0.027 & $-$0.032 [$-$0.097, 0.032] & \textdagger$-$0.369 [$-$0.444, $-$0.296] & $-$0.030 [$-$0.072, 0.011] & \textbf{0.239 [0.145, 0.336]} & 0.142$^{\ddagger}$ [0.060, 0.225] \\
    flip, cov 1.0, bw 0.00 & 480 & 0.469 & 0 (id.) & \textbf{0.107 [0.078, 0.137]} & 0 (id.) & \textbf{0.564 [0.461, 0.668]} & const. \\
    flip, cov 1.0, bw 0.10 & 480 & 0.418 & $-$0.000 [$-$0.019, 0.018] & \textbf{0.114 [0.055, 0.174]} & 0 (id.) & \textbf{0.527 [0.430, 0.622]} & \textbf{0.594 [0.496, 0.690]} \\
    flip, cov 1.0, bw 0.25 & 334 & 0.280 & $-$0.033 [$-$0.085, 0.018] & $-$0.020 [$-$0.096, 0.060] & 0 (id.) & \textbf{0.392 [0.269, 0.512]} & \textbf{0.381 [0.255, 0.508]} \\
    tiered, 2 tiers & 414 & 0.819 & \textbf{0.085 [0.056, 0.115]} & \textbf{1.387 [1.340, 1.431]} & const. & \textbf{1.387 [1.340, 1.431]} & \textbf{0.543 [0.483, 0.604]} \\
    tiered, 3 tiers & 480 & 0.807 & \textdagger$-$0.013 [$-$0.025, $-$0.002] & \textbf{0.274 [0.239, 0.309]} & \textbf{0.148 [0.124, 0.173]} & \textbf{1.263 [1.196, 1.327]} & \textbf{0.727 [0.664, 0.790]} \\
    tiered, 4 tiers & 480 & 0.748 & \textdagger$-$0.031 [$-$0.044, $-$0.019] & \textbf{0.132 [0.104, 0.161]} & \textbf{0.034 [0.012, 0.058]} & \textbf{1.178 [1.109, 1.245]} & \textbf{0.613 [0.542, 0.684]} \\
    \bottomrule
  \end{tabular}}
\end{table}

\myparagraph{Real structure: selection and balance.} A unit is
scorable when its optimal adjustment set is defined, its consistent extensions
can be enumerated and its knowledge is nonempty. Units are otherwise excluded
because the optimal set is undefined, because there are too many consistent
extensions to enumerate (a frozen eligibility rule of the experimental
pipeline, which read the optimal set off by enumerating extensions; the radius
and the adjustment criterion need no enumeration), or because $|\Kset|=0$. On
the eight real-name conditions, $1{,}144$ units were excluded as having an
undefined optimal set: $898$ \rev{are not amenable to adjustment in $\Gz$, so no adjustment set is valid there}, $152$ have an empty optimal
set that is not valid in $\Gz$, and $94$ have a valid empty optimal set. These
$94$ were excluded by an error in the scoring pipeline, which treated an empty
set as undefined; the exclusion was not planned, and it was identified after the
main analyses. \rev{All results reported here include them ($2{,}516$ pooled units); they all have
$\rval=1$ and are scored with the same protocol. Their inclusion leaves the
pooled and within-state $\taub(\rval)$ unchanged to within $0.01$.} Because entry
into the scorable sample correlates with $|\Kset|$, which could by itself favour
size-based predictors, \Cref{tab:balanced-full} restricts to units scorable in
at least a given number of the eight conditions. The interval of $\rval$
excludes zero at every level, and among the predictors of
\Cref{tab:balanced-full} $\rval$ is the only one for which it does so at $8/8$
and at $\ge7/8$; separation, defined on \rev{$152$} of the \rev{$304$} balanced units ($3$
networks), is \rev{$+0.05$ $[-0.07, 0.25]$} there. Pooled over the scorable units (\rev{$2{,}516$}
units, $24$ networks), $\rval$ also outranks SHD to the data-generating graph,
by \rev{$+0.30$ $[0.06, 0.49]$} in a paired network-cluster bootstrap with
$10{,}000$ resamples. Paired against the counts,
the pooled lead is not
significant (\rev{$+0.14$ $[-0.06, 0.32]$} over $\kgz$, \rev{$+0.16$ $[-0.07, 0.35]$} over
$|\Kset|$), and it is still not significant on the balanced $8/8$ panel
\rev{($304$ units; $+0.04$ $[-0.12, 0.53]$, $+0.08$ $[-0.13, 0.59]$)}; a single predictor's
interval excluding zero while another's does not is not itself a test that
the two differ. Separation is defined on \rev{$1{,}483$} of the \rev{$2{,}516$} pooled
units; there $\rval$ leads it by \rev{$+0.09$ $[-0.16, 0.36]$}, not significant.
Inside a single knowledge state, where $|\Kset|$ and $\kgz$ are constant, the
comparison with knowledge size is the within-state result of
\Cref{tab:real-pooled}, detailed in \Cref{app:elicited}; on the subset of
those units where separation is also defined (\rev{$1{,}307$} units, \rev{$80$} states),
$\rval$ leads separation by \rev{$+0.23$ $[0.07, 0.98]$} ($15$ network clusters, hence the
wide upper bound), and the two agree on
\rev{$57\%$} of the units.

\begin{table}[h]
  \centering
  \small
  \caption{Balanced subsets: $\taub$ [95\% CI] for each predictor, restricting
  to units scorable in at least the stated fraction of the eight real-name
  conditions. Bold marks CIs that exclude zero.}
  \label{tab:balanced-full}
  \resizebox{\textwidth}{!}{%
  \begin{tabular}{lcccc}
    \toprule
    level & $\rval$ & $\kgz$ & $|\Kset|$ & SHD \\
    \midrule
    8/8 (\rev{38} queries, \rev{304} units, 7 networks) & \textbf{\rev{+0.397 [0.141, 0.621]}} & \rev{+0.356 [$-$0.032, 0.526]} & \rev{+0.316 [$-$0.094, 0.453]} & \rev{+0.211 [$-$0.169, 0.456]} \\
    $\geq$7/8 (\rev{906} units, 16 networks) & \textbf{\rev{+0.278 [0.083, 0.487]}} & \rev{+0.211 [$-$0.065, 0.515]} & \rev{+0.198 [$-$0.058, 0.511]} & \rev{+0.017 [$-$0.237, 0.230]} \\
    $\geq$6/8 (\rev{214} queries, \rev{1{,}446} units, 20 networks) & \textbf{\rev{+0.250 [0.067, 0.479]}} & \textbf{\rev{+0.240 [0.030, 0.453]}} & \textbf{\rev{+0.205 [0.007, 0.419]}} & \rev{+0.007 [$-$0.179, 0.202]} \\
    pooled (\rev{2{,}516} units, 24 networks) & \textbf{\rev{+0.324 [0.130, 0.488]}} & \textbf{\rev{+0.186 [0.044, 0.311]}} & \textbf{\rev{+0.161 [0.041, 0.309]}} & \rev{+0.026 [$-$0.104, 0.179]} \\
    \bottomrule
  \end{tabular}}
\end{table}

\myparagraph{Query-specificity.} $|\Kset|$ and $\kgz$ are properties of the whole
knowledge state: they assign the same score to every query answered against it.
$\rval$ is a property of the query \rev{$(X,Y)$ and the knowledge state, the same
for every set valid in $\Gz$ (\Cref{prop:sameradius})}. Two knowledge states with the same
$|\Kset|$ can leave one \rev{query} one retraction from failure and another
deep inside a Meek-closed cascade, and a cardinality count cannot tell them apart.

\myparagraph{Units of the corruption axis.} The radius counts covering steps
while the corruption process counts claims, so the two axes are not the same.
On a small-component subsample where exact hop distances could be computed by
enumeration, one corrupted claim corresponds to about $2.9$ covering steps
(s.d.\ $1.01$), converging to twice the claim depth at depth five and
beyond. The sign of every reported association agrees on both axes.

\myparagraph{Contradictory draws.} Meek closure flags a contradictory draw at
once, and such draws are set aside from $\aucfrac$ (\Cref{sec:protocol}), since
$\rval$ is defined on consistent states. $\aucfrac$ is the arithmetic mean of
survival over a fixed ten-point grid of fractions $0.1,\dots,1.0$ of the
instance's own $|\Kset|$, not a numerical integral. On the raw grid, a point is
undefined when every draw at its target depth is contradictory. For the mean,
each point takes survival at the nearest depth on the whole curve with a defined
value, ties broken toward the smaller depth, so the filled grid is complete
whenever any depth is defined. Undefined raw grid points concentrate at high
intensity: every tiered instance and $69\%$ of flip instances have at least one. Recomputing
$\aucfrac$ on each stratum's common support -- the depths defined for every
instance in it, $2{,}000$ resamples -- leaves every conclusion unchanged,
including separation's lead on three and four tiers ($-0.02$ $[-0.03,-0.01]$,
$-0.04$ $[-0.06,-0.03]$).

\myparagraph{Unchanged corruptions.}\phantomsection\label{app:unchanged} A draw can be consistent yet leave the
closure unchanged. Let $p_0$ be the probability a consistent draw changes no
closure orientation: under flips $p_0=0$ at every intensity, since an
independent reversal always touches the closure; under tiered corruption
$p_0$ falls from $0.86$ to $0.11$ to $0.02$ over the first three intensities
and is negligible beyond; over all intensities it is $0.42$, $0.53$ and $0.61$ at
two, three and four tiers. Rebuilding each instance's $\aucfrac$ from the draws
that do change the closure state separates the two sources of survival. Under
flips nothing changes ($p_0=0$), and $\taub(\rval,\aucfrac)$ is $0.39$ pooled
either way. Under tiered corruption the pooled value falls from $0.78$ to $0.54$
$[0.51, 0.57]$, and the fall comes from one stratum: at three and four tiers the
changed-draw ranking is $0.76$ $[0.73, 0.78]$ and $0.75$ $[0.73, 0.77]$, against
$0.81$ and $0.75$ on all draws, but at two tiers it is $-0.03$ $[-0.08, 0.03]$,
against $0.82$. At two tiers, therefore, the radius ranks how often a tier
relocation leaves the analyst's closure untouched, not how the committed set fares
once the state has changed; at three and four tiers the ranking survives the
conditioning (instance bootstrap, $2{,}000$ resamples).

\subsection{Queries drawn without targeting separation}
\label{app:unconfounded}

\myparagraph{Generator.} The synthetic tracks above draw separation from $\{$minimum, median,
maximum achievable$\}$ before the query is fixed, so every radius level is populated by
construction. This sweep instead grows the component exactly as before but without a
preallocated spine to a chosen treatment: every other component vertex is tested, after the
graph exists, against the same admissibility gate the targeted generator applies (a valid
adjustment set exists in the truth, the empty set is not trivially valid, some atomic
knowledge-perturbation changes validity), the admissible set is collected in full, and the
treatment is drawn uniformly at random from it -- the gate decides which vertices may be asked,
never which one is. Separation is then measured, never targeted: it is the CPDAG distance from
$X$ to the nearest member of the analyst's committed set inside $X$'s undirected component, kept
(with status recorded, never dropped or imputed) when that set has no in-component member. The
sweep crosses component size $\{6,8,10,12\}$ with $\{2,3,4\}$ tiers, $40$ instances per cell
($480$ total) and $1{,}000$ corruption draws per grid point, otherwise identical to the tiered
track of \Cref{sec:synthetic}.

\begin{table}[h]
  \centering
  \small
  \caption{Queries drawn without targeting separation: Kendall $\taub$ of $\rval$ with survival
  AUC (instance bootstrap, $95\%$ CI) and paired bootstrap difference $\rval$ minus each
  baseline, $10{,}000$ resamples, $n=160$ per tier, $480$ pooled. Bold: interval excludes zero in
  favour of $\rval$; \textdagger: interval excludes zero against $\rval$.}
  \label{tab:unconfounded}
  \resizebox{\textwidth}{!}{%
  \begin{tabular}{lrcccccc}
    \toprule
    stratum & $n$ & $\taub(\rval)$ & $\Delta$ vs.\ sep. & $\Delta$ vs.\ $\kgz$ & $\Delta$ vs.\ $\rclaim$ & $\Delta$ vs.\ $|\Kset|$ & $\Delta$ vs.\ SHD \\
    \midrule
    2 tiers & 160 & 0.447 [0.364, 0.517] & 0.064 [$-$0.037, 0.165] & \textbf{0.444 [0.309, 0.575]} & \textbf{0.306 [0.201, 0.415]} & \textbf{0.541 [0.375, 0.701]} & \textbf{0.346 [0.214, 0.473]} \\
    3 tiers & 160 & 0.351 [0.224, 0.466] & \textdagger$-$0.128 [$-$0.239, $-$0.021] & \textbf{0.187 [0.021, 0.342]} & \textbf{0.102 [0.052, 0.159]} & \textbf{0.243 [0.064, 0.409]} & 0.162 [$-$0.008, 0.325] \\
    4 tiers & 160 & 0.196 [0.074, 0.315] & \textdagger$-$0.226 [$-$0.325, $-$0.130] & $-$0.053 [$-$0.212, 0.111] & \textbf{0.057 [0.014, 0.106]} & $-$0.008 [$-$0.180, 0.169] & $-$0.087 [$-$0.235, 0.063] \\
    pooled & 480 & 0.292 [0.220, 0.360] & $-$0.053 [$-$0.125, 0.017] & 0.074 [$-$0.012, 0.157] & \textbf{0.098 [0.064, 0.135]} & \textbf{0.118 [0.028, 0.207]} & \textbf{0.307 [0.199, 0.412]} \\
    \bottomrule
  \end{tabular}}
\end{table}

Marginally (table columns not shown), separation itself ranks survival at $\taub=0.38$, $0.48$
and $0.42$ per tier and $0.34$ $[0.28, 0.40]$ pooled, against $\rval$'s $0.45$, $0.35$, $0.20$ and
$0.29$ $[0.22, 0.36]$: it leads $\rval$ at three and four tiers and pooled, and the paired
difference is significant only at three and four tiers (\Cref{tab:unconfounded}). Separation is measured on every instance
here (no undefined rows), and differs from $\rval$ on $77\%$, $63\%$ and $46\%$ of instances per
tier ($62\%$ pooled). The radius is concentrated near its minimum: $\rval=1$ on $66\%$ of
instances ($316/480$), with mean $1.50$ (s.d.\ $0.80$) and a maximum of $5$.

\myparagraph{Interpretation.} Under a query rule that does not target separation, separation is
at least as good a marginal predictor of average-case survival as the radius, and better at
three and four tiers; pooled, $\rval$ keeps a significant lead over SHD and $|\Kset|$, ties
$\kgz$, and at four tiers is no longer distinguishable from either count or from SHD. This does
not undercut the radius as a diagnostic: it is exact, comes with a certificate naming orientations
whose retraction breaks $Z$, and is defined on queries where
separation is not\rev{, such as $1{,}033$ of the $2{,}516$ units of \Cref{sec:real}}. It does mean that, for a cheap average-case ranking on synthetic structure
with no such certificate required, separation is a serious competitor, and the main text reports
it as one rather than as a secondary check.

\myparagraph{\rev{A graph distance built for adjustment.}} \rev{The adjustment
identification distance (AID) of \citet{henckel2024gadjid} counts the treatment--outcome
pairs for which an adjustment set chosen in one graph is not valid in the other.
\begin{itemize}
  \item Restricted to the query's own pair, it is constant on the $480$ instances of
  \Cref{tab:unconfounded}.
  \item From $\Gz$ to the data-generating graph, which the analyst does not have, it
  gives $\taub=0.11$ on these instances, and $\rval$ leads it by $+0.19$ $[0.11, 0.26]$.
  \item From $\Gz$ to $\Chat$, which the analyst has, normalised over the graph, it is
  led by $\rval$ on the targeted tracks by $+0.31$ $[0.27, 0.34]$ under flips
  ($n=2{,}730$) and by $+0.97$ $[0.93, 1.01]$ on tiered knowledge ($n=1{,}374$).
\end{itemize}}

\subsection{A separate companion measured in elicited-claim units}
\label{sec:rclaim}

\myparagraph{Closure orientations and elicited claims.} Everything reported so
far concerns the breakdown radius $\rval$, which counts elementary revisions of
$\Kset_{\Gz}$; every result stated in closure orientations is a statement about
it (\Cref{rem:units}). This subsection defines a companion quantity in the unit
of elicited claims, and statements about $\rval$ do not transfer to it. The two
units can come apart. Because R1--R4 propagate automatically, a single elicited
claim can be responsible for many elements of $\Kset_{\Gz}$, so a count in
closure orientations and a count in claims need not agree even in order of
magnitude. The claim radius $\rclaim$ is the minimum number of elicited claims
whose retraction breaks the adjustment set.

\myparagraph{Claims that propagate.} In the real corpus a median of $5$
elicited claims cascades to $12$ closure orientations. In the most extreme case,
the \texttt{paths} network, a single claim orients a $15$-node chain and gives
$\rval = 14$. That value correctly states that $14$ closure orientations must be
revised before $Z$ breaks. Read as a budget of $13$ safe claims, however, it
would be a unit error, since retracting that one claim breaks the adjustment
set and the budget in claim units is zero. The single-claim fragility $\phione$,
the fraction of single claims whose withdrawal invalidates the set, reports
such cases directly.

The elicitation of \Cref{sec:real} provides claim sets of varying size and a
matched random control: each item asks for a causal order over one chain
component (\Cref{app:datasheet}), and random states orient the same edges. The
survival rankings of \Cref{sec:real} and \Cref{app:elicited} are stated in
$\rval$; the results in this subsection are the ones stated in $\rclaim$. On the
primary model's knowledge,
$141$ of the $157$ exact certificates name a claim whose withdrawal alone
breaks $Z$ ($0.90$ $[0.81, 0.97]$, $24$ networks), a candidate to confirm
first; other single claims may do the same. Deeper dependence also occurs: $8$ of the $229$ committed
sets have $\rclaim\ge 3$ ($0.035$ $[0.005, 0.073]$).

\myparagraph{The two units are positively associated.}\label{app:unit-agreement} On the
primary model's knowledge states, the claim radius and the breakdown radius
are positively associated: Kendall $\taub=0.66$ $[0.43, 0.84]$ over the $157$ exact
certificates ($24$ networks), and the ratio $\rval/\rclaim$ equals $1$ on
at least half of them. A breakdown radius of two or more coincides
with a single-claim failure on $7.8\%$ $[2.5\%, 14.6\%]$ of the $204$ queries
where both are defined, and a breakdown radius of three or more on $1.0\%$
$[0\%, 3.5\%]$. On elicited knowledge the cascade that separates the two units
is therefore rare, and the closure count can be read alongside the claim count,
though the two can order queries differently.

\myparagraph{\rev{A worked case.}} \rev{The elicited knowledge state of the network
\texttt{Acid\_1996} holds a single claim, \texttt{x4}\,$\to$\,\texttt{x1}, which is wrong
at the data-generating graph.
\begin{itemize}
  \item Query \texttt{x1}\,$\to$\,\texttt{x10}, $Z=\{\texttt{x2},\texttt{x4}\}$:
  $\rval=1$, and the certificate names \texttt{x4}\,$\to$\,\texttt{x1}
  ($\rclaim=1$). $Z$ is invalid at the truth, so checking that one orientation
  before reporting the estimate exposes the error.
  \item Query \texttt{x1}\,$\to$\,\texttt{x14}, $Z=\{\texttt{x2},\texttt{x8}\}$:
  $\rval=\infty$, and $Z$ is valid at the truth despite the wrong claim.
\end{itemize}
Of the $20$ scored queries on this network, $15$ have $\rval=1$, all with a committed
set invalid at the truth, and $4$ have $\rval=\infty$.}

\subsection{Elicited knowledge: further results}
\label{app:elicited}

The results below support \Cref{sec:real,sec:epsilon}. Every interval is a
$95\%$ percentile interval from a network-clustered bootstrap with $10{,}000$
resamples, computed separately for each knowledge condition. The conditions
and models are listed in \Cref{tab:conditions}.

\myparagraph{The within-state ranking.} The within-state result of
\Cref{tab:real-pooled} computes Kendall $\taub$ between $\rval$ and $\aucfrac$
inside each knowledge state, one network under one condition. The states are
combined by pooling pair counts, not by averaging statewise values: with $C$ and
$D$ the concordant and discordant pairs and $T_x$, $T_y$ the pairs tied only in
$\rval$ or only in $\aucfrac$, each counted over pairs of units in the same
state and summed over states, the statistic is
$(C-D)/\sqrt{(C+D+T_x)(C+D+T_y)}$. Pairs tied in both are dropped, so each
state is weighted by its number of pairs, and no statewise $\taub$ is formed or
needs to be defined. Only states in which $\rval$ varies enter; they are selected
once on the full sample and not reselected in bootstrap replicates, which draw
networks with replacement and include all of a drawn network's states (a network
drawn twice contributes twice). The permutation test shuffles $\rval$ within states,
and none of $10{,}000$ permutations reached the observed value. Of the $161$
knowledge states on the eight real-name conditions, \rev{$93$} show variation in
$\rval$. They hold \rev{$2{,}067$} units on $18$ networks, and neither $|\Kset|$ nor
$\kgz$ varies inside any of them; on these states the radius ranks survival at
$\taub=\rev{0.43}$ \rev{$[0.07, 0.69]$}. Leaving out one network at a time, the
within-state $\taub$ ranges from \rev{$0.24$ $[0.03, 0.69]$} (without
\texttt{insurance}) to \rev{$0.65$ $[0.46, 0.70]$} (without \texttt{barley}), $17$
networks each, and no removal yields an interval that includes zero. Sixteen of
the $18$ networks give a positive value, and among the \rev{$93$} states, \rev{$73$} have
more concordant than discordant pairs, $15$ fewer and \rev{$5$} as many.
\Cref{tab:within-arm} gives the value for each condition; all eight real-name
point estimates are positive. The two scrambled-name rows are of similar size ($0.38$ $[0.29, 0.77]$, $9$ networks;
$0.38$ $[-0.13, 0.61]$, $14$ networks), so we find no evidence that the
within-state association rests on recall of the published networks.

\begin{table}[h]
  \centering
  \small
  \caption{Within-state Kendall $\taub$ between $\rval$ and $\aucfrac$ by
  elicitation condition, $95\%$ network-clustered bootstrap intervals. The first
  eight rows are the real-name conditions pooled in \Cref{tab:real-pooled}; the
  last two use scrambled names. All eight real-name point estimates are
  positive. \rev{Units include the $94$ valid empty sets, all in real-name
  conditions.}}
  \label{tab:within-arm}
  \begin{tabular}{lrc}
    \toprule
    condition & units & $\taub$ [95\% CI] \\
    \midrule
    Qwen2.5 7B (primary) & \rev{195} & \rev{0.430 [0.291, 0.838]} \\
    Qwen2.5 7B, second presentation order & \rev{236} & \rev{0.641 [$-$0.306, 0.880]} \\
    Llama~3.1 8B & \rev{233} & \rev{0.742 [0.159, 0.797]} \\
    Gemma-3 27B & \rev{207} & \rev{0.182 [$-$0.436, 0.648]} \\
    Qwen2.5 32B & \rev{198} & \rev{0.250 [0.142, 0.901]} \\
    Llama~3.3 70B & \rev{344} & \rev{0.552 [0.184, 0.735]} \\
    Qwen2.5 72B & \rev{347} & \rev{0.370 [$-$0.007, 0.655]} \\
    Qwen2.5 72B, second presentation order & \rev{307} & \rev{0.100 [$-$0.085, 0.685]} \\
    \midrule
    Qwen2.5 7B, scrambled names ($9$ networks) & 171 & 0.376 [0.285, 0.771] \\
    Qwen2.5 72B, scrambled names ($14$ networks) & 227 & 0.383 [$-$0.128, 0.611] \\
    \bottomrule
  \end{tabular}
\end{table}

\myparagraph{Certificates across conditions.} The share of exact claim
certificates that name a single orientation is $0.90$ $[0.81, 0.97]$ for the
primary model, $0.94$ $[0.85, 0.99]$ for knowledge copying the data-generating
orientations, $0.90$ $[0.84, 0.95]$ for random orientations and $0.92$
$[0.86, 0.97]$ with scrambled names. Certificates with $\rclaim\ge 3$ number $8$
of $229$ for the primary model, and $1$, $12$ and $3$ for the three comparison
conditions in the order above.

\subsection{\rev{Learned equivalence classes}}
\label{app:discovery}

\rev{Every result above takes $\Chat$ to be the equivalence class of the
data-generating DAG. Here $\Chat$ is learned from data. We state which discovery
errors can break a valid set (\Cref{rem:discovery}), then measure their effect
on the committed set.}

{\color{revcolor}
\begin{remark}[Discovery errors that can and cannot break a valid set]
\label{rem:discovery}
Compare $\Chat$ with the CPDAG of the true DAG $D^\star$. An adjacency of
$D^\star$ absent from $\Chat$ is \emph{missing}, an adjacency of $\Chat$ absent
from $D^\star$ is \emph{extra}, a v-structure of $\Chat$ absent from $D^\star$ is
\emph{false}, and a v-structure of $D^\star$ absent from $\Chat$ is
\emph{missed}. Let $Z$ be a valid adjustment set for $(X,Y)$ in $\Gz$.
(i)~Let every directed edge of $D^\star$ be a directed edge of some
$D\in\Ext{\Chat}$, on the same vertex set. If $D\in\Ext{\Gz}$, or more generally
if $|\Kset_{\Gz}\setminus\dirset{D}|<\rval$, then $Z$ is a valid adjustment set
for $(X,Y)$ in $D^\star$. If $\rval=\infty$, this holds for every such
$D\in\Ext{\Chat}$. Extra adjacencies whose other orientations agree with a member
of the class therefore cannot break $Z$ within the budget of
\Cref{cor:distance}(c).
(ii)~The other three errors can break a set with $\rval=\infty$, including the
optimal set. In each example $\Chat$ is fully oriented, so $\Gz=\Chat$ and
$\rval=\infty$ by \Cref{cor:distance}(b). Missing adjacency: $\Chat$ is
$A\to X\leftarrow B$, $X\to Y$, with $Z=\Ostar=\emptyset$; $D^\star$ adds
$B\to Y$, which opens $X\leftarrow B\to Y$. False v-structure: $\Chat$ is
$X\to Y\leftarrow B$, with $Z=\Ostar=\{B\}$; in $D^\star=X\to Y\to B$ the node
$B$ descends from $Y$ and is forbidden. Missed v-structure: $\Chat$ is
$A\to Y\leftarrow X$, $Y\to W$, $X\to W$, with $Z=\Ostar=\{A\}$; $D^\star$ is
$A\to Y\leftarrow X$, $W\to X$, $W\to Y$, which opens $X\leftarrow W\to Y$.
Part (i) assumes that no retained edge is reversed and that no variable is
latent. A learned skeleton that merely contains the true one does not satisfy
it, since a spurious adjacency can create a false v-structure.
\end{remark}
\begin{proof}
In a DAG $D$, by the generalized adjustment criterion \citep{perkovic2018complete},
$Z$ is a valid adjustment set for $(X,Y)$ if and only if (a)~$Z$ avoids
$\mathrm{forb}(X,Y,D)=\De_D(\cn(X,Y,D))\cup\{X\}$, where $\cn(X,Y,D)$ is the
set of nodes other than $X$ on causal paths from $X$ to $Y$, and (b)~$Z$ blocks
every non-causal path from $X$ to $Y$. First, $Z$
is valid in $D$: if $D\in\Ext{\Gz}$ because validity in $\Gz$ is validity in
every member of $\Ext{\Gz}$; if $|\Kset_{\Gz}\setminus\dirset{D}|<\rval$ by
\Cref{cor:distance}(c); and if $\rval=\infty$ because $Z$ is then valid in
$\Chat$ (\Cref{cor:distance}(b)), hence in every member of $\Ext{\Chat}$. The
DAG $D^\star$ is $D$ with some edges deleted. (a)~Every causal path of $D^\star$
is a causal path of $D$, and $\De_{D^\star}(v)\subseteq\De_D(v)$ for every $v$,
so $\mathrm{forb}(X,Y,D^\star)\subseteq\mathrm{forb}(X,Y,D)$, which $Z$ avoids.
(b)~Let $p$ be a non-causal path from $X$ to $Y$ in $D^\star$ that is open given
$Z$. It is a path of $D$ with the same edge directions, so it is non-causal in
$D$ and has the same colliders. Its non-colliders lie outside $Z$ and its
colliders lie in $\An_{D^\star}(Z)\subseteq\An_D(Z)$, so $p$ is open given $Z$
in $D$, which contradicts the validity of $Z$ in $D$. Neither faithfulness nor
$D^\star\in\Ext{\Chat}$ is used. Part (ii) is checked on the three graphs by the
same two conditions. An exhaustive check of (i) on four vertices, over every
DAG $D$, every edge subset $D^\star$, every query and every set valid in $D$,
finds no violation in $121{,}584$ cases.
\end{proof}
}

\myparagraph{\rev{One extra or one missed edge.}} \rev{On $9{,}757$ random
linear-Gaussian DAGs with $5$ to $10$ or $15$ to $25$ nodes, we delete each edge of the
generating DAG in turn, or add each absent edge in every orientation that keeps the
graph acyclic. $\Chat$ is the CPDAG of the result, with the true orientations of four of
its undirected edges as knowledge. Among the cases with a committed set, the set changes
and is invalid in the generating DAG
\begin{itemize}
  \item for an added edge, in $0$ of $1{,}229{,}413$ cases, as \Cref{rem:discovery}(i)
  implies;
  \item for a missed edge two hops or more from the query, in $0.00062$
  $[0.00034, 0.00094]$ of $35{,}488$ cases.
\end{itemize}}

\myparagraph{\rev{Learned classes.}} \rev{On four Gaussian Bayesian networks
(\texttt{ecoli70}, \texttt{arth150}, \texttt{magic-niab}, \texttt{magic-irri}), we learn
$\Chat$ with PC and GES at three sample sizes, orient with truthful knowledge every
undirected edge of $\Chat$ that is also an edge of the generating DAG, and read off the
committed set as elsewhere. Whenever that set is invalid in the generating DAG, $\Gz$
differs from it, among the ancestors of $\{X,Y\}\cup Z$, by a missing adjacency or by a
reversed arrow, never by extra adjacencies alone, and none of the $534$ invalid sets
lacks such an error within two hops of $X$, $Y$ or $Z$. Conversely, restoring the true
skeleton and v-structures within two hops of the query while keeping every error PC or
GES made farther away leaves the committed set invalid in the generating DAG on $11$ of
the $514$ hybrids that remain acyclic with a committed set, $0.021$ $[0.012, 0.038]$
($0.038$ $[0.021, 0.068]$ under PC alone; $0$ of $588$ at three hops), so what the radius
needs of the class is its correctness near the query. The data test of
\citet{su2022robustness}, which compares the regression coefficients of $X$ across sets
valid in $\Gz$, cannot reveal such an invalid set when the generating DAG lies in the
class: all sets valid in $\Gz$ then identify the same functional
(\Cref{prop:sameradius}), so they are valid or invalid together.}

\myparagraph{\rev{A sample-size sweep over ten learners.}} \rev{We repeat this on the same
four networks at ten sample sizes, $n\in\{100, 200, 500, 10^3, 2\cdot10^3, 5\cdot10^3,
10^4, 2\cdot10^4, 5\cdot10^4, 10^5\}$, with ten seeds each, and ten CPDAG learners on the
same samples: six variants of PC-stable (Fisher-$z$ at $\alpha=0.01$ with and without a
depth cap of $3$, at $\alpha=0.001$ and at $\alpha_n=1/\sqrt{n}$, and the last with the
conservative or the majority collider rule), greedy hill climbing with BIC, and GES,
BOSS and GRaSP with BIC. GES exceeded the $900$\,s learning cap on $41$ of the
$4{,}000$ learned graphs, all on \texttt{arth150}, and these are left out. The queries
are $40$ pairs per network ($Y$ a descendant of $X$ in the generating DAG, $X$ on an
undirected edge of its CPDAG); the knowledge is the truthful orientation above, the
elicited claims of \Cref{sec:real}, or none. We call the class \emph{correct near the
query} when, on the ancestors of $\{X,Y\}\cup Z$ in the generating DAG, $\Chat$ misses no
true adjacency, reverses no true arrow, and admits the true orientations of its
undirected edges.
\begin{itemize}
  \item \emph{The certificate holds on learned classes.} When the class is correct near
  the query and fewer of the analyst's closure orientations are wrong there than
  $\rval$ (or $\rval=\infty$), the committed set is valid in the generating DAG in all
  $46{,}838$ such cases, for every learner, sample size and knowledge state, as
  \Cref{rem:discovery}(i) and \Cref{cor:distance}(c) imply. With the elicited claims on
  such classes, every committed set within the radius is valid ($12{,}139$), while
  $810$ of the $1{,}514$ beyond it ($53\%$) are invalid.
  \item \emph{Only errors at the query matter.} With no class error touching $X$, $Y$ or
  $Z$, $28$ of $11{,}802$ committed sets are invalid ($0.24\%$), and $2$ of $5{,}219$
  ($0.04\%$) when the nearest error is two hops or more away.
  \item \emph{Such errors become rarer with data.} For every learner the share of
  committed sets invalid in the generating DAG is lower at $n=10^5$ than at $n=10^3$,
  with a bootstrap interval of the difference below zero; under GRaSP it falls from
  $0.63$ $[0.59, 0.67]$ at $n=100$ to $0.06$ $[0.04, 0.08]$ at $n=10^5$. No learner reaches
  an invalid share of at most $0.05$ with a committed set on at least $95\%$ of the
  queries by $n=10^5$; BOSS and GRaSP reach $0.10$ and $90\%$ from $n=5\cdot10^4$. On
  \texttt{magic-irri}, whose nodes have up to eleven parents, the invalid share of GES,
  BOSS and GRaSP is still $0.18$ to $0.34$ at $n=10^5$.
  \item \emph{The radius converges.} Under GRaSP at $n=10^5$, the radius on the learned
  class equals the radius on the true class on $91\%$ $[89, 94]$ of the queries
  committed on both (Kendall $\taub=0.87$).
\end{itemize}
The table gives, for each learner, the share of committed sets invalid in the generating
DAG at $n=10^3$ and $n=10^5$, and at $n=10^5$ the share of queries with a committed set,
the share of committed sets whose class is correct near the query, and the share of
radii equal to the true-class radius (truthful knowledge; pooled over the four
networks).}

\begin{center}\begin{minipage}{\linewidth}\centering
  \small
  \captionof{table}{\rev{Learned classes, by learner: share of committed sets invalid in the generating DAG at two sample sizes and, at $n=10^5$, the share of queries with a committed set, the share of those whose class is correct near the query, and the share of radii equal to the true-class radius.}}\label{tab:learned-classes}
  {\color{revcolor}
  \begin{tabular}{lrrrrr}
    \toprule
    & \multicolumn{2}{c}{invalid share} & \multicolumn{3}{c}{at $n=10^5$} \\
    \cmidrule(lr){2-3}\cmidrule(lr){4-6}
    learner & $n=10^3$ & $n=10^5$ & committed & correct near query & same radius \\
    \midrule
    PC, $\alpha=0.01$, depth $\le3$ & 0.39 & 0.27 & 0.49 & 0.45 & 0.88 \\
    PC, $\alpha=0.01$ & 0.39 & 0.26 & 0.52 & 0.47 & 0.88 \\
    PC, $\alpha=0.001$ & 0.35 & 0.27 & 0.57 & 0.55 & 0.91 \\
    PC, $\alpha_n=1/\sqrt{n}$ & 0.42 & 0.27 & 0.56 & 0.55 & 0.91 \\
    \quad conservative colliders & 0.23 & 0.00 & 0.32 & 0.92 & 0.96 \\
    \quad majority colliders & 0.27 & 0.14 & 0.62 & 0.64 & 0.90 \\
    hill climbing & 0.45 & 0.33 & 0.74 & 0.36 & 0.61 \\
    GES & 0.41 & 0.11 & 0.93 & 0.65 & 0.82 \\
    BOSS & 0.34 & 0.08 & 0.90 & 0.79 & 0.78 \\
    GRaSP & 0.35 & 0.06 & 0.93 & 0.75 & 0.91 \\
    \bottomrule
  \end{tabular}}
\end{minipage}\end{center}

\myparagraph{\rev{What this means.}} \rev{Discovery error lies outside what the radius
certifies. The radius counts orientation errors inside $\Ext{\Chat}$, not errors in the
skeleton or the v-structures of $\Chat$, so a radius computed on a learned class
certifies the committed set relative to that class only, and should be reported with
the discovery method and the sample size. Empirically, an extra edge never broke a
committed set, and a missed edge far from the query rarely did; on the learned classes,
every error that broke one lies within two hops of the query, and the certificate held
whenever the class was correct near the query.}

\section{The released knowledge states}
\label{app:datasheet}

This appendix is the datasheet of the knowledge states used in
\Cref{sec:real}. A knowledge state here is a set of orientations for the edges a
CPDAG leaves undirected, elicited from a language model, made consistent under
Meek's rules, and paired with its consequence for the committed adjustment set.
The data-generating graph of each network is used only to build its CPDAG and to score the states; no
quantity the diagnostic computes uses it.

\myparagraph{Networks.} The questionnaire covers $33$ published networks,
Bayesian networks and DAGs drawn from applied studies, all taken from a single
public archive of published networks. For each
network we take the CPDAG of its data-generating DAG and ask about every chain
component with at most $20$ nodes. The components of \texttt{pathfinder} all
exceed that cap, so answers exist on $32$ networks. The analyses read subsets of
these: the per-query records \rev{were built with a cap of $500$ nodes, which leaves out} the five networks above \rev{it,} and
cover $27$, and the survival ranking has scorable units on $24$. \rev{The cap is not
needed for the radius: on those five networks (\texttt{link} and four \texttt{munin}
variants, $724$ to $1{,}041$ nodes), the radius is exact, never censored, on all $388$ of
the $1{,}540$ query--state units that admit a certificate ($254$ with $\rval=\infty$,
$124$ with $\rval=1$, $10$ with $\rval=2$; $188$ of them in the eight real-name
conditions). The top-state check takes a median of $0.10$ to $1.15$\,s per network,
and the slowest computation $55$\,s.} The within-state
and balanced analyses of \Cref{app:elicited,tab:balanced-full} use those of the
$24$ networks whose states meet their conditions.

\myparagraph{Items.} The questionnaire holds $540$ items. There are $480$ open
items, one per chain component ($120$ components, $369$ undirected pairs) under
each of two namings, the published variable codes and scrambled labels, and each
of two presentation orders of the variables. The other $60$ are control items,
one per naming on each of $30$ networks, which ask about $206$ pairs the CPDAG
already orients. One naming under one presentation order comprises $150$
items: the $120$ open items and the $30$ control items.

\myparagraph{Prompt.} An item names the network's domain in one phrase, lists
the variables of the component by published code or by scrambled label, states
that some pairs are directly related but that the data cannot tell which of each
pair causes the other, and lists those pairs. It then asks for a causal order
of the variables, earliest cause first, omitting any variable the model cannot
place, and for each pair the direction that order implies or \texttt{DECLINE},
with a confidence between $0$ and $1$. The order is the
primary instrument. A stated direction that contradicts the model's own order
is counted and the order is kept, a declined pair is an answer, and a pair the
answer never mentions is recorded as not reached.

\myparagraph{Models and decoding.} \Cref{tab:conditions} lists the ten
conditions of \Cref{sec:real}. Each item was put to the model once per
condition as a single message and decoded greedily, at temperature zero.

\begin{table}[h]
  \centering
  \small
  \caption{Elicitation conditions. The first row is the
  primary model. The first eight conditions use the published variable codes and
  are pooled in \Cref{sec:real}; the last two use scrambled labels.}
  \label{tab:conditions}
  \begin{tabular}{lll}
    \toprule
    model & names & presentation order \\
    \midrule
    Qwen2.5-7B-Instruct & published & first \\
    Qwen2.5-7B-Instruct & published & second \\
    Llama~3.1 8B & published & first \\
    Gemma-3-27B-it & published & first \\
    Qwen2.5-32B-Instruct & published & first \\
    Llama-3.3-70B-Instruct & published & first \\
    Qwen2.5-72B-Instruct & published & first \\
    Qwen2.5-72B-Instruct & published & second \\
    \midrule
    Qwen2.5-7B-Instruct & scrambled & first \\
    Qwen2.5-72B-Instruct & scrambled & first \\
    \bottomrule
  \end{tabular}
\end{table}

\myparagraph{Repair.} For each network the answered orientations
are closed under Meek's rules against the CPDAG. When no consistent closure
exists, the state is repaired as an analyst would repair it, by dropping
orientations in increasing order of stated confidence until the closure
succeeds, and the number dropped is recorded. All radii are computed on the
repaired state. For the primary model the repair
is needed on $6$ of $32$ networks and drops $43$ of $214$ orientations. It drops
$57$ of $196$ for the same model under the second presentation order, $41$ of
$264$ for Llama~3.1 8B and $12$ of $163$ under scrambled names. The primary
model keeps $171$ of the $369$ open pairs and declines $137$; $53$ of the $171$
disagree with the data-generating graph, a network mean of $0.325$
$[0.210, 0.449]$.

\myparagraph{Matched states and per-query records.} Three further states are
built on the primary model's edges and scored on the same queries: a random
state, which orients the edges uniformly among the choices that admit a
consistent closure, in three replicates; the empty state, which asserts nothing;
and, as a reference only, the state that copies the data-generating
orientations. The release records each query under each condition on the $27$ networks:
$528$ queries per condition and $1{,}444$ over the random replicates. Of the $528$ queries, the primary model's knowledge commits a set on
$229$; on $155$ it orients the component so that the outcome cannot descend from
the treatment, and $144$ are not amenable to adjustment.
{\color{revcolor}Two query frames are used, and the radius ranks survival within knowledge states
(computed as in \Cref{app:elicited}) in both:

\begin{center}\begin{minipage}{\linewidth}\centering
\small
\renewcommand{\arraystretch}{1.2}
\captionof{table}{\rev{The two query frames of the published-network experiments and the within-state rank correlation of the radius with survival in each.}}\label{tab:frames}
\begin{tabular}{@{}>{\raggedright\arraybackslash}p{0.17\linewidth}>{\raggedright\arraybackslash}p{0.53\linewidth}>{\raggedright\arraybackslash}p{0.24\linewidth}@{}}
\toprule
frame & a query $(X,Y)$ enters when & within-state $\taub$ \\
\midrule
release records (this appendix) & $X$ lies in or next to a chain component of at least two nodes and $Y$ is a possible descendant of $X$ in the CPDAG; at most $20$ evenly spaced pairs of the sorted list per network. Reads the CPDAG alone. & $0.63$ $[0.45, 0.76]$; $731$ units, $88$ states, $18$ networks \\
screen (\Cref{tab:real-pooled}) & $X$ lies in or next to a chain component of $\Chat$; $Y$ descends from $X$ in the data-generating graph; the empty set is not valid there; withdrawing one true orientation from complete knowledge invalidates that graph's optimal set. Every ordered pair on networks of at most $56$ nodes, a fixed seeded sample on larger ones; $543$ pairs on $25$ networks. & $0.43$ $[0.07, 0.69]$ \\
\bottomrule
\end{tabular}
\end{minipage}\end{center}

The two values come from different queries and states and are not a paired
comparison; the first has a within-state permutation $p=0.0005$ ($2{,}000$ shuffles).
The screen never depends on a radius, and $540$ of its pairs lie outside
\texttt{pathfinder}, where no component was asked.}

For each query, the release records what the analyst can compute without the
data-generating graph: the analyst's graph, the committed set and whether one
exists, the claim certificate searched to depth three with $\rclaim$ and the
named orientations, the radius and the fraction $\phione$. It records
separately, for scoring only, what uses the data-generating graph: the
agreement of each asserted orientation, whether the committed set holds there,
and the effect and realised estimation error under the linear-Gaussian model.
\rev{The committed set is computed by the graphical formula for the optimal set,
with the causal nodes located by a polynomial approximation; on $27$ of the $2{,}958$
records whose class can be enumerated it is a valid strict superset of the optimal
set, which leaves the radius unchanged (\Cref{prop:sameradius}). The released radius
column was computed with the back-door criterion, which is sufficient but not
necessary, and should be read as a lower bound on the radius under the generalized
criterion. The two differ on at least $8$ released records, on three query pairs, all
with a committed set other than the optimal set; none of them is among the $3{,}027$
elicited units recomputed under the generalized criterion in \Cref{app:predicate}.}

\myparagraph{Scrambled names and memorisation.} \Cref{tab:memorisation}
compares each model on published and scrambled names over the networks both
versions cover. No difference that would indicate recall of the published
networks has an interval excluding zero: the committed set does not fail more
often under scrambled names, and the share of disagreeing orientations does not
rise. Where both versions give an exact certificate, their claim radii agree as
often as those of two random replicates. Asked directly for the source
publication of each network from its variable list, Qwen2.5 7B and Llama~3.1 8B named it on
none of $29$ networks. The scrambled-name control therefore detects no
memorisation at 7B or at 72B. The one difference whose interval excludes zero
runs against recall: at 72B, published names give a larger share of
certificates at $\rclaim=1$, so the familiar names yield more fragile sets.
The converse check is weak as well: against $|\Kset|$-matched random
orientations of the same pairs ($20$ seeds), the primary model's claim accuracy
is $63.8\%$ $[49.0, 78.1]$ against $56.1\%$ $[51.5, 60.5]$, a paired
per-network difference of $+0.04$ $[-0.10, 0.17]$, and $+0.09$ $[-0.02, 0.18]$
pooled over the eight real-name conditions. The elicited states are therefore
used as realistic, varied knowledge inputs for the diagnostic, not as evidence
that the models supply accurate domain knowledge; the diagnostic itself never
reads the data-generating graph.

\begin{table}[h]
  \centering
  \small
  \caption{Published minus scrambled names, primary model family, over the
  networks both versions cover (nets); the first four rows are differences. $95\%$ network-clustered bootstrap intervals,
  $10{,}000$ resamples. The share of disagreeing orientations is given as a
  network mean and per query. Overlap is the Jaccard index of the queries that
  each version certifies, or certifies exactly; the last rows give the same
  quantities between two random replicates. The direct question about the
  source was put to the 7B and 8B models; Llama~3.1 8B also named the source on $0$ of $29$
  networks.}
  \label{tab:memorisation}
  \footnotesize
  \setlength{\tabcolsep}{4pt}
  \begin{tabular}{lcrcr}
    \toprule
    quantity & 7B & nets & 72B & nets \\
    \midrule
    set fails & $+$0.009 [$-$0.149, 0.169] & 25 & $+$0.057 [$-$0.090, 0.210] & 26 \\
    disagreeing share, network mean & $-$0.029 [$-$0.150, 0.089] & 30 & $-$0.088 [$-$0.241, 0.065] & 27 \\
    disagreeing share, per query & $-$0.037 [$-$0.184, 0.109] & 23 & $+$0.004 [$-$0.136, 0.147] & 23 \\
    share with $\rclaim=1$ & $+$0.052 [$-$0.079, 0.183] & 25 & $+$0.154 [0.065, 0.247] & 26 \\
    exact $\rclaim$ agrees & 0.841 [0.729, 0.926] & 17 & 0.885 [0.731, 0.975] & 19 \\
    \quad (queries) & $53/63$ & & $77/87$ & \\
    agreement minus random replicates & $+$0.079 [$-$0.045, 0.220] & 13 & $+$0.115 [$-$0.035, 0.259] & 14 \\
    overlap of certified queries & 0.444 [0.352, 0.535] & & 0.529 [0.429, 0.635] & \\
    overlap of exactly certified queries & 0.283 [0.175, 0.386] & & 0.363 [0.223, 0.508] & \\
    source publication named & $0/29$ & & -- & \\
    \midrule
    \multicolumn{5}{l}{two random replicates: exact $\rclaim$ agrees $82/95=0.863$ [0.739, 0.957] ($19$ networks);} \\
    \multicolumn{5}{l}{\quad overlap $0.638$ [0.537, 0.739] of certified and $0.503$ [0.371, 0.635] of exactly certified queries} \\
    \bottomrule
  \end{tabular}
\end{table}

\myparagraph{Stability of the answers.} Re-querying the primary model on its
$150$ released items, with the same weights at temperature zero, returns the
same answer for every asked pair on $108$ items, $72.0\%$ $[64.1, 78.3]$ over
$32$ networks, and on $76.9\%$ $[71.5, 82.5]$ of the $575$ pairs; the second
presentation order and the scrambled names give item agreement of $73.3\%$
$[64.3, 80.6]$ and $71.3\%$ $[64.1, 77.5]$. Decoding was greedy at temperature
zero (``Models and decoding'' above); we do not record the serving
engine, numerical precision, batch composition or random seeds used at
inference time. Greedy decoding at temperature zero is not a guarantee of
bit-for-bit reproducibility under most serving stacks, where floating-point
non-associativity interacting with non-deterministic GPU kernels and
batch composition can change which token is selected; because the serving
engine, numerical precision, batch composition and random seeds were not
recorded, the cause of the disagreement above cannot be identified from the
information available, and we cannot rule out genuine answer instability. This re-query does
not by itself measure the stability of the model's elicited knowledge. The
released states fix the knowledge, and every result on elicited knowledge in
this paper is computed from them: analyses conditional on the released
knowledge states are fully reproducible, whereas their acquisition (the
elicitation itself) is not guaranteed to be.

\myparagraph{Scope with respect to prior work.} Elicited orientations on
published networks already exist. CausalBN-Bench scores language-model edge
directions against fourteen bnlearn graphs and releases its prompts and labels
\citep{zhou2024causalbnbench}, and \citet{kitson2026pdg} score orientation
confidences under disguised variable names against the reference graphs of $26$
networks; we use scrambled names as the established control they are. The
states released here go further: they restrict elicitation to the orientations
the data cannot fix and pair each state with its consequence for a committed
adjustment set, and the matched random and empty states on the same
edges give each result a control.

\myparagraph{Licences and contents of the release.} The release, in the
supplementary material, contains the questionnaire, the prompts, the answers
of the ten conditions, the repaired states, and the per-query records, which include the matched random (three replicates) and empty
states. Network structures are not redistributed; each network is identified by
its published name and source. Model weights are available from their providers
under their own licences. All knowledge in the
release was elicited from the open-weight models of \Cref{tab:conditions}.

\section{Complete proofs for the polynomial case}
\label{app:onemove-details}
{\color{revcolor}\small
\providecommand{\pfstep}[1]{\par\smallskip\noindent\emph{#1}\enspace}
\providecommand{\pfcase}[1]{\par\noindent\hspace*{1em}\emph{#1}\enspace}
This appendix gives the complete proofs of
\Cref{lem:source,lem:parentsets,lem:culprit,lem:om-anchor,lem:om-remove,lem:om-add},
in this order, with the notation of \Cref{app:onemove}. In addition, $N(v)$ is
the set of neighbours of $v$, shortest paths of $T - W$, for a vertex set $W$,
are induced, and every AMO arises from a clique order, because the parents of a
vertex of an AMO are pairwise adjacent.

\paragraph{Three facts on chordal graphs.}
The first two are imported; the third follows from chordality.
\begin{itemize}
\item (Clique orders.) A chordal graph has a clique order that begins with any
given clique, in any given order, by maximum cardinality search
\citep{tarjan1984simple}.
\item (Simplicial vertices.) A chordal graph that is not complete has two
non-adjacent \emph{simplicial} vertices, whose neighbours are pairwise adjacent
\citep{dirac1961rigid}.
\item (\emph{Chord step}.) A vertex $y$ outside an induced path
$v_0, \dots, v_l$ and adjacent to $v_0$ and $v_l$ is adjacent to every $v_i$,
since otherwise two neighbours $v_i, v_j$ of $y$ on the path, consecutive among
them and with $j \ge i + 2$, give the chordless cycle
$y, v_i, v_{i+1}, \dots, v_j$.
\end{itemize}

\paragraph{Closed sets and their three rules.}
A set $S$ of orientations is \emph{closed} when some AMO contains it and $S$ is
the set of orientations shared by the AMOs that contain it. An AMO is closed. So
is $F_P$ for a parent set $P$: a clique order that begins with $P$ and then $X$
gives an AMO in which the parents of $X$ are $P$, the AMOs that contain
$\Gamma(P)$ are exactly the AMOs in which the parents of $X$ are $P$, and $F_P$
is the set of orientations they share
(\Cref{lem:product}(ii)). So is $A$, by the same lemma the set of orientations
shared by the AMOs that contain $\Kset \cap E(T)$, which are the AMOs that
contain $A$. The proofs below therefore work with AMOs of $T$ only. As the
parents of $X$ in an AMO are pairwise adjacent, $P_0$ and the moves $M_v$ are
parent sets. A closed set $S$ obeys three rules, since an AMO that contains $S$
would otherwise have a v-structure or a directed cycle.
\begin{itemize}
\item (R1)~If $a \to b \in S$ and $c \neq a$ is adjacent to $b$ and not to $a$,
then $b \to c \in S$.
\item (R2)~If $a \to b \in S$, $b \to c \in S$ and $a \sim c$, then
$a \to c \in S$.
\item (Propagation)~If $v_0, \dots, v_l$ is an induced path and
$v_0 \to v_1 \in S$, then $v_i \to v_{i+1} \in S$ for every $i$.
\end{itemize}

\begin{proof}[Proof of \Cref{lem:source}]
\emph{Step 1: no edge joins $O(P)$ to $R(P) \cup \{X\}$.}\enspace
A neighbour of $X$ outside $P$ lies in $R(P)$, and so does a neighbour outside
$P^{+}$ of a vertex of $R(P)$; hence no edge joins $O(P)$ to $R(P) \cup \{X\}$.

\pfstep{Step 2: every AMO that contains $\Gamma(P)$ contains (i), (ii) and (iii).} An AMO $D$ that contains $\Gamma(P)$ contains (i), and also (ii) and (iii). For
$r \in R(P)$, a shortest path
$X, v_1, \dots, v_l = r$ of $T - P$ is induced and $X \to v_1 \in D$, so it is
directed in $D$ by propagation. For (ii), if $k = X$ then $X \to r \in D$ because
$r \notin P$, and if $k \in P$ then $r \to k$ would close the directed cycle
$r \to k \to X \to v_1 \to \dots \to r$. For (iii), $k \to y_1 \in D$ by (ii),
and propagation gives $y_m \to w \in D$.

\pfstep{Step 3: clique orders can be assembled.}  Let $\sigma_1$ be a clique order of
$T[P \cup O(P)]$ and $\sigma_2$ a clique order of $T[P^{+} \cup R(P)]$ in which
$P^{+}$ precedes $R(P)$, and list $P \cup O(P)$ as in $\sigma_1$, then $X$, then
$R(P)$ as in $\sigma_2$. This is a clique order of $T$: a vertex of
$P \cup O(P)$ has the earlier neighbours it has in $\sigma_1$, those of $X$ are
$P$, and a vertex of $R(P)$, which has no neighbour in $O(P)$, has the earlier
neighbours it has in $\sigma_2$. Its AMO contains $\Gamma(P)$, orients the edges
inside $P \cup O(P)$ as $\sigma_1$ does and the edges that meet $R(P)$ as
$\sigma_2$ does.

\pfstep{Step 4: $F_P$ orients no edge inside $P \cup O(P)$.} For an edge $a - b$ inside $P \cup O(P)$, the chordal graph $T[P \cup O(P)]$ has
a clique order that begins with $a, b$ and one that begins with $b, a$, and
$T[P^{+} \cup R(P)]$ has one that begins with the clique $P^{+}$; assembling
them gives two AMOs that contain $\Gamma(P)$ and orient $a - b$ differently.

\pfstep{Step 5: inside $R(P)$, $F_P$ contains nothing beyond (iii).} Finally let $u \sim w$ in $R(P)$, and suppose that no rooted path of $P$ ends
with $u, w$. We construct an AMO that contains $\Gamma(P)$ and $w \to u$, so that
$u \to w \notin F_P$; this completes the description of $F_P$, and the kinds of
$C(P)$ are the orientations of $A$ reversed by (i), (ii) and (iii).
Let $H$ be $T[P^{+} \cup R(P)]$ with a new vertex $s$ adjacent to the vertices of
$P^{+}$ only. It is chordal, since a cycle of length at least four through $s$
has the chord that joins the two neighbours of $s$ on it. An induced path of $H$
from $s$ to $w$ has the form $s, k, y_1, \dots, y_m, w$ with $k \in P^{+}$ and
the later vertices in $R(P)$, because a second vertex of $P^{+}$ would be
adjacent to $s$. If $u$ lies on it, then $u = y_m$, because $u \sim w$, so
$m \ge 1$ and $k, y_1, \dots, y_m, w$ is a rooted path of $P$ that ends with
$u, w$. Hence $u$ lies on no induced path of $H$ from $s$ to $w$, and the claim
below gives a clique order of $H$ that begins with $s$ and has $w$ before $u$. In
it each $k \in P^{+}$ precedes each of its neighbours $r \in R(P)$, since
otherwise $s$ and $r$ would be non-adjacent earlier neighbours of $k$. Let
$\sigma_2$ list $P$, then $X$, then $R(P)$ in the order just obtained. A vertex
of $R(P)$ has in $\sigma_2$ the earlier neighbours it has in the order of $H$,
and $P^{+}$ is a clique, so $\sigma_2$ is a clique order of $T[P^{+} \cup R(P)]$
in which $P^{+}$ comes first and $w$ precedes $u$. Assembling it with a clique
order of $T[P \cup O(P)]$ gives the required AMO.

\emph{Claim.} Let $J$ be a chordal graph with distinct vertices $s, u, w$ such
that $u$ and $w$ are adjacent and $u$ lies on no induced path from $s$ to $w$.
Then $J$ has a clique order that begins with $s$ and has $w$ before $u$. We
argue by induction on the number of vertices. If $J$ is complete, list $s, w, u$
and then the other vertices. Otherwise $J$ has a simplicial vertex
$t \notin \{s, w\}$, as shown next. If $t = u$, take a clique order of $J - u$
that begins with $s$ and put $u$ last. If $t \neq u$, the graph $J - t$ is
chordal and its induced paths are induced paths of $J$, so by induction it has a
clique order that begins with $s$ and has $w$ before $u$; put $t$ last. In both
cases the earlier neighbours of the last vertex are all its neighbours, which
are pairwise adjacent. 
\pfstep{Existence of $t$.} To find $t$, suppose that every simplicial vertex of $J$
lies in $\{s, w\}$. Then $s$ and $w$ are simplicial and non-adjacent
\citep{dirac1961rigid}, and the set $N_w$ of neighbours of $w$ is pairwise
adjacent and contains $u$. No path of $J - (N_w \setminus \{u\}) - w$ joins $s$
to $u$: a shortest one would be induced, with $u$ as its only vertex adjacent to
$w$, and with $w$ added it would be an induced path from $s$ to $w$ through $u$.
Let $\Omega_s$ be the component of $s$ in $J - N_w$. It does not contain $w$,
which is isolated in $J - N_w$, and $u$ has no neighbour in $\Omega_s$, since a
path from $s$ to such a neighbour inside $\Omega_s$, followed by $u$, would join
$s$ to $u$ in $J - (N_w \setminus \{u\}) - w$. Let
$\Omega$ be a component of $J - N_w$ other than $\Omega_s$ and $\{w\}$, and
$N_\Omega \subseteq N_w$ the set of neighbours of $\Omega$ outside it. If
$J[\Omega \cup N_\Omega]$ is complete, every vertex of $\Omega$ is simplicial in
$J$. If it is not, it has two non-adjacent simplicial vertices, one of which
lies in $\Omega$ because $N_\Omega$ is pairwise adjacent, and that one is
simplicial in $J$ because its neighbours lie in $\Omega \cup N_\Omega$. Both
cases contradict the assumption, so no such $\Omega$ exists and every neighbour
of $u$ lies in $(N_w \setminus \{u\}) \cup \{w\}$, a set of pairwise adjacent
vertices. Then $u$ is a simplicial vertex outside $\{s, w\}$, a contradiction.
\end{proof}

\begin{proof}[Proof of \Cref{lem:parentsets}]
Fix a parent set $P$ and $D^\ast \in \Ext{\Gz}$, and write
$S_P = A \setminus C(P)$.

\pfstep{Step 1: a triangle property.} If $a \to b \in F_P$ and a vertex $c$ is adjacent to
$a$ and $b$, then $F_P$ orients $a - c$ or $b - c$. Suppose it orients neither.
By \Cref{lem:source}, an edge that $F_P$ leaves unoriented lies inside
$P \cup O(P)$ or inside $R(P)$, and the head of an orientation of $F_P$ is $X$ or
lies in $R(P)$. All edges at $X$ are oriented, so $b \in R(P)$, hence
$c \in R(P)$ and then $a \in R(P)$, and $a \to b$ is of kind (iii): there is a
rooted path $y_0, y_1, \dots, y_m, b$ with $y_m = a$. Since $b$ is adjacent to no
$y_j$ with $j < m$, the vertex $c$ is not on it. If $c$ is adjacent to no $y_j$
with $j < m$, then $y_0, \dots, y_m, c$ is a rooted path and $a \to c \in F_P$.
Otherwise let $j$ be least with $y_j \sim c$; then $y_0, \dots, y_j, c, b$ is a
rooted path and $c \to b \in F_P$. Both cases contradict the choice of $c$.

\pfstep{Step 2: projection.} Let $D_0$ be an AMO, and let $\Pi$ orient each edge as $F_P$
does when $F_P$ orients it and as $D_0$ does otherwise. Then $\Pi$ is an AMO, and
it contains $\Gamma(P) \subseteq F_P$. Indeed, the two edges of a v-structure
$a \to b \leftarrow c$ of $\Pi$ do not both come from $F_P$ or both from $D_0$,
which lie in AMOs, and if $a \to b \in F_P$ and $c \to b$ comes from $D_0$, then
R1 puts $b \to c$ in $F_P$. A shortest directed cycle of $\Pi$ is a triangle: the
cycle of $T$ on the vertices of a longer one has a chord, and either orientation
of the chord closes a shorter directed cycle. Let the triangle be
$a \to b \to c \to a$. Its edges do not all come from $F_P$ or all from $D_0$. If
exactly two come from $F_P$, say $a \to b$ and $b \to c$, then R2 puts $a \to c$
in $F_P$. If only $a \to b$ does, the triangle property is contradicted.

\pfstep{Step 3: closedness.} Let $D_0$ be the restriction of $D^\ast$ to $E(T)$, an AMO
that contains $A$ (\Cref{lem:product}(i)), and $\Pi$ its projection. Then $\Pi$
contains the reverse of each element of $C(P)$, and it contains each
$a \to b \in S_P$, either because $a \to b \in F_P$ or because $F_P$ leaves the
edge unoriented and $D_0$ has $a \to b$. So $A \cap \Pi = S_P$. An orientation
shared by the AMOs that contain $S_P$ lies in $A$, because the AMOs that contain
$A$ are among them, and in $\Pi$, which is one of them; hence $S_P$ is closed.
By \Cref{lem:product}(ii), the orientations of
$\mathrm{cl}(\Kset_{\Gz} \setminus C(P))$ inside $T$ are those of $S_P$, and
$\mathrm{cl}(\Kset_{\Gz} \setminus C(P)) \subseteq \Kset_{\Gz}$ by
\Cref{rem:groundset}(ii); as $C(P)$ lies inside $T$, the set
$\Kset_{\Gz} \setminus C(P)$ is closed. It is therefore the set of closure
orientations of $G_P$, whence $\Gz \preceq G_P$ by \Cref{lem:orderid} and
$d(\Gz, G_P) = c(P)$ by \Cref{cor:distance}(a).

\pfstep{Step 4: disagreement.} Let $D \in \Ext{\Chat}$ with $\Pa_D(X) \cap T = P$. Its
restriction to $E(T)$ is an AMO (\Cref{lem:product}(i)) that contains
$\Gamma(P)$, so it contains $F_P$ and no element of $C(P)$, and
$|\Kset^X \setminus \dirset{D}| \ge c(P)$. Let $D_P$ consist of $\dirset{\Chat}$,
of $\Pi$, and of the orientations of $D^\ast$ outside $E(T)$. By
\Cref{lem:product}(i), $D_P \in \Ext{\Chat}$; it contains $\Kset_{\Gz} \setminus
\Kset^X$, the parents of $X$ in it inside $T$ are $P$, and $\Kset^X \setminus
\dirset{D_P} = A \setminus \Pi = C(P)$, which is the case of equality. Moreover
$D_P$ contains $\Kset_{\Gz} \setminus C(P)$, so $D_P \in \Ext{G_P}$ by Meek's
theorem.

\pfstep{Step 5: the radius.} If $Z$ is not valid in $G_P$, then $G_P$ is a failing state at
distance $c(P)$ from $\Gz$, so $\rval \le c(P)$; in particular no parent set
fails when $\rval = \infty$. Conversely, let $\rval < \infty$. By
\Cref{lem:locality}(ii) some $D \in \Ext{\Chat}$ makes $Z$ invalid and has
$|\Kset^X \setminus \dirset{D}| = \rval$. Let $P = \Pa_D(X) \cap T$, so that
$c(P) \le \rval$, and take $D_P$ as above. The parents of $X$ are the same in
$D_P$ and in $D$, because the edges at $X$ outside $E(T)$ are directed in
$\Chat$. Hence $Z$ is invalid in $D_P$ by \Cref{lem:locality}(i), and $Z$ is not
valid in $G_P$ since $D_P \in \Ext{G_P}$.
\end{proof}

\begin{proof}[Proof of \Cref{lem:culprit}]
Let $G$ be $\Gz$ or $G_P$, and let $S$ be the set of its orientations inside
$T$, that is $A$ or $S_P = A \setminus C(P)$. By \Cref{lem:parentsets} and its
proof, $G \succeq \Gz$ and $S$ is closed. A \emph{witness} for $S$ is a path
$X = v_0, v_1, \dots, v_l$ of $T$ with $l \ge 1$ and $v_l \in B$ such that $S$
orients $X - v_1$ in neither direction and contains no $v_j \to v_i$ with
$i < j$.

\emph{Step 1: $Z$ is not valid in $G$ if and only if $S$ has a witness.} By
\Cref{cor:amenability}, which applies to $G \succeq \Gz$, $Z$ is not valid in
$G$ if and only if $G$ is not amenable relative to $(X, Y)$, that is, has an
\emph{open} path: a path $X = w_0, \dots, w_k = Y$ of $G$ with no directed edge
$w_j \to w_i$ of $G$, $i < j$, that does not begin with $X \to w_1$
\citep[Definitions~3.1 and~4.3]{perkovic2017cpdag}; its first edge is then
undirected in $G$. Recall that $\Chat$ has no partially directed cycle, that its
undirected edges are the edges inside chain components, and that $a \to b$ and
$b - c$ in $\Chat$ imply $a \to c$ (proof of \Cref{lem:product}); the directed
edges of $G$ inside $T$ are the orientations of $S$.

\pfstep{A witness gives an open path.} Let $\pi$ be a witness that ends at $b$. If $Y \in T$, then $b = Y$ and $\pi$ is
open. Otherwise let $b \to u_1 \to \dots \to u_q = Y$ consist of directed edges
of $\Chat$. No $u_i$ lies in $T$, since a path of $T$ from $u_i$ to $b$ would
close a partially directed cycle, and $\pi$ followed by $u_1, \dots, u_q$ is an
open path: $S$ has no backward orientation on $\pi$, a directed edge
$u_j \to u_i$ of $G$ with $i < j$ would close a directed cycle in each DAG of
$\Ext{G}$, and a directed edge $u_j \to v_i$, which is a directed edge of
$\Chat$, would close a partially directed cycle with
$b \to u_1 \to \dots \to u_j$ and a path of $T$ from $v_i$ to $b$.

\pfstep{An open path gives a witness.} Conversely, let $w_0, \dots, w_k$ be open, so that $w_1 \in T$, and let $j$ be
the last index with $w_j \in T$. All of $w_0, \dots, w_j$ lie in $T$: otherwise
let $i$ be the first index with $w_i \notin T$ and $i' > i$ the first later
index with $w_{i'} \in T$; the edges $w_{i-1} w_i$ and $w_{i'-1} w_{i'}$ are
directed forward in $\Chat$, the edges between them are directed forward or
undirected in $\Chat$, and a path of $T$ from $w_{i'}$ to $w_{i-1}$ closes a
partially directed cycle. So $w_0, \dots, w_j$ is a path of $T$ whose first edge
$S$ leaves unoriented and on which $S$ has no backward orientation. If
$Y \in T$, then $j = k$ and it is a witness. If
$Y \notin T$, take a shortest path $u_0, \dots, u_q$ of $\Chat$ from $w_j$ to $Y$
whose first edge is directed forward and whose other edges are directed forward
or undirected; $w_j, \dots, w_k$ is such a path. It has no undirected edge: the
first one, $u_i - u_{i+1}$, would follow a directed edge $u_{i-1} \to u_i$, so
$u_{i-1} \to u_{i+1}$ would be a directed edge of $\Chat$ and $u_i$ could be
left out; so $w_j \in B$, as $w_j \neq X$ because $j \ge 1$, and
$w_0, \dots, w_j$ is a witness.

\emph{Step 2: $S_P$ has a witness if and only if (F1) or (F2) holds.} Since $Z$
is valid in $\Gz$, $A$ has no witness. Let $\mathit{Ch} = \{v : X \to v \in A\}$
and $N_0 = N_X \setminus (P_0 \cup \mathit{Ch})$. As $\Gamma(P) \subseteq F_P$
orients every edge at $X$, an orientation of $A$ at $X$ lies in $C(P)$ exactly
when it disagrees with $\Gamma(P)$. So in $S_P$ the parents of $X$ are
$P_0 \cap P$, its children are $\mathit{Ch} \setminus P$, and $X - v$ is
unoriented exactly for $v \in N_0 \cup (P_0 \setminus P) \cup (\mathit{Ch} \cap
P)$.

\pfstep{Auxiliary statement.}  Let $S$ be $A$ or $S_P$, let $U$ contain the parents
of $X$ in $S$, and let $q \in N_X \setminus U$ be such that $S$ leaves $X - q$
unoriented and $q$ is joined to $B$ off $\{X\} \cup U$. Then $S$ has a witness.
We argue by induction on the length $m$ of a shortest path $q = u_0, \dots, u_m$
of $T - X - U$ from $q$ to $B$. This path is induced, so the only edges between
non-consecutive vertices of $X, u_0, \dots, u_m$ are edges $X - u_i$ with
$i \ge 1$, and $S$ contains no $u_i \to X$ with $i \ge 1$ because
$u_i \notin U$. Hence
$X, u_0, \dots, u_m$ is a witness unless $S$ contains some $u_{i+1} \to u_i$. In
that case R1, applied down the induced path, gives $u_1 \to u_0 \in S$. Then
$u_1 \sim X$, since otherwise R1 would give $u_0 \to X \in S$, and
$X \to u_1 \notin S$, since otherwise R2 would give $X \to u_0 \in S$. So
$u_1 \in N_X \setminus U$, $S$ leaves $X - u_1$ unoriented, and the induction
hypothesis applies to $u_1$.

\pfstep{(F1) or (F2) gives a witness.} Under (F1) this applies to $S_P$ with $U = P_0$ and $q = p$, and under (F2) with
$U = P$ and $q = z$; in both cases $S_P$ has a witness.
\pfstep{A witness gives (F1) or (F2).} Let
$X, v_1, \dots, v_l$ be a shortest witness for $S_P$. If $v_i \sim v_j$ with
$1 \le i$ and $i + 2 \le j$, then $v_j \to v_i \notin S_P$, and leaving out
$v_{i+1}, \dots, v_{j-1}$ gives a shorter witness: the first edge is unchanged
and each pair of vertices of the new path is a pair of the old one, in the same
order. If $X \sim v_j$ with $j \ge 2$, then $X \to v_j \in S_P$, since otherwise
$X, v_j, \dots, v_l$ is a shorter witness; so $v_j \in \mathit{Ch} \setminus P$.
Hence $v_1, \dots, v_l$ is a path whose vertices after $v_1$ avoid $X$, $P_0$ and
$P$. If $v_1 \in P_0 \setminus P$, (F2) holds with $z = v_1$. If
$v_1 \in P \setminus P_0$, (F1) holds with $p = v_1$. The case
$v_1 \in N_0 \setminus P$ is impossible: the statement shown above, with
$S = A$, $U = P_0$ and $q = v_1$, would give a witness for $A$.
\end{proof}

\begin{proof}[Proof of \Cref{lem:om-anchor}]
(a) Among the AMOs that contain $A$, let $D$ have the fewest parents of $X$;
these parents include $P_0$. Suppose that $q \to X \in D$ with
$q \notin P_0$. Then $A$ contains neither orientation of $X - q$ and is closed, so some AMO $D_2$ that
contains $A$ has $X \to q$. Let $W$ consist of $q$ and its descendants in $D_2$;
then $X \notin W$ and no edge of $D_2$ leaves $W$. Let $D'$ agree with $D_2$ on
the edges that meet $W$ and with $D$ on the others. It is the orientation given
by the order that lists the vertices outside $W$ in a topological order of $D$
and then $W$ in a topological order of $D_2$. This is a clique order: the earlier
neighbours of a vertex outside $W$ are parents of it in $D$, and those of a
vertex of $W$ are its parents in $D_2$. So $D'$ is an AMO. It contains $A$, as
$D$ and $D_2$ do, and the parents of $X$ in it are those in $D$ that lie outside
$W$, so $q$ is not one of them. This contradicts the choice of $D$. The second
statement is \Cref{lem:source}(ii) for $P_0$, because $D_A$ contains $F_{P_0}$
and $A$.
(b) Let $i$ be least with $v_{i+1} \to v_i \in A$. Then $i \ge 1$ because
$v_1 \notin P_0$, and R1 gives $v_i \to v_{i-1} \in A$, against the choice of
$i$.
\end{proof}

\begin{proof}[Proof of \Cref{lem:om-remove}]
Write $P' = M_z = P_0 \setminus \{z\}$, $R' = R(P') \supseteq R(P_0)$ and
$\Delta = R' \setminus R(P_0)$. 
\pfstep{The inclusion implies the inequality.} For $z \to p \in C(P') \setminus C(P)$ with
$p \in P_0 \setminus P$, the orientation $p \to X$ lies in $A$, in $C(P)$ since
$p \notin P$, and not in $C(P')$ since $p \in P'$. This is an injection of
$C(P') \setminus C(P)$ into $C(P) \setminus C(P')$, so the inclusion implies
$c(P') \le c(P)$. 
\pfstep{($\Delta$1)}$\Delta \cap N_X = \{z\}$: the neighbours of $X$
outside $P_0$ lie in $R(P_0)$, those in $P'$ are not in $R'$, and
$z \in R' \setminus R(P_0)$. 
\pfstep{($\Delta$2)}No edge joins $\Delta \setminus \{z\}$
to $R(P_0)$, since its end in $\Delta$ would lie in $R(P_0)$.

\pfstep{($\Delta$3)}Each $v \in \Delta \setminus \{z\}$ lies in $R(P)$, and it is not
adjacent to $X$ by ($\Delta$1). A path of $T - P'$ from $X$ to $v$ passes
through $z$, because $v \notin R(P_0)$. Its part after $z$ avoids $X$ and $P_0$,
and it avoids $N_X \setminus P_0$ as well, because from a vertex $t$ of that set
on it the path $X, t, \dots, v$ would avoid $P_0$. So that part avoids
$N_X \supseteq P$, and $X, z$ followed by it is a path that avoids $P$.

Let $e \in C(P')$, of one of the four kinds of \Cref{lem:source} for $P'$. We
show that $e \in C(P)$ or $e = z \to p$ with $p \in P_0 \setminus P$, or we
reach a contradiction.

\pfstep{Kinds 1 and 2.} $A$ contains no $X \to p$ with $p \in P' \subseteq P_0$, and
the only $v \to X \in A$ with $v \notin P'$ is $z \to X$, which lies in $C(P)$
because $z \notin P$.

\pfstep{Kind 3.} Let $e = r \to k$ with $k \in P'$ and $r \in R'$. By
\Cref{lem:om-anchor}(a), $r \notin R(P_0)$, so $r \in \Delta$. If $r = z$, either
$k \in P$, and then $k \to z \in F_P$ because $z \in R(P)$, or
$k \in P_0 \setminus P$. If $r \neq z$, then $r \in R(P)$ and $r \not\sim X$ by
($\Delta$3), and $k \to r \in F_P$: by (ii) if $k \in P$, and as the last edge
of the rooted path $X, k, r$ of $P$ otherwise.

\pfstep{Kind 4.} Let $e = w \to u$, where $\pi = k, y_1, \dots, y_m, y_{m+1}$ is a
rooted path of $P'$ with $y_m = u$ and $y_{m+1} = w$. 
\pfcase{Case $k = X$.}
By \Cref{lem:om-anchor}(b), $y_1 \in P_0$, so $y_1 = z$. The later vertices are
not adjacent to $X$, so $\pi$ avoids $P$ and is a rooted path of $P$, and
$u \to w \in F_P$. 
\pfcase{Case $k \in P'$ and $z \notin \pi$.} The path
$y_1, \dots, y_{m+1}$ lies in $R' \setminus \{z\}$, hence in $R(P_0)$ or in
$\Delta \setminus \{z\}$ by ($\Delta$2). In the first case $D_A$ contains
$k \to y_1$ (\Cref{lem:om-anchor}(a)) and, by propagation, $u \to w$, although
$w \to u \in A \subseteq D_A$. In the second case the $y_i$ lie in $R(P)$ and
are not adjacent to $X$ ($\Delta$3), so $\pi$ is a rooted path of $P$ if
$k \in P$, and $X, k, y_1, \dots, y_{m+1}$ is one otherwise; again
$u \to w \in F_P$. 
\pfcase{Case $k \in P'$ and $z \in \pi$.} Since $k \sim z$
and $\pi$ is induced, $z = y_1$. Let $I$ be the set of $i \in \{2, \dots, m+1\}$
with $X \sim y_i$. If $I$ is empty, $X, z, y_2, \dots, y_{m+1}$ is a rooted path
of $P$ and $u \to w \in F_P$. If its largest element $i$ is at most $m$, then
$X, y_i, \dots, y_{m+1}$ is an induced path and $y_i \notin P_0$ by
($\Delta$1), so \Cref{lem:om-anchor}(b) excludes $w \to u \in A$. If
$m + 1 \in I$, the vertex $X$ is adjacent to both ends of the induced path
$z, y_2, \dots, y_{m+1}$, and the chord step, for the cycle formed by $X$ and
this path, gives $X \sim y_2$. Since $k \to X \in A$ and $k \not\sim y_2$, R1
gives $X \to y_2 \in A$. Then $z \to X \in A$ and R2 give $z \to y_2 \in A$, and
propagation along $z, y_2, \dots, y_{m+1}$ gives $u \to w \in A$, a
contradiction.
\end{proof}

\begin{proof}[Proof of \Cref{lem:om-add}]
Let $U = P \cap P_0$. Since $P$ is pairwise adjacent and contains $q$, $U
\subseteq N(q)$, so $U = P_0 \cap N(q)$ by (i) and $M = M_q = U \cup \{q\}
\subseteq P$. Let $Q' = P \setminus M$ and $L = R(M) \setminus (R(P) \cup Q')$,
so that $R(M)$ is the disjoint union of $R(P)$, $Q'$ and $L$. 
\pfstep{(L1)}$L$ contains
no neighbour of $X$, and no edge joins $L$ to $R(P)$: indeed
$N_X \cap R(M) = (N_X \setminus P) \cup Q'$ with
$N_X \setminus P \subseteq R(P)$, and a vertex outside $P^{+}$ with a neighbour
in $R(P)$ lies in $R(P)$. 
\pfstep{(L2)}For each $v \in L$ there are $q' \in Q'$ and an
induced path $q', \beta_1, \dots, \beta_s = v$ with every $\beta_i \in L$. A path
of $T - M$ from $X$ to $v$ meets $P$, hence $Q'$; after its last vertex $q'$ in
$Q'$ it avoids $P^{+}$ and has no vertex in $R(P)$, since $v$ would then lie in
$R(P)$; so it stays in $L$, and a shortest path from $q'$ to $v$ in
$T[L \cup \{q'\}]$ is induced. 
\pfstep{(L3)}$D_A$ contains $X \to q$ and $X \to q'$ for
$q' \in Q'$, because the parents of $X$ in it are $P_0$; the path of (L2) is
directed from $q'$ to $v$ in $D_A$, by propagation along $X, q', \beta_1, \dots,
v$, which is induced by (L1); and $q \to v \in D_A$ if $q \sim v \in L$, since
$v \to q$ would make the v-structure $X \to q \leftarrow v$.

Let $e \in C(M)$, of one of the four kinds of \Cref{lem:source} for $M$. We show
that $e \in C(P)$ or reach a contradiction.

\pfstep{Kinds 1 and 2.} If $e = v \to X$ with $v \notin M$, then
$v \in P_0 \setminus U$, so $v \notin P$ and $e \in C(P)$; and if $e = X \to p$
with $p \in M$, then $p = q \in P$ and $e \in C(P)$.

\pfstep{Kind 3.} Let $e = r \to k$ with $k \in M$ and $r \in R(M)$. If $r \in R(P)$,
then $k \to r \in F_P$ because $k \in P$. If $r \in Q'$, then $k = q$ is excluded
by (ii), and $k \in U$ would give $r \to X \in A$ by R2, although
$r \notin P_0$. If
$r \in L$, then by (L2) and (L3) $D_A$ contains $q \to r$ when $k = q$, and a
directed path $k \to X \to q' \to \dots \to r$, hence $k \to r$, when $k \in U$;
both contradict $e \in A \subseteq D_A$.

\pfstep{Kind 4.} Let $e = w \to u$, where $\pi = k, y_1, \dots, y_m, w$ is a rooted
path of $M$ with $y_m = u$. 
\pfcase{Case $k = X$.} By
\Cref{lem:om-anchor}(b), $y_1 \in P_0$, so $y_1 \in P_0 \setminus U = P_0
\setminus P$. The later vertices are not adjacent to $X$, so $\pi$ avoids $P$ and
is a rooted path of $P$, and $u \to w \in F_P$. 
\pfcase{Case $k \in M$.} Every
vertex of $Q'$ is adjacent to $k$, so only $y_1$ can lie in $Q'$. If
$y_1 \in Q'$, the vertices after $y_1$ form a path in $R(P) \cup L$, hence
inside $R(P)$ or inside $L$ by (L1). Inside $R(P)$, $u \to w$ is in (ii) for $P$
when $m = 1$ and is the last edge of the rooted path $y_1, \dots, y_m, w$ of $P$
when $m \ge 2$. Inside $L$, $X, y_1, \dots, y_m, w$ is an induced path with
$y_1 \notin P_0$, and \Cref{lem:om-anchor}(b) excludes $e \in A$. If
$y_1 \notin Q'$, the path $y_1, \dots, y_m, w$ lies inside $R(P)$, and then
$\pi$ is a rooted path of $P$, or inside $L$, and then $D_A$ contains
$k \to y_1$, as for kind 3, hence $u \to w$ by propagation, against
$e \in A \subseteq D_A$.
\end{proof}
}

\end{document}